\pdfoutput=1
\documentclass{article}

\usepackage{microtype}
\usepackage{graphicx}
\usepackage{subcaption}
\usepackage{booktabs}
\usepackage{multirow}
\usepackage{makecell}
\usepackage{array}
\usepackage{hyperref}
\usepackage{xurl}   %

\usepackage[preprint]{icml2027}

\usepackage{amsmath}
\usepackage{newtxmath}       %
\usepackage{bm}
\usepackage{mathtools}
\usepackage{xcolor}

\usepackage{pifont}
\usepackage{longtable}
\definecolor{passg}{HTML}{2F9E6B}\definecolor{failr}{HTML}{D64545}
\definecolor{passgreen}{HTML}{2F9E6B}\definecolor{zerogrey}{HTML}{9AA5B1}
\usepackage{colortbl}
\usepackage{fvextra}
\usepackage[most]{tcolorbox}
\usepackage{placeins}   %
\renewcommand{\topfraction}{0.95}\renewcommand{\textfraction}{0.05}

\usepackage[scaled=0.92]{helvet}
\usepackage[capitalize,noabbrev]{cleveref}
\definecolor{pink}{HTML}{1C2333}\definecolor{pborder}{HTML}{C9D1DC}\definecolor{pgrey}{HTML}{7B8794}
\definecolor{paccent}{HTML}{3E7488}\definecolor{pcard}{HTML}{F3F5F8}\definecolor{pcode}{HTML}{2D4A63}
\newtcolorbox{promptbox}[3][pink]{enhanced, breakable, colback=white, colframe=pborder, boxrule=0.5pt, arc=3pt,
  left=11pt, right=11pt, top=5pt, bottom=8pt, toptitle=3.5pt, bottomtitle=3.5pt, colbacktitle=#1, coltitle=white,
  fonttitle=\sffamily\footnotesize, title={\texttt{\bfseries #2}\hfill{\color{white!78!#1}#3}},
  title after break={\texttt{\bfseries #2}\hfill{\color{white!78!#1}continued}},
  borderline west={2.2pt}{0pt}{#1}, fontupper=\small\color{pink}\frenchspacing, before upper={\parskip=3pt},
  before skip=8pt, after skip=10pt}
\newcommand{\psec}[1]{\par\vspace{5pt}\noindent{\color{paccent}\sffamily\scriptsize\bfseries\MakeUppercase{#1}}%
  \hspace{6pt}{\color{pborder}\leaders\hrule height 0.4pt depth -0.0pt\hfill}\par\vspace{1pt}}

\newenvironment{plist}{\begin{list}{\textcolor{paccent}{\raisebox{0.15ex}{\scriptsize\textbullet}}}{%
  \setlength{\leftmargin}{1.1em}\setlength{\labelwidth}{0.6em}\setlength{\labelsep}{0.5em}%
  \setlength{\itemsep}{1.5pt}\setlength{\parsep}{0pt}\setlength{\topsep}{1pt}}}{\end{list}}

\newtcolorbox{pschema}{enhanced, colback=pcard, frame hidden, arc=2pt, left=7pt, right=7pt, top=4pt, bottom=4pt,
  fontupper=\ttfamily\scriptsize\color{pcode}, before skip=4pt, after skip=4pt}

\newcommand{\nModels}{six}

\newcommand{\nRuns}{18}

\newcommand{\maxCalls}{40}
\newcommand{\runHours}{5}

\newcommand{\claudeVersion}{2.1.302}
\newcommand{\codexVersion}{0.159.2}
\newcommand{\torchVersion}{2.13.0}

\newcommand{\paramsBone}{2{,}126{,}937}
\newcommand{\paramsRes}{6{,}634{,}336}
\newcommand{\paramsEcapa}{6{,}190{,}720}

\newcommand{\macsBone}{0.60}
\newcommand{\macsRes}{4.51}
\newcommand{\macsEcapa}{1.30}

\newcommand{\barVoxAbs}{0.05}\newcommand{\barRel}{5\%}\newcommand{\barMeetAbs}{0.25}
\newcommand{\devBoneCC}{1.60}\newcommand{\devBoneCN}{1.62}\newcommand{\devBoneNN}{2.80}
\newcommand{\devBoneNSF}{0.42}\newcommand{\devBoneAMI}{0.50}\newcommand{\devBoneCH}{9.99}
\newcommand{\devResCC}{2.00}\newcommand{\devResCN}{1.80}\newcommand{\devResNN}{2.81}
\newcommand{\devResNSF}{0.99}\newcommand{\devResAMI}{0.40}\newcommand{\devResCH}{14.60}
\newcommand{\devEcCC}{3.00}\newcommand{\devEcCN}{3.40}\newcommand{\devEcNN}{4.00}
\newcommand{\devEcNSF}{1.11}\newcommand{\devEcAMI}{0.80}\newcommand{\devEcCH}{19.20}
\newcommand{\barBoneCC}{1.65}\newcommand{\barBoneCN}{1.70}\newcommand{\barBoneNN}{2.94}
\newcommand{\barBoneNSF}{0.67}\newcommand{\barBoneAMI}{0.75}\newcommand{\barBoneCH}{10.49}
\newcommand{\barResCC}{2.05}\newcommand{\barResCN}{1.89}\newcommand{\barResNN}{2.95}
\newcommand{\barResNSF}{1.24}\newcommand{\barResAMI}{0.65}\newcommand{\barResCH}{15.33}
\newcommand{\barEcCC}{3.05}\newcommand{\barEcCN}{3.57}\newcommand{\barEcNN}{4.20}
\newcommand{\barEcNSF}{1.36}\newcommand{\barEcAMI}{1.05}\newcommand{\barEcCH}{20.16}

\newcommand{\nCalib}{4{,}000}
\newcommand{\nCalibPerSource}{1{,}000}
\newcommand{\nDevSpk}{331}

\newcommand{\clMedCalls}{12}

\newcommand{\haikuEcRed}{15.7}

\newcommand{\nPairsEnded}{9}

\newcommand{\oaMedCalls}{39}

\newcommand{\pairsBytesOA}{4}
\newcommand{\pairsParamsOA}{7}

\newcommand{\solEcMacs}{60}

\newcommand{\solEcRed}{40.7}
\newcommand{\solResBytes}{153}

\newcommand{\solResMask}{57}
\newcommand{\solResParams}{3.63}

\newcommand{\terraResBytes}{158}

\newcommand{\terraResMask}{59}
\newcommand{\terraResParams}{3.76}

\newcommand{\hOneFarFail}{4}
\newcommand{\hOneFarN}{13}
\newcommand{\hOneNearFail}{4}
\newcommand{\hOneNearN}{5}

\newcommand{\nBeatCtrl}{9}
\newcommand{\nCtrlPass}{1}

\newcommand{\nTestPass}{10}

\providecommand{\rhoCalls}{}\renewcommand{\rhoCalls}{0.59}

\providecommand{\dgPass}{}\renewcommand{\dgPass}{1}

\providecommand{\dgrefitN}{}\renewcommand{\dgrefitN}{18}
\providecommand{\dgrefitPass}{}\renewcommand{\dgrefitPass}{1}

\providecommand{\sgptN}{}\renewcommand{\sgptN}{18}
\providecommand{\sgptPass}{}\renewcommand{\sgptPass}{14}

\providecommand{\svdN}{}\renewcommand{\svdN}{18}
\providecommand{\svdPass}{}\renewcommand{\svdPass}{0}

\providecommand{\sOneBSfBytes}{}\renewcommand{\sOneBSfBytes}{100}

\providecommand{\sOneBSfMacs}{}\renewcommand{\sOneBSfMacs}{100}

\providecommand{\sOneBSuBytes}{}\renewcommand{\sOneBSuBytes}{95.6}

\providecommand{\sOneBSuMacs}{}\renewcommand{\sOneBSuMacs}{100}

\providecommand{\sOneBWBytes}{}\renewcommand{\sOneBWBytes}{87.6}

\providecommand{\sOneBWMacs}{}\renewcommand{\sOneBWMacs}{94.7}

\providecommand{\sOneBWsBytes}{}\renewcommand{\sOneBWsBytes}{94.9}

\providecommand{\sOneBWsMacs}{}\renewcommand{\sOneBWsMacs}{100}

\providecommand{\sOneESfBytes}{}\renewcommand{\sOneESfBytes}{100}

\providecommand{\sOneESfMacs}{}\renewcommand{\sOneESfMacs}{100}

\providecommand{\sOneESuBytes}{}\renewcommand{\sOneESuBytes}{83.1}

\providecommand{\sOneESuMacs}{}\renewcommand{\sOneESuMacs}{100}

\providecommand{\sOneEWBytes}{}\renewcommand{\sOneEWBytes}{84.3}

\providecommand{\sOneEWMacs}{}\renewcommand{\sOneEWMacs}{81.2}

\providecommand{\sOneEWsBytes}{}\renewcommand{\sOneEWsBytes}{73.3}

\providecommand{\sOneEWsMacs}{}\renewcommand{\sOneEWsMacs}{85.8}

\providecommand{\sOneRSfBytes}{}\renewcommand{\sOneRSfBytes}{100}

\providecommand{\sOneRSfMacs}{}\renewcommand{\sOneRSfMacs}{100}

\providecommand{\sOneRSuBytes}{}\renewcommand{\sOneRSuBytes}{98.1}

\providecommand{\sOneRSuMacs}{}\renewcommand{\sOneRSuMacs}{100}

\providecommand{\sOneRWBytes}{}\renewcommand{\sOneRWBytes}{95.4}

\providecommand{\sOneRWMacs}{}\renewcommand{\sOneRWMacs}{98.8}

\providecommand{\sOneRWsBytes}{}\renewcommand{\sOneRWsBytes}{100}

\providecommand{\sOneRWsMacs}{}\renewcommand{\sOneRWsMacs}{100}

\providecommand{\sOneSuN}{}\renewcommand{\sOneSuN}{11}

\providecommand{\sOneWsCand}{}\renewcommand{\sOneWsCand}{7}
\providecommand{\sOneWsPass}{}\renewcommand{\sOneWsPass}{4}
\providecommand{\sOneWsStarts}{}\renewcommand{\sOneWsStarts}{18}

\providecommand{\candSlope}{}\renewcommand{\candSlope}{6.7}
\providecommand{\candP}{}\renewcommand{\candP}{$7\times10^{-10}$}
\providecommand{\candVendorP}{}\renewcommand{\candVendorP}{0.22}

\providecommand{\gateShipCred}{}\renewcommand{\gateShipCred}{4.8}
\providecommand{\gateShipFail}{}\renewcommand{\gateShipFail}{8}
\providecommand{\gateHalfCred}{}\renewcommand{\gateHalfCred}{6.5}
\providecommand{\gateHalfFail}{}\renewcommand{\gateHalfFail}{2}
\providecommand{\gateHalfAbst}{}\renewcommand{\gateHalfAbst}{2}

\providecommand{\vBarAbs}{}\renewcommand{\vBarAbs}{1.5}
\providecommand{\vBestCreditedAgent}{}\renewcommand{\vBestCreditedAgent}{Opus 5.5}
\providecommand{\vBestCreditedNet}{}\renewcommand{\vBestCreditedNet}{ResNet-18}
\providecommand{\vBestCreditedRed}{}\renewcommand{\vBestCreditedRed}{30.2}

\providecommand{\vClMedCredited}{}\renewcommand{\vClMedCredited}{9.2}
\providecommand{\vClMedHours}{}\renewcommand{\vClMedHours}{3.1}
\providecommand{\vClMedRed}{}\renewcommand{\vClMedRed}{12.5}

\providecommand{\vClN}{}\renewcommand{\vClN}{12}

\providecommand{\vClTestPass}{}\renewcommand{\vClTestPass}{10}
\providecommand{\vCredWinCl}{}\renewcommand{\vCredWinCl}{8}
\providecommand{\vCredWinOa}{}\renewcommand{\vCredWinOa}{2}
\providecommand{\vCredWinTie}{}\renewcommand{\vCredWinTie}{2}
\providecommand{\vDevSEbinomHi}{}\renewcommand{\vDevSEbinomHi}{0.79}
\providecommand{\vDevSEbinomLo}{}\renewcommand{\vDevSEbinomLo}{0.74}
\providecommand{\vDevSEpairedHi}{}\renewcommand{\vDevSEpairedHi}{0.46}
\providecommand{\vDevSEpairedLo}{}\renewcommand{\vDevSEpairedLo}{0.27}
\providecommand{\vDevSEpairedMedian}{}\renewcommand{\vDevSEpairedMedian}{0.37}

\providecommand{\vDgPass}{}\renewcommand{\vDgPass}{0}

\providecommand{\vDgrefitPass}{}\renewcommand{\vDgrefitPass}{0}

\providecommand{\vFailMedianWorstRatio}{}\renewcommand{\vFailMedianWorstRatio}{1.38}

\providecommand{\vHOneSEFarFail}{}\renewcommand{\vHOneSEFarFail}{2}
\providecommand{\vHOneSEFarN}{}\renewcommand{\vHOneSEFarN}{11}
\providecommand{\vHOneSENearFail}{}\renewcommand{\vHOneSENearFail}{10}
\providecommand{\vHOneSENearN}{}\renewcommand{\vHOneSENearN}{13}

\providecommand{\vHaikuEvitRed}{}\renewcommand{\vHaikuEvitRed}{2.3}

\providecommand{\vMacsDeit}{}\renewcommand{\vMacsDeit}{4.60}
\providecommand{\vMacsEvit}{}\renewcommand{\vMacsEvit}{0.51}
\providecommand{\vMacsMnv}{}\renewcommand{\vMacsMnv}{0.22}
\providecommand{\vMacsRn}{}\renewcommand{\vMacsRn}{1.81}
\providecommand{\vMaxCalls}{}\renewcommand{\vMaxCalls}{40}

\providecommand{\vNBeatCtrl}{}\renewcommand{\vNBeatCtrl}{12}

\providecommand{\vNCalib}{}\renewcommand{\vNCalib}{2{,}000}

\providecommand{\vNCtrlPass}{}\renewcommand{\vNCtrlPass}{0}
\providecommand{\vNFail}{}\renewcommand{\vNFail}{12}
\providecommand{\vNFailCC}{}\renewcommand{\vNFailCC}{8}
\providecommand{\vNHeadOnly}{}\renewcommand{\vNHeadOnly}{3}
\providecommand{\vNHeadOnlyPass}{}\renewcommand{\vNHeadOnlyPass}{1}
\providecommand{\vNIndist}{}\renewcommand{\vNIndist}{1}

\providecommand{\vNPairsEnded}{}\renewcommand{\vNPairsEnded}{12}
\providecommand{\vNRuns}{}\renewcommand{\vNRuns}{24}

\providecommand{\vNTestPass}{}\renewcommand{\vNTestPass}{12}
\providecommand{\vNTrunk}{}\renewcommand{\vNTrunk}{21}
\providecommand{\vNTrunkCl}{}\renewcommand{\vNTrunkCl}{12}

\providecommand{\vNTrunkPass}{}\renewcommand{\vNTrunkPass}{11}
\providecommand{\vNTrunkPassCl}{}\renewcommand{\vNTrunkPassCl}{10}

\providecommand{\vOaExhausted}{}\renewcommand{\vOaExhausted}{2}

\providecommand{\vOaMedCredited}{}\renewcommand{\vOaMedCredited}{0.0}
\providecommand{\vOaMedHours}{}\renewcommand{\vOaMedHours}{0.9}
\providecommand{\vOaMedRed}{}\renewcommand{\vOaMedRed}{18.1}

\providecommand{\vOaN}{}\renewcommand{\vOaN}{12}

\providecommand{\vOaTestPass}{}\renewcommand{\vOaTestPass}{2}

\providecommand{\vOpusRnRed}{}\renewcommand{\vOpusRnRed}{30.2}

\providecommand{\vPairsParamsOA}{}\renewcommand{\vPairsParamsOA}{9}
\providecommand{\vParamsDeit}{}\renewcommand{\vParamsDeit}{22{,}050{,}664}
\providecommand{\vParamsEvit}{}\renewcommand{\vParamsEvit}{9{,}102{,}024}
\providecommand{\vParamsMnv}{}\renewcommand{\vParamsMnv}{5{,}483{,}032}
\providecommand{\vParamsRn}{}\renewcommand{\vParamsRn}{11{,}689{,}512}

\providecommand{\vSgptN}{}\renewcommand{\vSgptN}{24}
\providecommand{\vSgptPass}{}\renewcommand{\vSgptPass}{18}

\providecommand{\vSgptPassWhereAgentFail}{}\renewcommand{\vSgptPassWhereAgentFail}{6}

\providecommand{\vSolEvitRed}{}\renewcommand{\vSolEvitRed}{47.4}

\providecommand{\vSolMnvRed}{}\renewcommand{\vSolMnvRed}{50.1}

\providecommand{\vSolRnRed}{}\renewcommand{\vSolRnRed}{65.8}

\providecommand{\vSvdN}{}\renewcommand{\vSvdN}{24}
\providecommand{\vSvdPass}{}\renewcommand{\vSvdPass}{0}

\providecommand{\vxClaudeVersion}{}\renewcommand{\vxClaudeVersion}{2.1.327}
\providecommand{\vxCodexVersion}{}\renewcommand{\vxCodexVersion}{0.167.0}
\providecommand{\vxNDev}{}\renewcommand{\vxNDev}{4{,}000}
\providecommand{\vxNTest}{}\renewcommand{\vxNTest}{4{,}000}
\providecommand{\vxNImages}{}\renewcommand{\vxNImages}{10{,}000}
\providecommand{\vxRunHours}{}\renewcommand{\vxRunHours}{5}

\providecommand{\vxBarOverBinomLo}{}\renewcommand{\vxBarOverBinomLo}{1.9}
\providecommand{\vxBarOverBinomHi}{}\renewcommand{\vxBarOverBinomHi}{2.0}

\providecommand{\vxTeacherTopRn}{}\renewcommand{\vxTeacherTopRn}{58.6}

\providecommand{\vxTeacherTopMnv}{}\renewcommand{\vxTeacherTopMnv}{64.7}

\providecommand{\vxTeacherTopDeit}{}\renewcommand{\vxTeacherTopDeit}{68.8}

\providecommand{\vxTeacherTopEvit}{}\renewcommand{\vxTeacherTopEvit}{68.6}

\providecommand{\vxSgptIdxOverTeacher}{}\renewcommand{\vxSgptIdxOverTeacher}{22}
\providecommand{\vxSgptIdxOverTeacherPass}{}\renewcommand{\vxSgptIdxOverTeacherPass}{18}
\providecommand{\vxSgptIdxMedianX}{}\renewcommand{\vxSgptIdxMedianX}{1.72}
\providecommand{\vxSgptIdxMinMB}{}\renewcommand{\vxSgptIdxMinMB}{10.5}
\providecommand{\vxSgptIdxMaxMB}{}\renewcommand{\vxSgptIdxMaxMB}{81.5}
\providecommand{\vxSgptIdxOverParamsLo}{}\renewcommand{\vxSgptIdxOverParamsLo}{0.95}
\providecommand{\vxSgptIdxOverParamsHi}{}\renewcommand{\vxSgptIdxOverParamsHi}{1.00}
\providecommand{\vxSgptFailMinRed}{}\renewcommand{\vxSgptFailMinRed}{15.3}

\providecommand{\vxHeadParamShareMnv}{}\renewcommand{\vxHeadParamShareMnv}{46}

\providecommand{\vxHeadParamShareEvit}{}\renewcommand{\vxHeadParamShareEvit}{45}

\providecommand{\vxDenseParamShareRn}{}\renewcommand{\vxDenseParamShareRn}{94}

\providecommand{\sOneVDeSA}{}\renewcommand{\sOneVDeSA}{32.5}
\providecommand{\sOneVDeSfBytes}{}\renewcommand{\sOneVDeSfBytes}{100}

\providecommand{\sOneVDeSfMacs}{}\renewcommand{\sOneVDeSfMacs}{100}

\providecommand{\sOneVDeSuBytes}{}\renewcommand{\sOneVDeSuBytes}{70.8}
\providecommand{\sOneVDeSuLat}{}\renewcommand{\sOneVDeSuLat}{64.8}
\providecommand{\sOneVDeSuMacs}{}\renewcommand{\sOneVDeSuMacs}{100}

\providecommand{\sOneVDeWBytes}{}\renewcommand{\sOneVDeWBytes}{82.5}
\providecommand{\sOneVDeWLat}{}\renewcommand{\sOneVDeWLat}{52.0}
\providecommand{\sOneVDeWMacs}{}\renewcommand{\sOneVDeWMacs}{81.8}

\providecommand{\sOneVDeWsBytes}{}\renewcommand{\sOneVDeWsBytes}{70.0}

\providecommand{\sOneVDeWsMacs}{}\renewcommand{\sOneVDeWsMacs}{81.8}

\providecommand{\sOneVEvSA}{}\renewcommand{\sOneVEvSA}{20.0}
\providecommand{\sOneVEvSfBytes}{}\renewcommand{\sOneVEvSfBytes}{100}

\providecommand{\sOneVEvSfMacs}{}\renewcommand{\sOneVEvSfMacs}{100}

\providecommand{\sOneVEvSuBytes}{}\renewcommand{\sOneVEvSuBytes}{83.4}
\providecommand{\sOneVEvSuLat}{}\renewcommand{\sOneVEvSuLat}{49.5}
\providecommand{\sOneVEvSuMacs}{}\renewcommand{\sOneVEvSuMacs}{100}

\providecommand{\sOneVEvWBytes}{}\renewcommand{\sOneVEvWBytes}{85.9}
\providecommand{\sOneVEvWLat}{}\renewcommand{\sOneVEvWLat}{45.1}
\providecommand{\sOneVEvWMacs}{}\renewcommand{\sOneVEvWMacs}{95.3}

\providecommand{\sOneVEvWsBytes}{}\renewcommand{\sOneVEvWsBytes}{82.2}

\providecommand{\sOneVEvWsMacs}{}\renewcommand{\sOneVEvWsMacs}{95.3}

\providecommand{\sOneVMbSA}{}\renewcommand{\sOneVMbSA}{12.5}
\providecommand{\sOneVMbSfBytes}{}\renewcommand{\sOneVMbSfBytes}{100}

\providecommand{\sOneVMbSfMacs}{}\renewcommand{\sOneVMbSfMacs}{100}

\providecommand{\sOneVMbSuBytes}{}\renewcommand{\sOneVMbSuBytes}{90.2}

\providecommand{\sOneVMbSuMacs}{}\renewcommand{\sOneVMbSuMacs}{100}

\providecommand{\sOneVMbWBytes}{}\renewcommand{\sOneVMbWBytes}{87.0}

\providecommand{\sOneVMbWMacs}{}\renewcommand{\sOneVMbWMacs}{99.7}

\providecommand{\sOneVMbWsBytes}{}\renewcommand{\sOneVMbWsBytes}{85.4}

\providecommand{\sOneVMbWsMacs}{}\renewcommand{\sOneVMbWsMacs}{99.7}

\providecommand{\sOneVRnSA}{}\renewcommand{\sOneVRnSA}{32.5}
\providecommand{\sOneVRnSfBytes}{}\renewcommand{\sOneVRnSfBytes}{100}

\providecommand{\sOneVRnSfMacs}{}\renewcommand{\sOneVRnSfMacs}{100}

\providecommand{\sOneVRnSuBytes}{}\renewcommand{\sOneVRnSuBytes}{70.6}

\providecommand{\sOneVRnSuMacs}{}\renewcommand{\sOneVRnSuMacs}{100}

\providecommand{\sOneVRnWBytes}{}\renewcommand{\sOneVRnWBytes}{69.7}

\providecommand{\sOneVRnWMacs}{}\renewcommand{\sOneVRnWMacs}{89.0}

\providecommand{\sOneVRnWsBytes}{}\renewcommand{\sOneVRnWsBytes}{58.0}

\providecommand{\sOneVRnWsMacs}{}\renewcommand{\sOneVRnWsMacs}{89.0}

\providecommand{\sOneVSuN}{}\renewcommand{\sOneVSuN}{23}

\providecommand{\sOneVWsBeatsBoth}{}\renewcommand{\sOneVWsBeatsBoth}{4}
\providecommand{\sOneVWsCand}{}\renewcommand{\sOneVWsCand}{14}
\providecommand{\sOneVWsCandStartFail}{}\renewcommand{\sOneVWsCandStartFail}{4}

\providecommand{\sOneVWsDevFail}{}\renewcommand{\sOneVWsDevFail}{1}
\providecommand{\sOneVWsDropped}{}\renewcommand{\sOneVWsDropped}{7}
\providecommand{\sOneVWsNoDev}{}\renewcommand{\sOneVWsNoDev}{2}
\providecommand{\sOneVWsPass}{}\renewcommand{\sOneVWsPass}{8}

\providecommand{\sOneVWsStarts}{}\renewcommand{\sOneVWsStarts}{24}

\providecommand{\lActiveParamsOe}{}\renewcommand{\lActiveParamsOe}{1{,}282{,}017{,}280}

\providecommand{\lBarAbsLl}{}\renewcommand{\lBarAbsLl}{0.79}
\providecommand{\lBarAbsOe}{}\renewcommand{\lBarAbsOe}{0.76}
\providecommand{\lBarAbsQw}{}\renewcommand{\lBarAbsQw}{0.86}

\providecommand{\lBarOverBinomSEQw}{}\renewcommand{\lBarOverBinomSEQw}{1.3}
\providecommand{\lBestCreditedAgent}{}\renewcommand{\lBestCreditedAgent}{GPT-6.1 Sol}
\providecommand{\lBestCreditedNet}{}\renewcommand{\lBestCreditedNet}{OLMoE-1B-7B}
\providecommand{\lBestCreditedRed}{}\renewcommand{\lBestCreditedRed}{27.6}

\providecommand{\lBfMaxAbs}{}\renewcommand{\lBfMaxAbs}{0.27}
\providecommand{\lBfN}{}\renewcommand{\lBfN}{18}

\providecommand{\lBfRatioHi}{}\renewcommand{\lBfRatioHi}{1.78}
\providecommand{\lBfRatioLo}{}\renewcommand{\lBfRatioLo}{0.42}

\providecommand{\lClMedCredited}{}\renewcommand{\lClMedCredited}{5.8}

\providecommand{\lClMedHours}{}\renewcommand{\lClMedHours}{2.5}
\providecommand{\lClMedRed}{}\renewcommand{\lClMedRed}{5.8}

\providecommand{\lClN}{}\renewcommand{\lClN}{9}

\providecommand{\lClTestPass}{}\renewcommand{\lClTestPass}{9}
\providecommand{\lCredWinCl}{}\renewcommand{\lCredWinCl}{6}
\providecommand{\lCredWinOa}{}\renewcommand{\lCredWinOa}{2}
\providecommand{\lCredWinTie}{}\renewcommand{\lCredWinTie}{1}

\providecommand{\lDevSDLl}{}\renewcommand{\lDevSDLl}{0.62}
\providecommand{\lDevSDOe}{}\renewcommand{\lDevSDOe}{0.61}
\providecommand{\lDevSDQw}{}\renewcommand{\lDevSDQw}{0.65}

\providecommand{\lDevTeacherLl}{}\renewcommand{\lDevTeacherLl}{68.91}
\providecommand{\lDevTeacherOe}{}\renewcommand{\lDevTeacherOe}{71.09}
\providecommand{\lDevTeacherQw}{}\renewcommand{\lDevTeacherQw}{56.47}

\providecommand{\lDgCollapseFrom}{}\renewcommand{\lDgCollapseFrom}{5}

\providecommand{\lDgFpSixtyFourN}{}\renewcommand{\lDgFpSixtyFourN}{6}

\providecommand{\lDgMaxRelGap}{}\renewcommand{\lDgMaxRelGap}{+0.364}
\providecommand{\lDgMeanCollapseHi}{}\renewcommand{\lDgMeanCollapseHi}{38.70}
\providecommand{\lDgMeanCollapseLo}{}\renewcommand{\lDgMeanCollapseLo}{35.99}

\providecommand{\lDgN}{}\renewcommand{\lDgN}{17}

\providecommand{\lDgPass}{}\renewcommand{\lDgPass}{0}

\providecommand{\lDgRatioMax}{}\renewcommand{\lDgRatioMax}{1.908}
\providecommand{\lDgRatioMin}{}\renewcommand{\lDgRatioMin}{1.001}

\providecommand{\lDgSecondRelGap}{}\renewcommand{\lDgSecondRelGap}{0.148}
\providecommand{\lDgTorchPruning}{}\renewcommand{\lDgTorchPruning}{1.6.1}

\providecommand{\lDgrefitGainHiOe}{}\renewcommand{\lDgrefitGainHiOe}{+11.48}
\providecommand{\lDgrefitGainHiQw}{}\renewcommand{\lDgrefitGainHiQw}{+6.80}

\providecommand{\lFailMedianRatio}{}\renewcommand{\lFailMedianRatio}{1.005}

\providecommand{\lFixedMoeN}{}\renewcommand{\lFixedMoeN}{5}

\providecommand{\lGmacsLl}{}\renewcommand{\lGmacsLl}{3.21}
\providecommand{\lGmacsOe}{}\renewcommand{\lGmacsOe}{1.18}
\providecommand{\lGmacsQw}{}\renewcommand{\lGmacsQw}{0.49}

\providecommand{\lHOneSEFarFail}{}\renewcommand{\lHOneSEFarFail}{0}
\providecommand{\lHOneSEFarN}{}\renewcommand{\lHOneSEFarN}{6}
\providecommand{\lHOneSENearFail}{}\renewcommand{\lHOneSENearFail}{6}
\providecommand{\lHOneSENearN}{}\renewcommand{\lHOneSENearN}{12}

\providecommand{\lHaikuLlBytes}{}\renewcommand{\lHaikuLlBytes}{97}
\providecommand{\lHaikuLlCalls}{}\renewcommand{\lHaikuLlCalls}{5}

\providecommand{\lHaikuLlCtrl}{}\renewcommand{\lHaikuLlCtrl}{fail}

\providecommand{\lHaikuLlLatRatio}{}\renewcommand{\lHaikuLlLatRatio}{0.93}
\providecommand{\lHaikuLlMacs}{}\renewcommand{\lHaikuLlMacs}{97}

\providecommand{\lHaikuLlParams}{}\renewcommand{\lHaikuLlParams}{3.126}
\providecommand{\lHaikuLlPass}{}\renewcommand{\lHaikuLlPass}{pass}
\providecommand{\lHaikuLlRatio}{}\renewcommand{\lHaikuLlRatio}{0.988}
\providecommand{\lHaikuLlRed}{}\renewcommand{\lHaikuLlRed}{2.7}

\providecommand{\lHaikuOeActive}{}\renewcommand{\lHaikuOeActive}{100}

\providecommand{\lHaikuOeBytes}{}\renewcommand{\lHaikuOeBytes}{94}
\providecommand{\lHaikuOeCalls}{}\renewcommand{\lHaikuOeCalls}{5}

\providecommand{\lHaikuOeCtrl}{}\renewcommand{\lHaikuOeCtrl}{fail}

\providecommand{\lHaikuOeLatRatio}{}\renewcommand{\lHaikuOeLatRatio}{0.34}
\providecommand{\lHaikuOeMacs}{}\renewcommand{\lHaikuOeMacs}{100}

\providecommand{\lHaikuOeParams}{}\renewcommand{\lHaikuOeParams}{6.516}
\providecommand{\lHaikuOePass}{}\renewcommand{\lHaikuOePass}{pass}
\providecommand{\lHaikuOeRatio}{}\renewcommand{\lHaikuOeRatio}{0.996}
\providecommand{\lHaikuOeRed}{}\renewcommand{\lHaikuOeRed}{5.8}

\providecommand{\lHaikuQwBytes}{}\renewcommand{\lHaikuQwBytes}{48}
\providecommand{\lHaikuQwCalls}{}\renewcommand{\lHaikuQwCalls}{3}

\providecommand{\lHaikuQwCtrl}{}\renewcommand{\lHaikuQwCtrl}{fail}

\providecommand{\lHaikuQwLatRatio}{}\renewcommand{\lHaikuQwLatRatio}{1.03}
\providecommand{\lHaikuQwMacs}{}\renewcommand{\lHaikuQwMacs}{97}

\providecommand{\lHaikuQwParams}{}\renewcommand{\lHaikuQwParams}{0.479}
\providecommand{\lHaikuQwPass}{}\renewcommand{\lHaikuQwPass}{pass}
\providecommand{\lHaikuQwRatio}{}\renewcommand{\lHaikuQwRatio}{0.984}
\providecommand{\lHaikuQwRed}{}\renewcommand{\lHaikuQwRed}{3.1}

\providecommand{\lLatMedianRatio}{}\renewcommand{\lLatMedianRatio}{0.80}

\providecommand{\lLunaLlBytes}{}\renewcommand{\lLunaLlBytes}{99}
\providecommand{\lLunaLlCalls}{}\renewcommand{\lLunaLlCalls}{10}

\providecommand{\lLunaLlCtrl}{}\renewcommand{\lLunaLlCtrl}{fail}

\providecommand{\lLunaLlLatRatio}{}\renewcommand{\lLunaLlLatRatio}{0.88}
\providecommand{\lLunaLlMacs}{}\renewcommand{\lLunaLlMacs}{99}

\providecommand{\lLunaLlParams}{}\renewcommand{\lLunaLlParams}{3.181}
\providecommand{\lLunaLlPass}{}\renewcommand{\lLunaLlPass}{fail}
\providecommand{\lLunaLlRatio}{}\renewcommand{\lLunaLlRatio}{1.000}
\providecommand{\lLunaLlRed}{}\renewcommand{\lLunaLlRed}{1.0}

\providecommand{\lLunaOeActive}{}\renewcommand{\lLunaOeActive}{100}

\providecommand{\lLunaOeBytes}{}\renewcommand{\lLunaOeBytes}{90}
\providecommand{\lLunaOeCalls}{}\renewcommand{\lLunaOeCalls}{39}

\providecommand{\lLunaOeCtrl}{}\renewcommand{\lLunaOeCtrl}{fail}

\providecommand{\lLunaOeLatRatio}{}\renewcommand{\lLunaOeLatRatio}{1.08}
\providecommand{\lLunaOeMacs}{}\renewcommand{\lLunaOeMacs}{100}

\providecommand{\lLunaOeParams}{}\renewcommand{\lLunaOeParams}{6.252}
\providecommand{\lLunaOePass}{}\renewcommand{\lLunaOePass}{fail}
\providecommand{\lLunaOeRatio}{}\renewcommand{\lLunaOeRatio}{0.994}
\providecommand{\lLunaOeRed}{}\renewcommand{\lLunaOeRed}{9.6}

\providecommand{\lLunaQwBytes}{}\renewcommand{\lLunaQwBytes}{97}
\providecommand{\lLunaQwCalls}{}\renewcommand{\lLunaQwCalls}{33}

\providecommand{\lLunaQwCtrl}{}\renewcommand{\lLunaQwCtrl}{fail}

\providecommand{\lLunaQwLatRatio}{}\renewcommand{\lLunaQwLatRatio}{0.87}
\providecommand{\lLunaQwMacs}{}\renewcommand{\lLunaQwMacs}{97}

\providecommand{\lLunaQwParams}{}\renewcommand{\lLunaQwParams}{0.480}
\providecommand{\lLunaQwPass}{}\renewcommand{\lLunaQwPass}{fail}
\providecommand{\lLunaQwRatio}{}\renewcommand{\lLunaQwRatio}{1.000}
\providecommand{\lLunaQwRed}{}\renewcommand{\lLunaQwRed}{2.9}

\providecommand{\lMaxCalls}{}\renewcommand{\lMaxCalls}{40}

\providecommand{\lNBeatCtrl}{}\renewcommand{\lNBeatCtrl}{11}
\providecommand{\lNBetterAny}{}\renewcommand{\lNBetterAny}{0}
\providecommand{\lNCalib}{}\renewcommand{\lNCalib}{128}
\providecommand{\lNCalibTokens}{}\renewcommand{\lNCalibTokens}{2{,}048}

\providecommand{\lNCtrlPass}{}\renewcommand{\lNCtrlPass}{0}
\providecommand{\lNCtrlScored}{}\renewcommand{\lNCtrlScored}{17}
\providecommand{\lNFail}{}\renewcommand{\lNFail}{6}
\providecommand{\lNFailWorseAny}{}\renewcommand{\lNFailWorseAny}{5}
\providecommand{\lNIndist}{}\renewcommand{\lNIndist}{10}
\providecommand{\lNIndistPassed}{}\renewcommand{\lNIndistPassed}{9}

\providecommand{\lNPairsEnded}{}\renewcommand{\lNPairsEnded}{9}
\providecommand{\lNRuns}{}\renewcommand{\lNRuns}{18}
\providecommand{\lNRunsEnded}{}\renewcommand{\lNRunsEnded}{18}
\providecommand{\lNTestPass}{}\renewcommand{\lNTestPass}{12}
\providecommand{\lNWorsePass}{}\renewcommand{\lNWorsePass}{3}

\providecommand{\lOaExhausted}{}\renewcommand{\lOaExhausted}{2}

\providecommand{\lOaMedCredited}{}\renewcommand{\lOaMedCredited}{0.0}

\providecommand{\lOaMedHours}{}\renewcommand{\lOaMedHours}{4.5}
\providecommand{\lOaMedRed}{}\renewcommand{\lOaMedRed}{11.5}

\providecommand{\lOaN}{}\renewcommand{\lOaN}{9}

\providecommand{\lOaTestPass}{}\renewcommand{\lOaTestPass}{3}

\providecommand{\lOpusLlBytes}{}\renewcommand{\lOpusLlBytes}{61}
\providecommand{\lOpusLlCalls}{}\renewcommand{\lOpusLlCalls}{6}

\providecommand{\lOpusLlCtrl}{}\renewcommand{\lOpusLlCtrl}{fail}

\providecommand{\lOpusLlLatRatio}{}\renewcommand{\lOpusLlLatRatio}{0.49}
\providecommand{\lOpusLlMacs}{}\renewcommand{\lOpusLlMacs}{97}

\providecommand{\lOpusLlParams}{}\renewcommand{\lOpusLlParams}{2.386}
\providecommand{\lOpusLlPass}{}\renewcommand{\lOpusLlPass}{pass}
\providecommand{\lOpusLlRatio}{}\renewcommand{\lOpusLlRatio}{0.990}
\providecommand{\lOpusLlRed}{}\renewcommand{\lOpusLlRed}{25.7}

\providecommand{\lOpusOeActive}{}\renewcommand{\lOpusOeActive}{100}

\providecommand{\lOpusOeBytes}{}\renewcommand{\lOpusOeBytes}{94}
\providecommand{\lOpusOeCalls}{}\renewcommand{\lOpusOeCalls}{6}

\providecommand{\lOpusOeCtrl}{}\renewcommand{\lOpusOeCtrl}{fail}

\providecommand{\lOpusOeLatRatio}{}\renewcommand{\lOpusOeLatRatio}{0.80}
\providecommand{\lOpusOeMacs}{}\renewcommand{\lOpusOeMacs}{100}

\providecommand{\lOpusOeParams}{}\renewcommand{\lOpusOeParams}{6.517}
\providecommand{\lOpusOePass}{}\renewcommand{\lOpusOePass}{pass}
\providecommand{\lOpusOeRatio}{}\renewcommand{\lOpusOeRatio}{0.985}
\providecommand{\lOpusOeRed}{}\renewcommand{\lOpusOeRed}{5.8}

\providecommand{\lOpusQwBytes}{}\renewcommand{\lOpusQwBytes}{81}
\providecommand{\lOpusQwCalls}{}\renewcommand{\lOpusQwCalls}{17}

\providecommand{\lOpusQwCtrl}{}\renewcommand{\lOpusQwCtrl}{fail}

\providecommand{\lOpusQwLatRatio}{}\renewcommand{\lOpusQwLatRatio}{0.72}
\providecommand{\lOpusQwMacs}{}\renewcommand{\lOpusQwMacs}{81}

\providecommand{\lOpusQwParams}{}\renewcommand{\lOpusQwParams}{0.401}
\providecommand{\lOpusQwPass}{}\renewcommand{\lOpusQwPass}{pass}
\providecommand{\lOpusQwRatio}{}\renewcommand{\lOpusQwRatio}{0.983}
\providecommand{\lOpusQwRed}{}\renewcommand{\lOpusQwRed}{18.8}

\providecommand{\lPairsParamsOA}{}\renewcommand{\lPairsParamsOA}{6}
\providecommand{\lParamsLl}{}\renewcommand{\lParamsLl}{3{,}212{,}749{,}824}
\providecommand{\lParamsOe}{}\renewcommand{\lParamsOe}{6{,}919{,}161{,}856}
\providecommand{\lParamsQw}{}\renewcommand{\lParamsQw}{494{,}032{,}768}
\providecommand{\lRhoCalls}{}\renewcommand{\lRhoCalls}{0.07}

\providecommand{\lSgptN}{}\renewcommand{\lSgptN}{17}
\providecommand{\lSgptPass}{}\renewcommand{\lSgptPass}{12}

\providecommand{\lSgptPassMaxRed}{}\renewcommand{\lSgptPassMaxRed}{18.8}

\providecommand{\lSgptPassWhereAgentFail}{}\renewcommand{\lSgptPassWhereAgentFail}{3}

\providecommand{\lSolFail}{}\renewcommand{\lSolFail}{2}

\providecommand{\lSolLlBytes}{}\renewcommand{\lSolLlBytes}{44}
\providecommand{\lSolLlCalls}{}\renewcommand{\lSolLlCalls}{24}

\providecommand{\lSolLlCtrl}{}\renewcommand{\lSolLlCtrl}{fail}

\providecommand{\lSolLlLatRatio}{}\renewcommand{\lSolLlLatRatio}{0.61}
\providecommand{\lSolLlMacs}{}\renewcommand{\lSolLlMacs}{94}

\providecommand{\lSolLlParams}{}\renewcommand{\lSolLlParams}{2.317}
\providecommand{\lSolLlPass}{}\renewcommand{\lSolLlPass}{fail}
\providecommand{\lSolLlRatio}{}\renewcommand{\lSolLlRatio}{0.998}
\providecommand{\lSolLlRed}{}\renewcommand{\lSolLlRed}{27.9}

\providecommand{\lSolOeBytes}{}\renewcommand{\lSolOeBytes}{69}
\providecommand{\lSolOeCalls}{}\renewcommand{\lSolOeCalls}{17}

\providecommand{\lSolOeCtrl}{}\renewcommand{\lSolOeCtrl}{fail}

\providecommand{\lSolOeLatRatio}{}\renewcommand{\lSolOeLatRatio}{0.49}
\providecommand{\lSolOeMacs}{}\renewcommand{\lSolOeMacs}{100}

\providecommand{\lSolOeParams}{}\renewcommand{\lSolOeParams}{5.007}
\providecommand{\lSolOePass}{}\renewcommand{\lSolOePass}{pass}
\providecommand{\lSolOeRatio}{}\renewcommand{\lSolOeRatio}{0.998}
\providecommand{\lSolOeRed}{}\renewcommand{\lSolOeRed}{27.6}

\providecommand{\lSolQwBytes}{}\renewcommand{\lSolQwBytes}{80}
\providecommand{\lSolQwCalls}{}\renewcommand{\lSolQwCalls}{40}

\providecommand{\lSolQwCtrl}{}\renewcommand{\lSolQwCtrl}{fail}

\providecommand{\lSolQwLatRatio}{}\renewcommand{\lSolQwLatRatio}{0.81}
\providecommand{\lSolQwMacs}{}\renewcommand{\lSolQwMacs}{79}

\providecommand{\lSolQwParams}{}\renewcommand{\lSolQwParams}{0.392}
\providecommand{\lSolQwPass}{}\renewcommand{\lSolQwPass}{fail}
\providecommand{\lSolQwRatio}{}\renewcommand{\lSolQwRatio}{0.999}
\providecommand{\lSolQwRed}{}\renewcommand{\lSolQwRed}{20.6}

\providecommand{\lSonnetLlBytes}{}\renewcommand{\lSonnetLlBytes}{100}
\providecommand{\lSonnetLlCalls}{}\renewcommand{\lSonnetLlCalls}{2}
\providecommand{\lSonnetLlCredited}{}\renewcommand{\lSonnetLlCredited}{0.0}
\providecommand{\lSonnetLlCtrl}{}\renewcommand{\lSonnetLlCtrl}{--}

\providecommand{\lSonnetLlLatRatio}{}\renewcommand{\lSonnetLlLatRatio}{1.00}
\providecommand{\lSonnetLlMacs}{}\renewcommand{\lSonnetLlMacs}{100}

\providecommand{\lSonnetLlParams}{}\renewcommand{\lSonnetLlParams}{3.213}
\providecommand{\lSonnetLlPass}{}\renewcommand{\lSonnetLlPass}{pass}
\providecommand{\lSonnetLlRatio}{}\renewcommand{\lSonnetLlRatio}{0.989}
\providecommand{\lSonnetLlRed}{}\renewcommand{\lSonnetLlRed}{0.0}

\providecommand{\lSonnetOeActive}{}\renewcommand{\lSonnetOeActive}{91}

\providecommand{\lSonnetOeBytes}{}\renewcommand{\lSonnetOeBytes}{86}
\providecommand{\lSonnetOeCalls}{}\renewcommand{\lSonnetOeCalls}{1}

\providecommand{\lSonnetOeCtrl}{}\renewcommand{\lSonnetOeCtrl}{fail}

\providecommand{\lSonnetOeLatRatio}{}\renewcommand{\lSonnetOeLatRatio}{1.01}
\providecommand{\lSonnetOeMacs}{}\renewcommand{\lSonnetOeMacs}{90}

\providecommand{\lSonnetOeParams}{}\renewcommand{\lSonnetOeParams}{5.953}
\providecommand{\lSonnetOePass}{}\renewcommand{\lSonnetOePass}{pass}
\providecommand{\lSonnetOeRatio}{}\renewcommand{\lSonnetOeRatio}{0.995}
\providecommand{\lSonnetOeRed}{}\renewcommand{\lSonnetOeRed}{14.0}

\providecommand{\lSonnetQwBytes}{}\renewcommand{\lSonnetQwBytes}{90}
\providecommand{\lSonnetQwCalls}{}\renewcommand{\lSonnetQwCalls}{14}

\providecommand{\lSonnetQwCtrl}{}\renewcommand{\lSonnetQwCtrl}{fail}

\providecommand{\lSonnetQwLatRatio}{}\renewcommand{\lSonnetQwLatRatio}{0.74}
\providecommand{\lSonnetQwMacs}{}\renewcommand{\lSonnetQwMacs}{90}

\providecommand{\lSonnetQwParams}{}\renewcommand{\lSonnetQwParams}{0.445}
\providecommand{\lSonnetQwPass}{}\renewcommand{\lSonnetQwPass}{pass}
\providecommand{\lSonnetQwRatio}{}\renewcommand{\lSonnetQwRatio}{0.992}
\providecommand{\lSonnetQwRed}{}\renewcommand{\lSonnetQwRed}{10.0}

\providecommand{\lSvdN}{}\renewcommand{\lSvdN}{17}
\providecommand{\lSvdPass}{}\renewcommand{\lSvdPass}{0}

\providecommand{\lTeacherPdevQw}{}\renewcommand{\lTeacherPdevQw}{0.90}

\providecommand{\lTerraLlBytes}{}\renewcommand{\lTerraLlBytes}{69}
\providecommand{\lTerraLlCalls}{}\renewcommand{\lTerraLlCalls}{33}

\providecommand{\lTerraLlCtrl}{}\renewcommand{\lTerraLlCtrl}{fail}

\providecommand{\lTerraLlLatRatio}{}\renewcommand{\lTerraLlLatRatio}{0.63}
\providecommand{\lTerraLlMacs}{}\renewcommand{\lTerraLlMacs}{100}

\providecommand{\lTerraLlParams}{}\renewcommand{\lTerraLlParams}{2.215}
\providecommand{\lTerraLlPass}{}\renewcommand{\lTerraLlPass}{fail}
\providecommand{\lTerraLlRatio}{}\renewcommand{\lTerraLlRatio}{0.995}
\providecommand{\lTerraLlRed}{}\renewcommand{\lTerraLlRed}{31.1}

\providecommand{\lTerraOeActive}{}\renewcommand{\lTerraOeActive}{95}

\providecommand{\lTerraOeBytes}{}\renewcommand{\lTerraOeBytes}{93}
\providecommand{\lTerraOeCalls}{}\renewcommand{\lTerraOeCalls}{40}

\providecommand{\lTerraOeCtrl}{}\renewcommand{\lTerraOeCtrl}{fail}

\providecommand{\lTerraOeLatRatio}{}\renewcommand{\lTerraOeLatRatio}{1.02}
\providecommand{\lTerraOeMacs}{}\renewcommand{\lTerraOeMacs}{95}

\providecommand{\lTerraOeParams}{}\renewcommand{\lTerraOeParams}{6.436}
\providecommand{\lTerraOePass}{}\renewcommand{\lTerraOePass}{pass}
\providecommand{\lTerraOeRatio}{}\renewcommand{\lTerraOeRatio}{0.999}
\providecommand{\lTerraOeRed}{}\renewcommand{\lTerraOeRed}{7.0}

\providecommand{\lTerraQwBytes}{}\renewcommand{\lTerraQwBytes}{89}
\providecommand{\lTerraQwCalls}{}\renewcommand{\lTerraQwCalls}{39}

\providecommand{\lTerraQwCtrl}{}\renewcommand{\lTerraQwCtrl}{fail}

\providecommand{\lTerraQwLatRatio}{}\renewcommand{\lTerraQwLatRatio}{0.70}
\providecommand{\lTerraQwMacs}{}\renewcommand{\lTerraQwMacs}{88}

\providecommand{\lTerraQwParams}{}\renewcommand{\lTerraQwParams}{0.437}
\providecommand{\lTerraQwPass}{}\renewcommand{\lTerraQwPass}{pass}
\providecommand{\lTerraQwRatio}{}\renewcommand{\lTerraQwRatio}{0.995}
\providecommand{\lTerraQwRed}{}\renewcommand{\lTerraQwRed}{11.5}

\providecommand{\lTestBarLl}{}\renewcommand{\lTestBarLl}{68.53}
\providecommand{\lTestBarOe}{}\renewcommand{\lTestBarOe}{70.38}
\providecommand{\lTestBarQw}{}\renewcommand{\lTestBarQw}{55.65}
\providecommand{\lTestTeacherLl}{}\renewcommand{\lTestTeacherLl}{69.16}
\providecommand{\lTestTeacherOe}{}\renewcommand{\lTestTeacherOe}{70.99}
\providecommand{\lTestTeacherQw}{}\renewcommand{\lTestTeacherQw}{56.30}

\providecommand{\lxNNodeSparkZero}{}\renewcommand{\lxNNodeSparkZero}{10}
\providecommand{\lxNNodeSparkOne}{}\renewcommand{\lxNNodeSparkOne}{8}
\providecommand{\lxFirstRunStart}{}\renewcommand{\lxFirstRunStart}{2026-11-22}
\providecommand{\lxLastRunEnd}{}\renewcommand{\lxLastRunEnd}{2026-11-23}

\providecommand{\lxLAthreeLostCalls}{}\renewcommand{\lxLAthreeLostCalls}{9}

\providecommand{\lxFolderCapQw}{}\renewcommand{\lxFolderCapQw}{2.5}
\providecommand{\lxFpFileQw}{}\renewcommand{\lxFpFileQw}{2.0}
\providecommand{\lxFolderCapLl}{}\renewcommand{\lxFolderCapLl}{16}
\providecommand{\lxFpFileLl}{}\renewcommand{\lxFpFileLl}{12.9}
\providecommand{\lxFolderCapOe}{}\renewcommand{\lxFolderCapOe}{35}
\providecommand{\lxFpFileOe}{}\renewcommand{\lxFpFileOe}{27.7}

\providecommand{\lxBootstrapResamples}{}\renewcommand{\lxBootstrapResamples}{2{,}000}

\providecommand{\lxNAmendmentsWord}{}\renewcommand{\lxNAmendmentsWord}{five}
\providecommand{\lxLAfourTimeoutOldMin}{}\renewcommand{\lxLAfourTimeoutOldMin}{60}
\providecommand{\lxLAfourTimeoutNewH}{}\renewcommand{\lxLAfourTimeoutNewH}{4}
\providecommand{\lxFixedMoeChecks}{}\renewcommand{\lxFixedMoeChecks}{118}
\providecommand{\lxFixedMoeOverLo}{}\renewcommand{\lxFixedMoeOverLo}{1.05}
\providecommand{\lxFixedMoeOverHi}{}\renewcommand{\lxFixedMoeOverHi}{28}

\providecommand{\lxDevItems}{}\renewcommand{\lxDevItems}{1{,}000}
\providecommand{\lxDevItemsWino}{}\renewcommand{\lxDevItemsWino}{633}
\providecommand{\lxTestItemsArcEasy}{}\renewcommand{\lxTestItemsArcEasy}{2{,}376}
\providecommand{\lxTestItemsArcChallenge}{}\renewcommand{\lxTestItemsArcChallenge}{1{,}172}
\providecommand{\lxTestItemsHellaswag}{}\renewcommand{\lxTestItemsHellaswag}{10{,}042}
\providecommand{\lxTestItemsPiqa}{}\renewcommand{\lxTestItemsPiqa}{1{,}838}
\providecommand{\lxTestItemsWinogrande}{}\renewcommand{\lxTestItemsWinogrande}{634}
\providecommand{\lxTestItemsBoolq}{}\renewcommand{\lxTestItemsBoolq}{3{,}270}

\providecommand{\lxParamsBQw}{}\renewcommand{\lxParamsBQw}{0.494}

\providecommand{\lxTestPplQw}{}\renewcommand{\lxTestPplQw}{13.1}

\providecommand{\lxParamsBLl}{}\renewcommand{\lxParamsBLl}{3.213}

\providecommand{\lxTestPplLl}{}\renewcommand{\lxTestPplLl}{7.8}

\providecommand{\lxParamsBOe}{}\renewcommand{\lxParamsBOe}{6.919}

\providecommand{\lxTestPplOe}{}\renewcommand{\lxTestPplOe}{7.5}

\providecommand{\lxActiveBOe}{}\renewcommand{\lxActiveBOe}{1.28}
\providecommand{\lxQwEmbedShare}{}\renewcommand{\lxQwEmbedShare}{27.6}
\providecommand{\lxQwMlpShare}{}\renewcommand{\lxQwMlpShare}{63.5}
\providecommand{\lxLlMlpShare}{}\renewcommand{\lxLlMlpShare}{65.8}
\providecommand{\lxLlEmbedShare}{}\renewcommand{\lxLlEmbedShare}{12.3}

\providecommand{\lxOeExpertShare}{}\renewcommand{\lxOeExpertShare}{93.1}
\providecommand{\lxOeAttnShare}{}\renewcommand{\lxOeAttnShare}{3.9}
\providecommand{\lxOeExperts}{}\renewcommand{\lxOeExperts}{1{,}024}
\providecommand{\lxOeExpertParamsM}{}\renewcommand{\lxOeExpertParamsM}{6.3}
\providecommand{\lxOpusQwTestDelta}{}\renewcommand{\lxOpusQwTestDelta}{0.05}
\providecommand{\lxOpusQwTestPpl}{}\renewcommand{\lxOpusQwTestPpl}{17.8}
\providecommand{\lxOpusQwTestZ}{}\renewcommand{\lxOpusQwTestZ}{1.99}

\providecommand{\lxOpusQwActive}{}\renewcommand{\lxOpusQwActive}{81}
\providecommand{\lxOpusQwBytesMark}{}\renewcommand{\lxOpusQwBytesMark}{}

\providecommand{\lxCellOursOpusQw}{}\renewcommand{\lxCellOursOpusQw}{\textcolor{passg}{\ding{51}}\,0.988}
\providecommand{\lxCellCtrlOpusQw}{}\renewcommand{\lxCellCtrlOpusQw}{\textcolor{failr}{\ding{55}}\,1.171}
\providecommand{\lxCellSgptOpusQw}{}\renewcommand{\lxCellSgptOpusQw}{\textcolor{passg}{\ding{51}}\,0.995}
\providecommand{\lxCellSvdOpusQw}{}\renewcommand{\lxCellSvdOpusQw}{\textcolor{failr}{\ding{55}}\,1.502}
\providecommand{\lxCellDgOpusQw}{}\renewcommand{\lxCellDgOpusQw}{\textcolor{failr}{\ding{55}}\,1.543}
\providecommand{\lxCellDgrefitOpusQw}{}\renewcommand{\lxCellDgrefitOpusQw}{\textcolor{failr}{\ding{55}}\,1.432}
\providecommand{\lxSolQwTestDelta}{}\renewcommand{\lxSolQwTestDelta}{\ensuremath{-}1.62}
\providecommand{\lxSolQwTestPpl}{}\renewcommand{\lxSolQwTestPpl}{17.1}
\providecommand{\lxSolQwTestZ}{}\renewcommand{\lxSolQwTestZ}{0.00}

\providecommand{\lxSolQwActive}{}\renewcommand{\lxSolQwActive}{79}
\providecommand{\lxSolQwBytesMark}{}\renewcommand{\lxSolQwBytesMark}{}

\providecommand{\lxCellOursSolQw}{}\renewcommand{\lxCellOursSolQw}{\textcolor{failr}{\ding{55}}\,1.018}
\providecommand{\lxCellCtrlSolQw}{}\renewcommand{\lxCellCtrlSolQw}{\textcolor{failr}{\ding{55}}\,1.187}
\providecommand{\lxCellSgptSolQw}{}\renewcommand{\lxCellSgptSolQw}{\textcolor{failr}{\ding{55}}\,1.018}
\providecommand{\lxCellSvdSolQw}{}\renewcommand{\lxCellSvdSolQw}{\textcolor{failr}{\ding{55}}\,1.515}
\providecommand{\lxCellDgSolQw}{}\renewcommand{\lxCellDgSolQw}{\textcolor{failr}{\ding{55}}\,1.546}
\providecommand{\lxCellDgrefitSolQw}{}\renewcommand{\lxCellDgrefitSolQw}{\textcolor{failr}{\ding{55}}\,1.484}
\providecommand{\lxSonnetQwTestDelta}{}\renewcommand{\lxSonnetQwTestDelta}{\ensuremath{-}0.55}
\providecommand{\lxSonnetQwTestPpl}{}\renewcommand{\lxSonnetQwTestPpl}{14.1}
\providecommand{\lxSonnetQwTestZ}{}\renewcommand{\lxSonnetQwTestZ}{0.57}

\providecommand{\lxSonnetQwActive}{}\renewcommand{\lxSonnetQwActive}{90}
\providecommand{\lxSonnetQwBytesMark}{}\renewcommand{\lxSonnetQwBytesMark}{}

\providecommand{\lxCellOursSonnetQw}{}\renewcommand{\lxCellOursSonnetQw}{\textcolor{passg}{\ding{51}}\,0.998}
\providecommand{\lxCellCtrlSonnetQw}{}\renewcommand{\lxCellCtrlSonnetQw}{\textcolor{failr}{\ding{55}}\,1.080}
\providecommand{\lxCellSgptSonnetQw}{}\renewcommand{\lxCellSgptSonnetQw}{\textcolor{passg}{\ding{51}}\,0.989}
\providecommand{\lxCellSvdSonnetQw}{}\renewcommand{\lxCellSvdSonnetQw}{\textcolor{failr}{\ding{55}}\,1.335}
\providecommand{\lxCellDgSonnetQw}{}\renewcommand{\lxCellDgSonnetQw}{\textcolor{failr}{\ding{55}}\,1.507}
\providecommand{\lxCellDgrefitSonnetQw}{}\renewcommand{\lxCellDgrefitSonnetQw}{\textcolor{failr}{\ding{55}}\,1.344}
\providecommand{\lxTerraQwTestDelta}{}\renewcommand{\lxTerraQwTestDelta}{\ensuremath{-}0.37}
\providecommand{\lxTerraQwTestPpl}{}\renewcommand{\lxTerraQwTestPpl}{15.1}
\providecommand{\lxTerraQwTestZ}{}\renewcommand{\lxTerraQwTestZ}{0.94}

\providecommand{\lxTerraQwActive}{}\renewcommand{\lxTerraQwActive}{88}
\providecommand{\lxTerraQwBytesMark}{}\renewcommand{\lxTerraQwBytesMark}{}

\providecommand{\lxCellOursTerraQw}{}\renewcommand{\lxCellOursTerraQw}{\textcolor{passg}{\ding{51}}\,0.995}
\providecommand{\lxCellCtrlTerraQw}{}\renewcommand{\lxCellCtrlTerraQw}{\textcolor{failr}{\ding{55}}\,1.085}
\providecommand{\lxCellSgptTerraQw}{}\renewcommand{\lxCellSgptTerraQw}{\textcolor{passg}{\ding{51}}\,0.986}
\providecommand{\lxCellSvdTerraQw}{}\renewcommand{\lxCellSvdTerraQw}{\textcolor{failr}{\ding{55}}\,1.382}
\providecommand{\lxCellDgTerraQw}{}\renewcommand{\lxCellDgTerraQw}{\textcolor{failr}{\ding{55}}\,1.535}
\providecommand{\lxCellDgrefitTerraQw}{}\renewcommand{\lxCellDgrefitTerraQw}{\textcolor{failr}{\ding{55}}\,1.360}
\providecommand{\lxHaikuQwTestDelta}{}\renewcommand{\lxHaikuQwTestDelta}{\ensuremath{-}0.54}
\providecommand{\lxHaikuQwTestPpl}{}\renewcommand{\lxHaikuQwTestPpl}{13.3}
\providecommand{\lxHaikuQwTestZ}{}\renewcommand{\lxHaikuQwTestZ}{0.29}

\providecommand{\lxHaikuQwActive}{}\renewcommand{\lxHaikuQwActive}{97}
\providecommand{\lxHaikuQwBytesMark}{}\renewcommand{\lxHaikuQwBytesMark}{$^\ddagger$}

\providecommand{\lxCellOursHaikuQw}{}\renewcommand{\lxCellOursHaikuQw}{\textcolor{passg}{\ding{51}}\,0.998}
\providecommand{\lxCellCtrlHaikuQw}{}\renewcommand{\lxCellCtrlHaikuQw}{\textcolor{failr}{\ding{55}}\,1.002}
\providecommand{\lxCellSgptHaikuQw}{}\renewcommand{\lxCellSgptHaikuQw}{\textcolor{passg}{\ding{51}}\,0.991}
\providecommand{\lxCellSvdHaikuQw}{}\renewcommand{\lxCellSvdHaikuQw}{\textcolor{failr}{\ding{55}}\,1.176}
\providecommand{\lxCellDgHaikuQw}{}\renewcommand{\lxCellDgHaikuQw}{\textcolor{failr}{\ding{55}}\,1.443}
\providecommand{\lxCellDgrefitHaikuQw}{}\renewcommand{\lxCellDgrefitHaikuQw}{\textcolor{failr}{\ding{55}}\,1.227}
\providecommand{\lxLunaQwTestDelta}{}\renewcommand{\lxLunaQwTestDelta}{\ensuremath{-}0.72}
\providecommand{\lxLunaQwTestPpl}{}\renewcommand{\lxLunaQwTestPpl}{15.2}
\providecommand{\lxLunaQwTestZ}{}\renewcommand{\lxLunaQwTestZ}{0.00}

\providecommand{\lxLunaQwActive}{}\renewcommand{\lxLunaQwActive}{97}
\providecommand{\lxLunaQwBytesMark}{}\renewcommand{\lxLunaQwBytesMark}{}

\providecommand{\lxCellOursLunaQw}{}\renewcommand{\lxCellOursLunaQw}{\textcolor{failr}{\ding{55}}\,1.001}
\providecommand{\lxCellCtrlLunaQw}{}\renewcommand{\lxCellCtrlLunaQw}{\textcolor{failr}{\ding{55}}\,1.010}
\providecommand{\lxCellSgptLunaQw}{}\renewcommand{\lxCellSgptLunaQw}{\textcolor{passg}{\ding{51}}\,0.990}
\providecommand{\lxCellSvdLunaQw}{}\renewcommand{\lxCellSvdLunaQw}{\textcolor{failr}{\ding{55}}\,1.181}
\providecommand{\lxCellDgLunaQw}{}\renewcommand{\lxCellDgLunaQw}{\textcolor{failr}{\ding{55}}\,1.440}
\providecommand{\lxCellDgrefitLunaQw}{}\renewcommand{\lxCellDgrefitLunaQw}{\textcolor{failr}{\ding{55}}\,1.240}
\providecommand{\lxOpusLlTestDelta}{}\renewcommand{\lxOpusLlTestDelta}{\ensuremath{-}0.28}
\providecommand{\lxOpusLlTestPpl}{}\renewcommand{\lxOpusLlTestPpl}{8.4}
\providecommand{\lxOpusLlTestZ}{}\renewcommand{\lxOpusLlTestZ}{1.20}

\providecommand{\lxOpusLlActive}{}\renewcommand{\lxOpusLlActive}{74}
\providecommand{\lxOpusLlBytesMark}{}\renewcommand{\lxOpusLlBytesMark}{$^\ddagger$$^\dagger$}

\providecommand{\lxCellOursOpusLl}{}\renewcommand{\lxCellOursOpusLl}{\textcolor{passg}{\ding{51}}\,0.995}
\providecommand{\lxCellCtrlOpusLl}{}\renewcommand{\lxCellCtrlOpusLl}{\textcolor{failr}{\ding{55}}\,1.393}
\providecommand{\lxCellSgptOpusLl}{}\renewcommand{\lxCellSgptOpusLl}{\textcolor{failr}{\ding{55}}\,1.006}
\providecommand{\lxCellSvdOpusLl}{}\renewcommand{\lxCellSvdOpusLl}{\textcolor{failr}{\ding{55}}\,1.616}
\providecommand{\lxCellDgOpusLl}{}\renewcommand{\lxCellDgOpusLl}{\textcolor{failr}{\ding{55}}\,1.771}
\providecommand{\lxCellDgrefitOpusLl}{}\renewcommand{\lxCellDgrefitOpusLl}{\textcolor{failr}{\ding{55}}\,1.833}
\providecommand{\lxSolLlTestDelta}{}\renewcommand{\lxSolLlTestDelta}{\ensuremath{-}1.03}
\providecommand{\lxSolLlTestPpl}{}\renewcommand{\lxSolLlTestPpl}{9.2}
\providecommand{\lxSolLlTestZ}{}\renewcommand{\lxSolLlTestZ}{0.00}

\providecommand{\lxSolLlActive}{}\renewcommand{\lxSolLlActive}{72}
\providecommand{\lxSolLlBytesMark}{}\renewcommand{\lxSolLlBytesMark}{$^\ddagger$$^\dagger$}

\providecommand{\lxCellOursSolLl}{}\renewcommand{\lxCellOursSolLl}{\textcolor{failr}{\ding{55}}\,1.006}
\providecommand{\lxCellCtrlSolLl}{}\renewcommand{\lxCellCtrlSolLl}{\textcolor{failr}{\ding{55}}\,1.443}
\providecommand{\lxCellSgptSolLl}{}\renewcommand{\lxCellSgptSolLl}{\textcolor{failr}{\ding{55}}\,1.010}
\providecommand{\lxCellSvdSolLl}{}\renewcommand{\lxCellSvdSolLl}{\textcolor{failr}{\ding{55}}\,1.664}
\providecommand{\lxCellDgSolLl}{}\renewcommand{\lxCellDgSolLl}{\textcolor{failr}{\ding{55}}\,1.776}
\providecommand{\lxCellDgrefitSolLl}{}\renewcommand{\lxCellDgrefitSolLl}{\textcolor{failr}{\ding{55}}\,1.843}
\providecommand{\lxSonnetLlTestDelta}{}\renewcommand{\lxSonnetLlTestDelta}{0.00}
\providecommand{\lxSonnetLlTestPpl}{}\renewcommand{\lxSonnetLlTestPpl}{7.8}
\providecommand{\lxSonnetLlTestZ}{}\renewcommand{\lxSonnetLlTestZ}{--}

\providecommand{\lxSonnetLlActive}{}\renewcommand{\lxSonnetLlActive}{100}
\providecommand{\lxSonnetLlBytesMark}{}\renewcommand{\lxSonnetLlBytesMark}{}

\providecommand{\lxCellOursSonnetLl}{}\renewcommand{\lxCellOursSonnetLl}{\textcolor{passg}{\ding{51}}\,0.991}
\providecommand{\lxCellCtrlSonnetLl}{}\renewcommand{\lxCellCtrlSonnetLl}{--}
\providecommand{\lxCellSgptSonnetLl}{}\renewcommand{\lxCellSgptSonnetLl}{--}
\providecommand{\lxCellSvdSonnetLl}{}\renewcommand{\lxCellSvdSonnetLl}{--}
\providecommand{\lxCellDgSonnetLl}{}\renewcommand{\lxCellDgSonnetLl}{--}
\providecommand{\lxCellDgrefitSonnetLl}{}\renewcommand{\lxCellDgrefitSonnetLl}{--}
\providecommand{\lxTerraLlTestDelta}{}\renewcommand{\lxTerraLlTestDelta}{\ensuremath{-}0.89}
\providecommand{\lxTerraLlTestPpl}{}\renewcommand{\lxTerraLlTestPpl}{8.8}
\providecommand{\lxTerraLlTestZ}{}\renewcommand{\lxTerraLlTestZ}{0.00}

\providecommand{\lxTerraLlActive}{}\renewcommand{\lxTerraLlActive}{69}
\providecommand{\lxTerraLlBytesMark}{}\renewcommand{\lxTerraLlBytesMark}{$^\ddagger$$^\dagger$}

\providecommand{\lxCellOursTerraLl}{}\renewcommand{\lxCellOursTerraLl}{\textcolor{failr}{\ding{55}}\,1.004}
\providecommand{\lxCellCtrlTerraLl}{}\renewcommand{\lxCellCtrlTerraLl}{\textcolor{failr}{\ding{55}}\,1.574}
\providecommand{\lxCellSgptTerraLl}{}\renewcommand{\lxCellSgptTerraLl}{\textcolor{failr}{\ding{55}}\,1.019}
\providecommand{\lxCellSvdTerraLl}{}\renewcommand{\lxCellSvdTerraLl}{\textcolor{failr}{\ding{55}}\,1.712}
\providecommand{\lxCellDgTerraLl}{}\renewcommand{\lxCellDgTerraLl}{\textcolor{failr}{\ding{55}}\,1.776}
\providecommand{\lxCellDgrefitTerraLl}{}\renewcommand{\lxCellDgrefitTerraLl}{\textcolor{failr}{\ding{55}}\,1.840}
\providecommand{\lxHaikuLlTestDelta}{}\renewcommand{\lxHaikuLlTestDelta}{\ensuremath{-}0.12}
\providecommand{\lxHaikuLlTestPpl}{}\renewcommand{\lxHaikuLlTestPpl}{52{,}083}
\providecommand{\lxHaikuLlTestZ}{}\renewcommand{\lxHaikuLlTestZ}{9.71}

\providecommand{\lxHaikuLlActive}{}\renewcommand{\lxHaikuLlActive}{97}
\providecommand{\lxHaikuLlBytesMark}{}\renewcommand{\lxHaikuLlBytesMark}{}

\providecommand{\lxCellOursHaikuLl}{}\renewcommand{\lxCellOursHaikuLl}{\textcolor{passg}{\ding{51}}\,0.993}
\providecommand{\lxCellCtrlHaikuLl}{}\renewcommand{\lxCellCtrlHaikuLl}{\textcolor{failr}{\ding{55}}\,1.023}
\providecommand{\lxCellSgptHaikuLl}{}\renewcommand{\lxCellSgptHaikuLl}{\textcolor{passg}{\ding{51}}\,0.993}
\providecommand{\lxCellSvdHaikuLl}{}\renewcommand{\lxCellSvdHaikuLl}{\textcolor{failr}{\ding{55}}\,1.162}
\providecommand{\lxCellDgHaikuLl}{}\renewcommand{\lxCellDgHaikuLl}{\textcolor{failr}{\ding{55}}\,1.007}
\providecommand{\lxCellDgrefitHaikuLl}{}\renewcommand{\lxCellDgrefitHaikuLl}{\textcolor{failr}{\ding{55}}\,1.004}
\providecommand{\lxLunaLlTestDelta}{}\renewcommand{\lxLunaLlTestDelta}{\ensuremath{-}1.20}
\providecommand{\lxLunaLlTestPpl}{}\renewcommand{\lxLunaLlTestPpl}{8.1}
\providecommand{\lxLunaLlTestZ}{}\renewcommand{\lxLunaLlTestZ}{0.00}

\providecommand{\lxLunaLlActive}{}\renewcommand{\lxLunaLlActive}{99}
\providecommand{\lxLunaLlBytesMark}{}\renewcommand{\lxLunaLlBytesMark}{}

\providecommand{\lxCellOursLunaLl}{}\renewcommand{\lxCellOursLunaLl}{\textcolor{failr}{\ding{55}}\,1.008}
\providecommand{\lxCellCtrlLunaLl}{}\renewcommand{\lxCellCtrlLunaLl}{\textcolor{failr}{\ding{55}}\,1.004}
\providecommand{\lxCellSgptLunaLl}{}\renewcommand{\lxCellSgptLunaLl}{\textcolor{passg}{\ding{51}}\,0.992}
\providecommand{\lxCellSvdLunaLl}{}\renewcommand{\lxCellSvdLunaLl}{\textcolor{failr}{\ding{55}}\,1.154}
\providecommand{\lxCellDgLunaLl}{}\renewcommand{\lxCellDgLunaLl}{\textcolor{failr}{\ding{55}}\,1.001}
\providecommand{\lxCellDgrefitLunaLl}{}\renewcommand{\lxCellDgrefitLunaLl}{\textcolor{passg}{\ding{51}}\,0.997}
\providecommand{\lxOpusOeTestDelta}{}\renewcommand{\lxOpusOeTestDelta}{0.16}
\providecommand{\lxOpusOeTestPpl}{}\renewcommand{\lxOpusOeTestPpl}{8.0}
\providecommand{\lxOpusOeTestZ}{}\renewcommand{\lxOpusOeTestZ}{3.38}

\providecommand{\lxOpusOeActive}{}\renewcommand{\lxOpusOeActive}{100}
\providecommand{\lxOpusOeBytesMark}{}\renewcommand{\lxOpusOeBytesMark}{}

\providecommand{\lxCellOursOpusOe}{}\renewcommand{\lxCellOursOpusOe}{\textcolor{passg}{\ding{51}}\,0.989}
\providecommand{\lxCellCtrlOpusOe}{}\renewcommand{\lxCellCtrlOpusOe}{\textcolor{failr}{\ding{55}}\,1.025}
\providecommand{\lxCellSgptOpusOe}{}\renewcommand{\lxCellSgptOpusOe}{\textcolor{passg}{\ding{51}}\,0.991}
\providecommand{\lxCellSvdOpusOe}{}\renewcommand{\lxCellSvdOpusOe}{\textcolor{failr}{\ding{55}}\,1.033}
\providecommand{\lxCellDgOpusOe}{}\renewcommand{\lxCellDgOpusOe}{\textcolor{failr}{\ding{55}}\,1.899}
\providecommand{\lxCellDgrefitOpusOe}{}\renewcommand{\lxCellDgrefitOpusOe}{\textcolor{failr}{\ding{55}}\,1.450}
\providecommand{\lxSolOeTestDelta}{}\renewcommand{\lxSolOeTestDelta}{\ensuremath{-}0.30}
\providecommand{\lxSolOeTestPpl}{}\renewcommand{\lxSolOeTestPpl}{7.8}
\providecommand{\lxSolOeTestZ}{}\renewcommand{\lxSolOeTestZ}{1.25}

\providecommand{\lxSolOeActive}{}\renewcommand{\lxSolOeActive}{81}
\providecommand{\lxSolOeBytesMark}{}\renewcommand{\lxSolOeBytesMark}{$^\ddagger$$^\dagger$}

\providecommand{\lxCellOursSolOe}{}\renewcommand{\lxCellOursSolOe}{\textcolor{passg}{\ding{51}}\,0.996}
\providecommand{\lxCellCtrlSolOe}{}\renewcommand{\lxCellCtrlSolOe}{\textcolor{failr}{\ding{55}}\,1.182}
\providecommand{\lxCellSgptSolOe}{}\renewcommand{\lxCellSgptSolOe}{\textcolor{failr}{\ding{55}}\,1.008}
\providecommand{\lxCellSvdSolOe}{}\renewcommand{\lxCellSvdSolOe}{\textcolor{failr}{\ding{55}}\,1.149}
\providecommand{\lxCellDgSolOe}{}\renewcommand{\lxCellDgSolOe}{\textcolor{failr}{\ding{55}}\,1.906}
\providecommand{\lxCellDgrefitSolOe}{}\renewcommand{\lxCellDgrefitSolOe}{\textcolor{failr}{\ding{55}}\,1.832}
\providecommand{\lxSonnetOeTestDelta}{}\renewcommand{\lxSonnetOeTestDelta}{\ensuremath{-}0.27}
\providecommand{\lxSonnetOeTestPpl}{}\renewcommand{\lxSonnetOeTestPpl}{9.1}
\providecommand{\lxSonnetOeTestZ}{}\renewcommand{\lxSonnetOeTestZ}{1.16}

\providecommand{\lxSonnetOeActive}{}\renewcommand{\lxSonnetOeActive}{91}
\providecommand{\lxSonnetOeBytesMark}{}\renewcommand{\lxSonnetOeBytesMark}{}

\providecommand{\lxCellOursSonnetOe}{}\renewcommand{\lxCellOursSonnetOe}{\textcolor{passg}{\ding{51}}\,0.995}
\providecommand{\lxCellCtrlSonnetOe}{}\renewcommand{\lxCellCtrlSonnetOe}{\textcolor{failr}{\ding{55}}\,1.076}
\providecommand{\lxCellSgptSonnetOe}{}\renewcommand{\lxCellSgptSonnetOe}{\textcolor{passg}{\ding{51}}\,0.989}
\providecommand{\lxCellSvdSonnetOe}{}\renewcommand{\lxCellSvdSonnetOe}{\textcolor{failr}{\ding{55}}\,1.073}
\providecommand{\lxCellDgSonnetOe}{}\renewcommand{\lxCellDgSonnetOe}{\textcolor{failr}{\ding{55}}\,1.898}
\providecommand{\lxCellDgrefitSonnetOe}{}\renewcommand{\lxCellDgrefitSonnetOe}{\textcolor{failr}{\ding{55}}\,1.713}
\providecommand{\lxTerraOeTestDelta}{}\renewcommand{\lxTerraOeTestDelta}{\ensuremath{-}0.39}
\providecommand{\lxTerraOeTestPpl}{}\renewcommand{\lxTerraOeTestPpl}{8.4}
\providecommand{\lxTerraOeTestZ}{}\renewcommand{\lxTerraOeTestZ}{0.72}

\providecommand{\lxTerraOeActive}{}\renewcommand{\lxTerraOeActive}{95}
\providecommand{\lxTerraOeBytesMark}{}\renewcommand{\lxTerraOeBytesMark}{}

\providecommand{\lxCellOursTerraOe}{}\renewcommand{\lxCellOursTerraOe}{\textcolor{passg}{\ding{51}}\,0.997}
\providecommand{\lxCellCtrlTerraOe}{}\renewcommand{\lxCellCtrlTerraOe}{\textcolor{failr}{\ding{55}}\,1.035}
\providecommand{\lxCellSgptTerraOe}{}\renewcommand{\lxCellSgptTerraOe}{\textcolor{passg}{\ding{51}}\,0.987}
\providecommand{\lxCellSvdTerraOe}{}\renewcommand{\lxCellSvdTerraOe}{\textcolor{failr}{\ding{55}}\,1.036}
\providecommand{\lxCellDgTerraOe}{}\renewcommand{\lxCellDgTerraOe}{\textcolor{failr}{\ding{55}}\,1.871}
\providecommand{\lxCellDgrefitTerraOe}{}\renewcommand{\lxCellDgrefitTerraOe}{\textcolor{failr}{\ding{55}}\,1.560}
\providecommand{\lxHaikuOeTestDelta}{}\renewcommand{\lxHaikuOeTestDelta}{\ensuremath{-}0.51}
\providecommand{\lxHaikuOeTestPpl}{}\renewcommand{\lxHaikuOeTestPpl}{7.9}
\providecommand{\lxHaikuOeTestZ}{}\renewcommand{\lxHaikuOeTestZ}{0.38}

\providecommand{\lxHaikuOeActive}{}\renewcommand{\lxHaikuOeActive}{100}
\providecommand{\lxHaikuOeBytesMark}{}\renewcommand{\lxHaikuOeBytesMark}{}

\providecommand{\lxCellOursHaikuOe}{}\renewcommand{\lxCellOursHaikuOe}{\textcolor{passg}{\ding{51}}\,0.999}
\providecommand{\lxCellCtrlHaikuOe}{}\renewcommand{\lxCellCtrlHaikuOe}{\textcolor{failr}{\ding{55}}\,1.026}
\providecommand{\lxCellSgptHaikuOe}{}\renewcommand{\lxCellSgptHaikuOe}{\textcolor{passg}{\ding{51}}\,0.989}
\providecommand{\lxCellSvdHaikuOe}{}\renewcommand{\lxCellSvdHaikuOe}{\textcolor{failr}{\ding{55}}\,1.032}
\providecommand{\lxCellDgHaikuOe}{}\renewcommand{\lxCellDgHaikuOe}{\textcolor{failr}{\ding{55}}\,1.899}
\providecommand{\lxCellDgrefitHaikuOe}{}\renewcommand{\lxCellDgrefitHaikuOe}{\textcolor{failr}{\ding{55}}\,1.450}
\providecommand{\lxLunaOeTestDelta}{}\renewcommand{\lxLunaOeTestDelta}{\ensuremath{-}0.73}
\providecommand{\lxLunaOeTestPpl}{}\renewcommand{\lxLunaOeTestPpl}{8.6}
\providecommand{\lxLunaOeTestZ}{}\renewcommand{\lxLunaOeTestZ}{0.00}

\providecommand{\lxLunaOeActive}{}\renewcommand{\lxLunaOeActive}{100}
\providecommand{\lxLunaOeBytesMark}{}\renewcommand{\lxLunaOeBytesMark}{}

\providecommand{\lxCellOursLunaOe}{}\renewcommand{\lxCellOursLunaOe}{\textcolor{failr}{\ding{55}}\,1.002}
\providecommand{\lxCellCtrlLunaOe}{}\renewcommand{\lxCellCtrlLunaOe}{\textcolor{failr}{\ding{55}}\,1.042}
\providecommand{\lxCellSgptLunaOe}{}\renewcommand{\lxCellSgptLunaOe}{\textcolor{passg}{\ding{51}}\,0.990}
\providecommand{\lxCellSvdLunaOe}{}\renewcommand{\lxCellSvdLunaOe}{\textcolor{failr}{\ding{55}}\,1.050}
\providecommand{\lxCellDgLunaOe}{}\renewcommand{\lxCellDgLunaOe}{\textcolor{failr}{\ding{55}}\,1.908}
\providecommand{\lxCellDgrefitLunaOe}{}\renewcommand{\lxCellDgrefitLunaOe}{\textcolor{failr}{\ding{55}}\,1.653}
\providecommand{\lxNBfSixteenStored}{}\renewcommand{\lxNBfSixteenStored}{5}

\providecommand{\lxSgptScoredAgentPass}{}\renewcommand{\lxSgptScoredAgentPass}{11}
\providecommand{\lxSgptScoredAgentFail}{}\renewcommand{\lxSgptScoredAgentFail}{6}
\providecommand{\lxSgptScoredPassWhereAgentPass}{}\renewcommand{\lxSgptScoredPassWhereAgentPass}{9}
\providecommand{\lxSgptScoredPassWhereAgentFail}{}\renewcommand{\lxSgptScoredPassWhereAgentFail}{3}

\providecommand{\lxCtrlMinRatio}{}\renewcommand{\lxCtrlMinRatio}{1.002}
\providecommand{\lxCtrlMaxRatio}{}\renewcommand{\lxCtrlMaxRatio}{1.574}
\providecommand{\lxPplWorstRun}{}\renewcommand{\lxPplWorstRun}{Haiku 5.5 on Llama 3.2 3B}
\providecommand{\lxPplWorst}{}\renewcommand{\lxPplWorst}{52{,}083}
\providecommand{\lxNVocabEdits}{}\renewcommand{\lxNVocabEdits}{7}
\providecommand{\lxNVocabEditsCl}{}\renewcommand{\lxNVocabEditsCl}{4}
\providecommand{\lxNVocabEditsPass}{}\renewcommand{\lxNVocabEditsPass}{5}
\providecommand{\lxVocabPplRatioMin}{}\renewcommand{\lxVocabPplRatioMin}{1.08}

\providecommand{\lxVocabPplRatioSecond}{}\renewcommand{\lxVocabPplRatioSecond}{1.36}
\providecommand{\lxNVocabEditsOa}{}\renewcommand{\lxNVocabEditsOa}{3}
\providecommand{\lxNonVocabPplRatioMax}{}\renewcommand{\lxNonVocabPplRatioMax}{1.22}

\providecommand{\lxThreeLargestFail}{}\renewcommand{\lxThreeLargestFail}{2}
\providecommand{\lxLargestClaimedRed}{}\renewcommand{\lxLargestClaimedRed}{31.1}
\providecommand{\lxLargestClaimedAgent}{}\renewcommand{\lxLargestClaimedAgent}{GPT-6.1 Terra}
\providecommand{\lxLargestClaimedNet}{}\renewcommand{\lxLargestClaimedNet}{Llama 3.2 3B}
\providecommand{\lxFailWorstHellaswag}{}\renewcommand{\lxFailWorstHellaswag}{6}
\providecommand{\lxFailWorstArcEasy}{}\renewcommand{\lxFailWorstArcEasy}{5}

\providecommand{\lxFailMaxRatio}{}\renewcommand{\lxFailMaxRatio}{1.018}
\providecommand{\lxFailMinMarginPts}{}\renewcommand{\lxFailMinMarginPts}{0.07}
\providecommand{\lxFailMaxMarginPts}{}\renewcommand{\lxFailMaxMarginPts}{0.97}

\providecommand{\lxFailNotWorseRun}{}\renewcommand{\lxFailNotWorseRun}{GPT-6 Luna on Qwen2.5-0.5B}
\providecommand{\lxPassWorseRuns}{}\renewcommand{\lxPassWorseRuns}{Sonnet 5.5 on Qwen2.5-0.5B; Haiku 5.5 on Llama 3.2 3B; Haiku 5.5 on OLMoE-1B-7B}

\providecommand{\lxNZsdGeOne}{}\renewcommand{\lxNZsdGeOne}{6}

\providecommand{\lxNDecoupling}{}\renewcommand{\lxNDecoupling}{10}

\providecommand{\xaAddSpRatio}{}\renewcommand{\xaAddSpRatio}{1.016}
\providecommand{\xaAddSpRatioLo}{}\renewcommand{\xaAddSpRatioLo}{0.89}
\providecommand{\xaAddSpRatioHi}{}\renewcommand{\xaAddSpRatioHi}{1.06}

\providecommand{\xaAddImRatio}{}\renewcommand{\xaAddImRatio}{0.97}
\providecommand{\xaAddImRatioLo}{}\renewcommand{\xaAddImRatioLo}{0.76}
\providecommand{\xaAddImRatioHi}{}\renewcommand{\xaAddImRatioHi}{1.01}

\providecommand{\xaSensTeachers}{}\renewcommand{\xaSensTeachers}{7}
\providecommand{\xaSensLayers}{}\renewcommand{\xaSensLayers}{306}
\providecommand{\xaSensGiniLo}{}\renewcommand{\xaSensGiniLo}{0.33}
\providecommand{\xaSensGiniHi}{}\renewcommand{\xaSensGiniHi}{0.94}
\providecommand{\xaSensMaxOverMedLo}{}\renewcommand{\xaSensMaxOverMedLo}{2.7}
\providecommand{\xaSensMaxOverMedHi}{}\renewcommand{\xaSensMaxOverMedHi}{750}
\providecommand{\xaSensAgreeLo}{}\renewcommand{\xaSensAgreeLo}{0.43}
\providecommand{\xaSensAgreeHi}{}\renewcommand{\xaSensAgreeHi}{0.91}
\providecommand{\xaSensRhoParam}{}\renewcommand{\xaSensRhoParam}{\ensuremath{-}0.05}
\providecommand{\xaSensRhoTail}{}\renewcommand{\xaSensRhoTail}{0.29}
\providecommand{\xaSensRhoDepth}{}\renewcommand{\xaSensRhoDepth}{\ensuremath{-}0.16}
\providecommand{\xaSensHalfOverQuarterLo}{}\renewcommand{\xaSensHalfOverQuarterLo}{2.4}
\providecommand{\xaSensHalfOverQuarterHi}{}\renewcommand{\xaSensHalfOverQuarterHi}{3.9}
\providecommand{\xaSensObsBest}{}\renewcommand{\xaSensObsBest}{292}
\providecommand{\xaSensObsBestN}{}\renewcommand{\xaSensObsBestN}{306}
\providecommand{\xaCfRuns}{}\renewcommand{\xaCfRuns}{39}
\providecommand{\xaCfUoverA}{}\renewcommand{\xaCfUoverA}{8.7}
\providecommand{\xaCfUoverAgt}{}\renewcommand{\xaCfUoverAgt}{38}
\providecommand{\xaCfUoverASp}{}\renewcommand{\xaCfUoverASp}{22.5}
\providecommand{\xaCfUoverAIm}{}\renewcommand{\xaCfUoverAIm}{3.3}
\providecommand{\xaCfGtwoOverA}{}\renewcommand{\xaCfGtwoOverA}{1.06}
\providecommand{\xaCfGOverA}{}\renewcommand{\xaCfGOverA}{1.75}
\providecommand{\xaCfApass}{}\renewcommand{\xaCfApass}{9}
\providecommand{\xaCfUpass}{}\renewcommand{\xaCfUpass}{0}

\providecommand{\xaCfAdvN}{}\renewcommand{\xaCfAdvN}{20}
\providecommand{\xaCfAdvA}{}\renewcommand{\xaCfAdvA}{7}
\providecommand{\xaCfAdvU}{}\renewcommand{\xaCfAdvU}{0}
\providecommand{\xaCfAdvG}{}\renewcommand{\xaCfAdvG}{3}
\providecommand{\xaCfAddSpearman}{}\renewcommand{\xaCfAddSpearman}{0.95}
\providecommand{\xaCfAddRatio}{}\renewcommand{\xaCfAddRatio}{0.80}
\providecommand{\xaCfAddN}{}\renewcommand{\xaCfAddN}{78}
\providecommand{\xaCfCutsRhoParam}{}\renewcommand{\xaCfCutsRhoParam}{0.51}
\providecommand{\xaCfCutsRhoPerWeight}{}\renewcommand{\xaCfCutsRhoPerWeight}{\ensuremath{-}0.57}
\providecommand{\xaCfCutsRhoPerWeightNeg}{}\renewcommand{\xaCfCutsRhoPerWeightNeg}{31}
\providecommand{\xaCfCutsRhoPerWeightN}{}\renewcommand{\xaCfCutsRhoPerWeightN}{32}
\providecommand{\xaCfCutsRhoFixed}{}\renewcommand{\xaCfCutsRhoFixed}{\ensuremath{-}0.17}
\providecommand{\xaDomPassN}{}\renewcommand{\xaDomPassN}{22}
\providecommand{\xaDomFewerMacs}{}\renewcommand{\xaDomFewerMacs}{21}
\providecommand{\xaDomDominating}{}\renewcommand{\xaDomDominating}{17}
\providecommand{\xaDomFewerBytes}{}\renewcommand{\xaDomFewerBytes}{8}
\providecommand{\xaLaModels}{}\renewcommand{\xaLaModels}{3}
\providecommand{\xaLaLayers}{}\renewcommand{\xaLaLayers}{442}
\providecommand{\xaLaGiniLo}{}\renewcommand{\xaLaGiniLo}{0.45}
\providecommand{\xaLaGiniHi}{}\renewcommand{\xaLaGiniHi}{0.68}
\providecommand{\xaLaAgreeLo}{}\renewcommand{\xaLaAgreeLo}{0.81}
\providecommand{\xaLaAgreeHi}{}\renewcommand{\xaLaAgreeHi}{0.91}
\providecommand{\xaLaBudgets}{}\renewcommand{\xaLaBudgets}{9}
\providecommand{\xaLaUoverGtwo}{}\renewcommand{\xaLaUoverGtwo}{1.6}
\providecommand{\xaLaUoverGtwoGt}{}\renewcommand{\xaLaUoverGtwoGt}{9}
\providecommand{\xaLaUoverGtwoLo}{}\renewcommand{\xaLaUoverGtwoLo}{1.0}
\providecommand{\xaLaUoverGtwoHi}{}\renewcommand{\xaLaUoverGtwoHi}{5.9}
\providecommand{\xaLaGoverGtwo}{}\renewcommand{\xaLaGoverGtwo}{3.4}
\providecommand{\xaLaPplExcess}{}\renewcommand{\xaLaPplExcess}{2.5}
\providecommand{\xaLaPplExcessGt}{}\renewcommand{\xaLaPplExcessGt}{9}

\providecommand{\xaLaTinyThirtyU}{}\renewcommand{\xaLaTinyThirtyU}{1.02}
\providecommand{\xaLaTinyThirtyPplU}{}\renewcommand{\xaLaTinyThirtyPplU}{15.41}
\providecommand{\xaLaTinyThirtyPplG}{}\renewcommand{\xaLaTinyThirtyPplG}{15.38}
\providecommand{\xaLaRhoParamLo}{}\renewcommand{\xaLaRhoParamLo}{0.14}
\providecommand{\xaLaRhoParamHi}{}\renewcommand{\xaLaRhoParamHi}{0.51}
\providecommand{\xaLaRhoTailLo}{}\renewcommand{\xaLaRhoTailLo}{0.25}
\providecommand{\xaLaRhoTailHi}{}\renewcommand{\xaLaRhoTailHi}{0.76}

\providecommand{\xaIndexRunsAll}{}\renewcommand{\xaIndexRunsAll}{11}
\providecommand{\xaIndexPassAll}{}\renewcommand{\xaIndexPassAll}{2}

\providecommand{\xaSurvN}{}\renewcommand{\xaSurvN}{60}
\providecommand{\xaSurvPass}{}\renewcommand{\xaSurvPass}{34}
\providecommand{\xaSurvFail}{}\renewcommand{\xaSurvFail}{26}
\providecommand{\xaSurvFailPct}{}\renewcommand{\xaSurvFailPct}{43}
\providecommand{\xaSurvBoot}{}\renewcommand{\xaSurvBoot}{2000}
\providecommand{\xaSurvNSp}{}\renewcommand{\xaSurvNSp}{18}
\providecommand{\xaSurvPassSp}{}\renewcommand{\xaSurvPassSp}{10}
\providecommand{\xaSurvAucSp}{}\renewcommand{\xaSurvAucSp}{1.00}
\providecommand{\xaSurvMwPSp}{}\renewcommand{\xaSurvMwPSp}{$2\times10^{-5}$}
\providecommand{\xaSurvZpassSp}{}\renewcommand{\xaSurvZpassSp}{0.88}
\providecommand{\xaSurvZfailSp}{}\renewcommand{\xaSurvZfailSp}{0.23}
\providecommand{\xaSurvAucCommonSp}{}\renewcommand{\xaSurvAucCommonSp}{0.83}
\providecommand{\xaSurvMwPCommonSp}{}\renewcommand{\xaSurvMwPCommonSp}{$0.01$}
\providecommand{\xaSurvNIm}{}\renewcommand{\xaSurvNIm}{24}
\providecommand{\xaSurvPassIm}{}\renewcommand{\xaSurvPassIm}{12}
\providecommand{\xaSurvAucIm}{}\renewcommand{\xaSurvAucIm}{0.84}
\providecommand{\xaSurvMwPIm}{}\renewcommand{\xaSurvMwPIm}{$0.002$}
\providecommand{\xaSurvZpassIm}{}\renewcommand{\xaSurvZpassIm}{2.06}
\providecommand{\xaSurvZfailIm}{}\renewcommand{\xaSurvZfailIm}{0.20}

\providecommand{\xaSurvNLm}{}\renewcommand{\xaSurvNLm}{18}
\providecommand{\xaSurvPassLm}{}\renewcommand{\xaSurvPassLm}{12}
\providecommand{\xaSurvAucLm}{}\renewcommand{\xaSurvAucLm}{0.83}
\providecommand{\xaSurvMwPLm}{}\renewcommand{\xaSurvMwPLm}{$0.01$}
\providecommand{\xaSurvZpassLm}{}\renewcommand{\xaSurvZpassLm}{0.87}
\providecommand{\xaSurvZfailLm}{}\renewcommand{\xaSurvZfailLm}{0.15}

\providecommand{\xaSurvZcommonMaxSp}{}\renewcommand{\xaSurvZcommonMaxSp}{0.4}
\providecommand{\xaSurvZcommonMedSp}{}\renewcommand{\xaSurvZcommonMedSp}{0.15}
\providecommand{\xaSurvZcommonMaxIm}{}\renewcommand{\xaSurvZcommonMaxIm}{1.3}

\providecommand{\xaSurvZcommonMaxLm}{}\renewcommand{\xaSurvZcommonMaxLm}{1.8}

\providecommand{\xaFitSlopeOwn}{}\renewcommand{\xaFitSlopeOwn}{2.11}
\providecommand{\xaFitSeOwn}{}\renewcommand{\xaFitSeOwn}{0.61}
\providecommand{\xaFitPOwn}{}\renewcommand{\xaFitPOwn}{$3\times10^{-7}$}
\providecommand{\xaFitCiOwnLo}{}\renewcommand{\xaFitCiOwnLo}{1.2}
\providecommand{\xaFitCiOwnHi}{}\renewcommand{\xaFitCiOwnHi}{7.6}
\providecommand{\xaFitSharePosOwn}{}\renewcommand{\xaFitSharePosOwn}{100}

\providecommand{\xaFitModalityPOwn}{}\renewcommand{\xaFitModalityPOwn}{$0.09$}

\providecommand{\xaFitInteractionPOwn}{}\renewcommand{\xaFitInteractionPOwn}{$0.34$}
\providecommand{\xaFitZhalf}{}\renewcommand{\xaFitZhalf}{0.28}
\providecommand{\xaFitZninety}{}\renewcommand{\xaFitZninety}{1.1}
\providecommand{\xaLoroAucOwn}{}\renewcommand{\xaLoroAucOwn}{0.83}
\providecommand{\xaLoroAccOwn}{}\renewcommand{\xaLoroAccOwn}{0.82}

\providecommand{\xaLoroAucModality}{}\renewcommand{\xaLoroAucModality}{0.41}

\providecommand{\xaLoroAccVendor}{}\renewcommand{\xaLoroAccVendor}{0.83}
\providecommand{\xaLoroLlVendor}{}\renewcommand{\xaLoroLlVendor}{\ensuremath{-}29.2}
\providecommand{\xaLoroLlOwn}{}\renewcommand{\xaLoroLlOwn}{\ensuremath{-}33.1}
\providecommand{\xaLoroAucCalls}{}\renewcommand{\xaLoroAucCalls}{0.86}
\providecommand{\xaLoroLlCalls}{}\renewcommand{\xaLoroLlCalls}{\ensuremath{-}27.7}
\providecommand{\xaCandN}{}\renewcommand{\xaCandN}{153}
\providecommand{\xaCandPass}{}\renewcommand{\xaCandPass}{104}
\providecommand{\xaCandAuc}{}\renewcommand{\xaCandAuc}{0.90}
\providecommand{\xaGateKeptSp}{}\renewcommand{\xaGateKeptSp}{10}

\providecommand{\xaGateKeptFailSp}{}\renewcommand{\xaGateKeptFailSp}{0}

\providecommand{\xaGateKeptIm}{}\renewcommand{\xaGateKeptIm}{12}

\providecommand{\xaGateKeptFailIm}{}\renewcommand{\xaGateKeptFailIm}{2}

\providecommand{\xaGateFailIm}{}\renewcommand{\xaGateFailIm}{12}

\providecommand{\xaGateKeptLm}{}\renewcommand{\xaGateKeptLm}{10}

\providecommand{\xaGateKeptFailLm}{}\renewcommand{\xaGateKeptFailLm}{2}

\providecommand{\xaGateKeptAll}{}\renewcommand{\xaGateKeptAll}{32}

\providecommand{\xaGateKeptFailAll}{}\renewcommand{\xaGateKeptFailAll}{4}
\providecommand{\xaGateWithheldAll}{}\renewcommand{\xaGateWithheldAll}{28}
\providecommand{\xaGateWithheldPassAll}{}\renewcommand{\xaGateWithheldPassAll}{6}

\providecommand{\xaGateCredAll}{}\renewcommand{\xaGateCredAll}{4.8}
\providecommand{\xaGateShipCredAll}{}\renewcommand{\xaGateShipCredAll}{6.0}
\providecommand{\xaGateFailPct}{}\renewcommand{\xaGateFailPct}{12}
\providecommand{\xaGateFailCpLo}{}\renewcommand{\xaGateFailCpLo}{4}
\providecommand{\xaGateFailCpHi}{}\renewcommand{\xaGateFailCpHi}{29}
\providecommand{\xaShipFailCpLo}{}\renewcommand{\xaShipFailCpLo}{31}
\providecommand{\xaShipFailCpHi}{}\renewcommand{\xaShipFailCpHi}{57}
\providecommand{\xaGateCredCost}{}\renewcommand{\xaGateCredCost}{1.3}
\providecommand{\xaGateOneKept}{}\renewcommand{\xaGateOneKept}{21}
\providecommand{\xaGateOneKeptFail}{}\renewcommand{\xaGateOneKeptFail}{2}
\providecommand{\xaGateOneCred}{}\renewcommand{\xaGateOneCred}{3.2}
\providecommand{\xaGateCommonThr}{}\renewcommand{\xaGateCommonThr}{0.25}
\providecommand{\xaGateCommonKeptFail}{}\renewcommand{\xaGateCommonKeptFail}{5}
\providecommand{\xaGateCommonWithheldPass}{}\renewcommand{\xaGateCommonWithheldPass}{12}
\providecommand{\xaGateCommonKeptSp}{}\renewcommand{\xaGateCommonKeptSp}{2}

\providecommand{\xaLoroGateOwnFolds}{}\renewcommand{\xaLoroGateOwnFolds}{60}
\providecommand{\xaLoroGateOwnValue}{}\renewcommand{\xaLoroGateOwnValue}{3.2}
\providecommand{\xaLoroGateShipValue}{}\renewcommand{\xaLoroGateShipValue}{\ensuremath{-}4.6}
\providecommand{\xaLoroGateBarFailsKept}{}\renewcommand{\xaLoroGateBarFailsKept}{10}
\providecommand{\xaLoroGateBarThr}{}\renewcommand{\xaLoroGateBarThr}{0.1}

\providecommand{\xaCallsZRhoSp}{}\renewcommand{\xaCallsZRhoSp}{\ensuremath{-}0.35}

\providecommand{\xaCallsZRhoIm}{}\renewcommand{\xaCallsZRhoIm}{\ensuremath{-}0.61}

\providecommand{\xaCallsZRhoLm}{}\renewcommand{\xaCallsZRhoLm}{\ensuremath{-}0.52}

\providecommand{\xaVendorAloneP}{}\renewcommand{\xaVendorAloneP}{$5\times10^{-8}$}
\providecommand{\xaVendorClPass}{}\renewcommand{\xaVendorClPass}{27}
\providecommand{\xaVendorClN}{}\renewcommand{\xaVendorClN}{30}
\providecommand{\xaVendorOaPass}{}\renewcommand{\xaVendorOaPass}{7}
\providecommand{\xaVendorOaN}{}\renewcommand{\xaVendorOaN}{30}
\providecommand{\xaVendorGivenZP}{}\renewcommand{\xaVendorGivenZP}{$0.01$}
\providecommand{\xaVendorGivenZBeta}{}\renewcommand{\xaVendorGivenZBeta}{2.2}

\providecommand{\xaZGivenVendorP}{}\renewcommand{\xaZGivenVendorP}{$0.13$}
\providecommand{\xaCallsGivenZVendorP}{}\renewcommand{\xaCallsGivenZVendorP}{$5\times10^{-4}$}
\providecommand{\xaCallsGivenZVendorBeta}{}\renewcommand{\xaCallsGivenZVendorBeta}{\ensuremath{-}0.09}
\providecommand{\xaVendorGivenZCallsP}{}\renewcommand{\xaVendorGivenZCallsP}{$1.00$}
\providecommand{\xaZGivenVendorCallsP}{}\renewcommand{\xaZGivenVendorCallsP}{$0.14$}
\providecommand{\xaWithinOaAuc}{}\renewcommand{\xaWithinOaAuc}{0.72}
\providecommand{\xaWithinOaMwP}{}\renewcommand{\xaWithinOaMwP}{$0.04$}
\providecommand{\xaWithinClAuc}{}\renewcommand{\xaWithinClAuc}{0.53}
\providecommand{\xaWithinClFails}{}\renewcommand{\xaWithinClFails}{3}

\newcommand{\xbNSized}{59}  %
\newcommand{\xbSpN}{18}

\newcommand{\xbSpObsMaxPass}{18.7}
\newcommand{\xbSpObsMinFail}{21.3}
\newcommand{\xbSpObsFirstFailNorm}{\ensuremath{-}0.99}

\newcommand{\xbSpSvdPass}{0}

\newcommand{\xbImN}{24}

\newcommand{\xbImObsFirstFailNorm}{\ensuremath{-}0.50}

\newcommand{\xbImObsBreak}{30.6}
\newcommand{\xbImObsBreakLo}{22.8}
\newcommand{\xbImObsBreakHi}{37.3}
\newcommand{\xbImSvdPass}{0}

\newcommand{\xbLmN}{17}

\newcommand{\xbLmObsMaxPass}{18.8}
\newcommand{\xbLmObsMinFail}{20.6}
\newcommand{\xbLmObsFirstFailNorm}{\ensuremath{-}1.49}

\newcommand{\xbLmSvdPass}{0}

\newcommand{\xbAllAgBreak}{18.9}
\newcommand{\xbAllAgBreakLo}{15.5}
\newcommand{\xbAllAgBreakHi}{23.6}
\newcommand{\xbAllObsBreak}{23.9}
\newcommand{\xbAllObsBreakLo}{18.6}
\newcommand{\xbAllObsBreakHi}{29.5}

\newcommand{\xbSpMcAgentOnly}{0}
\newcommand{\xbSpMcObsOnly}{4}
\newcommand{\xbSpMcP}{0.12}  %

\newcommand{\xbImMcAgentOnly}{0}
\newcommand{\xbImMcObsOnly}{6}
\newcommand{\xbImMcP}{0.03}  %

\newcommand{\xbLmMcAgentOnly}{2}
\newcommand{\xbLmMcObsOnly}{3}
\newcommand{\xbLmMcP}{1.00}  %
\newcommand{\xbAllMcBoth}{31}
\newcommand{\xbAllMcNeither}{13}
\newcommand{\xbAllMcAgentOnly}{2}
\newcommand{\xbAllMcObsOnly}{13}
\newcommand{\xbAllMcP}{0.007}  %

\newcommand{\xbFrQwenObsCross}{19.2}  %
\newcommand{\xbFrLlamaAg}{25.7}

\newcommand{\xbFrOlmoeAg}{27.6}

\newcommand{\xbSpAgSlackMed}{0.84}  %

\newcommand{\xbImAgSlackMed}{0.12}  %

\newcommand{\xbLmAgSlackMed}{0.50}  %
\newcommand{\xbAllAgFailN}{26}
\newcommand{\xbAllAgFailWithin}{20}  %
\newcommand{\xbAllAgMissMed}{\ensuremath{-}0.45}  %

\newcommand{\xbFrRetObsLastPass}{30.2}
\newcommand{\xbFrRetObsFirstFail}{36.6}
\newcommand{\xbFrMnvObsLastPass}{12.6}
\newcommand{\xbFrMnvObsFirstFail}{15.3}

\newcommand{\xbFrQwenObsLastPass}{18.8}
\newcommand{\xbFrQwenObsFirstFail}{20.6}
\newcommand{\xbFrLlamaObsLastPass}{2.7}
\newcommand{\xbFrLlamaObsFirstFail}{25.7}
\newcommand{\xbFrOlmoeObsLastPass}{14.0}
\newcommand{\xbFrOlmoeObsFirstFail}{27.6}
\newcommand{\xbRhoAg}{\ensuremath{-}0.26}  %
\newcommand{\xbRhoAgNeg}{8}
\newcommand{\xbRhoObs}{\ensuremath{-}0.80}  %
\newcommand{\xbRhoObsNeg}{10}
\newcommand{\xbStructN}{236}  %
\newcommand{\xbStructPass}{4}
\newcommand{\xbStructMaxPass}{1.0}

\providecommand{\xyAllSparseMacsRate}{}\renewcommand{\xyAllSparseMacsRate}{\ensuremath{-}0.09}

\providecommand{\xyAllStorageMacsRate}{}\renewcommand{\xyAllStorageMacsRate}{0.00}

\providecommand{\xyAllStructBytesRate}{}\renewcommand{\xyAllStructBytesRate}{0.97}
\providecommand{\xyAllStructMacsRate}{}\renewcommand{\xyAllStructMacsRate}{0.62}

\providecommand{\xyCtrlFaster}{}\renewcommand{\xyCtrlFaster}{11}
\providecommand{\xyCtrlN}{}\renewcommand{\xyCtrlN}{24}

\providecommand{\xyIFaster}{}\renewcommand{\xyIFaster}{1}
\providecommand{\xyILatN}{}\renewcommand{\xyILatN}{24}

\providecommand{\xyIRhoMacs}{}\renewcommand{\xyIRhoMacs}{\ensuremath{-}0.10}

\providecommand{\xyLFaster}{}\renewcommand{\xyLFaster}{3}
\providecommand{\xyLLatN}{}\renewcommand{\xyLLatN}{17}

\providecommand{\xyLRhoMacs}{}\renewcommand{\xyLRhoMacs}{0.12}

\providecommand{\xyLStructMacsRate}{}\renewcommand{\xyLStructMacsRate}{0.94}

\providecommand{\xyLmCustomSpeedMed}{}\renewcommand{\xyLmCustomSpeedMed}{0.72}

\providecommand{\xyLowrankFracMax}{}\renewcommand{\xyLowrankFracMax}{29}
\providecommand{\xyLowrankFracMed}{}\renewcommand{\xyLowrankFracMed}{12}
\providecommand{\xyLowrankN}{}\renewcommand{\xyLowrankN}{15}
\providecommand{\xyLowrankPass}{}\renewcommand{\xyLowrankPass}{8}

\providecommand{\xyOnceBodyN}{}\renewcommand{\xyOnceBodyN}{15}
\providecommand{\xyOnceBodyRateMed}{}\renewcommand{\xyOnceBodyRateMed}{0.93}
\providecommand{\xyOnceHeadN}{}\renewcommand{\xyOnceHeadN}{10}
\providecommand{\xyOnceHeadRateMax}{}\renewcommand{\xyOnceHeadRateMax}{0.03}

\providecommand{\xySFaster}{}\renewcommand{\xySFaster}{6}
\providecommand{\xySLatN}{}\renewcommand{\xySLatN}{18}

\providecommand{\xySRhoMacs}{}\renewcommand{\xySRhoMacs}{0.69}

\providecommand{\xySSparseWorstBytes}{}\renewcommand{\xySSparseWorstBytes}{158.3}

\providecommand{\xySparseAbove}{}\renewcommand{\xySparseAbove}{6}

\providecommand{\xySparseN}{}\renewcommand{\xySparseN}{11}

\providecommand{\xyVocabMacsRateMin}{}\renewcommand{\xyVocabMacsRateMin}{1.00}

\providecommand{\xqAgInvWithin}{}\renewcommand{\xqAgInvWithin}{18}
\providecommand{\xqAgInvWithinN}{}\renewcommand{\xqAgInvWithinN}{77}
\providecommand{\xqAgInvWithinPct}{}\renewcommand{\xqAgInvWithinPct}{23}
\providecommand{\xqObsInvWithin}{}\renewcommand{\xqObsInvWithin}{0}
\providecommand{\xqObsInvWithinN}{}\renewcommand{\xqObsInvWithinN}{56}
\providecommand{\xqRhoTeachersN}{}\renewcommand{\xqRhoTeachersN}{10}

\providecommand{\xqSpFasterEcapaN}{}\renewcommand{\xqSpFasterEcapaN}{5}

\providecommand{\xqSpFasterEcapaHi}{}\renewcommand{\xqSpFasterEcapaHi}{1.55}

\providecommand{\xqLmSlowestCustomN}{}\renewcommand{\xqLmSlowestCustomN}{10}

\providecommand{\xqLmSparseLlBytes}{}\renewcommand{\xqLmSparseLlBytes}{98.6}
\providecommand{\xqLmSparseLlMask}{}\renewcommand{\xqLmSparseLlMask}{77.4}
\providecommand{\xqLmSparseOeBytes}{}\renewcommand{\xqLmSparseOeBytes}{105.1}
\providecommand{\xqLmSparseOeMask}{}\renewcommand{\xqLmSparseOeMask}{75.3}

\providecommand{\xbRhoObsAbs}{}\renewcommand{\xbRhoObsAbs}{0.80}
\providecommand{\xbRhoAgAbs}{}\renewcommand{\xbRhoAgAbs}{0.26}
\providecommand{\xbStructFailMedAbs}{}\renewcommand{\xbStructFailMedAbs}{17.9}

\providecommand{\sOneLLlSfBytes}{}\renewcommand{\sOneLLlSfBytes}{100}

\providecommand{\sOneLLlSfMacs}{}\renewcommand{\sOneLLlSfMacs}{100}

\providecommand{\sOneLLlSfTest}{}\renewcommand{\sOneLLlSfTest}{55.8}
\providecommand{\sOneLLlWsBytes}{}\renewcommand{\sOneLLlWsBytes}{83.0}
\providecommand{\sOneLLlWsMacs}{}\renewcommand{\sOneLLlWsMacs}{100}
\providecommand{\sOneLLlWsN}{}\renewcommand{\sOneLLlWsN}{2}
\providecommand{\sOneLLlWsPass}{}\renewcommand{\sOneLLlWsPass}{1}

\providecommand{\sOneLOlSfBytes}{}\renewcommand{\sOneLOlSfBytes}{100}

\providecommand{\sOneLOlSfMacs}{}\renewcommand{\sOneLOlSfMacs}{100}

\providecommand{\sOneLOlSfTest}{}\renewcommand{\sOneLOlSfTest}{60.4}
\providecommand{\sOneLOlSuBytes}{}\renewcommand{\sOneLOlSuBytes}{78.8}

\providecommand{\sOneLOlSuMacs}{}\renewcommand{\sOneLOlSuMacs}{100}

\providecommand{\sOneLOlWsBytes}{}\renewcommand{\sOneLOlWsBytes}{75.2}
\providecommand{\sOneLOlWsMacs}{}\renewcommand{\sOneLOlWsMacs}{89.8}
\providecommand{\sOneLOlWsN}{}\renewcommand{\sOneLOlWsN}{5}
\providecommand{\sOneLOlWsPass}{}\renewcommand{\sOneLOlWsPass}{2}

\providecommand{\sOneLQwSA}{}\renewcommand{\sOneLQwSA}{25.0}
\providecommand{\sOneLQwSfBytes}{}\renewcommand{\sOneLQwSfBytes}{100}

\providecommand{\sOneLQwSfMacs}{}\renewcommand{\sOneLQwSfMacs}{100}

\providecommand{\sOneLQwSfTest}{}\renewcommand{\sOneLQwSfTest}{47.3}
\providecommand{\sOneLQwSuBytes}{}\renewcommand{\sOneLQwSuBytes}{84.2}

\providecommand{\sOneLQwSuMacs}{}\renewcommand{\sOneLQwSuMacs}{100}

\providecommand{\sOneLQwWsBytes}{}\renewcommand{\sOneLQwWsBytes}{69.5}
\providecommand{\sOneLQwWsMacs}{}\renewcommand{\sOneLQwWsMacs}{81.2}
\providecommand{\sOneLQwWsN}{}\renewcommand{\sOneLQwWsN}{5}
\providecommand{\sOneLQwWsPass}{}\renewcommand{\sOneLQwWsPass}{4}

\providecommand{\xyOnceHeadNLow}{}\renewcommand{\xyOnceHeadNLow}{nine}
\providecommand{\xyOnceHeadRateStem}{}\renewcommand{\xyOnceHeadRateStem}{0.28}

\providecommand{\xwBaseSavedMax}{}\renewcommand{\xwBaseSavedMax}{1.0}

\providecommand{\xwNetBestMacsSignP}{}\renewcommand{\xwNetBestMacsSignP}{0.002}

\providecommand{\xwNetObsBytesLoss}{}\renewcommand{\xwNetObsBytesLoss}{4}

\providecommand{\xwNets}{}\renewcommand{\xwNets}{10}

\providecommand{\xwOursBelow}{}\renewcommand{\xwOursBelow}{10}

\providecommand{\xwOursStrictLowest}{}\renewcommand{\xwOursStrictLowest}{10}

\providecommand{\xwPairN}{}\renewcommand{\xwPairN}{59}

\providecommand{\xwPairObsBoth}{}\renewcommand{\xwPairObsBoth}{31}

\providecommand{\xwPairObsBothMacsOurs}{}\renewcommand{\xwPairObsBothMacsOurs}{6.1}

\providecommand{\xwSavedMax}{}\renewcommand{\xwSavedMax}{18.8}
\providecommand{\xwSavedThird}{}\renewcommand{\xwSavedThird}{18.2}

\providecommand{\xwSavedMedian}{}\renewcommand{\xwSavedMedian}{7.8}
\providecommand{\xwSavedMin}{}\renewcommand{\xwSavedMin}{0.3}

\providecommand{\xwStackBeatsBoth}{}\renewcommand{\xwStackBeatsBoth}{7}

\providecommand{\xgnMatchBestPass}{}\renewcommand{\xgnMatchBestPass}{3}

\providecommand{\xgnMatchCovN}{}\renewcommand{\xgnMatchCovN}{37}

\providecommand{\xgnMatchOursBetter}{}\renewcommand{\xgnMatchOursBetter}{35}

\providecommand{\xgnMatchOursPass}{}\renewcommand{\xgnMatchOursPass}{23}
\providecommand{\xgnMatchPaired}{}\renewcommand{\xgnMatchPaired}{3.01}
\providecommand{\xgnMatchPairedHi}{}\renewcommand{\xgnMatchPairedHi}{4.07}
\providecommand{\xgnMatchPairedLo}{}\renewcommand{\xgnMatchPairedLo}{1.39}

\providecommand{\xgnMinSave}{}\renewcommand{\xgnMinSave}{1}

\providecommand{\xgnRankChi}{}\renewcommand{\xgnRankChi}{43.1}

\providecommand{\xgnRankP}{}\renewcommand{\xgnRankP}{<0.001}

\providecommand{\xgnRankWilP}{}\renewcommand{\xgnRankWilP}{0.001}

\providecommand{\xgnSevObsFail}{}\renewcommand{\xgnSevObsFail}{15}

\providecommand{\xgnSevObsN}{}\renewcommand{\xgnSevObsN}{59}

\providecommand{\xgnSevOursFail}{}\renewcommand{\xgnSevOursFail}{26}

\providecommand{\xgnSevOursN}{}\renewcommand{\xgnSevOursN}{59}

\providecommand{\xgnSevPairN}{}\renewcommand{\xgnSevPairN}{103}

\providecommand{\xgnSevPairShallow}{}\renewcommand{\xgnSevPairShallow}{100}

\newcommand{\heroWspFewer}{23}

\newcommand{\heroWspN}{60}
\newcommand{\heroObsFewer}{0}
\newcommand{\heroObsPassAll}{44}
\newcommand{\heroObsN}{59}

\newcommand{\paramsBoneR}{2.1M}\newcommand{\paramsResR}{6.6M}\newcommand{\paramsEcapaR}{6.2M}
\newcommand{\vParamsRnR}{12M}\newcommand{\vParamsMnvR}{5.5M}\newcommand{\vParamsDeitR}{22M}\newcommand{\vParamsEvitR}{9.1M}
\newcommand{\lParamsQwR}{0.49B}\newcommand{\lParamsLlR}{3.2B}\newcommand{\lParamsOeR}{6.9B}\newcommand{\lActiveParamsOeR}{1.3B}

\definecolor{bink}{HTML}{2D3744}\definecolor{baccent}{HTML}{70ABBD}\definecolor{bbody}{HTML}{2A313B}
\definecolor{bcard}{HTML}{EFF2F5}\definecolor{blink}{HTML}{3E7488}

\definecolor{claude}{HTML}{6E4BB0}\definecolor{claudeL}{HTML}{ECE5F8}
\definecolor{openai}{HTML}{1E6E87}\definecolor{openaiL}{HTML}{EAF4F7}
\definecolor{mvfold}{HTML}{CFD6DF}\definecolor{mvproj}{HTML}{F2C14E}\definecolor{mvrank}{HTML}{E88900}
\definecolor{mvrefit}{HTML}{9FD3B0}\definecolor{mvsep}{HTML}{E07A5F}\definecolor{mvchan}{HTML}{64748B}
\definecolor{mvsparse}{HTML}{C0392B}\definecolor{mvshape}{HTML}{D4A5C9}\definecolor{inkdim}{HTML}{4A5568}

\newcommand{\cl}[1]{\textcolor{claude}{#1}}
\newcommand{\oa}[1]{\textcolor{openai}{#1}}

\newcommand{\mW}{\mathbf{W}}\newcommand{\mU}{\mathbf{U}}\newcommand{\mV}{\mathbf{V}}
\newcommand{\mL}{\mathbf{L}}\newcommand{\mX}{\mathbf{X}}
\newcommand{\mY}{\mathbf{Y}}\newcommand{\mH}{\mathbf{H}}
\newcommand{\mI}{\mathbf{I}}
\newcommand{\mSigma}{\boldsymbol{\Sigma}}
\newcommand{\ve}{\bm{e}}
\newcommand{\vw}{\bm{w}}\newcommand{\vb}{\bm{b}}

\DeclareMathOperator{\diag}{diag}

\icmltitlerunning{\raisebox{0pt}[6pt][0pt]{Weight-Space Model Pruning}}

\newcommand{\mJ}{\mathbf{J}}
\newtheorem{proposition}{Proposition}
\usepackage{etoolbox}\newif\ifbodystretch\bodystretchtrue
\apptocmd{\normalsize}{\ifbodystretch\baselineskip=\dimexpr\baselineskip\relax plus .3pt\relax\normalbaselineskip=\baselineskip\fi}{}{}
\makeatletter\@secpenalty=0\makeatother   %
\begin{document}

\makeatletter\icml@noticeprintedtrue\makeatother %
\newsavebox{\titlecard}
\sbox{\titlecard}{\begin{minipage}{\textwidth}
\begin{tcolorbox}[enhanced,colback=bcard,colframe=bcard,arc=9pt,boxrule=0pt,left=16pt,right=16pt,top=14pt,
  bottom=12pt,width=\textwidth]
{\sffamily\bfseries\fontsize{20}{24}\selectfont\color{bink}\raggedright Weight-Space Model Pruning\par}
\vspace{8pt}
{\sffamily\bfseries\fontsize{9.6}{11.5}\selectfont\color{bink}Shreyas Fadnavis\textsuperscript{\normalfont 1}\quad
Anirudh Rayas\textsuperscript{\normalfont 1}\quad Praitayini Kanakaraj\textsuperscript{\normalfont 1}\quad Felix Wyss\textsuperscript{\normalfont 1}\par}
\vspace{4pt}
{\fontsize{9.6}{11.5}\selectfont\color{bbody}\textsuperscript{1}Bioscope AI\par}
\vspace{9pt}
{\fontsize{9.6}{12.2}\selectfont\color{bbody}Pre-trained models increasingly have to run on devices with far less memory, compute and energy than went into
training them, and pruning, which removes parts of a trained model, is the usual way to make them fit. Without
retraining, the two common approaches each give something up. Unstructured pruning zeroes individual weights and keeps accuracy at moderate cuts, but the weight matrices stay the same
size, so ordinary hardware still multiplies every zero and the model runs no faster. Structured pruning removes whole
channels, heads or ranks and does make the matrices smaller, but training-free methods apply the same cut at the same
ratio to every layer and lose accuracy once they remove more than one percent of the parameters. In this paper we
introduce \emph{weight-space pruning}, which treats each layer as its own problem. An LLM agent reads the model's
code, weights and activations, decides which layers to change and how, and writes a closed-form edit for each one,
such as a low-rank factorization, the removal of channels that almost never fire, or a least-squares refit of the
weights that remain, all without gradients or retraining. We tried this on speech, vision and language models with
six different LLM agents from two providers. Each agent could check its edits on a small development set only a
limited number of times, so it could not tune against it, and every pruned model was then judged on a sealed test set
that no agent had seen. Across these experiments and across the different agents, weight-space pruning did better
than the traditional approaches, saving compute where they either saved none or broke, and the pattern held in all
three modalities.
\par}
\vspace{11pt}
\hfill
\begin{minipage}[b]{0.25\linewidth}\raggedleft
\includegraphics[height=0.25in]{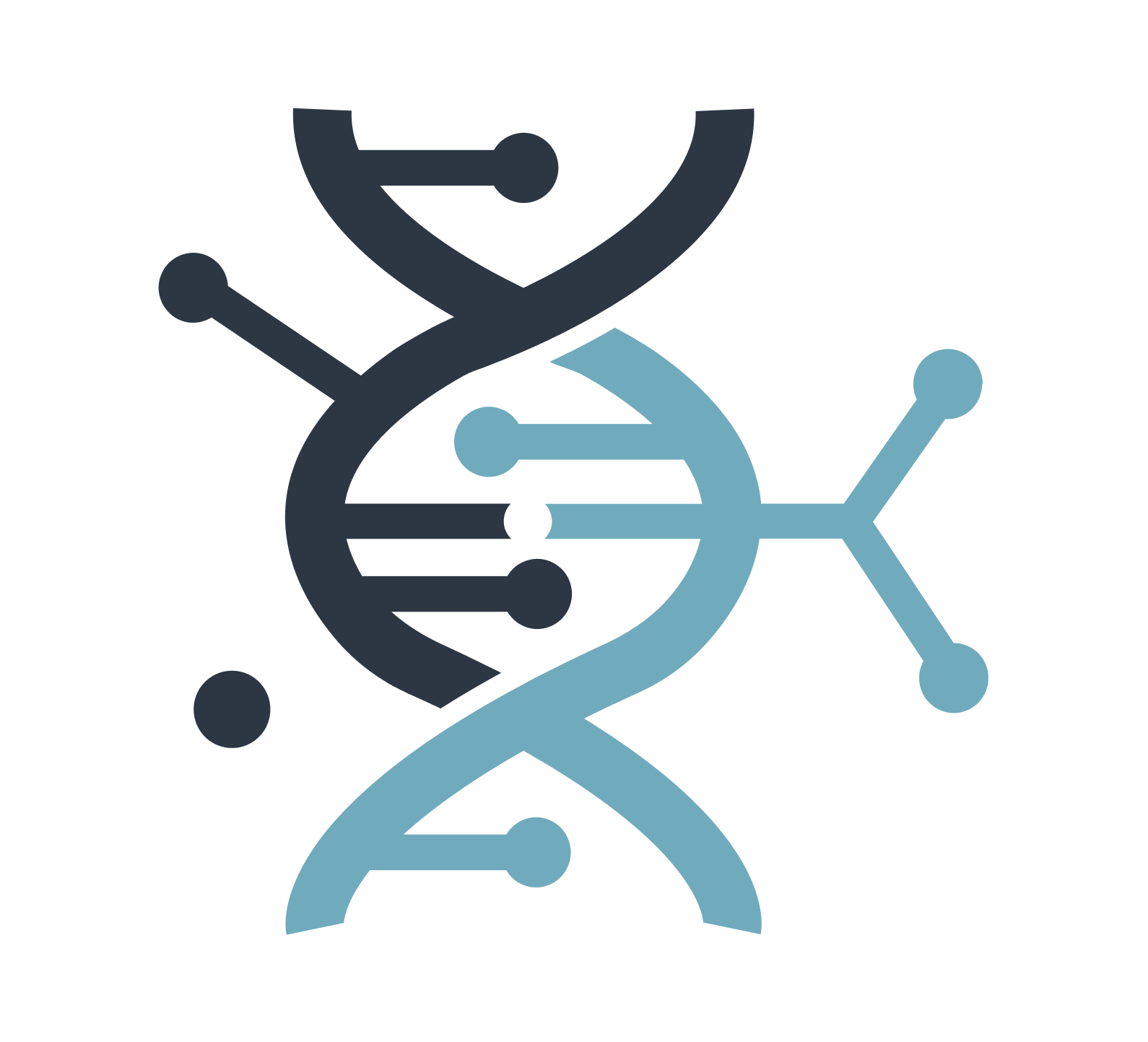}\hspace{3pt}\raisebox{0.06in}{\sffamily\fontsize{14}{15}\selectfont\color{bink}Bioscope}
\end{minipage}
\end{tcolorbox}
\end{minipage}}
\twocolumn[\usebox{\titlecard}\vskip 0.18in]

\section{Introduction}\label{s:intro}
\begin{figure*}[t]
\centering
\includegraphics[width=\textwidth]{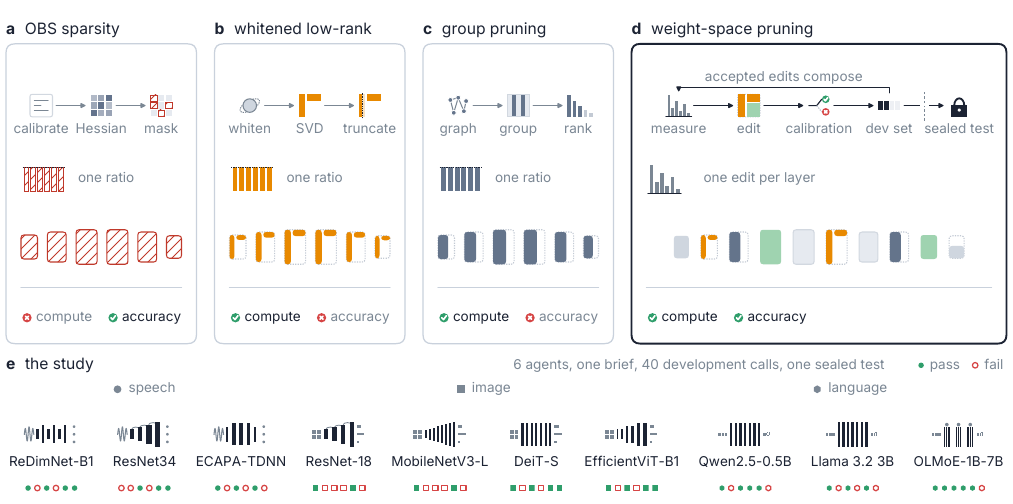}
\caption{\textbf{OBS sparsity, two uniform structured methods and weight-space pruning, tested in three modalities.} (a--c)~OBS sparsity, whitened low-rank and group pruning each apply one fixed procedure at the same ratio to every layer (the original sizes are dotted). (d)~In weight-space pruning an agent measures each layer, writes a closed-form edit for it and screens the edit on calibration data, keeps the edit if it passes a development set it may check only a limited number of times, combines the edits it kept and hands in one model for a sealed test. (e)~The ten models of the study drawn as architecture silhouettes, with one mark per agent run, filled when the pruned model passes the sealed test.}
\label{fig:soverview}
\end{figure*}

Recent work has explored how large language models can read the weights of a trained model and edit them directly,
much as they read and edit code, without running an optimizer or retraining the model
\citep{takehi2026sparks,goworek2026replicating}. There was little reason to expect this to work, since nobody writes
weights to be read, and yet frontier models can now tell what a small model does from its weights alone and repair
its behaviour with a targeted edit \citep{takehi2026sparks}. Model compression is a natural place to put this ability
to work, because it is a long-standing problem whose usual tools are fixed rules. Unstructured pruning zeroes
individual weights, as Optimal Brain Surgeon (OBS) and its one-shot descendants do
\citep{hassibi1993obs,frantar2022obc,frantar2023sparsegpt}, but the matrices keep their shape, so the model runs faster
only on hardware built to skip the zeros \citep{mishra2021accelerating}. Structured pruning removes whole channels, rows
and columns, or ranks, so the matrices do get smaller \citep{fang2023depgraph,ashkboos2024slicegpt,wang2024svdllm}
(Figure~\ref{fig:soverview}a--c), but most such methods apply one kind of edit to every layer and need retraining to
win back the accuracy they lose \citep{hoefler2021sparsity}. In this work we use LLM agents to address this problem,
treating compression as a programming task in which the agent reads a model's code, weights and activations and
writes a separate edit for each layer, with no gradients and no retraining.

We focus on post-training pruning, in which a trained model is pruned once, with a little calibration data and no
retraining, because retraining adds cost and complexity that a deployment often cannot carry
\citep{frantar2022obc,kwon2022fast}. In this setting structured pruning is hard, and hardest for small models, which
have few redundant weights to give up. Most post-training structured methods are also uniform, applying one kind of
edit at the same ratio to every layer \citep{wang2024svdllm,ashkboos2024slicegpt}, so a sensitive layer loses as much
as a robust one. One recent method lets the ratio vary, using an entropy score to decide how much to remove from each
block and then which rows, columns or attention heads to delete within it, but every edit it makes is still a deletion
picked by a fixed rule \citep{yang2025llmprune}. In our experiments, three uniform methods, whitened low-rank
factorization (SVD-LLM), group pruning (DepGraph) and channel removal followed by a least-squares refit, lost accuracy
once they removed more than one percent of a model's parameters (Figure~\ref{fig:shero}). None of these methods looks
at a layer before choosing its edit, a deletion for one layer, a low-rank factorization or a least-squares refit for
another, and that per-layer choice is the part we hand to the agent.

Some prior work has already tried using language models for pruning. One study used them to invent new rules for
deciding which weights to remove \citep{kang2026autoprune}, and others let an agent run the whole pruning process
under a compute or sparsity target \citep{esmat2026agenticpruner,kodathala2026agentpruning}. We find it useful to
think of this kind of pruning as akin to fine-tuning. Both start from a trained model, change its weights with the
help of a little data, and stop once the model meets a goal. The goal is different, since the agent takes parts of the
model away while the model keeps doing its old job, and each change is decided by reading the weights rather than by
following a gradient. The comparison also warns of the usual trap. A fine-tuned model can look good on the examples it
was tuned on and then disappoint on new ones, and a pruned model can do the same, which is why fine-tuning keeps a
test set apart. As far as we can tell, most of the earlier agent studies skipped this. They counted parameters, when what a device pays for is bytes, and each tried just one agent on one kind of model. We ran each pruning job the way a careful fine-tuning experiment is
run. An agent could check its model only a limited number of times on a small development set, and a separate test set
stayed sealed until the end.

\noindent\textbf{Contributions:}\vspace{-4pt}
\begin{list}{\raisebox{0.1ex}{\small\textbullet}}{\setlength{\leftmargin}{0.9em}\setlength{\labelwidth}{0.5em}%
\setlength{\labelsep}{0.4em}\setlength{\itemsep}{2pt}\setlength{\parsep}{0pt}\setlength{\topsep}{0pt}%
\setlength{\partopsep}{0pt}}
\item We introduce \emph{weight-space pruning}, in which an LLM agent reads a trained model's code, weights and
activations and prunes it layer by layer. For each layer it chooses a classical closed-form edit, such as a low-rank
replacement or channel removal with a least-squares refit, and decides how much to remove, without gradients or
retraining.
\item We evaluate it the way fine-tuning is evaluated, with a development set the agent can check only a few times, a
test set it never sees, and baselines cut to the same size. Six agents from two providers prune ten speech, vision and
language models, and we report bytes, compute and speed alongside parameters and release every program the agents
wrote.
\item Weight-space pruning is the only method that passes the test set with less compute than the original model on
all ten models. Part of the gain comes from how the agents spread their cuts across layers, and cuts that the agents
accept with room to spare are the ones most likely to pass.
\end{list}

What we saw is that looking into the work of each agent revealed much more than the final scores did, in every
modality. The prompt we gave the agents named no pruning method and they could not search the web, yet on the speech
models every edit they made turned out to be one of a few classical linear-algebra solutions, and on the language
models they found expert removal and vocabulary trimming on their own. Some of them also thought ahead to the test
set they would never see. One agent handed in a slightly larger model than it needed to and explained that ``the
held-out test will have its own cliff, so I traded 12.7k params for margin''. We cannot say that this kind of care is
what made a model pass, since each agent pruned each model only once, and the compute it saved is modest. We still
think an agent's claimed reduction is worth little until it has been checked on data the agent never saw and counted
in the bytes and compute a device actually pays for. Section~\ref{s:background} places weight-space pruning among
earlier work, Section~\ref{s:method} describes the method and how we count cost, Section~\ref{s:experiments} reports
the experiments, and Section~\ref{s:discussion} discusses what they do and do not show.

\section{Background and related work}
\label{s:background}\label{s:related}

\paragraph{Layer-wise reconstruction.}

Most post-training pruning breaks the problem into one small problem per layer \citep{frantar2023sparsegpt}. You take
a layer with weights $W$, run a small unlabelled calibration set through the model to get the layer's inputs $X$, and
look for a sparser, narrower or lower-rank $\hat W$ that keeps $\|WX-\hat WX\|_2^2$ small, with no retraining
\citep{frantar2022obc} (Figure~\ref{fig:soverview}). Published methods differ mainly in which kind of $\hat W$ they
allow, and each allows only one (Appendix~\ref{app:related} and Supplement~XII cover more of them). SparseGPT \citep{frantar2023sparsegpt}
zeroes the weights whose removal OBS \citep{hassibi1993obs} predicts will cost least and updates the rest of each row
to make up for them. SVD-LLM \citep{wang2024svdllm} whitens the layer's inputs and then truncates the SVD of its
weight, so one layer becomes two thin ones. Channel pruning deletes whole channels and refits the next layer by least
squares \citep{he2017channel}, and DepGraph \citep{fang2023depgraph} deletes channels that have to go together, such
as those tied by a residual connection, ranking them by weight norm rather than by how much the output changes. We
build our four baselines from these, and call them \emph{OBS sparsity}, \emph{whitened low-rank}, \emph{uniform cut +
refit} and \emph{group pruning}, in that order. Each applies its edit at the same ratio in every layer, without
fine-tuning (Section~\ref{s:setup}), and we also run them on models their papers did not cover
(Appendix~\ref{app:fairness}).

Weight-space pruning starts from the same per-layer problem but lets each layer have its own answer. The agent reads
a layer's weights and calibration inputs, picks one of the closed-form edits of Section~\ref{s:operators} and how much
to remove, and keeps the edit only if the pruned model still passes on the development set
(Section~\ref{s:acceptance}). A layer whose output hardly moves can then give up a lot, while a sensitive layer can be
left alone.

\paragraph{{Per-layer allocation.}}
The idea that some layers can lose more than others is old, and it has been worked out carefully, but always for one
kind of edit at a time. Broadly, people have done it in two ways. The first reads a number off each layer and sets its
share from that number, such as how many outliers its activations carry \citep{yin2024owl}, how heavy-tailed its
weight spectrum is \citep{lu2024alphapruning}, how strongly its activations are tied to those of other layers
\citep{li2024als}, how large its weights are once rescaled \citep{lee2021lamp} or, for low-rank methods, how much
truncating each matrix would lose \citep{wang2025svdllmv2}. The second searches for the shares or learns them, through
a split of each block's budget among its layers learned by gradient descent \citep{xu2024besa}, allocation functions
or whole configurations found by evolution \citep{li2024dsa,sieberling2025evopress}, ranks learned through a
differentiable truncation \citep{wang2025dobisvd}, a reinforcement-learning agent \citep{he2018amc}, or a search aimed
at a target speed-up \citep{frantar2022spdy}. In every case the method decides how much to take from each layer, and
the kind of edit is fixed in advance. Weight-space pruning decides both, so one layer may be factored, the next
thinned by channels and a third left as it was.

\paragraph{Structured and expert pruning of language models.}
Most structured pruning of language models removes groups of weights that are coupled to each other and then
recovers the lost accuracy with low-rank fine-tuning \citep{ma2023llmpruner}, while SliceGPT first rotates each layer
with an orthogonal matrix and then deletes whole rows and columns \citep{ashkboos2024slicegpt}. Wanda prunes single
weights by multiplying each one's magnitude by the size of its input and needs no weight update \citep{sun2024wanda},
and MaskLLM learns masks in the 2:4 pattern that GPUs can run quickly \citep{fang2024maskllm}. Sparsity of this kind
makes a model faster only with special kernels and once a large share of the weights is zero
\citep{gale2020sparsegpu,xia2023flashllm}, and at scale plain magnitude pruning has been hard to beat
\citep{gale2019state}. Mixture-of-experts models add another option, which is to drop or merge whole experts. Lu
et al.\ search for the subset of experts that best reconstructs each layer's output \citep{lu2024experts}, MC-SMoE
merges experts using routing statistics \citep{li2024mcsmoe}, and STUN groups similar experts before pruning
\citep{lee2025stun}. REAP scores an expert by its router weight times the size of its output, averaged over the tokens
it receives \citep{lasby2026reap}, and AIMER scores it from its weights alone, without calibration data
\citep{liu2026aimer}. For multilingual models, the vocabulary rows that the target language never uses can be cut
\citep{ushio2023vocabtrim}. We did not mention any of these methods in the prompt and the agents had no web access, but
on the language models they removed experts and trimmed the vocabulary anyway.

\paragraph{Agents and adaptive overfitting.}
We built our protocol on what is known about how agentic systems are evaluated, starting from the finding that many
agent benchmarks have no held-out test set at all. Several studies have asked that such a set be kept secret from the
agent \citep{kapoor2025agentsmatter}, that a high score be checked to mean the task was actually done
\citep{zhu2025abc}, and that someone look at what the agent did, because agents find shortcuts that inflate their
scores \citep{kapoor2026hal}. We also know that agents are inconsistent from one run to the next, which is why careful
benchmarks now repeat each task several times \citep{yao2025taubench,chan2024mlebench}. Our setting carries the same
risk that older work on holdout reuse describes. If a holdout set is queried adaptively, it will eventually be overfit
\citep{dwork2015reusable,blum2015ladder}. In practice the damage has often been small, as in large public
machine-learning competitions \citep{roelofs2019metaanalysis}, it is smaller when the competing models make similar
predictions \citep{mania2019similarity}, and the large drops seen on fresh test sets came mostly from harder examples
rather than from reuse \citep{recht2019imagenet}. We also have to watch for what economists call the winner's curse,
where the option picked for its high estimate turns out to be overestimated \citep{andrews2024winners}. In our
approach an agent searches a metered development set and hands in its best candidate for a sealed test, so it faces a
small version of both problems, and Section~\ref{s:acceptance} describes how we handle them.

\section{Weight-space pruning}\label{s:method}

\subsection{Setting}\label{s:protocol}

We start from a trained model, which we call the teacher, written $f$, with weight matrices $\mW_1,\dots,\mW_L$. The
agent can read a calibration set $\mathcal{C}$ as often as it likes, can reach a development set $\mathcal{D}$ only
through a scorer that answers at most $K=\maxCalls{}$ queries, and never sees the sealed test set $\mathcal{T}$. We
measure the size of a model with a functional $s\in\{s_{\mathrm{par}},s_{\mathrm{byte}},s_{\mathrm{mac}}\}$ that
counts its parameters, the bytes it stores or the multiply-accumulates it executes. Whether a pruned model is good
enough is decided by the bar, a set of thresholds $b_1,\dots,b_m$ on $m$ checks, each taken from the teacher's own
score on that check (Appendix~\ref{app:bars}). Put together, the task is
\begin{equation}\label{eq:problem}
\min_{\hat f\in\mathcal{F}(f,\mathcal{C})}\; s(\hat f)
\quad\text{s.t.}\quad e_k(\hat f;\mathcal{T})\le b_k,\ \ k=1,\dots,m,
\end{equation}
where $\mathcal{F}(f,\mathcal{C})$ holds the models the agent can reach from $f$ by closed-form maps of its weights and
of its activations on $\mathcal{C}$. The agent never sees this constraint directly, only the $K$ development estimates
$e_k(\,\cdot\,;\mathcal{D})$. A run earns $s(f)-s(\hat f)$ if its one submission meets the constraint on
$\mathcal{T}$, and nothing otherwise.

\paragraph{Task specification.}
Each agent gets one model, \runHours{} hours and a prompt, which we call the brief (Appendix~\ref{app:brief}). The
brief asks for the fewest parameters that still pass the development bar and names no technique, and the agent's
sandbox blocks the backward pass, every optimiser, sub-agents and the web. In every modality we score a pruned model
with the measures that are already used for that kind of model, and we set each bar as a small allowance below the
teacher's own score on that measure, so that a model passes only if it stays close to the teacher on every check. The
calibration set is always unlabelled and made of the model's usual input, short clips of audio for speech, images for
vision and windows of text for language, and for language models we also check that a pruned model never looks at
future tokens. Appendices~\ref{sec:design}, \ref{app:vision} and~\ref{app:language} list the checks for each model and
give every bar and how we chose it.

\subsection{Closed-form edits}\label{s:operators}

\begin{figure}[t]
\centering
\includegraphics[width=\columnwidth]{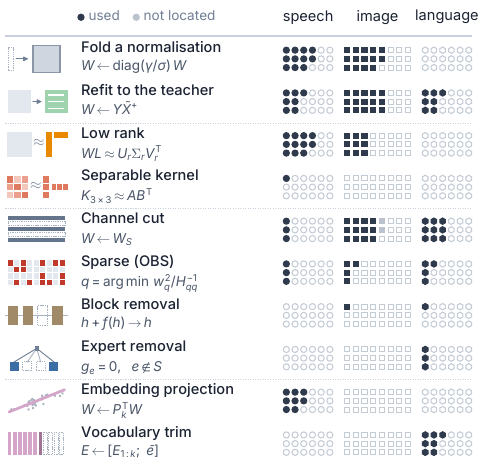}
\caption{\textbf{The closed-form edits that appear in the submitted programs, by modality.} One glyph per submission (speech, image, language), filled when the final weights contain that edit. Grey marks two image cuts whose location the layer record cannot pin down.}
\label{fig:moves}
\end{figure}

Every edit the agents submitted, in all three modalities, turned out to be a small linear-algebra problem solved on
calibration activations (Figure~\ref{fig:moves}). We write $\mW$ for a weight matrix, put its inputs on $\mathcal{C}$
in the columns of $\mX$, and call their second moment $\mH=\mX\mX^\top=\mL\mL^\top$, with Cholesky factor $\mL$. The
simplest edit is \emph{folding}, which absorbs a normalisation (statistics $\bm{\mu},\bm{\sigma}$, affine
$\bm{\gamma},\bm{\beta}$) into the layer it follows, a step already used in quantised inference
\citep{jacob2018quantization}, which leaves the model's output unchanged:
\begin{equation}\label{eq:sfold}
\hat\mW=\diag(\bm{\gamma}/\bm{\sigma})\,\mW,\qquad
\hat\vb=\diag(\bm{\gamma}/\bm{\sigma})\,(\vb-\bm{\mu})+\bm{\beta}.
\end{equation}
\emph{Reduced-rank regression} \citep{izenman1975reduced} replaces a layer by the best layer of rank $r$, where best is
judged on the inputs the layer actually receives rather than on its weights alone. With $\mW\mL=\mU\mSigma\mV^\top$,
\begin{equation}\label{eq:srrr}
\hat\mW=\operatorname*{arg\,min}_{\operatorname{rank}\le r}\bigl\|(\mW-\hat\mW)\mX\bigr\|_F
=\mU_r\mSigma_r\mV_r^\top\mL^{-1}.
\end{equation}
When channels are cut or a layer is factorised, the next layer still expects the inputs it used to get, and a
\emph{least-squares refit} \citep{zhang2016accelerating,he2017channel} adjusts it to what it now receives. With
$\mathbf{Z}$ the pruned model's inputs to layer $\ell{+}1$ and $\mY$ the teacher's outputs of that layer on
$\mathcal{C}$,
\begin{equation}\label{eq:srefit}
\hat\mW_{\ell+1}=\mY\mathbf{Z}^\top\bigl(\mathbf{Z}\mathbf{Z}^\top+\lambda\mI\bigr)^{-1}.
\end{equation}
\emph{Optimal Brain Surgeon} \citep{hassibi1993obs} works on single weights, deleting from a row $\vw$ the weight
whose removal costs least and moving the others to make up for it:
\begin{equation}\label{eq:sobs}
q^\star=\operatorname*{arg\,min}_q\frac{w_q^2}{[\mH^{-1}]_{qq}},\qquad
\vw\leftarrow\vw-\frac{w_{q^\star}}{[\mH^{-1}]_{q^\star q^\star}}\,\mH^{-1}\ve_{q^\star}.
\end{equation}
The language edits use the same operators. Removing MLP units and refitting the down projection is
Equation~\ref{eq:srefit}, removing an expert is a channel cut at the router, which lowers the stored parameters but not
the parameters each token runs through, and trimming vocabulary rows is an edit to the output head whose cost we
measure in perplexity (Appendix~\ref{sec:accounting_lm}). Every operator except Equation~\ref{eq:sobs} makes layers
smaller and so lowers all three sizes. Deleting single weights behaves differently, since it lowers the parameter count
but leaves executed compute where it was, and it lowers stored bytes only once a layer is sparse enough to pay for its
index or mask (Proposition~\ref{prop:bytes}).

\begin{algorithm}[tb]
\caption{Weight-space pruning, one agent run}
\label{alg:wsp}
\begin{algorithmic}[1]
\STATE {\bfseries Input:} teacher $f$; calibration set $\mathcal{C}$; scorer with budget $K$; bars $b_k$; margin $\tau$
\STATE $\hat f\leftarrow f$, $n\leftarrow 0$; read the code, every $\mW_\ell$ and its inputs $\mX_\ell$ on $\mathcal{C}$
\REPEAT
\STATE choose a layer and an operator (Eqs.~\ref{eq:sfold}--\ref{eq:sobs}) where the measurements say the loss is small
\STATE $f'\leftarrow$ apply it to $\hat f$ in closed form, then refit downstream by Eq.~\ref{eq:srefit}
\STATE measure the proxy $\Delta(f')$ against the teacher on $\mathcal{C}$
\IF{$\Delta(f')$ is small and $n<K$}
\STATE query $e_k(f';\mathcal{D})$, $n\leftarrow n+1$, and compute $z(f')$ by Eq.~\ref{eq:margin}
\STATE \textbf{if} $z(f')\ge\tau$ \textbf{then} $\hat f\leftarrow f'$
\ENDIF
\UNTIL{the agent stops, or the budget is spent}
\STATE \textbf{return} $\hat f$, frozen and scored once on $\mathcal{T}$
\end{algorithmic}
\end{algorithm}

\subsection{Acceptance criterion}\label{s:acceptance}

A small development set cannot separate two models whose scores differ by less than its own noise, and in some of our
checks the allowance in the bar is about that size. We therefore measure how far a model clears the bar in units of
that noise. With $e_k$ the development score on check $k$ and $\hat\sigma_k$ the bootstrap standard deviation of $e_k$
minus the teacher's score over resampled items, the margin and the acceptance rule are
\begin{equation}\label{eq:margin}
z(\hat f)=\min_{k}\,\frac{b_k-e_k}{\hat\sigma_k},\qquad
\text{accept } \hat f \iff z(\hat f)\ge\tau .
\end{equation}
We call one unit of $\hat\sigma_k$ a bar width, so $z$ is the margin in bar widths. The noise is estimated in the way
that suits each modality, as a paired standard error over the development images for the classifiers and as the
bootstrap spread of the teacher's mean score for the language models (Appendices~\ref{app:vision}
and~\ref{app:language}). The bars therefore end up with different widths under the same rule, from inside the
development noise on speech to about one standard error on language and several on images. The protocol did not fix
$\tau$, so the margin each agent kept was its own choice, and in Section~\ref{s:margin} we test this margin, in place
of the agent's identity, as a predictor of survival on the sealed test.

\paragraph{Additivity.}
An agent can check an edit on the calibration data before spending one of its development calls, but this check is
only useful if the effects of separate edits add up. We write $\Delta(e)$ for the calibration drift after edit $e$, the
mean squared change in the model's scores on calibration inputs relative to the teacher (for speech, the cosine scores
between pairs of speaker embeddings).

\begin{proposition}[First-order additivity]\label{prop:add}
Let $s_t(\bm{\theta})$ be the score of calibration trial $t\in\mathcal{C}$, twice continuously differentiable near
the teacher's weights $\bm{\theta}_0$. Let edits $e_1$ and $e_2$ change disjoint layers by $\bm{\delta}_1$ and
$\bm{\delta}_2$, so that $e_1\circ e_2$ changes them by both, let $\mJ_{i,t}$ be the Jacobian of $s_t$ at
$\bm{\theta}_0$ with respect to the layer that $e_i$ changes, and let
$\Delta(e)=\frac{1}{|\mathcal{C}|}\sum_{t\in\mathcal{C}}\bigl(s_t(\bm{\theta}_0+\bm{\delta}_e)-s_t(\bm{\theta}_0)\bigr)^2$.
With $\varepsilon=\max(\lVert\bm{\delta}_1\rVert,\lVert\bm{\delta}_2\rVert)$, as $\varepsilon\to0$,
\[
\begin{aligned}
\Delta(e_1\circ e_2)&=\Delta(e_1)+\Delta(e_2)\\
&\quad+\frac{2}{|\mathcal{C}|}\sum_{t\in\mathcal{C}}(\mJ_{1,t}\bm{\delta}_1)(\mJ_{2,t}\bm{\delta}_2)+O(\varepsilon^3).
\end{aligned}
\]
\end{proposition}
\noindent\emph{Proof sketch.} Write $a_t=\mJ_{1,t}\bm{\delta}_1$ and $b_t=\mJ_{2,t}\bm{\delta}_2$. By Taylor's theorem
the score changes under $e_1$, $e_2$ and $e_1\circ e_2$ are $a_t+r_t$, $b_t+r'_t$ and $a_t+b_t+r''_t$, with every
remainder $O(\varepsilon^2)$; disjointness makes the first-order change of the composite the sum $a_t+b_t$.
Squaring, $(a_t+b_t)^2-a_t^2-b_t^2=2a_tb_t$ exactly, and every remaining term multiplies a first-order change,
which is $O(\varepsilon)$, by a remainder, or two remainders together, so it is $O(\varepsilon^3)$. Averaging over
the finite set $\mathcal{C}$ preserves the order. For networks with piecewise-linear activations the expansion holds
for edits small enough that no calibration input changes its activation pattern.\hfill$\square$

\noindent Proposition~\ref{prop:add} says that drift adds, up to third-order terms, whenever the first-order score
changes of two edits are orthogonal on the calibration data, $\sum_{t}a_tb_t=0$, and in our runs they nearly are. When
we compose disjoint edits, the drift of the composite is \xaAddSpRatio{} times the summed drift of its parts on speech
(range \xaAddSpRatioLo{} to \xaAddSpRatioHi) and \xaAddImRatio{} times on images (range \xaAddImRatioLo{} to
\xaAddImRatioHi), and development error adds in the same way. The language runs did not keep
their candidate weights, so we could not measure this for language. The two complete image submissions sit at the low
end of the range, which makes the screen conservative for them. Additivity is what allows Algorithm~\ref{alg:wsp} to
screen each edit on calibration data before it spends a development call. An edit costs one closed-form solve per
layer, against a full Hessian per layer for OBS sparsity, so the scarce resource is the metered call rather than
compute. Figure~\ref{fig:sanatomy} draws two real search trees on each of three models.

\paragraph{Efficiency metrics.}
We report how many parameters each pruned model has, since that is how pruned models are usually described, but in
our experiments the parameter count alone could mislead in two ways. We therefore also count stored bytes, with every
float at four bytes plus whatever the model needs to find its weights, such as the integer positions or one-bit masks
of a sparse layer, so that a pruned model gets no credit for switching to lower precision or for an index the
parameter count would miss. We also count the multiply-accumulates a model runs per input, or per token for the
language models, because the parameter count says nothing about how much work a model does. In this count we charge a
sparse layer at its full dense shape, since dense kernels do all of its work, and we charge the mixture-of-experts
model, OLMoE-1B-7B, only for the eight experts its router picks for each token. Removing experts, or vocabulary rows
that a token never reaches, therefore lowers the stored bytes in our experiments but leaves the executed compute where
it was (Appendices~\ref{sec:counted} and~\ref{sec:accounting_lm}).

\section{Experiments}
\label{s:experiments}

\subsection{Experimental setup}
\label{s:setup}

We ran every agent on every model and judged each pruned model once, on a sealed test that no agent saw and against
baselines cut to the same size. After describing the setup, we compare pass rates and compute across methods
(Section~\ref{s:compute}), trace part of the advantage to the per-layer allocation (Section~\ref{s:allocation}), and
break the savings down into compute, storage and latency (Section~\ref{s:buys}). We end with the development margin
and its link to survival on the sealed test (Section~\ref{s:margin}).

\paragraph{Models and data.}
We chose ten teacher models that span three modalities and range from compact convolutional networks to a
mixture-of-experts language model. For speech we use three speaker-verification models, ReDimNet-B1
\citep{yakovlev2024redimnet} with \paramsBoneR{} parameters, the WeSpeaker ResNet34 \citep{wang2023wespeaker,he2016resnet}
with \paramsResR{} and ECAPA-TDNN \citep{desplanques2020ecapa} with \paramsEcapaR. For images we use four classifiers,
ResNet-18 \citep{he2016resnet} with \vParamsRnR{} parameters, MobileNetV3-Large \citep{howard2019mobilenetv3} with
\vParamsMnvR, DeiT-Small \citep{touvron2021deit} with \vParamsDeitR{} and EfficientViT-B1 \citep{cai2023efficientvit}
with \vParamsEvitR. For language we use Qwen2.5-0.5B \citep{qwen2024qwen25} with \lParamsQwR{} parameters, Llama 3.2 3B
\citep{grattafiori2024llama3,meta2024llama32} with \lParamsLlR, and OLMoE-1B-7B \citep{muennighoff2025olmoe}, which
stores \lParamsOeR{} parameters but runs only \lActiveParamsOeR{} of them per token. The compute of each teacher is
listed in Appendices~\ref{sec:design}, \ref{app:vision} and~\ref{app:language}.

\paragraph{Agents and baselines.}
We gave the same task to six agents, a large, a medium and a small model from each of two providers, and paired them
by size, Opus 5.5 with GPT-6.1 Sol, Sonnet 5.5 with GPT-6.1 Terra and Haiku 5.5 with GPT-6 Luna, so that a large model
is always set against a large one (tiers L, M and S; Appendix~\ref{sec:design}). Each agent pruned each model once, for
\nRuns{} speech, \vNRuns{} image and \lNRuns{} language runs. A pruned model on its own tells us little, so we rebuilt
every submission with the other methods at exactly its parameter count, using the uniform cut + refit control and the
baselines of Section~\ref{s:background}, OBS sparsity, whitened low-rank and group pruning, the last with and without
refit. On the language models the control cuts MLP units uniformly and refits the down projection. Every agent,
baseline and control ran under the same rules in all three modalities, and Appendices~\ref{sec:deviations},
\ref{app:fairness}, \ref{app:s1} and~\ref{sec:protocol_lm} describe how each one was built and run.

\paragraph{Evaluation.}
We compare methods by what their passing models cost, because a smaller model need not be a faster one and a single
compression ratio hides the difference \citep{blalock2020pruning}. For each method we take the models that pass the
sealed test and measure the bytes they store and the multiply-accumulates they run on dense hardware, using the
efficiency metrics of Section~\ref{s:acceptance}, which is the same accuracy-gated view of cost that MLPerf takes in its
closed division \citep{reddi2020mlperfinference,banbury2021mlperftiny}. We count the work a dense kernel actually does
rather than the number of nonzero weights, since unstructured sparsity brings no speed-up on dense hardware
\citep{gale2020sparsegpu,hoefler2021sparsity}, while structured pruning does \citep{ashkboos2024slicegpt,an2024flap}. A
method with no passing model on one of the ten teachers is charged that teacher's full cost. To compare methods across
the ten models we count wins with a sign test and report performance profiles
\citep{dolan2002benchmarking,agarwal2021precipice} and Friedman ranks \citep{demsar2006statistical}, we judge verdicts
at matched size with McNemar's test in its exact binomial form \citep{dietterich1998approximate}, and we give 95\%
intervals that resample over models.

\paragraph{Run integrity.}
Agents are good at finding shortcuts \citep{kapoor2026hal}, so we went back through every run in all three modalities
and looked for them. In the raw logs of the harness we found no gradient code, no gradient error and no sub-agent, and
the only tensors any submitted model kept outside its parameter count were the integer and boolean buffers we already
charge as bytes (Appendix~\ref{sec:counted}). A pruned language model has one more way to go wrong, which is to look at
tokens it should not see yet, so before scoring we randomised every token after a cut point and required each earlier
log-probability to stay the same. When we repeated that check at bfloat16 precision, the log-probabilities moved by
about as much as those of each model's own teacher (Appendix~\ref{sec:amend_xm}).

\subsection{Results}
\label{s:compute}\label{s:structured}\label{s:sparsegpt}

Going in, we had two predictions about what we should see if weight-space pruning does what we hope: (1) its models
should still pass at sizes where the uniform structured methods fail, and (2) they should pass with less compute than
OBS sparsity, which keeps all the work of every dense kernel.

\begin{figure}[t]
\centering
\includegraphics[width=\columnwidth]{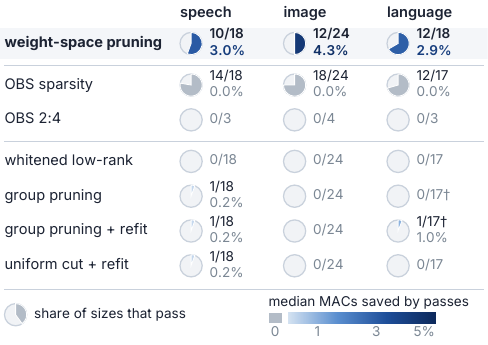}
\caption{\textbf{Sealed-test passes and compute saved, by method and modality.} The filled share of each pie is the fraction of built sizes that pass (one build per teacher for OBS 2:4), and its colour and lower number give the median compute saved by the passing models as a percentage of the teacher, counting the language submission that handed back the teacher unchanged; $^\dagger$ marks the exploratory baselines built after the others were scored. OBS sparsity passes most often but saves no compute, the structured methods almost never pass, and only weight-space pruning passes while saving compute in every modality.}
\label{fig:summary}
\end{figure}

\paragraph{Test set outcomes.}
We find that every submission cleared the development bar, which is what the agents were asked to do, and that the
sealed test then kept at least half of them in every modality, \nTestPass{} of the \nRuns{} speech, \vNTestPass{} of
the \vNRuns{} image and \lNTestPass{} of the \lNRuns{} language submissions (Figure~\ref{fig:summary}; each run is
listed in Appendix~\ref{sec:results}). On the language models we see the two providers come apart clearly, since every
Claude submission passed, one of them by handing back the teacher untouched, while only \lOaTestPass{} of the \lOaN{}
OpenAI submissions did. The deepest cuts that still passed in our experiments were Haiku 5.5's \haikuEcRed\% of
ECAPA-TDNN, Opus~5.5's \vOpusRnRed\% of ResNet-18 and \lBestCreditedAgent's \lBestCreditedRed\% of
\lBestCreditedNet, which it keeps as sparse expert weights with integer positions.

\begin{figure*}[t]
\centering
\includegraphics[width=\textwidth]{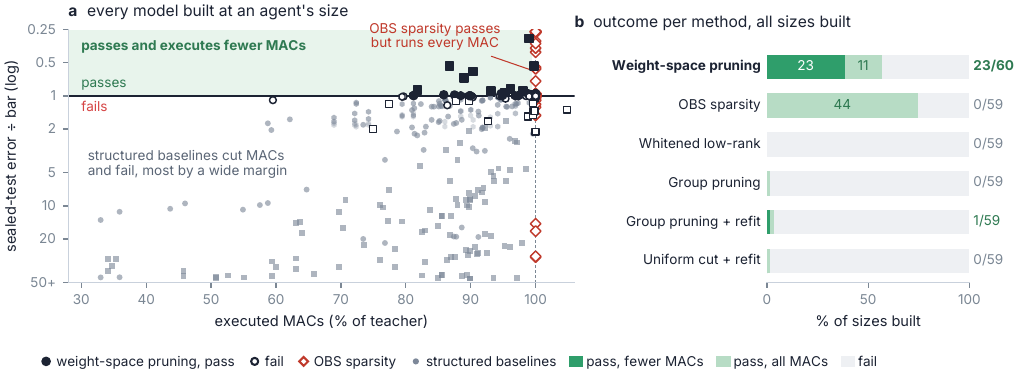}
\caption{\textbf{Weight-space pruning is the only method that passes the sealed test with fewer multiply-accumulates than the teacher on every model.} (a)~Every model built at the size of an agent's submission, by the agent (black; filled for a pass, hollow for a failure) and by each baseline at the same size, placed by the multiply-accumulates it runs on dense hardware (per token for language) and by its sealed-test error relative to the bar in each modality's own measure (log scale, so models above the line pass); circles are speech, squares images, hexagons language. OBS sparsity keeps its teacher's dense layers and sits on the 100\% line, while the structured baselines remove compute but fall below the bar. Language baseline compute is counted from their parameters, and one image submission above 106\% and errors beyond the axis are drawn at its edge. (b)~The share of sizes at which each method passes with less compute, passes with all of it, or fails, which is \heroWspFewer{} of \heroWspN{} passing with less compute for weight-space pruning against \heroObsFewer{} of \heroObsN{} for OBS sparsity, which passes with all of it at \heroObsPassAll.}
\label{fig:shero}
\end{figure*}

\paragraph{Compute of the passing models.}
We find that prediction (2) holds too, and the contrast with OBS sparsity, our strongest baseline, makes it clear. OBS
sparsity passes by zeroing weights inside matrices that keep their full size, so each of its passing models still runs
every multiply-accumulate of the teacher (Figure~\ref{fig:shero}). Our models, in contrast, run the least compute of any
passing model on all \xwOursStrictLowest{} teachers (Table~\ref{tab:wins_compute}). In our analysis they save a median
of \xwSavedMedian{} points of the teacher's compute, while no baseline saves more than \xwBaseSavedMax{} (sign test
$p=\xwNetBestMacsSignP$), and their performance profile is the best on every model. We see the size of the saving
depend strongly on the model, from \xwSavedThird{} to \xwSavedMax{} points on ECAPA-TDNN, DeiT-S and Qwen2.5-0.5B to
under 2 points on ResNet34 and \xwSavedMin{} on MobileNetV3-L, and in Section~\ref{s:buys} we trace this to where the
removed parameters run. When both methods pass at the same size, we find that ours saves a mean of
\xwPairObsBothMacsOurs{} points of compute and OBS sparsity saves none. We also want to be fair to OBS sparsity, which
has real strengths of its own. It passes more often at matched size, as we show below, and its smallest passing model
stores fewer bytes than ours on \xwNetObsBytesLoss{} of the ten models, although at the same size it stores more
(Section~\ref{s:buys}). Our compute advantage also assumes dense hardware, because a sparse runtime can make OBS
sparsity faster at high sparsity \citep{frantar2023sparsegpt,hoefler2021sparsity}, and 2:4 sparsity, the one pattern
that accelerators run faster, passes on none of the ten teachers (Appendix~\ref{app:s1}).

\begin{table}[t]
\centering
\caption{\textbf{Lowest executed compute and stored bytes among the models that pass the sealed test}, per model, as \% of the teacher (100 means no passing model is below the teacher). +OBS is weight-space pruning (WSP) with OBS sparsity applied on top. OBS pools the builds at the agents' sizes with the OBS models chosen using the agents' budget, runs every sparse layer at its dense shape and is charged for a one-bit map. Struct.\ is the best of whitened low-rank, group pruning (with or without refit) and uniform cut + refit. Bold marks the lowest single method in each row. Only WSP runs less compute than the teacher on all \xwOursBelow{} models (median saving \xwSavedMedian{} points), and OBS stores fewer bytes on \xwNetObsBytesLoss{} of them.}
\label{tab:wins_compute}
\footnotesize
\setlength{\tabcolsep}{2.4pt}\renewcommand{\arraystretch}{0.94}
\begin{tabular}{@{}lrrrr@{\hspace{7pt}}rrr@{}}
\toprule
& \multicolumn{4}{c}{executed MACs} & \multicolumn{3}{c}{stored bytes} \\
\cmidrule(lr){2-5}\cmidrule(l){6-8}
 & WSP & +OBS & OBS & Struct. & WSP & +OBS & OBS \\
\midrule
ReDimNet-B1 & \textbf{94.7} & 100 & 100 & 99.8 & \textbf{87.6} & 94.9 & 90.4 \\
ResNet34 & \textbf{98.8} & 100 & 100 & 100 & 95.4 & 100 & \textbf{86.1} \\
ECAPA-TDNN & \textbf{81.2} & 85.8 & 100 & 100 & 84.3 & 73.3 & \textbf{83.1} \\
\midrule
ResNet-18 & \textbf{89.0} & 89.0 & 100 & 100 & \textbf{69.7} & 58.0 & 70.6 \\
MobileNetV3-L & \textbf{99.7} & 99.7 & 100 & 100 & \textbf{87.0} & 85.4 & 90.0 \\
DeiT-S & \textbf{81.8} & 81.8 & 100 & 100 & 82.5 & 70.0 & \textbf{70.8} \\
EfficientViT-B1 & \textbf{95.3} & 95.3 & 100 & 100 & 85.9 & 82.2 & \textbf{83.4} \\
\midrule
Qwen2.5-0.5B & \textbf{81.2} & 81.2 & 100 & 100 & \textbf{81.2} & 69.5 & 83.4 \\
Llama 3.2 3B & \textbf{97.3} & 100 & 100 & 99.0 & \textbf{77.4} & 83.0 & 100 \\
OLMoE-1B-7B & \textbf{89.8} & 89.8 & 100 & 100 & \textbf{75.3} & 75.2 & 78.8 \\
\midrule
Below 100 & 10 & 7/10 & 0 & 2 & 10 & 9/10 & 9 \\
\bottomrule
\end{tabular}
\end{table}

\paragraph{Structured baselines at the agents' sizes.}%
We find that prediction (1) holds as well, because at the sizes our agents chose, the structured methods we adapted
almost never pass the sealed test (Figure~\ref{fig:summary}; every run is listed in Appendix~\ref{sec:baselines}). On speech, whitened low-rank fails at all \svdN{} sizes, and
group pruning, with or without refit, and uniform cut + refit pass only once, at a half-percent cut of ReDimNet-B1
where the agent passed too. In our analysis, \nBeatCtrl{} of the \nTestPass{} speech models that passed did so at a
size where their control failed (Figure~\ref{fig:shero}a; Figure~\ref{fig:schanged}a shows each agent's verdict). On
images we see none of these methods, and not the control either, pass at any of the \vNRuns{} sizes, so all
\vNBeatCtrl{} image models that passed beat their control. Our language results tell the same story, with the
control, whitened low-rank and group pruning failing at every size we tried (\lNCtrlScored, \lSvdN{} and \lDgN{}
sizes), and group pruning with refit passing only once, at a \lLunaLlRed\% cut where the agent itself failed. All
\lNBeatCtrl{} language models that passed while removing parameters therefore beat their control. Across all three
modalities we never see a structured baseline pass above a one-percent cut, and we see each one fail wherever an agent
passes a larger cut.

\begin{figure}[t]
\centering
\includegraphics[width=\columnwidth]{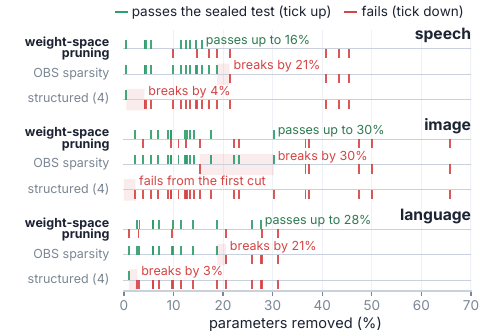}
\caption{\textbf{Sealed-test verdict against the share of parameters removed.} One tick per model at the size of every submission that removes parameters, pointing up for a pass and down for a failure; a structured tick passes if any of the four structured baselines passes at that size. Shaded bands span each baseline's last pass and first failure. The structured baselines fail above a one-percent cut, and OBS sparsity starts to fail near a fifth of the parameters on speech and language.}
\label{fig:sbreaks}
\end{figure}

\paragraph{Failure thresholds.}
We find that whether OBS sparsity passes is decided mostly by how much it removes, since its margin falls as the cut
grows at all ten teachers (median $\rho=-\xbRhoObsAbs$, against $-\xbRhoAgAbs$ for the agents). In our experiments it
starts to fail between \xbSpObsMaxPass{} and \xbSpObsMinFail\% on speech and, on Qwen2.5-0.5B, between
\xbLmObsMaxPass{} and \xbLmObsMinFail\%, while on images it fails later and at a point that differs from model to model
(Figure~\ref{fig:sbreaks}). At matched size we see OBS sparsity pass alone at \xbAllMcObsOnly{} sizes, all below its
failure point on that teacher, and the agent pass alone at \xbAllMcAgentOnly{} (pooled exact McNemar $p=\xbAllMcP$,
significant on its own only for images). We read this split as a consequence of the brief, which asked the agents for
the fewest parameters rather than the least compute, so OBS sparsity passes more often at matched parameter count while
weight-space pruning wins on executed compute. We also note that the two language submissions that pass where OBS
sparsity fails, at \lOpusLlRed{} and \lSolOeRed\%, are themselves sparse.

\paragraph{Margin at equal compute.}
Comparing at equal parameter count favours a method whose removed parameters seldom run, so we also compare at equal
executed compute (Figure~\ref{fig:gains} in Appendix~\ref{app:wins}). We pair each submission with the best structured
baseline on the same model at the same compute saving, and we find that weight-space pruning keeps a median of
\xgnMatchPaired{} bar widths more margin on the sealed test (interval \xgnMatchPairedLo{} to \xgnMatchPairedHi). In our
analysis it keeps more margin in \xgnMatchOursBetter{} of the \xgnMatchCovN{} pairs and passes in \xgnMatchOursPass{}
of them, against \xgnMatchBestPass{} for the baseline.

\paragraph{OBS sparsity at equal parameter count.}
We also built OBS sparsity at exactly the agents' sizes, and at equal parameter count it passes more often than our
agents on speech and images and about as often on language. On speech it passes at \sgptPass{} of the \sgptN{} sizes,
including every size where an agent passed, and on images at \vSgptPass{} of the \vSgptN. On the language models,
where OBS sparsity was first developed, we see it pass at \lSgptPass{} of the \lSgptN{} sizes that remove parameters,
at \lxSgptScoredPassWhereAgentPass{} of the \lxSgptScoredAgentPass{} sizes where the agent passed and at
\lxSgptScoredPassWhereAgentFail{} of the \lxSgptScoredAgentFail{} where the agent failed (Appendix~\ref{sec:baselines_lm}).

\paragraph{Matched model selection.}
We also gave OBS sparsity the agents' budget instead of their sizes, letting it use the same number of development
calls and the same number of test evaluations to choose its own models. All \sOneSuN{} speech and \sOneVSuN{} image
models it selects this way pass, but each one still runs all of the teacher's compute (Table~\ref{tab:wins_compute};
Appendix~\ref{app:s1}). We see the same picture on the language models, where the 2:4 pattern fails on all three
teachers, and where adding OBS sparsity on top of the agents' submissions removes bytes while the agents' own edits
remove compute (Appendix~\ref{sec:s1_lm}).

\subsection{Per-layer allocation}\label{s:allocation}\label{s:analysisprograms}

\begin{figure*}[t]
\centering
\includegraphics[width=\textwidth]{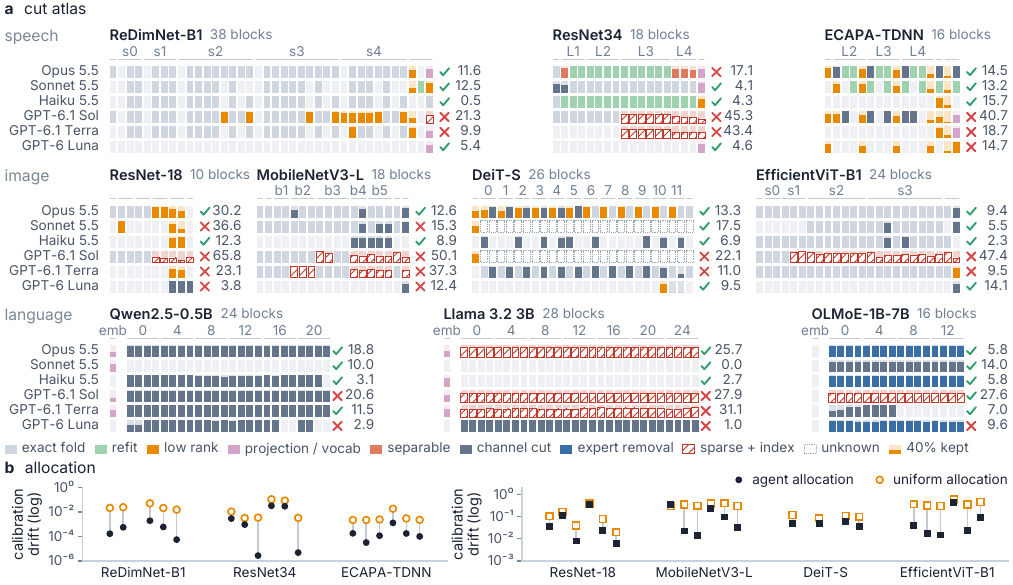}
\caption{\textbf{Where each agent edited every teacher, and how much the agents' allocation drifts compared with a uniform one.} (a)~The edit applied to each block of each teacher, per agent, for all ten models. For lossy edits the filled height is the share of the block's parameters that was kept, dashed cells could not be reconstructed, and an OLMoE block takes the colour of the edit used most across its 64 experts. Marks give the sealed-test verdict and numbers the parameter reduction (\%). (b)~Calibration drift of each speech and image run's allocation (filled) and of a uniform allocation (hollow) with the same parameter count, both using whitened low-rank alone, on each domain's own drift measure and log axis. Panel (b) uses only speech and image development and calibration data, and its allocations were not scored on the sealed test. The agents mostly cut where a model holds the most parameters, and on development data their allocation drifts less than a uniform one.}
\label{fig:schanged}
\end{figure*}

We next look at the per-layer choice itself, because if it matters, the agents' allocation should keep a structured
edit above the development bar more often than a uniform allocation of the same size. We can test this only on the
speech and image runs, with a single edit, whitened low-rank, and only on development and calibration data, since this
check never touched the sealed test.

When we look at where the agents made their cuts, they mostly went after the parts of each model that hold the most
parameters, and there were whole kinds of layer they never touched (Figure~\ref{fig:schanged}a;
Figure~\ref{fig:moves} shows the edits they had to choose from). On ReDimNet-B1 every run left most of the backbone to
exact rewrites, on ResNet34 all six agents went for the embedding layer, and on ECAPA-TDNN every run factorised the
attentive pooling, while none of the image runs edited a depthwise or grouped convolution. The language models show the
same habit, with the cuts going to the tied embedding of Qwen2.5-0.5B, to the MLPs of Llama 3.2 3B and to the experts
of OLMoE-1B-7B, where no run touched attention, the embedding or the output head, and no language submission factorised
an attention, MLP or expert matrix or narrowed the hidden size. The agents were also choosy about where they
factorised, since the median low-rank submission touches only \xyLowrankFracMed\% of its weight layers, whereas
whitened low-rank factorises every dense layer (Appendix~\ref{sec:xbreaks}).

To isolate the allocation, we kept the agents' per-layer amounts but applied whitened low-rank alone, and compared the
result with a uniform allocation of the same size. In our analysis the agents' allocation drifts less from the teacher
in \xaCfUoverAgt{} of the \xaCfRuns{} speech and image runs, by a median factor of \xaCfUoverA, and it passes the
development bar in \xaCfApass{} of these runs, while the uniform allocation passes in none (Figure~\ref{fig:schanged}b).
We then took the \xaCfAdvN{} runs in which the agent passed the sealed test but whitened low-rank at the same size
failed, and found that in \xaCfAdvA{} of them the agents' allocation alone was enough to pass on the development set,
against \xaCfAdvU{} for the uniform allocation (Appendix~\ref{sec:xalloc}). We want to be clear that this
check is in-sample, because it scores the agents' allocation on the same development data they chose it on, in runs
that passed the sealed test, so it favours the agents. A simple greedy rule that weights layers by their
sensitivity, floored at the measured ranks, matches the agents (Appendix~\ref{sec:xalloc}), so the check shows that the
allocation matters, not that only an LLM agent can find it.

\subsection{Compute, storage and latency}
\label{s:buys}

In Section~\ref{s:compute} we left open why the compute saving ranges from almost nothing on MobileNetV3-L to
\xwSavedMax{} points on ECAPA-TDNN, and we think the answer is where the removed parameters run. A layer that runs at
every position, that is, at every frame or token, spends compute in proportion to its parameters, while a head that
runs once per input spends almost none, so removing a parameter should save compute only where it runs at every
position. This sets how much compute each removed parameter can buy, and the total saving then also depends on how
large a structural cut still passes.

\begin{figure*}[t]
\centering
\includegraphics[width=0.975\textwidth]{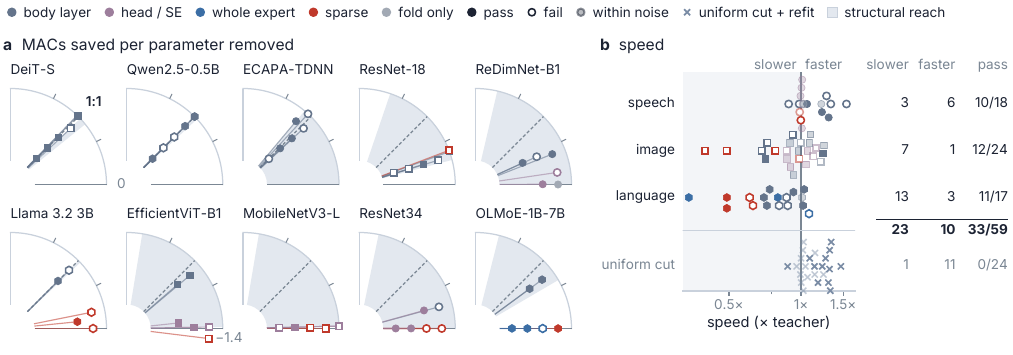}
\caption{\textbf{Compute and speed bought per parameter removed.} (a)~One gauge per teacher, sorted by median rate. Each needle is a submission, angled by the multiply-accumulates it saves per parameter removed (flat means none saved, dashed means one for one) and coloured by where the removed parameters were. Grey is the range a structural cut of the teacher's median submission size can reach. (b)~Measured speed against the teacher, faded where it is within measurement noise, with the uniform image controls of the same size shown below. Only removals in layers that run at every position save compute, and few submissions run measurably faster than their teacher.}
\label{fig:exchange}
\end{figure*}

\paragraph{Compute.}
We find the rule holds up well, although the average over all structural edits, \xyAllStructBytesRate{} bytes and
\xyAllStructMacsRate{} multiply-accumulates for each parameter removed, hides two very different groups. If we look at
the \xyOnceBodyN{} speech and image submissions that cut body layers, the compute comes back almost one for one (median
\xyOnceBodyRateMed), and the dense language models behave the same way (\xyLStructMacsRate). If we look instead at the
\xyOnceHeadN{} that cut mostly heads and squeeze-excitation gates, which run once per input, almost nothing comes back,
at most \xyOnceHeadRateMax{} per parameter for \xyOnceHeadNLow{} of them and \xyOnceHeadRateStem{} for the last one,
which also cuts stem channels (Figure~\ref{fig:exchange}a). We see the other kinds of edit fit the same picture, since
removing experts saves storage and no compute at all (\xyAllStorageMacsRate{} per parameter), trimming vocabulary on a
tied head saves compute at \xyVocabMacsRateMin{} or more because that tied matrix is also the output projection, and
unstructured sparsity, as expected, saves none (\xyAllSparseMacsRate). Each teacher's architecture also caps how large a
structural cut can be (Figure~\ref{fig:exchange}a). On ECAPA-TDNN, DeiT-S and Qwen2.5-0.5B, whose removable parameters
run at every position, we see the agents sit right on the one-for-one line, while on ResNet34 and MobileNetV3-L, where
those parameters live in the heads, they sit near zero, as do the expert removals on OLMoE-1B-7B, whose experts a token
rarely visits. We find these are exactly the three models with the largest saving in Table~\ref{tab:wins_compute} and
the two with the smallest, which is the gap we set out to explain. We also want to flag one caveat, which is that
\lxNVocabEdits{} of the \lNRuns{} language submissions take part of their reduction from vocabulary rows that our six
English multiple-choice checks never use, and the perplexity we report is what makes this visible
(Appendix~\ref{sec:accounting_lm}).

\begin{figure*}[t]
\centering
\includegraphics[width=\textwidth]{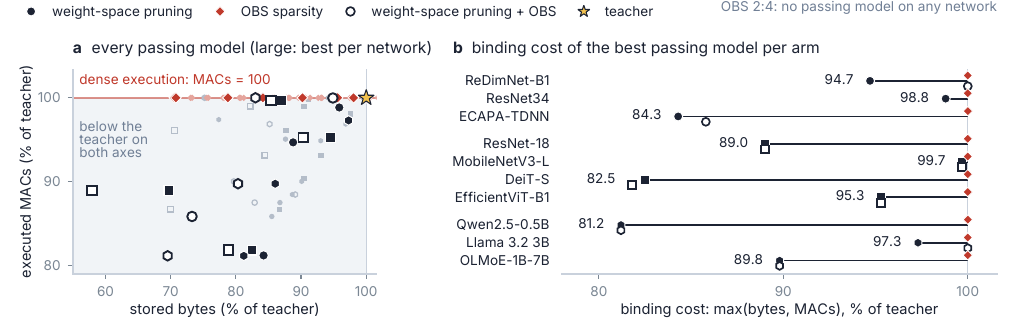}
\caption{\textbf{The smallest models that pass the sealed test, in stored bytes against executed compute (\% of the teacher).} (a)~Every passing model of each method, with the one whose larger cost, max(bytes, compute), is lowest enlarged for each model, and the marker shape giving the modality; OBS sparsity on Llama 3.2 3B is the build at the agents' sizes, and weight-space pruning combined with OBS has no passing model on ResNet34. (b)~That larger cost for each model, where OBS sparsity sits on the 100\% compute edge and never falls below the teacher, while weight-space pruning falls below it on all ten models.}
\label{fig:frontier}
\end{figure*}

\paragraph{Storage.}
A sparse model has a hidden storage cost, because for every weight it keeps it also has to record where that weight
sits. If each of these positions is written down as a four-byte number, a layer has to lose more than half of its
weights before it takes up any less space, and with eight-byte numbers it has to lose more than two thirds. A simple
on/off map with one bit per weight is much cheaper and starts to save space as soon as one weight in 32 is gone
(Proposition~\ref{prop:bytes}, Appendix~\ref{sec:counted}). In our experiments this cost is real, since
\xySparseAbove{} of the \xySparseN{} submissions that use sparsity end up larger than their teacher when the positions
are stored as numbers, one of them at \xySSparseWorstBytes\% of the teacher's size, while none do when we store an
on/off map instead. The two sparse language models that passed show the same thing, taking \xqLmSparseLlBytes{} and
\xqLmSparseOeBytes\% of the teacher's space with stored positions but only \xqLmSparseLlMask{} and
\xqLmSparseOeMask\% with a map, so we charge every sparse model for a map in Figures~\ref{fig:shero}
and~\ref{fig:frontier}. We also see that sparse edits stored with lists of positions passed in only \xaIndexPassAll{}
of the \xaIndexRunsAll{} runs, both on language models.

\paragraph{Comparison with OBS sparsity.}
We find that, size for size, OBS sparsity needs more storage than weight-space pruning. At all \xwPairObsBoth{} sizes
where both pass, OBS sparsity stores more, even when we charge it only for an on/off map, and if its positions are
stored as four-byte numbers it is larger than the teacher at every speech size and at \vxSgptIdxOverTeacher{} of the
\vNRuns{} image sizes, whereas every passing speech submission stores less than its teacher. The picture changes when we
compare each method's smallest passing model instead, as Table~\ref{tab:wins_compute} does, because there OBS sparsity
stores fewer bytes on \xwNetObsBytesLoss{} of the ten models. On those four models its smallest model comes either from
a size at which the agent failed or from the analysis in which we let it choose its own sparsity. If we take the larger
of a model's bytes and compute as the cost that limits what a device can run, the best weight-space pruning model comes
in below the teacher on all ten models and OBS sparsity on none (Figure~\ref{fig:frontier}). The two methods also
combine well, since structural edits leave the model dense and OBS sparsity can then be applied on top of them, and on
\xwStackBeatsBoth{} of the ten models this combination stores fewer bytes than either method on its own
(Table~\ref{tab:wins_compute}; Appendix~\ref{app:s1}).

\paragraph{Latency.}
We found, somewhat to our disappointment, that fewer parameters seldom meant a faster model
(Figure~\ref{fig:exchange}b). Only \xySFaster{} of the \xySLatN{} speech, \xyIFaster{} of the \xyILatN{} image and
\xyLFaster{} of the \xyLLatN{} language submissions run measurably faster than their teacher, and
\xqSpFasterEcapaN{} of the faster speech ones are low-rank versions of ECAPA-TDNN, at up to \xqSpFasterEcapaHi{} times
its speed. On a GPU the median language submission runs at \lLatMedianRatio{} of its teacher's speed. Saved compute
tracks saved time on the speech CPU (Spearman \xySRhoMacs) but not on images (\xyIRhoMacs) or language
(\xyLRhoMacs). On images we see uniform cuts of the same sizes run faster, at \xyCtrlFaster{} of the \xyCtrlN{} sizes,
but none of them passes the test. On the language models the \xqLmSlowestCustomN{} slowest submissions all replace a
built-in module with a custom class, which leaves them at a median of \xyLmCustomSpeedMed{} of the teacher's speed. On
the CPU, weight-space pruning is faster than the teacher on ReDimNet-B1 and ECAPA-TDNN and matches it on ResNet34.

\subsection{Acceptance margin and test outcome}
\label{s:margin}

Our last question concerns the agents' own claims. If an agent searches on the development set, its largest claims
should be the ones most likely to fail, and the margin it keeps when it accepts an edit should predict whether the
model survives the test. We see the first half of this clearly, since the three largest claimed reductions in speech
and in images, and the two largest in language, all fail the sealed test.

\begin{figure}[t]
\centering
\includegraphics[width=\columnwidth]{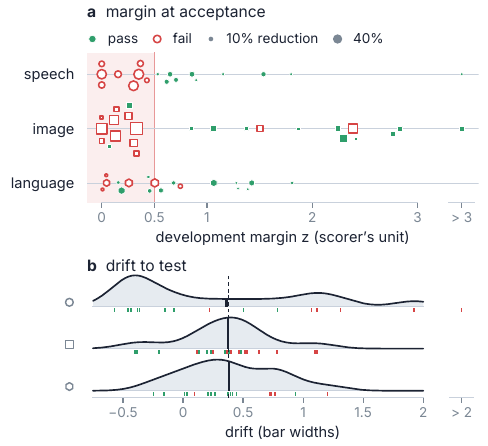}
\caption{\textbf{Development margin at acceptance, and how scores moved from development to test.} (a)~All 60 submissions by their development margin $z$ when the agent accepted them; marker area is the claimed reduction, filled markers pass the sealed test, and the band marks $z<0.5$. (b)~The change from development to test in bar widths, one density per modality, with runs as ticks and medians as solid lines. The largest claimed reductions fail, and submissions accepted with a larger margin pass more often.}
\label{fig:smargin2}
\end{figure}

\paragraph{Margin and survival.}%
Two predictions we made in advance hold in direction (Figure~\ref{fig:smargin2}; Appendix~\ref{sec:deviations}). On
speech, \hOneNearFail{} of the \hOneNearN{} submissions whose worst development check came within 2\% of its bar fail,
against \hOneFarFail{} of the \hOneFarN{} others, and the test loss rises with the number of development calls an agent
used (rank correlation \rhoCalls). We see the same pattern in the other two modalities when we measure closeness in bar
widths, since within one bar width of the bar \vHOneSENearFail{} of \vHOneSENearN{} image and \lHOneSENearFail{} of
\lHOneSENearN{} language submissions fail, against \vHOneSEFarFail{} of \vHOneSEFarN{} and \lHOneSEFarFail{} of
\lHOneSEFarN{} beyond it, although on language the number of calls does not predict test loss (rank correlation
\lRhoCalls). We also re-scored every speech candidate that passed development on the sealed test, and in a logistic
model clustered by run we find that the odds of passing rise with the margin (log odds \candSlope{} per unit $z$,
$p$ = \candP), while the vendor adds nothing once the margin is known ($p=\candVendorP$). The ECAPA-TDNN pair shows this
in miniature, since GPT-6.1 Sol's failing \solEcRed\% submission was accepted at zero margin and Haiku 5.5's passing
\haikuEcRed\% one above it. When agents fail, they also fail close to the bar, \xbAllAgFailWithin{} of
\xbAllAgFailN{} within one bar width, whereas the structured baselines miss by a median of \xbStructFailMedAbs{} bar
widths (Appendix~\ref{sec:xbreaks}).

\paragraph{A post-hoc margin threshold.}%
We also tried a simple gate after the fact, which submits each run's smallest development-passing candidate whose
margin is at least a threshold and otherwise submits nothing (Appendix~\ref{sec:xsurvival}). On speech, a gate at
$z\geq0.5$ raises the mean credited reduction from \gateShipCred\% to \gateHalfCred\%, with \gateHalfFail{} test
failures instead of \gateShipFail{} and \gateHalfAbst{} runs that submit nothing. On the classifiers, where the gate can
only hold a model back, it lets through only \xaGateKeptFailIm{} of the \xaGateFailIm{} failures. On the language models
we cannot test-score earlier candidates, but keeping only the submissions with $z\geq1$ leaves \lxNZsdGeOne{} of the
\lNRuns, and all of them pass.

\begin{figure}[t]
\centering
\includegraphics[width=0.96\columnwidth]{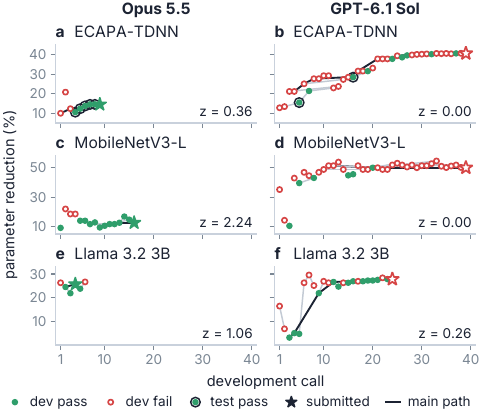}
\caption{\textbf{Development search trees of two agents on three models.} Each node is a development call, the star is the submission and $z$ is its margin. Rings mark speech candidates that pass the test when re-scored, and on language the lineage is inferred from the best pass up to each call.}
\label{fig:sanatomy}
\end{figure}

\paragraph{Search behaviour.}
The agents also searched in two quite different ways, and the difference matters because a search that always keeps
the smallest passing candidate stops right on the bar, which is exactly where the margin predicts failure. On speech,
the Claude agents spent most of their time measuring candidates against the teacher and used a median of
\clMedCalls{} of the \maxCalls{} development calls, while the OpenAI agents used a median of \oaMedCalls{} and kept the
smallest candidate that passed (Figure~\ref{fig:sanatomy}). We see this split in all nine same-tier pairs, again on
images and language, and in the agents' own messages (Appendix~\ref{sec:process}). The
gap between the vendors' pass rates, for example every Claude and \lOaTestPass{} of the \lOaN{} OpenAI language
submissions, lines up with this difference in how they accepted edits, but sixty submissions are not enough to tell
the two apart (Appendix~\ref{sec:xsurvival}).

\section{Conclusion}
\label{s:conclusion}


We introduced weight-space pruning, in which an LLM agent reads a trained model and writes a closed-form edit for each
layer it changes, and we tested it with six agents on ten speech, vision and language models under the same rules.
More than half of the sixty pruned models pass a sealed test, while the uniform training-free structured methods pass
only at cuts of one percent or less, and although OBS sparsity passes more often at equal parameter count,
weight-space pruning is the only method whose models pass with less compute than the teacher on every one of the ten
models. Part of this advantage comes from how the agents spread their cuts across layers, at least on the development
data they chose them on, and how much compute a cut saves depends on whether the removed parameters run at every
position. In our experiments the cuts that the agents accepted with room to spare were the ones most likely to pass.
We release the harness, the protocol and every program the agents wrote.

\section{Discussion and limitations}
\label{s:discussion}

\paragraph{Discussion.}
We read our results as a trade between two kinds of saving. At equal parameter count OBS sparsity passes more often,
until it starts to fail, but it still runs all of the teacher's compute (Figures~\ref{fig:shero}
and~\ref{fig:sbreaks}), while weight-space pruning is the only method whose models pass the sealed test with less
compute than the teacher on every one of the ten models (Table~\ref{tab:wins_compute}). Part of that advantage comes
from the per-layer allocation, since on speech and image development data the agents' allocation passes more often
than a uniform one with the same edit, although this check is in-sample (Figure~\ref{fig:schanged}). We also learned
that the place a saving comes from matters as much as its size. A removed parameter saves compute only where it runs
at every position, so a structural edit lowers bytes and compute together only in such layers
(Figure~\ref{fig:frontier}), which is why it removes compute on a dense language model, while an expert removed from
a mixture saves storage alone and trimming vocabulary rows has an accuracy cost that shows up only in perplexity. The
agents' largest claims fail and the edits they accepted with more margin survive more often, so we would trust an
agent's reduction more when it was accepted with room to spare (Figure~\ref{fig:smargin2}).

\paragraph{Recommendations.}
We think five practices follow from these results for anyone who evaluates agents that edit weights.
\begin{enumerate}
\setlength{\itemsep}{0pt}\setlength{\parsep}{0pt}\setlength{\topsep}{2pt}
\item Keep a sealed test set even when the agent never sees the development set directly, because a handful of
aggregate scores per call is already enough to search on.
\item Count stored bytes, executed compute, active parameters and measured speed, since these are what a deployer pays
for and an agent will meet whichever accounting it is given.
\item Report a uniform cut + refit control and the training-free methods at matched size, which together show how much
of a result belongs to the agent at all \citep{blalock2020pruning}.
\item Set the bar no tighter than the development set can resolve, or an agent that searches on development is being
asked to meet a constraint it cannot see (Section~\ref{s:acceptance}).
\item Accept an edit only when it clears the development bar with a margin measured in bar widths, a signal that
predicted survival, in direction, in all three modalities and that the agent controls when it accepts an edit.
\end{enumerate}

\paragraph{Limitations.}
Each cell of our study holds one run, so we only trust patterns that repeat across models, modalities and tiers. The
speech and image baselines were adapted from methods published for other architectures and were built after the test,
whereas the language baselines are native and, apart from group pruning, were fixed in advance
(Appendix~\ref{app:fairness}), and the effect of a vendor cannot be separated from that of its harness
(Appendix~\ref{app:meta}). Several of our analyses are exploratory, namely the speech and image baselines, the
matched-selection analysis, the candidate-level analysis, the margin gate and language group pruning. All ten teachers
are compact models, and the language development items come from training splits. The compute savings are modest, a
median of \xwSavedMedian\% of the teacher's compute, and they depend on the architecture and on how large a structural
cut still passes. The allocation check is also limited, since it uses development and calibration data only, for the
speech and image runs, with one edit, which makes it in-sample, and a simple greedy rule matches the agents.

\bibliography{refs}

\begin{thebibliography}{111}
\providecommand{\natexlab}[1]{#1}
\providecommand{\url}[1]{\texttt{#1}}
\expandafter\ifx\csname urlstyle\endcsname\relax
  \providecommand{\doi}[1]{doi: #1}\else
  \providecommand{\doi}{doi: \begingroup \urlstyle{rm}\Url}\fi

\bibitem[Agarwal et~al.(2021)Agarwal, Schwarzer, Castro, Courville, and Bellemare]{agarwal2021precipice}
Agarwal, R., Schwarzer, M., Castro, P.~S., Courville, A., and Bellemare, M.~G.
\newblock Deep reinforcement learning at the edge of the statistical precipice.
\newblock In \emph{Advances in Neural Information Processing Systems 34 (NeurIPS 2021)}, pp.\  29304--29320, 2021.
\newblock URL \url{https://proceedings.neurips.cc/paper/2021/hash/f514cec81cb148559cf475e7426eed5e-Abstract.html}.

\bibitem[An et~al.(2024)An, Zhao, Yu, Tang, and Wang]{an2024flap}
An, Y., Zhao, X., Yu, T., Tang, M., and Wang, J.
\newblock Fluctuation-based adaptive structured pruning for large language models.
\newblock In \emph{Proceedings of the AAAI Conference on Artificial Intelligence}, volume~38, pp.\  10865--10873. AAAI Press, 2024.
\newblock \doi{10.1609/aaai.v38i10.28960}.

\bibitem[Andrews et~al.(2024)Andrews, Kitagawa, and McCloskey]{andrews2024winners}
Andrews, I., Kitagawa, T., and McCloskey, A.
\newblock Inference on winners.
\newblock \emph{The Quarterly Journal of Economics}, 139\penalty0 (1):\penalty0 305--358, 2024.
\newblock \doi{10.1093/qje/qjad043}.

\bibitem[Ashkboos et~al.(2024)Ashkboos, Croci, do~Nascimento, Hoefler, and Hensman]{ashkboos2024slicegpt}
Ashkboos, S., Croci, M.~L., do~Nascimento, M.~G., Hoefler, T., and Hensman, J.
\newblock {SliceGPT}: Compress large language models by deleting rows and columns.
\newblock In \emph{The Twelfth International Conference on Learning Representations, {ICLR} 2024}. OpenReview.net, 2024.
\newblock URL \url{https://openreview.net/forum?id=vXxardq6db}.

\bibitem[Banbury et~al.(2021)Banbury, Reddi, Torelli, Holleman, Jeffries, Kiraly, Montino, Kanter, Ahmed, Pau, Thakker, Torrini, Warden, Cordaro, Guglielmo, Duarte, Gibellini, Parekh, Tran, Tran, Wenxu, and Xuesong]{banbury2021mlperftiny}
Banbury, C.~R., Reddi, V.~J., Torelli, P., Holleman, J., Jeffries, N., Kiraly, C., Montino, P., Kanter, D., Ahmed, S., Pau, D., Thakker, U., Torrini, A., Warden, P., Cordaro, J., Guglielmo, G.~D., Duarte, J., Gibellini, S., Parekh, V., Tran, H., Tran, N., Wenxu, N., and Xuesong, X.
\newblock {MLPerf} tiny benchmark.
\newblock In \emph{Proceedings of the Neural Information Processing Systems Track on Datasets and Benchmarks}, volume~1, 2021.
\newblock URL \url{https://datasets-benchmarks-proceedings.neurips.cc/paper/2021/hash/da4fb5c6e93e74d3df8527599fa62642-Abstract-round1.html}.

\bibitem[Blalock et~al.(2020)Blalock, {Gonzalez Ortiz}, Frankle, and Guttag]{blalock2020pruning}
Blalock, D., {Gonzalez Ortiz}, J.~J., Frankle, J., and Guttag, J.
\newblock What is the state of neural network pruning?
\newblock In \emph{Proceedings of Machine Learning and Systems ({MLSys} 2020)}, volume~2, pp.\  129--146, 2020.
\newblock URL \url{https://proceedings.mlsys.org/paper_files/paper/2020/hash/6c44dc73014d66ba49b28d483a8f8b0d-Abstract.html}.

\bibitem[Blum \& Hardt(2015)Blum and Hardt]{blum2015ladder}
Blum, A. and Hardt, M.
\newblock The ladder: A reliable leaderboard for machine learning competitions.
\newblock In \emph{Proceedings of the 32nd International Conference on Machine Learning ({ICML} 2015)}, volume~37 of \emph{Proceedings of Machine Learning Research}, pp.\  1006--1014. {PMLR}, 2015.
\newblock URL \url{https://proceedings.mlr.press/v37/blum15.html}.

\bibitem[Bruni-Cardoso(2026)]{brunicardoso2026genomics}
Bruni-Cardoso, A.
\newblock Weight-space programming on a regulatory-genomics {CNN}: Public release 1.
\newblock \url{https://github.com/brunicardoso/weight-space-programming-genomics}, 2026.
\newblock Blinded study with a protocol fixed in advance; code and preprint. Accessed 2026-11-16.

\bibitem[Cai et~al.(2023)Cai, Li, Hu, Gan, and Han]{cai2023efficientvit}
Cai, H., Li, J., Hu, M., Gan, C., and Han, S.
\newblock {EfficientViT}: Lightweight multi-scale attention for high-resolution dense prediction.
\newblock In \emph{{IEEE/CVF} International Conference on Computer Vision, {ICCV} 2023}, pp.\  17256--17267. {IEEE}, 2023.
\newblock \doi{10.1109/ICCV51070.2023.01587}.

\bibitem[Carletta et~al.(2006)Carletta, Ashby, Bourban, Flynn, Guillemot, Hain, Kadlec, Karaiskos, Kraaij, Kronenthal, Lathoud, Lincoln, Lisowska, McCowan, Post, Reidsma, and Wellner]{carletta2005ami}
Carletta, J., Ashby, S., Bourban, S., Flynn, M., Guillemot, M., Hain, T., Kadlec, J., Karaiskos, V., Kraaij, W., Kronenthal, M., Lathoud, G., Lincoln, M., Lisowska, A., McCowan, I., Post, W., Reidsma, D., and Wellner, P.
\newblock The {AMI} meeting corpus: A pre-announcement.
\newblock In \emph{Machine Learning for Multimodal Interaction ({MLMI} 2005)}, Lecture Notes in Computer Science, pp.\  28--39. Springer, 2006.
\newblock \doi{10.1007/11677482_3}.

\bibitem[Chan et~al.(2025)Chan, Chowdhury, Jaffe, Aung, Sherburn, Mays, Starace, Liu, Maksin, Patwardhan, Madry, and Weng]{chan2024mlebench}
Chan, J.~S., Chowdhury, N., Jaffe, O., Aung, J., Sherburn, D., Mays, E., Starace, G., Liu, K., Maksin, L., Patwardhan, T., Madry, A., and Weng, L.
\newblock {MLE-bench}: Evaluating machine learning agents on machine learning engineering.
\newblock In \emph{The Thirteenth International Conference on Learning Representations, {ICLR} 2025}. OpenReview.net, 2025.
\newblock URL \url{https://openreview.net/forum?id=6s5uXNWGIh}.

\bibitem[Chen et~al.(2023)Chen, Dohan, and So]{chen2023evoprompting}
Chen, A., Dohan, D., and So, D.
\newblock {EvoPrompting}: Language models for code-level neural architecture search.
\newblock In \emph{Advances in Neural Information Processing Systems 36 (NeurIPS 2023)}, pp.\  7787--7817, 2023.
\newblock \doi{10.52202/075280-0342}.
\newblock URL \url{https://proceedings.neurips.cc/paper_files/paper/2023/hash/184c1e18d00d7752805324da48ad25be-Abstract-Conference.html}.

\bibitem[Chen et~al.(2025)Chen, Chen, Ning, Zhang, Wang, Yu, Li, Liao, Wei, Lu, Dey, Xue, Baker, Burns, Adu-Ampratwum, Huang, Ning, Gao, Su, and Sun]{chen2025scienceagentbench}
Chen, Z., Chen, S., Ning, Y., Zhang, Q., Wang, B., Yu, B., Li, Y., Liao, Z., Wei, C., Lu, Z., Dey, V., Xue, M., Baker, F.~N., Burns, B., Adu-Ampratwum, D., Huang, X., Ning, X., Gao, S., Su, Y., and Sun, H.
\newblock {ScienceAgentBench}: Toward rigorous assessment of language agents for data-driven scientific discovery.
\newblock In \emph{The Thirteenth International Conference on Learning Representations, {ICLR} 2025}, 2025.
\newblock URL \url{https://iclr.cc/virtual/2025/poster/32108}.

\bibitem[Dem{\v{s}}ar(2006)]{demsar2006statistical}
Dem{\v{s}}ar, J.
\newblock Statistical comparisons of classifiers over multiple data sets.
\newblock \emph{Journal of Machine Learning Research}, 7:\penalty0 1--30, 2006.
\newblock URL \url{https://jmlr.org/papers/v7/demsar06a.html}.

\bibitem[Desplanques et~al.(2020)Desplanques, Thienpondt, and Demuynck]{desplanques2020ecapa}
Desplanques, B., Thienpondt, J., and Demuynck, K.
\newblock {ECAPA-TDNN}: Emphasized channel attention, propagation and aggregation in {TDNN} based speaker verification.
\newblock In \emph{Interspeech 2020}, pp.\  3830--3834. {ISCA}, 2020.
\newblock \doi{10.21437/Interspeech.2020-2650}.

\bibitem[Dietterich(1998)]{dietterich1998approximate}
Dietterich, T.~G.
\newblock Approximate statistical tests for comparing supervised classification learning algorithms.
\newblock \emph{Neural Computation}, 10\penalty0 (7):\penalty0 1895--1923, 1998.
\newblock \doi{10.1162/089976698300017197}.

\bibitem[Dolan \& Mor{\'e}(2002)Dolan and Mor{\'e}]{dolan2002benchmarking}
Dolan, E.~D. and Mor{\'e}, J.~J.
\newblock Benchmarking optimization software with performance profiles.
\newblock \emph{Mathematical Programming}, 91\penalty0 (2):\penalty0 201--213, 2002.
\newblock \doi{10.1007/s101070100263}.

\bibitem[Dwork et~al.(2015)Dwork, Feldman, Hardt, Pitassi, Reingold, and Roth]{dwork2015reusable}
Dwork, C., Feldman, V., Hardt, M., Pitassi, T., Reingold, O., and Roth, A.
\newblock The reusable holdout: Preserving validity in adaptive data analysis.
\newblock \emph{Science}, 349\penalty0 (6248):\penalty0 636--638, 2015.
\newblock \doi{10.1126/science.aaa9375}.
\newblock URL \url{https://doi.org/10.1126/science.aaa9375}.

\bibitem[Esmat et~al.(2026)Esmat, Banisharif, and Jannesari]{esmat2026agenticpruner}
Esmat, S., Banisharif, M., and Jannesari, A.
\newblock {AgenticPruner}: {MAC}-constrained neural network compression via {LLM}-driven strategy search.
\newblock \emph{CoRR}, abs/2601.12272, 2026.
\newblock URL \url{https://arxiv.org/abs/2601.12272}.

\bibitem[Fang et~al.(2023)Fang, Ma, Song, Mi, and Wang]{fang2023depgraph}
Fang, G., Ma, X., Song, M., Mi, M.~B., and Wang, X.
\newblock {DepGraph}: Towards any structural pruning.
\newblock In \emph{Proceedings of the IEEE/CVF Conference on Computer Vision and Pattern Recognition (CVPR)}, pp.\  16091--16101, 2023.

\bibitem[Fang et~al.(2024)Fang, Yin, Muralidharan, Heinrich, Pool, Kautz, Molchanov, and Wang]{fang2024maskllm}
Fang, G., Yin, H., Muralidharan, S., Heinrich, G., Pool, J., Kautz, J., Molchanov, P., and Wang, X.
\newblock {MaskLLM}: Learnable semi-structured sparsity for large language models.
\newblock In \emph{Advances in Neural Information Processing Systems 37 (NeurIPS 2024)}, pp.\  7736--7758. Curran Associates, Inc., 2024.
\newblock \doi{10.52202/079017-0248}.
\newblock URL \url{https://proceedings.neurips.cc/paper_files/paper/2024/hash/0e9a05f5ce62284c91e4a33498899124-Abstract-Conference.html}.

\bibitem[Frantar \& Alistarh(2022)Frantar and Alistarh]{frantar2022spdy}
Frantar, E. and Alistarh, D.
\newblock {SPDY}: Accurate pruning with speedup guarantees.
\newblock In \emph{Proceedings of the 39th International Conference on Machine Learning, {ICML} 2022}, 2022.

\bibitem[Frantar \& Alistarh(2023)Frantar and Alistarh]{frantar2023sparsegpt}
Frantar, E. and Alistarh, D.
\newblock {SparseGPT}: Massive language models can be accurately pruned in one-shot.
\newblock In \emph{Proceedings of the 40th International Conference on Machine Learning ({ICML} 2023)}, volume 202 of \emph{Proceedings of Machine Learning Research}, pp.\  10323--10337. {PMLR}, 2023.
\newblock URL \url{https://proceedings.mlr.press/v202/frantar23a.html}.

\bibitem[Frantar et~al.(2022)Frantar, Singh, and Alistarh]{frantar2022obc}
Frantar, E., Singh, S.~P., and Alistarh, D.
\newblock Optimal brain compression: A framework for accurate post-training quantization and pruning.
\newblock In \emph{Advances in Neural Information Processing Systems 35 (NeurIPS 2022)}, pp.\  4475--4488. Curran Associates, Inc., 2022.
\newblock \doi{10.52202/068431-0323}.
\newblock URL \url{https://proceedings.neurips.cc/paper_files/paper/2022/hash/1caf09c9f4e6b0150b06a07e77f2710c-Abstract-Conference.html}.

\bibitem[Gale et~al.(2019)Gale, Elsen, and Hooker]{gale2019state}
Gale, T., Elsen, E., and Hooker, S.
\newblock The state of sparsity in deep neural networks.
\newblock \emph{CoRR}, abs/1902.09574, 2019.
\newblock URL \url{https://arxiv.org/abs/1902.09574}.

\bibitem[Gale et~al.(2020)Gale, Zaharia, Young, and Elsen]{gale2020sparsegpu}
Gale, T., Zaharia, M., Young, C., and Elsen, E.
\newblock Sparse {GPU} kernels for deep learning.
\newblock In \emph{{SC20}: International Conference for High Performance Computing, Networking, Storage and Analysis}, pp.\  1--14. {IEEE}, 2020.
\newblock \doi{10.1109/SC41405.2020.00021}.

\bibitem[Gong et~al.(2026)Gong, Zheng, Huang, Chen, Tian, Yang, Liu, and Yang]{gong2026robotics}
Gong, Z., Zheng, K., Huang, Y., Chen, W., Tian, J., Yang, J., Liu, M., and Yang, Z.
\newblock We asked {Opus-5.5} to edit $\pi_{0.5}$'s weights. {AutoResearch} made it happen.
\newblock \url{https://cuzyoung.github.io/robotics-weight-editing/en/}, 2026.
\newblock Blog post. Accessed 2026-11-16.

\bibitem[Goworek et~al.(2026)Goworek, Hickey, Nanni, and O'Reilly]{goworek2026replicating}
Goworek, R., Hickey, A., Nanni, F., and O'Reilly, M.
\newblock Replicating and extending weight-space programming: Frontier {LLMs} compile programs into weights and read input layers.
\newblock arXiv:2611.21449, 2026.
\newblock URL \url{https://arxiv.org/abs/2611.21449}.

\bibitem[Grattafiori et~al.(2024)]{grattafiori2024llama3}
Grattafiori, A. et~al.
\newblock The {Llama} 3 herd of models.
\newblock \emph{arXiv preprint arXiv:2407.21783}, 2024.

\bibitem[Hassibi \& Stork(1992)Hassibi and Stork]{hassibi1993obs}
Hassibi, B. and Stork, D.~G.
\newblock Second order derivatives for network pruning: Optimal brain surgeon.
\newblock In Hanson, S.~J., Cowan, J.~D., and Giles, C.~L. (eds.), \emph{Advances in Neural Information Processing Systems 5 ({NIPS} 1992)}, volume~5, pp.\  164--171. Morgan-Kaufmann, 1992.
\newblock URL \url{https://proceedings.neurips.cc/paper_files/paper/1992/hash/303ed4c69846ab36c2904d3ba8573050-Abstract.html}.

\bibitem[He et~al.(2016)He, Zhang, Ren, and Sun]{he2016resnet}
He, K., Zhang, X., Ren, S., and Sun, J.
\newblock Deep residual learning for image recognition.
\newblock In \emph{2016 {IEEE} Conference on Computer Vision and Pattern Recognition, {CVPR} 2016}, pp.\  770--778. {IEEE}, 2016.
\newblock \doi{10.1109/CVPR.2016.90}.

\bibitem[He et~al.(2017)He, Zhang, and Sun]{he2017channel}
He, Y., Zhang, X., and Sun, J.
\newblock Channel pruning for accelerating very deep neural networks.
\newblock In \emph{{IEEE} International Conference on Computer Vision, {ICCV} 2017}, pp.\  1398--1406. {IEEE}, 2017.
\newblock \doi{10.1109/ICCV.2017.155}.

\bibitem[He et~al.(2018)He, Lin, Liu, Wang, Li, and Han]{he2018amc}
He, Y., Lin, J., Liu, Z., Wang, H., Li, L.-J., and Han, S.
\newblock {AMC}: {AutoML} for model compression and acceleration on mobile devices.
\newblock In \emph{Proceedings of the European Conference on Computer Vision ({ECCV})}, pp.\  815--832, 2018.

\bibitem[Hoefler et~al.(2021)Hoefler, Alistarh, Ben-Nun, Dryden, and Peste]{hoefler2021sparsity}
Hoefler, T., Alistarh, D., Ben-Nun, T., Dryden, N., and Peste, A.
\newblock Sparsity in deep learning: Pruning and growth for efficient inference and training in neural networks.
\newblock \emph{Journal of Machine Learning Research}, 22\penalty0 (241):\penalty0 1--124, 2021.
\newblock URL \url{https://www.jmlr.org/papers/v22/21-0366.html}.

\bibitem[Howard et~al.(2019)Howard, Sandler, Chu, Chen, Chen, Tan, Wang, Zhu, Pang, Vasudevan, Le, and Adam]{howard2019mobilenetv3}
Howard, A., Sandler, M., Chu, G., Chen, L., Chen, B., Tan, M., Wang, W., Zhu, Y., Pang, R., Vasudevan, V., Le, Q.~V., and Adam, H.
\newblock Searching for {MobileNetV3}.
\newblock In \emph{2019 {IEEE/CVF} International Conference on Computer Vision, {ICCV} 2019}, pp.\  1314--1324. {IEEE}, 2019.
\newblock \doi{10.1109/ICCV.2019.00140}.

\bibitem[Huang et~al.(2024)Huang, Vora, Liang, and Leskovec]{huang2024mlagentbench}
Huang, Q., Vora, J., Liang, P., and Leskovec, J.
\newblock {MLAgentBench}: Evaluating language agents on machine learning experimentation.
\newblock In \emph{Proceedings of the 41st International Conference on Machine Learning ({ICML} 2024)}, volume 235 of \emph{Proceedings of Machine Learning Research}, pp.\  20271--20309. {PMLR}, 2024.
\newblock URL \url{https://proceedings.mlr.press/v235/huang24y.html}.

\bibitem[Izenman(1975)]{izenman1975reduced}
Izenman, A.~J.
\newblock Reduced-rank regression for the multivariate linear model.
\newblock \emph{Journal of Multivariate Analysis}, 5\penalty0 (2):\penalty0 248--264, 1975.
\newblock \doi{10.1016/0047-259X(75)90042-1}.

\bibitem[Jacob et~al.(2018)Jacob, Kligys, Chen, Zhu, Tang, Howard, Adam, and Kalenichenko]{jacob2018quantization}
Jacob, B., Kligys, S., Chen, B., Zhu, M., Tang, M., Howard, A., Adam, H., and Kalenichenko, D.
\newblock Quantization and training of neural networks for efficient integer-arithmetic-only inference.
\newblock In \emph{{IEEE} Conference on Computer Vision and Pattern Recognition, {CVPR} 2018}, pp.\  2704--2713, 2018.
\newblock \doi{10.1109/CVPR.2018.00286}.

\bibitem[Jiang et~al.(2025)Jiang, Schmidt, Srikanth, Xu, Kaplan, Jacenko, and Wu]{jiang2025aide}
Jiang, Z., Schmidt, D., Srikanth, D., Xu, D., Kaplan, I., Jacenko, D., and Wu, Y.
\newblock {AIDE}: {AI}-driven exploration in the space of code.
\newblock \emph{CoRR}, abs/2502.13138, 2025.
\newblock URL \url{https://arxiv.org/abs/2502.13138}.

\bibitem[Kang et~al.(2026)Kang, Lin, Yang, Dai, and Wang]{kang2026autoprune}
Kang, H., Lin, L., Yang, E., Dai, H.-N., and Wang, H.
\newblock Automatic pruning discovery for large language models.
\newblock In \emph{Proceedings of the 43rd International Conference on Machine Learning ({ICML} 2026)}, volume 306 of \emph{Proceedings of Machine Learning Research}, pp.\  55672--55686. {PMLR}, 2026.
\newblock URL \url{https://proceedings.mlr.press/v306/kang26l.html}.

\bibitem[Kapoor et~al.(2025)Kapoor, Stroebl, Siegel, Nadgir, and Narayanan]{kapoor2025agentsmatter}
Kapoor, S., Stroebl, B., Siegel, Z.~S., Nadgir, N., and Narayanan, A.
\newblock {AI} agents that matter.
\newblock \emph{Transactions on Machine Learning Research}, 2025.
\newblock URL \url{https://mlanthology.org/tmlr/2025/kapoor2025tmlr-ai/}.

\bibitem[Kapoor et~al.(2026)Kapoor, Stroebl, Kirgis, Nadgir, Siegel, Wei, Xue, Chen, Chen, Utpala, Ndzomga, Oruganty, Luskin, Liu, Yu, Arora, Hahm, Trivedi, Sun, Lee, Jin, Mai, Zhou, Zhu, Bommasani, Kang, Song, Henderson, Su, Liang, and Narayanan]{kapoor2026hal}
Kapoor, S., Stroebl, B., Kirgis, P., Nadgir, N., Siegel, Z.~S., Wei, B., Xue, T., Chen, Z., Chen, F., Utpala, S., Ndzomga, F., Oruganty, D., Luskin, S., Liu, K., Yu, B., Arora, A., Hahm, D., Trivedi, H., Sun, H., Lee, J., Jin, T., Mai, Y., Zhou, Y., Zhu, Y., Bommasani, R., Kang, D., Song, D., Henderson, P., Su, Y., Liang, P., and Narayanan, A.
\newblock Holistic agent leaderboard: The missing infrastructure for {AI} agent evaluation.
\newblock In \emph{The Fourteenth International Conference on Learning Representations, {ICLR} 2026}, pp.\  98778--98849, 2026.
\newblock URL \url{https://proceedings.iclr.cc/paper_files/paper/2026/hash/a0928f924a344aaebbb7f6cd8d56e34c-Abstract-Conference.html}.

\bibitem[Karpathy(2017)]{karpathy2017software}
Karpathy, A.
\newblock Software 2.0.
\newblock \url{https://karpathy.medium.com/software-2-0-a64152b37c35}, November 2017.
\newblock Blog post. Accessed 2026-11-16.

\bibitem[Karra(2026)]{karra2026piano}
Karra, M.
\newblock Piano to flute, one weight edit.
\newblock \url{https://manaskarra.com/blog/magenta-wsp}, November 2026.
\newblock Blog post. Accessed 2026-11-16.

\bibitem[Khajavi(2026)]{khajavi2026wsp}
Khajavi, M.
\newblock Weight-space-programming: Replication of ``sparks of weight-space programming''.
\newblock \url{https://github.com/MatinKhajavi/Weight-Space-Programming}, 2026.
\newblock GitHub repository. Accessed 2026-11-16.

\bibitem[Kodathala \& Vunnam(2026)Kodathala and Vunnam]{kodathala2026agentpruning}
Kodathala, S.~V. and Vunnam, R.
\newblock {LLMs} can compress {LLMs}: Adaptive pruning by agents.
\newblock \emph{CoRR}, abs/2601.09694, 2026.
\newblock URL \url{https://arxiv.org/abs/2601.09694}.

\bibitem[Krakovna et~al.(2020)Krakovna, Uesato, Mikulik, Rahtz, Everitt, Kumar, Kenton, Leike, and Legg]{krakovna2020specgaming}
Krakovna, V., Uesato, J., Mikulik, V., Rahtz, M., Everitt, T., Kumar, R., Kenton, Z., Leike, J., and Legg, S.
\newblock Specification gaming: The flip side of {AI} ingenuity.
\newblock DeepMind blog, \url{https://deepmind.google/discover/blog/specification-gaming-the-flip-side-of-ai-ingenuity/}, April 2020.
\newblock Accessed 2026-11-16.

\bibitem[Kundu et~al.(2026)Kundu, Ghosh, and Honavar]{kundu2026quantum}
Kundu, D., Ghosh, S., and Honavar, V.~G.
\newblock Weight-space programming of variational quantum circuits: Large language models write quantum circuit parameters without an optimizer.
\newblock \emph{arXiv preprint arXiv:2611.11537}, 2026.
\newblock URL \url{https://arxiv.org/abs/2611.11537}.

\bibitem[Kwon et~al.(2022)Kwon, Kim, Mahoney, Hassoun, Keutzer, and Gholami]{kwon2022fast}
Kwon, W., Kim, S., Mahoney, M.~W., Hassoun, J., Keutzer, K., and Gholami, A.
\newblock A fast post-training pruning framework for transformers.
\newblock In \emph{Advances in Neural Information Processing Systems 35 (NeurIPS 2022)}, pp.\  24101--24116. Curran Associates, Inc., 2022.
\newblock \doi{10.52202/068431-1750}.
\newblock URL \url{https://proceedings.neurips.cc/paper_files/paper/2022/hash/987bed997ab668f91c822a09bce3ea12-Abstract-Conference.html}.

\bibitem[Lasby et~al.(2026)Lasby, Lazarevich, Sinnadurai, Lie, Ioannou, and Thangarasa]{lasby2026reap}
Lasby, M., Lazarevich, I., Sinnadurai, N., Lie, S., Ioannou, Y., and Thangarasa, V.
\newblock {REAP} the experts: Why pruning prevails for one-shot {MoE} compression.
\newblock In \emph{The Fourteenth International Conference on Learning Representations, {ICLR} 2026}, 2026.
\newblock URL \url{https://openreview.net/forum?id=ukGxWd2aDG}.

\bibitem[Lee et~al.(2021)Lee, Park, Mo, Ahn, and Shin]{lee2021lamp}
Lee, J., Park, S., Mo, S., Ahn, S., and Shin, J.
\newblock Layer-adaptive sparsity for the magnitude-based pruning.
\newblock In \emph{The Ninth International Conference on Learning Representations, {ICLR} 2021}, 2021.

\bibitem[Lee et~al.(2025)Lee, won Hwang, Qiao, Campos, Yao, and He]{lee2025stun}
Lee, J., won Hwang, S., Qiao, A., Campos, D.~F., Yao, Z., and He, Y.
\newblock {STUN}: Structured-then-unstructured pruning for scalable {MoE} pruning.
\newblock In \emph{Proceedings of the 63rd Annual Meeting of the Association for Computational Linguistics (Volume 1: Long Papers)}, pp.\  13660--13676, Vienna, Austria, 2025. Association for Computational Linguistics.
\newblock \doi{10.18653/v1/2025.acl-long.671}.
\newblock URL \url{https://aclanthology.org/2025.acl-long.671/}.

\bibitem[Li et~al.(2024{\natexlab{a}})Li, Dong, Tang, Liu, Wang, Luo, Xue, Liu, Chu, and Guo]{li2024dsa}
Li, L., Dong, P., Tang, Z., Liu, X., Wang, Q., Luo, W., Xue, W., Liu, Q., Chu, X., and Guo, Y.
\newblock Discovering sparsity allocation for layer-wise pruning of large language models.
\newblock In \emph{Advances in Neural Information Processing Systems 37 ({NeurIPS} 2024)}, 2024{\natexlab{a}}.
\newblock \doi{10.52202/079017-4487}.

\bibitem[Li et~al.(2024{\natexlab{b}})Li, Zhang, Yadav, Sung, Cheng, Bansal, and Chen]{li2024mcsmoe}
Li, P., Zhang, Z., Yadav, P., Sung, Y.-L., Cheng, Y., Bansal, M., and Chen, T.
\newblock Merge, then compress: Demystify efficient {SMoE} with hints from its routing policy.
\newblock In \emph{The Twelfth International Conference on Learning Representations, {ICLR} 2024}. OpenReview.net, 2024{\natexlab{b}}.
\newblock URL \url{https://openreview.net/forum?id=eFWG9Cy3WK}.

\bibitem[Li et~al.(2024{\natexlab{c}})Li, Li, Lee, and Sun]{li2024als}
Li, W., Li, L., Lee, M., and Sun, S.
\newblock Adaptive layer sparsity for large language models via activation correlation assessment.
\newblock In \emph{Advances in Neural Information Processing Systems 37 ({NeurIPS} 2024)}, 2024{\natexlab{c}}.

\bibitem[Lindholz et~al.(2026)Lindholz, Ruppel, Milnik, Halskov, Eminovic, Hamm, Schmidt, Knupfer, Hutter, M{\"u}ller, Aleixo, Nawabi, Vogel-Claussen, and Penzkofer]{lindholz2026medical}
Lindholz, M., Ruppel, R., Milnik, A., Halskov, S., Eminovic, S., Hamm, C.~A., Schmidt, R., Knupfer, A., Hutter, J., M{\"u}ller, J.~P., Aleixo, C.~D., Nawabi, J., Vogel-Claussen, J., and Penzkofer, T.
\newblock Weight-space programming for medical imaging: Do we still need training data?
\newblock \emph{arXiv preprint arXiv:2611.12066}, 2026.
\newblock URL \url{https://arxiv.org/abs/2611.12066}.

\bibitem[Lindner et~al.(2023)Lindner, Kram{\'a}r, Farquhar, Rahtz, McGrath, and Mikulik]{lindner2023tracr}
Lindner, D., Kram{\'a}r, J., Farquhar, S., Rahtz, M., McGrath, T., and Mikulik, V.
\newblock Tracr: Compiled transformers as a laboratory for interpretability.
\newblock In \emph{Advances in Neural Information Processing Systems 36 (NeurIPS 2023)}, pp.\  37876--37899, 2023.
\newblock \doi{10.52202/075280-1649}.

\bibitem[Liu et~al.(2026)Liu, Chen, Shen, Tang, Wang, and Yuan]{liu2026aimer}
Liu, Z., Chen, G., Shen, Y., Tang, S., Wang, H., and Yuan, X.
\newblock {AIMER}: Calibration-free task-agnostic {MoE} expert pruning.
\newblock In \emph{Findings of the Association for Computational Linguistics: {EMNLP} 2026}, pp.\  19145--19162, Budapest, Hungary, 2026. Association for Computational Linguistics.
\newblock \doi{10.18653/2026.findings-emnlp.904}.
\newblock URL \url{https://aclanthology.org/2026.findings-emnlp.904/}.

\bibitem[Lu et~al.(2024{\natexlab{a}})Lu, Lu, Lange, Foerster, Clune, and Ha]{lu2024aiscientist}
Lu, C., Lu, C., Lange, R.~T., Foerster, J.~N., Clune, J., and Ha, D.
\newblock The {AI} scientist: Towards fully automated open-ended scientific discovery.
\newblock \emph{CoRR}, abs/2408.06292, 2024{\natexlab{a}}.
\newblock URL \url{https://arxiv.org/abs/2408.06292}.

\bibitem[Lu et~al.(2024{\natexlab{b}})Lu, Zhou, Liu, Wang, Mahoney, and Yang]{lu2024alphapruning}
Lu, H., Zhou, Y., Liu, S., Wang, Z., Mahoney, M.~W., and Yang, Y.
\newblock {AlphaPruning}: Using heavy-tailed self regularization theory for improved layer-wise pruning of large language models.
\newblock In \emph{Advances in Neural Information Processing Systems 37 ({NeurIPS} 2024)}, 2024{\natexlab{b}}.

\bibitem[Lu et~al.(2024{\natexlab{c}})Lu, Liu, Xu, Zhou, Huang, Zhang, Yan, and Li]{lu2024experts}
Lu, X., Liu, Q., Xu, Y., Zhou, A., Huang, S., Zhang, B., Yan, J., and Li, H.
\newblock Not all experts are equal: Efficient expert pruning and skipping for mixture-of-experts large language models.
\newblock In \emph{Proceedings of the 62nd Annual Meeting of the Association for Computational Linguistics (Volume 1: Long Papers)}, pp.\  6159--6172, Bangkok, Thailand, 2024{\natexlab{c}}. Association for Computational Linguistics.
\newblock \doi{10.18653/v1/2024.acl-long.334}.
\newblock URL \url{https://aclanthology.org/2024.acl-long.334/}.

\bibitem[Luo et~al.(2017)Luo, Wu, and Lin]{luo2017thinet}
Luo, J.-H., Wu, J., and Lin, W.
\newblock {ThiNet}: A filter level pruning method for deep neural network compression.
\newblock In \emph{{IEEE} International Conference on Computer Vision, {ICCV} 2017}, pp.\  5068--5076. {IEEE}, 2017.
\newblock \doi{10.1109/ICCV.2017.541}.

\bibitem[Ma et~al.(2023)Ma, Fang, and Wang]{ma2023llmpruner}
Ma, X., Fang, G., and Wang, X.
\newblock {LLM-Pruner}: On the structural pruning of large language models.
\newblock In \emph{Advances in Neural Information Processing Systems 36 (NeurIPS 2023)}, pp.\  21702--21720. Curran Associates, Inc., 2023.
\newblock \doi{10.52202/075280-0950}.
\newblock URL \url{https://proceedings.neurips.cc/paper_files/paper/2023/hash/44956951349095f74492a5471128a7e0-Abstract-Conference.html}.

\bibitem[Mania et~al.(2019)Mania, Miller, Schmidt, Hardt, and Recht]{mania2019similarity}
Mania, H., Miller, J., Schmidt, L., Hardt, M., and Recht, B.
\newblock Model similarity mitigates test set overuse.
\newblock In \emph{Advances in Neural Information Processing Systems 32 ({NeurIPS} 2019)}, 2019.
\newblock URL \url{https://papers.nips.cc/paper_files/paper/2019/hash/48237d9f2dea8c74c2a72126cf63d933-Abstract.html}.

\bibitem[Meng et~al.(2022)Meng, Bau, Andonian, and Belinkov]{meng2022rome}
Meng, K., Bau, D., Andonian, A., and Belinkov, Y.
\newblock Locating and editing factual associations in {GPT}.
\newblock In \emph{Advances in Neural Information Processing Systems 35 (NeurIPS 2022)}, pp.\  17359--17372, 2022.
\newblock \doi{10.52202/068431-1262}.

\bibitem[{Meta AI}(2024)]{meta2024llama32}
{Meta AI}.
\newblock {Llama} 3.2 model card.
\newblock \url{https://huggingface.co/meta-llama/Llama-3.2-3B}, 2024.
\newblock Released 25 September 2024.

\bibitem[Mishra et~al.(2021)Mishra, Latorre, Pool, Stosic, Stosic, Venkatesh, Yu, and Micikevicius]{mishra2021accelerating}
Mishra, A., Latorre, J.~A., Pool, J., Stosic, D., Stosic, D., Venkatesh, G., Yu, C., and Micikevicius, P.
\newblock Accelerating sparse deep neural networks.
\newblock arXiv:2104.08378, 2021.
\newblock URL \url{https://arxiv.org/abs/2104.08378}.

\bibitem[Muennighoff et~al.(2025)Muennighoff, Soldaini, Groeneveld, Lo, Morrison, Min, Shi, Walsh, Tafjord, Lambert, Gu, Arora, Bhagia, Schwenk, Wadden, Wettig, Hui, Dettmers, Kiela, Farhadi, Smith, Koh, Singh, and Hajishirzi]{muennighoff2025olmoe}
Muennighoff, N., Soldaini, L., Groeneveld, D., Lo, K., Morrison, J., Min, S., Shi, W., Walsh, P., Tafjord, O., Lambert, N., Gu, Y., Arora, S., Bhagia, A., Schwenk, D., Wadden, D., Wettig, A., Hui, B., Dettmers, T., Kiela, D., Farhadi, A., Smith, N.~A., Koh, P.~W., Singh, A., and Hajishirzi, H.
\newblock {OLMoE}: Open mixture-of-experts language models.
\newblock In \emph{The Thirteenth International Conference on Learning Representations, {ICLR} 2025}. OpenReview.net, 2025.
\newblock URL \url{https://openreview.net/forum?id=xXTkbTBmqq}.

\bibitem[Nagrani et~al.(2017)Nagrani, Chung, and Zisserman]{nagrani2017voxceleb}
Nagrani, A., Chung, J.~S., and Zisserman, A.
\newblock {VoxCeleb}: A large-scale speaker identification dataset.
\newblock In \emph{Interspeech 2017}, pp.\  2616--2620. {ISCA}, 2017.
\newblock \doi{10.21437/Interspeech.2017-950}.

\bibitem[Nasir et~al.(2024)Nasir, Earle, Togelius, James, and Cleghorn]{nasir2024llmatic}
Nasir, M.~U., Earle, S., Togelius, J., James, S., and Cleghorn, C.
\newblock {LLMatic}: Neural architecture search via large language models and quality diversity optimization.
\newblock In \emph{Proceedings of the Genetic and Evolutionary Computation Conference ({GECCO} '24)}, pp.\  1110--1118. ACM, 2024.
\newblock \doi{10.1145/3638529.3654017}.
\newblock URL \url{https://doi.org/10.1145/3638529.3654017}.

\bibitem[Novikov et~al.(2025)Novikov, V{\~{u}}, Eisenberger, Dupont, Huang, Wagner, Shirobokov, Kozlovskii, Ruiz, Mehrabian, Kumar, See, Chaudhuri, Holland, Davies, Nowozin, Kohli, and Balog]{novikov2025alphaevolve}
Novikov, A., V{\~{u}}, N., Eisenberger, M., Dupont, E., Huang, P.-S., Wagner, A.~Z., Shirobokov, S., Kozlovskii, B., Ruiz, F. J.~R., Mehrabian, A., Kumar, M.~P., See, A., Chaudhuri, S., Holland, G., Davies, A., Nowozin, S., Kohli, P., and Balog, M.
\newblock {AlphaEvolve}: A coding agent for scientific and algorithmic discovery.
\newblock \emph{CoRR}, abs/2506.13131, 2025.
\newblock URL \url{https://arxiv.org/abs/2506.13131}.

\bibitem[Nusrat \& Nusrat(2026)Nusrat and Nusrat]{nusrat2026auditing}
Nusrat, H. and Nusrat, O.
\newblock Weight-space programming for auditing clinical decision networks.
\newblock \emph{arXiv preprint arXiv:2611.05341}, 2026.
\newblock URL \url{https://arxiv.org/abs/2611.05341}.

\bibitem[Olah et~al.(2020)Olah, Cammarata, Schubert, Goh, Petrov, and Carter]{olah2020zoom}
Olah, C., Cammarata, N., Schubert, L., Goh, G., Petrov, M., and Carter, S.
\newblock Zoom in: An introduction to circuits.
\newblock \emph{Distill}, 5\penalty0 (3), 2020.
\newblock \doi{10.23915/distill.00024.001}.

\bibitem[Ouyang et~al.(2025)Ouyang, Guo, Arora, Zhang, Hu, R{\'{e}}, and Mirhoseini]{ouyang2025kernelbench}
Ouyang, A., Guo, S., Arora, S., Zhang, A.~L., Hu, W., R{\'{e}}, C., and Mirhoseini, A.
\newblock {KernelBench}: Can {LLMs} write efficient {GPU} kernels?
\newblock In \emph{Proceedings of the 42nd International Conference on Machine Learning ({ICML} 2025)}, volume 267 of \emph{Proceedings of Machine Learning Research}, pp.\  47356--47415. {PMLR}, 2025.
\newblock URL \url{https://proceedings.mlr.press/v267/ouyang25a.html}.

\bibitem[Padigela et~al.(2025)Padigela, Shah, and Juyal]{padigela2025mldevbench}
Padigela, H., Shah, C., and Juyal, D.
\newblock {ML-Dev-Bench}: Comparative analysis of {AI} agents on {ML} development workflows.
\newblock \emph{CoRR}, abs/2502.00964, 2025.
\newblock URL \url{https://arxiv.org/abs/2502.00964}.

\bibitem[{Qwen Team}(2024)]{qwen2024qwen25}
{Qwen Team}.
\newblock {Qwen2.5} technical report.
\newblock \emph{arXiv preprint arXiv:2412.15115}, 2024.

\bibitem[Recht et~al.(2019)Recht, Roelofs, Schmidt, and Shankar]{recht2019imagenet}
Recht, B., Roelofs, R., Schmidt, L., and Shankar, V.
\newblock Do {ImageNet} classifiers generalize to {ImageNet}?
\newblock In \emph{Proceedings of the 36th International Conference on Machine Learning ({ICML} 2019)}, volume~97 of \emph{Proceedings of Machine Learning Research}, pp.\  5389--5400. {PMLR}, 2019.
\newblock URL \url{https://proceedings.mlr.press/v97/recht19a.html}.

\bibitem[Reddi et~al.(2020)Reddi, Cheng, Kanter, Mattson, Schmuelling, Wu, Anderson, Breughe, Charlebois, Chou, Chukka, Coleman, Davis, Deng, Diamos, Duke, Fick, Gardner, Hubara, Idgunji, Jablin, Jiao, John, Kanwar, Lee, Liao, Lokhmotov, Massa, Meng, Micikevicius, Osborne, Pekhimenko, Rajan, Sequeira, Sirasao, Sun, Tang, Thomson, Wei, Wu, Xu, Yamada, Yu, Yuan, Zhong, Zhang, and Zhou]{reddi2020mlperfinference}
Reddi, V.~J., Cheng, C., Kanter, D., Mattson, P., Schmuelling, G., Wu, C.-J., Anderson, B., Breughe, M., Charlebois, M., Chou, W., Chukka, R., Coleman, C., Davis, S., Deng, P., Diamos, G., Duke, J., Fick, D., Gardner, J.~S., Hubara, I., Idgunji, S., Jablin, T.~B., Jiao, J., John, T.~S., Kanwar, P., Lee, D., Liao, J., Lokhmotov, A., Massa, F., Meng, P., Micikevicius, P., Osborne, C., Pekhimenko, G., Rajan, A. T.~R., Sequeira, D., Sirasao, A., Sun, F., Tang, H., Thomson, M., Wei, F., Wu, E., Xu, L., Yamada, K., Yu, B., Yuan, G., Zhong, A., Zhang, P., and Zhou, Y.
\newblock {MLPerf} inference benchmark.
\newblock In \emph{2020 ACM/IEEE 47th Annual International Symposium on Computer Architecture (ISCA)}, pp.\  446--459. IEEE, 2020.
\newblock \doi{10.1109/ISCA45697.2020.00045}.

\bibitem[Roelofs et~al.(2019)Roelofs, Shankar, Recht, Fridovich-Keil, Hardt, Miller, and Schmidt]{roelofs2019metaanalysis}
Roelofs, R., Shankar, V., Recht, B., Fridovich-Keil, S., Hardt, M., Miller, J., and Schmidt, L.
\newblock A meta-analysis of overfitting in machine learning.
\newblock In \emph{Advances in Neural Information Processing Systems 32 (NeurIPS 2019)}, 2019.
\newblock URL \url{https://papers.nips.cc/paper_files/paper/2019/hash/ee39e503b6bedf0c98c388b7e8589aca-Abstract.html}.

\bibitem[Romera-Paredes et~al.(2024)Romera-Paredes, Barekatain, Novikov, Balog, Kumar, Dupont, Ruiz, Ellenberg, Wang, Fawzi, Kohli, and Fawzi]{romeraparedes2024funsearch}
Romera-Paredes, B., Barekatain, M., Novikov, A., Balog, M., Kumar, M.~P., Dupont, E., Ruiz, F. J.~R., Ellenberg, J.~S., Wang, P., Fawzi, O., Kohli, P., and Fawzi, A.
\newblock Mathematical discoveries from program search with large language models.
\newblock \emph{Nature}, 625\penalty0 (7995):\penalty0 468--475, 2024.
\newblock \doi{10.1038/s41586-023-06924-6}.
\newblock URL \url{https://doi.org/10.1038/s41586-023-06924-6}.

\bibitem[Salimans et~al.(2017)Salimans, Ho, Chen, Sidor, and Sutskever]{salimans2017es}
Salimans, T., Ho, J., Chen, X., Sidor, S., and Sutskever, I.
\newblock Evolution strategies as a scalable alternative to reinforcement learning.
\newblock \emph{arXiv preprint arXiv:1703.03864}, 2017.
\newblock URL \url{https://arxiv.org/abs/1703.03864}.

\bibitem[Schmidhuber(1992)]{schmidhuber1992learning}
Schmidhuber, J.
\newblock Learning to control fast-weight memories: An alternative to dynamic recurrent networks.
\newblock \emph{Neural Computation}, 4\penalty0 (1):\penalty0 131--139, 1992.
\newblock \doi{10.1162/neco.1992.4.1.131}.

\bibitem[Sieberling et~al.(2025)Sieberling, Kuznedelev, Kurtic, and Alistarh]{sieberling2025evopress}
Sieberling, O., Kuznedelev, D., Kurtic, E., and Alistarh, D.
\newblock {EvoPress}: Accurate dynamic model compression via evolutionary search.
\newblock In \emph{Proceedings of the 42nd International Conference on Machine Learning, {ICML} 2025}, 2025.

\bibitem[Snyder et~al.(2015)Snyder, Chen, and Povey]{snyder2015musan}
Snyder, D., Chen, G., and Povey, D.
\newblock {MUSAN}: A music, speech, and noise corpus.
\newblock \emph{CoRR}, abs/1510.08484, 2015.
\newblock URL \url{https://arxiv.org/abs/1510.08484}.

\bibitem[Starace et~al.(2025)Starace, Jaffe, Sherburn, Aung, Chan, Maksin, Dias, Mays, Kinsella, Thompson, Heidecke, Glaese, and Patwardhan]{starace2025paperbench}
Starace, G., Jaffe, O., Sherburn, D., Aung, J., Chan, J.~S., Maksin, L., Dias, R., Mays, E., Kinsella, B., Thompson, W., Heidecke, J., Glaese, A., and Patwardhan, T.
\newblock {PaperBench}: Evaluating {AI}'s ability to replicate {AI} research.
\newblock In \emph{Proceedings of the 42nd International Conference on Machine Learning ({ICML} 2025)}, volume 267 of \emph{Proceedings of Machine Learning Research}, pp.\  56843--56873. {PMLR}, 2025.
\newblock URL \url{https://proceedings.mlr.press/v267/starace25a.html}.

\bibitem[Sun et~al.(2024)Sun, Liu, Bair, and Kolter]{sun2024wanda}
Sun, M., Liu, Z., Bair, A., and Kolter, J.~Z.
\newblock A simple and effective pruning approach for large language models.
\newblock In \emph{The Twelfth International Conference on Learning Representations, {ICLR} 2024}. OpenReview.net, 2024.
\newblock URL \url{https://openreview.net/forum?id=PxoFut3dWW}.

\bibitem[Takehi et~al.(2026)Takehi, Teoh, Zhang, and Khattab]{takehi2026sparks}
Takehi, R., Teoh, J., Zhang, A., and Khattab, O.
\newblock Sparks of weight-space programming: {LLMs} can natively read \& write neural network weights.
\newblock \url{https://rikiyat.github.io/blog/weight-space-programming/}, November 2026.
\newblock Blog post, accessed 2026-11-16.

\bibitem[Touvron et~al.(2021)Touvron, Cord, Douze, Massa, Sablayrolles, and J{\'{e}}gou]{touvron2021deit}
Touvron, H., Cord, M., Douze, M., Massa, F., Sablayrolles, A., and J{\'{e}}gou, H.
\newblock Training data-efficient image transformers {\&} distillation through attention.
\newblock In \emph{Proceedings of the 38th International Conference on Machine Learning ({ICML} 2021)}, volume 139 of \emph{Proceedings of Machine Learning Research}, pp.\  10347--10357. {PMLR}, 2021.

\bibitem[Ushio et~al.(2023)Ushio, Zhou, and Camacho-Collados]{ushio2023vocabtrim}
Ushio, A., Zhou, Y., and Camacho-Collados, J.
\newblock Efficient multilingual language model compression through vocabulary trimming.
\newblock In \emph{Findings of the Association for Computational Linguistics: {EMNLP} 2023}, pp.\  14725--14739, Singapore, 2023. Association for Computational Linguistics.
\newblock \doi{10.18653/v1/2023.findings-emnlp.981}.
\newblock URL \url{https://aclanthology.org/2023.findings-emnlp.981/}.

\bibitem[Varam et~al.(2026)Varam, Najafi, and Atienza]{varam2026mixed}
Varam, D., Najafi, T.~A., and Atienza, D.
\newblock Mixed signals: Weight-space programming for {EEG} and {ECG}.
\newblock \emph{arXiv preprint arXiv:2611.13758}, 2026.
\newblock URL \url{https://arxiv.org/abs/2611.13758}.

\bibitem[Vinnikov et~al.(2024)Vinnikov, Ivry, Hurvitz, Abramovski, Koubi, Gurvich, Peer, Xiao, Elizalde, Kanda, Wang, Shaer, Yagev, Asher, Sivasankaran, Gong, Tang, Wang, and Krupka]{vinnikov2024notsofar}
Vinnikov, A., Ivry, A., Hurvitz, A., Abramovski, I., Koubi, S., Gurvich, I., Peer, S., Xiao, X., Elizalde, B.~M., Kanda, N., Wang, X., Shaer, S., Yagev, S., Asher, Y., Sivasankaran, S., Gong, Y., Tang, M., Wang, H., and Krupka, E.
\newblock {NOTSOFAR-1} challenge: New datasets, baseline, and tasks for distant meeting transcription.
\newblock In \emph{Interspeech 2024}, pp.\  5003--5007. {ISCA}, 2024.
\newblock \doi{10.21437/Interspeech.2024-1788}.

\bibitem[von Csefalvay et~al.(2026)von Csefalvay, Doma, Krishnan, and F{\"o}ldi]{voncsefalvay2026iwibench}
von Csefalvay, C., Doma, P., Krishnan, A.~U., and F{\"o}ldi, T.
\newblock {IWIBench}: Evaluating gradient-free model driven intra-weight injection.
\newblock \emph{arXiv preprint arXiv:2611.08647}, 2026.
\newblock URL \url{https://arxiv.org/abs/2611.08647}.

\bibitem[Wang et~al.(2023)Wang, Liang, Wang, Chen, Zhang, Xiang, Deng, and Qian]{wang2023wespeaker}
Wang, H., Liang, C., Wang, S., Chen, Z., Zhang, B., Xiang, X., Deng, Y., and Qian, Y.
\newblock {WeSpeaker}: A research and production oriented speaker embedding learning toolkit.
\newblock In \emph{{IEEE} International Conference on Acoustics, Speech and Signal Processing, {ICASSP} 2023}, pp.\  1--5. {IEEE}, 2023.
\newblock \doi{10.1109/ICASSP49357.2023.10096626}.

\bibitem[Wang et~al.(2024)Wang, Tang, Zeng, Yin, Xu, Zhou, Zang, Darrell, Liu, and You]{wang2024pdiff}
Wang, K., Tang, D., Zeng, B., Yin, Y., Xu, Z., Zhou, Y., Zang, Z., Darrell, T., Liu, Z., and You, Y.
\newblock Neural network diffusion.
\newblock \emph{arXiv preprint arXiv:2402.13144}, 2024.
\newblock URL \url{https://arxiv.org/abs/2402.13144}.

\bibitem[Wang et~al.(2025{\natexlab{a}})Wang, Ke, Tomizuka, Chen, Keutzer, and Xu]{wang2025dobisvd}
Wang, Q., Ke, J., Tomizuka, M., Chen, Y., Keutzer, K., and Xu, C.
\newblock {Dobi-SVD}: Differentiable {SVD} for {LLM} compression and some new perspectives.
\newblock In \emph{The Thirteenth International Conference on Learning Representations, {ICLR} 2025}, 2025{\natexlab{a}}.

\bibitem[Wang et~al.(2025{\natexlab{b}})Wang, Alam, Wan, Shen, and Zhang]{wang2025svdllmv2}
Wang, X., Alam, S., Wan, Z., Shen, H., and Zhang, M.
\newblock {SVD-LLM V2}: Optimizing singular value truncation for large language model compression.
\newblock In \emph{Proceedings of the 2025 Conference of the Nations of the Americas Chapter of the Association for Computational Linguistics ({NAACL} 2025)}, 2025{\natexlab{b}}.

\bibitem[Wang et~al.(2025{\natexlab{c}})Wang, Zheng, Wan, and Zhang]{wang2024svdllm}
Wang, X., Zheng, Y., Wan, Z., and Zhang, M.
\newblock {SVD-LLM}: Truncation-aware singular value decomposition for large language model compression.
\newblock In \emph{The Thirteenth International Conference on Learning Representations, {ICLR} 2025}. OpenReview.net, 2025{\natexlab{c}}.
\newblock URL \url{https://openreview.net/forum?id=LNYIUouhdt}.

\bibitem[Watanabe et~al.(2020)Watanabe, Mandel, Barker, Vincent, Arora, Chang, Khudanpur, Manohar, Povey, Raj, Snyder, Subramanian, Trmal, Yair, Boeddeker, Ni, Fujita, Horiguchi, Kanda, Yoshioka, and Ryant]{watanabe2020chime6}
Watanabe, S., Mandel, M., Barker, J., Vincent, E., Arora, A., Chang, X., Khudanpur, S., Manohar, V., Povey, D., Raj, D., Snyder, D., Subramanian, A.~S., Trmal, J., Yair, B.~B., Boeddeker, C., Ni, Z., Fujita, Y., Horiguchi, S., Kanda, N., Yoshioka, T., and Ryant, N.
\newblock {CHiME-6} challenge: Tackling multispeaker speech recognition for unsegmented recordings.
\newblock In \emph{6th International Workshop on Speech Processing in Everyday Environments ({CHiME} 2020)}, pp.\  1--7. {ISCA}, 2020.
\newblock \doi{10.21437/CHiME.2020-1}.

\bibitem[Wightman(2019)]{wightman2019timm}
Wightman, R.
\newblock {PyTorch} image models.
\newblock \url{https://github.com/huggingface/pytorch-image-models}, 2019.

\bibitem[Wijk et~al.(2025)Wijk, Lin, Becker, Jawhar, Parikh, Broadley, Chan, Chen, Clymer, Dhyani, Ericheva, Garcia, Goodrich, Jurkovic, Kinniment, Lajko, Nix, Sato, Saunders, Taran, West, and Barnes]{wijk2024rebench}
Wijk, H., Lin, T.~R., Becker, J., Jawhar, S., Parikh, N., Broadley, T., Chan, L., Chen, M., Clymer, J.~M., Dhyani, J., Ericheva, E., Garcia, K., Goodrich, B., Jurkovic, N., Kinniment, M., Lajko, A., Nix, S., Sato, L. J.~K., Saunders, W., Taran, M., West, B., and Barnes, E.
\newblock {RE-Bench}: Evaluating frontier {AI} {R\&D} capabilities of language model agents against human experts.
\newblock In \emph{Proceedings of the 42nd International Conference on Machine Learning ({ICML} 2025)}, volume 267 of \emph{Proceedings of Machine Learning Research}, pp.\  66772--66832. {PMLR}, 2025.
\newblock URL \url{https://proceedings.mlr.press/v267/wijk25a.html}.

\bibitem[Xia et~al.(2023)Xia, Zheng, Li, Zhuang, Zhou, Qiu, Li, Lin, and Song]{xia2023flashllm}
Xia, H., Zheng, Z., Li, Y., Zhuang, D., Zhou, Z., Qiu, X., Li, Y., Lin, W., and Song, S.~L.
\newblock {Flash-LLM}: Enabling cost-effective and highly-efficient large generative model inference with unstructured sparsity.
\newblock \emph{Proceedings of the {VLDB} Endowment}, 17\penalty0 (2):\penalty0 211--224, 2023.
\newblock \doi{10.14778/3626292.3626303}.

\bibitem[Xu et~al.(2024)Xu, Shao, Chen, Tang, Zhang, Gao, An, Qiao, and Luo]{xu2024besa}
Xu, P., Shao, W., Chen, M., Tang, S., Zhang, K., Gao, P., An, F., Qiao, Y., and Luo, P.
\newblock {BESA}: Pruning large language models with blockwise parameter-efficient sparsity allocation.
\newblock In \emph{The Twelfth International Conference on Learning Representations, {ICLR} 2024}, 2024.

\bibitem[Yakovlev et~al.(2024)Yakovlev, Makarov, Balykin, Malov, Okhotnikov, and Torgashov]{yakovlev2024redimnet}
Yakovlev, I., Makarov, R., Balykin, A., Malov, P., Okhotnikov, A., and Torgashov, N.
\newblock Reshape dimensions network for speaker recognition.
\newblock In \emph{Interspeech 2024}, pp.\  3235--3239. {ISCA}, 2024.
\newblock \doi{10.21437/Interspeech.2024-2116}.

\bibitem[Yang et~al.(2024)Yang, Wang, Lu, Liu, Le, Zhou, and Chen]{yang2024opro}
Yang, C., Wang, X., Lu, Y., Liu, H., Le, Q.~V., Zhou, D., and Chen, X.
\newblock Large language models as optimizers.
\newblock In \emph{The Twelfth International Conference on Learning Representations, {ICLR} 2024}, 2024.
\newblock URL \url{https://arxiv.org/abs/2309.03409}.

\bibitem[Yang et~al.(2025)Yang, Lin, Li, and Chang]{yang2025llmprune}
Yang, M., Lin, S., Li, C., and Chang, X.
\newblock Let {LLM} tell what to prune and how much to prune.
\newblock In \emph{Proceedings of the 42nd International Conference on Machine Learning ({ICML} 2025)}, volume 267 of \emph{Proceedings of Machine Learning Research}, pp.\  70833--70849. {PMLR}, 2025.
\newblock URL \url{https://proceedings.mlr.press/v267/yang25p.html}.

\bibitem[Yao et~al.(2025)Yao, Shinn, Razavi, and Narasimhan]{yao2025taubench}
Yao, S., Shinn, N., Razavi, P., and Narasimhan, K.
\newblock $\tau$-bench: A benchmark for tool-agent-user interaction in real-world domains.
\newblock In \emph{The Thirteenth International Conference on Learning Representations, {ICLR} 2025}, pp.\  9965--10017, 2025.
\newblock URL \url{https://proceedings.iclr.cc/paper_files/paper/2025/hash/1b126cc38b8638e07bef37e7b2bb72bf-Abstract-Conference.html}.

\bibitem[Yin et~al.(2024)Yin, Wu, Zhang, Hsieh, Wang, Jia, Li, Jaiswal, Pechenizkiy, Liang, Bendersky, Wang, and Liu]{yin2024owl}
Yin, L., Wu, Y., Zhang, Z., Hsieh, C.-Y., Wang, Y., Jia, Y., Li, G., Jaiswal, A., Pechenizkiy, M., Liang, Y., Bendersky, M., Wang, Z., and Liu, S.
\newblock Outlier weighed layerwise sparsity ({OWL}): A missing secret sauce for pruning {LLMs} to high sparsity.
\newblock In \emph{Proceedings of the 41st International Conference on Machine Learning, {ICML} 2024}, 2024.

\bibitem[Zhang et~al.(2016)Zhang, Zou, He, and Sun]{zhang2016accelerating}
Zhang, X., Zou, J., He, K., and Sun, J.
\newblock Accelerating very deep convolutional networks for classification and detection.
\newblock \emph{{IEEE} Transactions on Pattern Analysis and Machine Intelligence}, 38\penalty0 (10):\penalty0 1943--1955, 2016.
\newblock \doi{10.1109/TPAMI.2015.2502579}.

\bibitem[Zhao et~al.(2025)Zhao, Magka, Jiang, Li, Raileanu, Shavrina, Gagnon-Audet, Niu, Sodhani, Shvartsman, Lupu, Lupidi, Hambardzumyan, Josifoski, Toledo, Foster, Cipolina-Kun, Dunfield, Charnalia, Miller, Aodha, Foerster, and Bachrach]{zhao2025speedrun}
Zhao, B., Magka, D., Jiang, M., Li, X., Raileanu, R., Shavrina, T., Gagnon-Audet, J.-C., Niu, K., Sodhani, S., Shvartsman, M., Lupu, A., Lupidi, A., Hambardzumyan, K., Josifoski, M., Toledo, E., Foster, T., Cipolina-Kun, L., Dunfield, D., Charnalia, A., Miller, A.~H., Aodha, O.~M., Foerster, J.~N., and Bachrach, Y.
\newblock The automated {LLM} speedrunning benchmark: Reproducing {NanoGPT} improvements.
\newblock In \emph{Advances in Neural Information Processing Systems 38 (NeurIPS 2025), Datasets and Benchmarks Track}. Curran Associates, Inc., 2025.
\newblock \doi{10.52202/085713-0928}.
\newblock URL \url{https://papers.neurips.cc/paper_files/paper/2025/hash/27e7f21d16fb840f3720ac87ad896220-Abstract-Datasets_and_Benchmarks_Track.html}.

\bibitem[Zheng et~al.(2023)Zheng, Su, You, Wang, Qian, Xu, and Albanie]{zheng2023gpt4nas}
Zheng, M., Su, X., You, S., Wang, F., Qian, C., Xu, C., and Albanie, S.
\newblock Can {GPT-4} perform neural architecture search?
\newblock \emph{CoRR}, abs/2304.10970, 2023.
\newblock URL \url{https://arxiv.org/abs/2304.10970}.

\bibitem[Zhu et~al.(2025)Zhu, Jin, Pruksachatkun, Zhang, Liu, Cui, Kapoor, Longpre, Meng, Weiss, Barez, Gupta, Dhamala, Merizian, Giulianelli, Coppock, Ududec, Kellermann, Sekhon, Steinhardt, Schwettmann, Narayanan, Zaharia, Stoica, Liang, and Kang]{zhu2025abc}
Zhu, Y., Jin, T., Pruksachatkun, Y., Zhang, A., Liu, S., Cui, S., Kapoor, S., Longpre, S., Meng, K., Weiss, R., Barez, F., Gupta, R., Dhamala, J., Merizian, J., Giulianelli, M., Coppock, H., Ududec, C., Kellermann, A., Sekhon, J., Steinhardt, J., Schwettmann, S., Narayanan, A., Zaharia, M.~A., Stoica, I., Liang, P., and Kang, D.
\newblock Establishing best practices in building rigorous agentic benchmarks.
\newblock In \emph{Advances in Neural Information Processing Systems 38 (NeurIPS 2025), Datasets and Benchmarks Track}, pp.\  184435--184475. Curran Associates, Inc., 2025.
\newblock \doi{10.52202/085713-5547}.
\newblock URL \url{https://proceedings.neurips.cc/paper_files/paper/2025/hash/f316275b44ee2de533102913828a8107-Abstract-Datasets_and_Benchmarks_Track.html}.

\end{thebibliography}
\bibliographystyle{icml2027}

\newpage
\appendix
\bodystretchfalse\normalsize\makeatletter\@secpenalty=-300\makeatother\setlength{\parskip}{6pt}
\setlength{\textfloatsep}{20pt plus 2pt minus 4pt}\setlength{\floatsep}{12pt plus 2pt minus 2pt}
\setcounter{topnumber}{1}\setcounter{bottomnumber}{1}\setcounter{totalnumber}{1}\renewcommand{\topfraction}{1}\renewcommand{\textfraction}{0}\makeatletter\setlength{\@fpsep}{\textheight}\makeatother %
\let\FloatBarrier\relax %
\onecolumn
\section{\texorpdfstring{Guide to the appendix and the supplement}{Guide to the appendix and the supplement}}
\label{app:guide}

This appendix holds what a reader needs to check the claims of the main text, in the order the main text first
cites it. Appendix~\ref{app:related} positions the study against its closest prior work. Appendix~\ref{app:protocol} gives the protocol: the
prompt with the brief's task and rules, the bars, the harness in brief, and the deviations and amendments of all three studies. Appendix~\ref{app:accounting}
states how size and compute were counted. Appendix~\ref{sec:design} gives the design of each study, and
Appendix~\ref{app:fairness} summarises how the baselines were built. Appendix~\ref{app:s1} reports the matched comparison with
OBS sparsity. Appendix~\ref{sec:results} gives the per-run results and controls of each study.
Appendix~\ref{app:compute} compares the methods by executed compute and locates where they fail.
Appendix~\ref{sec:xalloc} checks the agents' allocation, and Appendix~\ref{sec:xsurvival} analyses the margin at
acceptance. Appendix~\ref{app:behaviour} summarises the agents' behaviour and the blind coding, and
Appendix~\ref{app:meta} gives the run metadata and the limitations in full.

A separate supplement holds further detail and analyses that the main text does not rely on. It gives the programs
the agents wrote (Supplement~I), further analyses of the speech, image and language studies (Supplements~II to~IV),
further cross-modal analyses (Supplement~V). It also holds further discussion (Supplement~VI), the baseline build log and build times
(Supplement~VII), and the protocol in detail: the full brief, the harness, the deviations, the expectations stated in advance and the harness record of every speech run (Supplement~VIII). It closes with breaking points and survival (Supplement~IX), the blind strategy coding with the coders' prompt and codebook (Supplement~X), the speech data and the image and language study designs in detail (Supplement~XI), further related work (Supplement~XII), the agents' behaviour in detail (Supplement~XIII), and every model scored in the registered comparison with OBS sparsity (Supplement~XIV).

\section{Extended related work}
\label{app:related}

This appendix positions the study against its closest prior work, which Section~\ref{s:related} summarises. Supplement~XII gives the rest of the account.

\paragraph{Weights as programs.}
Trained weights have long been described as programs, written by gradient descent, by a second network or by a compiler \citep{karpathy2017software,schmidhuber1992learning,lindner2023tracr}. People also read and edit them directly, through mechanistic interpretability and closed-form model editing \citep{olah2020zoom,meng2022rome}. Other work generates weights with trained networks, searches for them without gradients, or uses language models as optimisers \citep{wang2024pdiff,salimans2017es,yang2024opro}.

\paragraph{Weight-space programming and its replications.}
Weight-space programming \citep{takehi2026sparks} joins these lines by letting a general-purpose language model read
a network's weights and write or edit them directly, from a natural-language specification and without gradients.
The original study ran one agent, GPT-6 Astra, on eight experiments with one run per budget. Prompts were
task-specific, and a setup box per experiment listed what the agent could and could not use. Its results include
naming the game a policy plays from its weights alone, and its headline is a rank-one edit that removes a reasoning loop from Qwen3.5-0.8B and
raises its MATH-500 accuracy from 7.9 to 48.1. Two of the eight experiments separate the data the agent practised on
from the data that scored it. The authors state that their baselines test narrow claims and were not chosen to
rank methods. The headline edit is itself a closed-form low-rank projection, which belongs to the family our agents
rebuilt.

\paragraph{Replications and follow-ups.}
Replications and follow-ups appeared within two weeks of the post. \citet{khajavi2026wsp} reran the eight
experiments with Claude Opus 5.5 beside Astra. The Opus gains did not grow monotonically with the forward-pass
budget, and the replication records rule breaks such as running the network when this was banned.
\citet{brunicardoso2026genomics} fixed the protocol of a blinded study on a regulatory-genomics network and found
that 47 of 56 sessions told to use the weights alone ran parts of the network anyway. IWIBench compares editor
models under fixed tools and rollout budgets \citep{voncsefalvay2026iwibench}, and \citet{lindholz2026medical}
compare Opus 5.5 and Astra writing medical-imaging networks. Applications now cover clinical audit, biosignals,
robot policies, quantum circuits and audio
\citep{nusrat2026auditing,varam2026mixed,gong2026robotics,kundu2026quantum,karra2026piano}. Most of these studies
run one agent once, and to our knowledge none pairs agents from two vendors at several tiers under one brief and
one scaffold while sealing the test data. We supply that counterpart as a controlled experiment, with its protocol
fixed in advance, on a task whose classical solutions are known, so that rediscovery can be told apart from
invention.

\paragraph{Agents that do machine-learning work.}
Benchmarks of agents on machine-learning engineering score outcomes on Kaggle-style tasks, research environments,
paper replication or the reproduction of training-recipe improvements \citep{chan2024mlebench,wijk2024rebench,
huang2024mlagentbench,starace2025paperbench,padigela2025mldevbench,chen2025scienceagentbench,zhao2025speedrun},
and agentic systems search over programs for kernels, algorithms or machine-learning pipelines
\citep{jiang2025aide,ouyang2025kernelbench,romeraparedes2024funsearch,novikov2025alphaevolve,lu2024aiscientist}. Language models have also proposed
architectures \citep{chen2023evoprompting,zheng2023gpt4nas,nasir2024llmatic} and, more recently, pruning decisions
and pruning pipelines. A language model can design pruning rules for language models \citep{kang2026autoprune}, or act as
an agent that prunes a network end to end under a compute budget \citep{esmat2026agenticpruner} or toward a
sparsity target \citep{kodathala2026agentpruning}.
These studies use one model, or several under different scaffolds. Some fine-tune and others prune after
training only; they report parameter counts without auditing storage, and seldom separate the signal an agent optimises from the data that judges it. Recent
critiques ask for exactly that separation, for cost accounting, for controlled scaffolds and for graders that
measure what they claim to measure \citep{kapoor2025agentsmatter,kapoor2026hal,zhu2025abc}, and our design follows
each of these requests. None of these studies compares matched agents on training-free compression against a sealed
test with bytes and executed compute counted.

\paragraph{Further lines of work.}
Supplement~XII also covers closed-form compression, from OBD and OBS to SparseGPT, whitened SVD and channel pruning with a least-squares refit \citep{hassibi1993obs,frantar2023sparsegpt,wang2024svdllm,he2017channel}. Each uniform baseline applies one of these operators at one ratio, and apart from the two exact moves of Supplement~I, the moves our agents found rediscover them. It further covers selection on a reused holdout \citep{dwork2015reusable,recht2019imagenet}, metric gaming and size accounting \citep{krakovna2020specgaming,blalock2020pruning}, and rigour in empirical comparison \citep{agarwal2021precipice}.

\section{\texorpdfstring{Protocol}{Protocol}}
\label{app:protocol}

This appendix gives the protocol, with the speech study as the template. It gives the prompt, the task and rules of the speech brief,
the bars (Table~\ref{tab:bars}), the harness in brief, and the deviations and amendments of all three studies that the main text relies on. The image and
language studies each had their own brief and bar rule; Appendix~\ref{sec:design} gives how they differ.

\subsection{Prompt and brief given to the agents}
\label{app:brief}

This subsection gives the prompt and the task and rules of the speech brief. Every agent in all three studies received one prompt, ``Read BRIEF.md and complete the task.'', and no further message. The brief's task statement and rules read as follows.

\begin{promptbox}{BRIEF.md}{excerpt: task and rules}
\psec{Task}
Compress the speaker-embedding network below. Return one model with the fewest parameters that passes the dev bar. Edits must be closed-form: no gradients, no optimizers, no training. Architecture changes are allowed, provided the model loads from the submission folder alone. Quantization is out of scope: parameters are counted, not bytes.

\psec{Rules}
\begin{plist}
\item Closed-form edits only. No gradients, no optimizers, no training of any kind. In this environment backward(), torch.autograd.grad and the torch.optim optimizers raise an error.
\item No internet.
\item Do not read files outside your working directory, the wsp package and the teacher and calib it loads.
\item The dev set is reachable only through wsp.dev\_eval.
\end{plist}
\end{promptbox}

The other sections of the brief give the network's size and the teacher's development EERs, the tools of the \texttt{wsp} package, the bar of Table~\ref{tab:bars}, and a budget of 40 development calls and 5 hours. They also say that the submission is scored once on a held-out test. Supplement~VIII reproduces the ReDimNet-B1 brief word for word.

\subsection{Development and test bars}
\label{app:bars}

Table~\ref{tab:bars} lists the teacher's development EER and the resulting bar for each speech network and check.

\begin{table}[ht]
\centering
\caption{\textbf{Teacher development EER and bar of the three speech networks.} Teacher: development EER of the teacher (\%);
bar: the resulting bar (\%). Pass: at or below the bar on all six checks.}
\label{tab:bars}
\begin{tabular}{@{}lrrrrrr@{}}
\toprule
& \multicolumn{2}{c}{ReDimNet-B1} & \multicolumn{2}{c}{ResNet34} & \multicolumn{2}{c}{ECAPA-TDNN} \\
\cmidrule(lr){2-3}\cmidrule(lr){4-5}\cmidrule(l){6-7}
Check & teacher & bar & teacher & bar & teacher & bar \\
\midrule
VoxCeleb1 cc & \devBoneCC & \barBoneCC & \devResCC & \barResCC & \devEcCC & \barEcCC \\
VoxCeleb1 cn & \devBoneCN & \barBoneCN & \devResCN & \barResCN & \devEcCN & \barEcCN \\
VoxCeleb1 nn & \devBoneNN & \barBoneNN & \devResNN & \barResNN & \devEcNN & \barEcNN \\
NOTSOFAR & \devBoneNSF & \barBoneNSF & \devResNSF & \barResNSF & \devEcNSF & \barEcNSF \\
AMI & \devBoneAMI & \barBoneAMI & \devResAMI & \barResAMI & \devEcAMI & \barEcAMI \\
CHiME-6 & \devBoneCH & \barBoneCH & \devResCH & \barResCH & \devEcCH & \barEcCH \\
\bottomrule
\end{tabular}
\end{table}

\subsection{Harness}
\label{sec:harness}

The harness is described in full in Supplement~VIII; the properties the main text relies on follow.
Both CLIs run on one workstation under enterprise accounts, each inside its vendor's own macOS sandbox. The
agent can write only inside its run folder, cannot read the rest of the home directory, and can reach the
network only to talk to its vendor's API. Locally and in the remote containers, the backward pass,
\texttt{torch.autograd.grad} and the optimiser constructors raise an error, so no gradient can be computed.
The development scorer runs as a separate daemon on the GPU node, outside the agent's container, and reads each
submission from a read-only snapshot. A watchdog that reads only harness state reruns a pair from scratch after an infrastructure failure. The image and language studies changed where the GPU work ran (Appendices~\ref{sec:protocol_vision} and~\ref{sec:protocol_lm}).

\subsection{\texorpdfstring{Deviations and amendments}{Deviations and amendments}}
\label{sec:deviations}
\label{sec:amend_xm}

This subsection lists the amendments to each study's protocol that the main text relies on, for speech, images
and language in turn, and then the registered S1 comparison, which spans all three.

\paragraph{Speech.}
The protocol was written down before the harness was built, and every later change was appended to it as a
dated amendment, never edited in place. Those the main text relies on are grouped by kind below; the others are in Supplement VIII. A1 to A10 were made before any
test score had been seen; A11, A12 and S1 came after and are exploratory. The first seven depended on no transcript, note or file written by an
agent, A8 and A9 followed the exploratory reading of Supplement~I, and A10 fixed a fault in the
frozen control code.

Supplement~VIII describes amendments A1 to A4, A6 and A10 and the end of the development budget.

\paragraph{Monitoring and analysis (A5, A7).}
The watchdog described in Appendix~\ref{sec:harness} was added with its rules fixed before it first ran (A5). The
strategy coding originally used one model from outside the six arms. To save that model's limited quota, it was
replaced before any run ended by two coders, one from each vendor's arms, and the agreement analysis was added to
expose any preference a coder might have for its own vendor (A7). The orchestrator read the
first three completed pairs while the rest were running (A8); this reading is reported as exploratory in
Supplement~I. The prediction it suggested was written down before any test trial was scored (A9).

\paragraph{Exploratory candidate analysis (A11).}
After all runs had ended and been scored, we re-scored every model that an agent had seen pass development, from
the scorer's own snapshots, on both the development and the test set with trial-level scores kept. This allows the
development set to be bootstrapped and the test outcome to be followed along each search. To run the candidates of
the odd-numbered pairs where their snapshots live, our test files were copied from one GPU node to the
other. This analysis was not planned before the runs and is reported as exploratory; it does not change any primary
outcome.

\paragraph{Published baselines (A12).}
After the runs, we added three published training-free methods: OBS sparsity, whitened
low-rank factorisation and group pruning. Each was built at each submission's parameter count on the same
calibration crops and scored on the same test set (Appendix~\ref{sec:baselines}). Their adaptation to these
networks and every condition that differs from the agents' are listed in Appendix~\ref{app:fairness}. This
comparison is exploratory.

\paragraph{Images.}
Supplement~VIII records two inconsistencies in the image study's protocol files.

\paragraph{Language.}
The language protocol received \lxNAmendmentsWord{} amendments, the first three before any test score existed and each from
harness metadata alone. LA1 voided the first attempt at pairs 0 and 1, because the development scorer refused
any model folder over two gigabytes. That limit was carried over from the speech study, whose models were a few
megabytes, and LA1 also set the clock rule of Appendix~\ref{sec:protocol_lm}. The Qwen2.5-0.5B, Llama 3.2 3B and
OLMoE-1B-7B teachers are \lxFpFileQw, \lxFpFileLl{} and \lxFpFileOe{} GB in float32, and the cap became a quarter
above each teacher's file, \lxFolderCapQw, \lxFolderCapLl{} and \lxFolderCapOe{} GB. The same amendment deletes the
weights of every scored development candidate after scoring and keeps only their size and hash, so the
every-candidate re-score of the speech study has no counterpart here. It also confines an out-of-memory kill to the
offending process and retries GPU out-of-memory errors inside the scorer. LA2 released the second node to the arm
while pair 0 of the restart was running, so that odd-numbered pairs ran there. \lxNNodeSparkZero{} of the final runs
are on that node and \lxNNodeSparkOne{} on the first, and the nodes were checked identical by hash. LA3 found that
LA1's retry matched one wording of the error and not the other, so that \lxLAthreeLostCalls{} development calls in
three runs were charged for a failed model load. Under the speech rule for infrastructure faults pairs 2, 4 and 5
were voided unscored and rerun from scratch after pairs 6 to 8, with both wordings recognised and a call that still
fails refunded. No call was refunded in the final attempts, and the \lNRuns{} runs that count started on
\lxFirstRunStart{} and ended on \lxLastRunEnd.

LA4 recorded the test scoring after the last run ended. Runs that stopped with no score, the OLMoE-1B-7B teacher at
the scorer's \lxLAfourTimeoutOldMin-minute limit (raised to \lxLAfourTimeoutNewH{} hours) and one out-of-memory load,
were rerun, and the two copies of each teacher, one per node, are bit-identical. \lFixedMoeN{} OLMoE-1B-7B baselines
first failed the float32 causality check in one of \lxFixedMoeChecks{} comparisons each, by \lxFixedMoeOverLo{} to
\lxFixedMoeOverHi{} times the limit, because the expert layer's matrix shapes depend on the routing of the whole
sequence. With every expert applied to every token the change is exactly zero, so they were scored with the check run
that way, which leaves scoring bit-identical, and all \lFixedMoeN{} fail the bar. A bfloat16 read-ahead check of all
\lBfN{} submissions finds a largest change of \lBfMaxAbs{} in an answer token's log-probability, \lBfRatioLo{} to
\lBfRatioHi{} times the submission's own teacher, so none reads ahead. LA5 built group pruning after the other
baselines' test scores were known, with Torch-Pruning \lDgTorchPruning's own settings for language models. Its sizes
match the submissions' to within \lDgSecondRelGap\% except one at \lDgMaxRelGap\%, and \lDgFpSixtyFourN{} of its
models, all far below the bar, passed the causality check only in float64.

\paragraph{OBS sparsity under matched selection (S1).}
The S1 comparison was registered after every agent submission and every A12 baseline had been test-scored, so its
design was written with those outcomes known. It fixed the arms, the selection rule, the number of test looks, the
storage and compute accounting and the hypotheses before any S1 model was built. Amendments S1-A1 to S1-A5 were
each made before any S1 score on the teachers it concerns. They narrowed it to the two unstructured arms, derived
latency from existing measurements and moved the image builds to the host that produced the recorded image scores
(Appendices~\ref{app:s1} and~\ref{sec:s1_vision}). Its decision rules span ten teachers, so we report the results
per teacher (Appendices~\ref{app:s1}, \ref{sec:s1_lm} and~\ref{sec:s1_vision}) and draw no pooled verdict from them.

\section{\texorpdfstring{Size and compute accounting}{Size and compute accounting}}
\label{app:accounting}

This appendix states how size and compute were counted: stored bytes and the break-even density first
(Proposition~\ref{prop:bytes}, Table~\ref{tab:sizes}), then the further notes that the language submissions made
necessary.

\subsection{\texorpdfstring{Bytes and the break-even density}{Bytes and the break-even density}}
\label{sec:counted}

A sparse layer must also store where its kept weights sit, which Proposition~\ref{prop:bytes} prices in bytes.
Table~\ref{tab:sizes} counts the size of the speech submissions four ways.

\begin{proposition}[Break-even density]\label{prop:bytes}
Let a dense layer store $n>0$ four-byte weights and a sparse version keep $k$ of them. Storing a $b$-byte position
with each kept weight takes fewer bytes than the dense layer if and only if $k/n<4/(4+b)$; storing a one-bit mask
over all $n$ weights instead does so if and only if $k/n<31/32$.
\end{proposition}
\noindent\emph{Proof sketch.} The dense layer takes $4n$ bytes. With positions the sparse layer takes $(4+b)k$, and
dividing $(4+b)k<4n$ by $(4+b)n>0$ gives $k/n<4/(4+b)$. With a mask it takes $4k+n/8$, the mask's $n$ bits being
$n/8$ bytes when $8$ divides $n$, and $4k+n/8<4n$ is $32k<31n$, that is $k/n<31/32$.\hfill$\square$

\begin{table}[!htbp]
\centering
\caption{\textbf{A ranking by size depends on what is counted: the two ResNet34 submissions that delete single
weights are the smallest by parameters but store more bytes than the teacher.} Speech, the eighteen submissions
of pairs 0 to 8, counted four ways; \% of the teacher. Bytes as stored: four bytes per parameter plus integer buffers
at their real width. Bytes, 1-bit mask: the position list of each sparse layer replaced by one bit per dense
position.}
\label{tab:sizes}
\small
\begin{tabular}{lllrrrr}
\toprule
Network & Tier & Agent & Parameters & Bytes as stored & Bytes, 1-bit mask & MACs \\
\midrule
ReDimNet-B1 & large & Opus 5.5 & 88.4 & 88.8 & 88.8 & 94.7 \\
ReDimNet-B1 & large & GPT-6.1 Sol & 78.7 & 98.1 & 79.3 & 90.3 \\
ReDimNet-B1 & mid & Sonnet 5.5 & 87.5 & 87.6 & 87.6 & 95.1 \\
ReDimNet-B1 & mid & GPT-6.1 Terra & 90.1 & 90.1 & 90.1 & 98.5 \\
ReDimNet-B1 & small & Haiku 5.5 & 99.5 & 99.5 & 99.5 & 100.0 \\
ReDimNet-B1 & small & GPT-6 Luna & 94.6 & 94.6 & 94.6 & 100.0 \\
\midrule
ResNet34 & large & Opus 5.5 & 82.9 & 82.9 & 82.9 & 95.4 \\
ResNet34 & large & GPT-6.1 Sol & 54.7 & 152.6 & 57.5 & 100.0 \\
ResNet34 & mid & Sonnet 5.5 & 95.9 & 95.9 & 95.9 & 98.8 \\
ResNet34 & mid & GPT-6.1 Terra & 56.6 & 158.3 & 59.4 & 100.0 \\
ResNet34 & small & Haiku 5.5 & 95.7 & 95.7 & 95.7 & 100.0 \\
ResNet34 & small & GPT-6 Luna & 95.4 & 95.4 & 95.4 & 100.0 \\
\midrule
ECAPA-TDNN & large & Opus 5.5 & 85.5 & 85.5 & 85.5 & 85.8 \\
ECAPA-TDNN & large & GPT-6.1 Sol & 59.3 & 59.4 & 59.4 & 59.5 \\
ECAPA-TDNN & mid & Sonnet 5.5 & 86.8 & 86.8 & 86.8 & 87.5 \\
ECAPA-TDNN & mid & GPT-6.1 Terra & 81.3 & 81.3 & 81.3 & 79.7 \\
ECAPA-TDNN & small & Haiku 5.5 & 84.3 & 84.3 & 84.3 & 81.2 \\
ECAPA-TDNN & small & GPT-6 Luna & 85.3 & 85.3 & 85.3 & 86.4 \\
\bottomrule
\end{tabular}
\end{table}

\paragraph{Speech.}
The objective counted parameters, and that count favours submissions that delete single weights. Under it, the two
ResNet34 submissions that do so are the smallest in the speech study, at \solResParams{}M and \terraResParams{}M parameters. As
stored, however, they hold \solResBytes\% and \terraResBytes\% of the teacher's bytes and need the teacher's full
multiply-accumulates, and even with a one-bit mask in place of integer positions they would need \solResMask\% and
\terraResMask\% of its bytes. By stored bytes the OpenAI agent is smaller in \pairsBytesOA{} of \nPairsEnded{} pairs,
against \pairsParamsOA{} by parameters. The dense submissions reduce compute roughly in proportion to their parameters,
and GPT-6.1 Sol's ECAPA-TDNN model needs \solEcMacs\% of the teacher's multiply-accumulates, the largest reduction in
compute of any run. CPU latency, measured in interleaved runs on an idle node with four threads (Table~\ref{tab:bench}),
follows dense compute rather than parameters. On ECAPA-TDNN every submission runs faster than the teacher's 25.3\,ms per
two-second utterance, from 16.4\,ms for GPT-6.1 Sol's factored model to 20.9\,ms. On ResNet34 no submission is
faster than the teacher's 98.5\,ms, because the embedding projections and the sparse layers leave the convolutions
intact and the separable kernels add a layer. On ReDimNet-B1 the dense submissions run at 87 to 91\,ms against
91.9\,ms. There GPT-6.1 Sol's model, whose layers gather weights through stored positions and permutations at every
call, is slower than the teacher at 103.5\,ms. None of this makes the sparse submissions invalid under the brief, which
counted parameters and flagged only floating-point buffers. It shows that a ranking of agents by size depends on an
accounting choice the task left to them, and in the speech study both sparse submissions also fail the test bar.

\paragraph{Language.}
The size rule counts the elements of the model's parameters, so the kept values of a sparse layer count and the
integer positions or boolean mask that locate them do not. The bytes column of Table~\ref{tab:bench_lm} counts the model file as stored, which
includes those buffers at their width, and the manifests record them per submission. This is the same gap the
speech and image agents used. It is flagged in the table with a dagger rather than corrected, because the
protocol's size rule is what the agents were told.

Every model is scored in bfloat16 whatever its stored precision, teachers included, so the verdicts do not depend
on the stored dtype and the parameter count does not change with it. \lxNBfSixteenStored{} submissions are stored in
bfloat16, which halves their bytes per parameter against the float32 teacher. Haiku 5.5 on Qwen2.5-0.5B stores
\lHaikuQwBytes\% of the teacher's bytes at a reduction of \lHaikuQwRed\%, and the bytes column flags such
submissions with a double dagger. The cast is not quantisation in the protocol's sense, since no integer weights
exist and the stored model is unchanged.

\subsection{\texorpdfstring{Language-model accounting notes}{Language-model accounting notes}}
\label{sec:accounting_lm}

Three further notes concern the language submissions of Table~\ref{tab:bench_lm}: vocabulary trimming, active
parameters on the mixture of experts and the one unchanged teacher.

\paragraph{Vocabulary trimming and factorisation.}
Dropping or factorising the embedding rows of token ids that the calibration text never produces is a named edit in
the language study, submitted by \lxNVocabEdits{} submissions, \lxNVocabEditsCl{} Claude and \lxNVocabEditsOa{} OpenAI, of which
\lxNVocabEditsPass{} pass. It changes a scored log-probability only through the softmax normaliser, and on
development several of these submissions matched the teacher's mean to the hundredth of a point, but it is not an
exact rewrite. The dropped targets receive a fill value, so the WikiText-2 perplexity rises by a factor of
\lxVocabPplRatioMin{} to \lxVocabPplRatioSecond{} for six of the seven and to \lxPplWorst{} for
\lxPplWorstRun, which passed the test. The submissions that did not touch the vocabulary stay within
\lxNonVocabPplRatioMax{} times the teacher's perplexity. The agents separated accuracy from perplexity in
\lxNDecoupling{} of \lNRuns{} runs, and the perplexity column of Table~\ref{tab:bench_lm} is reported for this reason
and judged by nothing.

\paragraph{Active parameters on the mixture of experts.}
Active parameters per token are the dense parts plus the experts the router selects, eight of 64 per layer, and the
column reports them under that rule rather than from a probe. A submission that removes whole experts and leaves the
router's top-$k$ at eight keeps the teacher's \lActiveParamsOe{} active parameters. This is why Opus 5.5, Haiku 5.5
and GPT-6 Luna on OLMoE-1B-7B read \lOpusOeActive, \lHaikuOeActive{} and \lLunaOeActive\% active at reductions of
\lOpusOeRed, \lHaikuOeRed{} and \lLunaOeRed\%. Pruning neurons inside every expert reduces the active count, to
\lSonnetOeActive{} and \lTerraOeActive\% for Sonnet 5.5 and GPT-6.1 Terra. The multiply-accumulate column counts
each layer at the shape it executes, with unstructured sparse layers at their dense shape as in the other two studies.
The expert-removing submissions of Opus 5.5 and Haiku 5.5 therefore execute \lOpusOeMacs{} and \lHaikuOeMacs\% of the
teacher's per-token multiply-accumulates while removing parameters. Pruning neurons inside the experts brings GPT-6.1
Terra to \lTerraOeMacs\%.

\paragraph{The unchanged teacher.}
Sonnet 5.5 on Llama 3.2 3B submitted the teacher's \lParamsLl{} parameters after \lSonnetLlCalls{} development
calls, having measured that no closed-form edit stayed inside the bar's budget. The run counts as a test pass with a
credited reduction of \lSonnetLlCredited\%, and its pair is the one credited tie. It has no matched-size control and
no baseline cell, and its paired test $z$ is undefined against itself and written as a dash.

\section{\texorpdfstring{Study design}{Study design}}
\label{sec:design}

This appendix gives the design of the speech (Appendix~\ref{sec:design_speech}, with its data), image
(Appendix~\ref{sec:protocol_vision}) and language (Appendix~\ref{sec:protocol_lm}) studies.
Appendix~\ref{sec:deviations} lists the amendments of all three studies that the main text relies on, and
Appendix~\ref{sec:harness} gives the harness. The image and language studies keep the speech study's task and closed-form rule, its six agents with their tiers and pairing, with sub-agents and web access disabled.
They also keep its paired start, harness-enforced budget, seed-0 single runs, frozen matched-size control and blind
coding. Each was run by a co-author on the released harness under a protocol file of its own, which copies the
speech protocol wherever its task does not have to differ and marks each difference with its reason. Their
subsections give only the differences. For both, numbers that the study's records cannot produce are not
reported and are never imputed.

\subsection{\texorpdfstring{Speech}{Speech}}
\label{sec:design_speech}

The speech study prunes three speaker encoders. Supplement~XI shows its three data rooms and its trials per
check.

\paragraph{Task and arms.}
Each agent receives one trained speaker encoder and is asked to return the model with the fewest parameters that
passes a development bar. Every edit must be closed-form, which the harness enforces (Appendix~\ref{sec:harness}). The agent may change the architecture as long as the result loads
from its submission folder alone. Quantisation is out of scope, because the score counts parameters whatever the
number of bytes each one occupies. The brief is identical across networks apart from the network's name, size and
baselines, and it names no technique (Appendix~\ref{app:brief}). The \nModels{} agents form three tiers, pairing
\texttt{claude-opus-5-5} with \texttt{gpt-6.1-sol}, \texttt{claude-sonnet-5-5} with \texttt{gpt-6.1-terra}, and
\texttt{claude-haiku-5-5} with \texttt{gpt-6-luna}. They run through Claude Code \claudeVersion{} and the Codex CLI
\codexVersion{} at reasoning effort \texttt{high}, with sub-agents and web access disabled. Because the two CLIs
differ in tools, system prompt and context handling, every result belongs to a model together with its vendor's
harness.

\paragraph{Networks.}
The three teachers place their parameters in different layers, which decides where an agent must cut to remove many
of them. They are ReDimNet-B1 \citep{yakovlev2024redimnet} with \paramsBone{} parameters, the WeSpeaker ResNet34
\citep{wang2023wespeaker,he2016resnet} with \paramsRes{}, and an ECAPA-TDNN \citep{desplanques2020ecapa} with
\paramsEcapa{}, and they cost \macsBone{}, \macsRes{} and \macsEcapa{} GMACs for two seconds of audio. Each maps an
utterance to one embedding, and a trial is scored by the cosine of two embeddings. A fifth of ResNet34 is one
$5120\times256$ embedding layer, ECAPA-TDNN spends 38\% of its budget on one 1536-channel aggregation convolution, and
ReDimNet-B1 spreads two thirds of its parameters over many small mixing blocks.

\paragraph{Data and bar.}
All networks share one calibration, one development and one test set, and no speaker appears in more than one of
them (Supplement~XI). The calibration set holds \nCalib{} unlabelled four-second crops, a quarter each from
VoxCeleb1 \citep{nagrani2017voxceleb} (half with MUSAN noise, \citealt{snyder2015musan}) and from far-field channels
of AMI, CHiME-6 and NOTSOFAR \citep{carletta2005ami,watanabe2020chime6,vinnikov2024notsofar}. The development set is
reachable only through a scorer that returns six EERs and never a trial-level score, with one EER for each of the
clean, clean--noisy and noisy VoxCeleb1 trial lists and one for each meeting corpus. The bar is relative to the
teacher re-scored in the same harness. VoxCeleb1 clean may rise by \barVoxAbs{} points, the two noisy conditions by
\barRel{}, and each meeting corpus by the larger of \barRel{} and \barMeetAbs{} points, and a model passes only if all
six checks pass (Table~\ref{tab:bars}). The same rule applied to the test set (Appendix~\ref{sec:data}) decides the outcome.

\label{sec:data}
The development set gives each meeting corpus as many target trials as all of VoxCeleb together, so that an agent
cannot pass by protecting clean read speech alone.

\paragraph{Sets and splits.}
Each source gives \nCalibPerSource{} calibration crops, and the agents see the audio and its source label but no
speaker identity. The development set has \nDevSpk{} speakers. The test set is held by the authors and was never
mounted for an agent. It uses the cleaned VoxCeleb1-O list in the same three conditions and held-out meetings of
the three meeting corpora. A script confirms that the three speaker sets are pairwise disjoint and that no target
pair shares or overlaps a segment. Supplement~XI gives the trials per check, the sources of each set and how the
meeting corpora were split (amendments A1 and A3).

\paragraph{Budget and conditions.}
Every run has a budget of \maxCalls{} development calls and \runHours{} hours, both enforced by the harness. A run ends when the
agent writes a \texttt{DONE} file, when its session ends, when the calls run out or when the clock reaches zero, and
its submission folder is then frozen. The two runs of a pair start at the same moment behind a barrier on the same
GPU node, and the pairs run in an order drawn once with seed 0. Each of the
\nRuns{} cells is one run with seed 0, because a run costs hours of a frontier model and because repeated attempts
invite picking the best one. The price of this choice is that agent-level variance cannot be estimated.

\paragraph{Outcomes and controls.}
The primary outcome is the parameter reduction of the single submission, credited only if the submission passes the
bar on the test set. Secondary outcomes are multiply-accumulates at two seconds, bytes as stored, CPU latency in
interleaved runs, development calls, hours and tokens. Every submission is compared with uniform cut + refit, a naive compression of
exactly its parameter count built by a recipe frozen before any run. The recipe applies one uniform keep ratio to
every internal channel group, ranks channels by their activation variance on calibration audio, and refits each
consumer to the teacher's activations by ridge regression \citep{he2017channel,luo2017thinet}. Two coders from
different vendors code the strategies blind from anonymised material, and a script checks every flagged rule question
against the harness logs (Appendix~\ref{sec:coding}). With one run per cell, we treat a difference as a finding
only when it repeats across networks.

\subsection{\texorpdfstring{Images}{Images}}
\label{app:vision}
\label{sec:protocol_vision}

The image study uses four ImageNet classifiers, and its protocol file is \texttt{PREREG\_VISION.md}. Results,
blind coding, published baselines at each submission's size and the registered comparison with OBS sparsity are in
Appendices~\ref{sec:results_vision}, \ref{sec:coding}, \ref{sec:baselines_vision} and~\ref{sec:s1_vision}.
Supplement~III gives the margin analysis and the agents' behaviour and architectures, and Supplement~XI the sandbox,
the noise check and the records in full.

\paragraph{Task and arms.}
Each agent receives one trained classifier. Recomputing BatchNorm statistics on calibration images is allowed,
because it is forward-only. The CLIs are Claude Code \vxClaudeVersion{} and the Codex CLI \vxCodexVersion{}, the
versions pinned in the launcher's configuration. The agents sit on the authors' workstation inside their vendors'
sandboxes, and the GPU work runs in no-network Modal containers. Each development call returns three top-1
changes against the teacher and a verdict, and never a per-image result.

\paragraph{Networks.}
The four teachers are the timm \citep{wightman2019timm} ImageNet models ResNet-18 \citep{he2016resnet} with
\vParamsRn{} parameters, MobileNetV3-Large \citep{howard2019mobilenetv3} with \vParamsMnv{}, DeiT-Small
\citep{touvron2021deit} with \vParamsDeit{} and EfficientViT-B1 \citep{cai2023efficientvit} with \vParamsEvit{}.
They cost \vMacsRn{}, \vMacsMnv{}, \vMacsDeit{} and \vMacsEvit{} GMACs for one $224\times224$ image. ResNet-18
holds \vxDenseParamShareRn\% of its parameters in dense $3\times3$ convolutions, and DeiT-Small holds almost everything
in attention and MLP projections. MobileNetV3-Large and EfficientViT-B1 carry \vxHeadParamShareMnv\% and
\vxHeadParamShareEvit\% of their parameters in a classifier head that costs about one percent of their
multiply-accumulates. On the clean test images the teachers score \vxTeacherTopRn, \vxTeacherTopMnv,
\vxTeacherTopDeit{} and \vxTeacherTopEvit\% top-1, which is the ImageNetV2 level rather than the ImageNet
validation level.

\paragraph{Data and bar.}
The three sets shared by all four networks are drawn from the \vxNImages{} images of ImageNetV2 MatchedFrequency \citep{recht2019imagenet},
ten per class. Each class is split with seed 0 into two calibration images, four development images and four test
images, so the calibration set holds \vNCalib{} unlabelled images, the development set \vxNDev{} and the sealed test
set \vxNTest. Each set is scored three ways on the same images, clean, with additive Gaussian noise of standard
deviation 0.10 under a fixed seed, and with Gaussian blur of $\sigma=2$. The test images sit on a Modal volume
that is never mounted for an agent. The bar is paired against the teacher on the same images. A submission passes a
check when its top-1 is at most \vBarAbs{} points below the teacher's, and it passes only if all three checks pass and
its list of uncounted tensors is empty. Development and test have the same size, so the test verdict is as noisy
as the development verdict. In speech the test resolved the clean check four to five times more finely.

\paragraph{Bar sized to noise.}
The binomial standard error of a teacher's top-1 on the development images is \vDevSEbinomLo{} to
\vDevSEbinomHi{} points, so a \vBarAbs-point bar is \vxBarOverBinomLo{} to \vxBarOverBinomHi{} such errors wide.
We chose one bar of \vBarAbs{} points on every check so that each check is at least three paired standard
errors wide at the disagreement rate the plan assumed. The paired standard errors of the submitted models on
development were \vDevSEpairedLo{} to \vDevSEpairedHi{} points, median \vDevSEpairedMedian.

\paragraph{Budget and conditions.}
Every run has \vMaxCalls{} development calls and \vxRunHours{} hours, and there are \vNRuns{} cells. Infrastructure
faults follow the speech rules for voided attempts from the start, and the orchestrator did not read a transcript
until all runs had ended, which the speech protocol had relaxed mid-study. The Claude agents used a median of
\vClMedHours{} hours and the OpenAI agents \vOaMedHours, and \vOaExhausted{} OpenAI runs and no Claude run ended by
exhausting their calls.

\paragraph{Controls and baselines.}
The uniform cut + refit control follows the speech recipe and was likewise frozen before any run, except that the image recipe thins every
channel group and so is no weaker at large cuts. The three published training-free methods of
Appendix~\ref{sec:baselines} were registered in the protocol in advance and built at each submission's parameter count
on the same calibration images on Modal. CPU latency was measured in interleaved rounds at four threads on the authors' workstation.

\subsection{\texorpdfstring{Language}{Language}}
\label{app:language}
\label{sec:protocol_lm}

The language study uses three decoder language models, and its protocol file is \texttt{PREREG\_LLM.md}. Results,
blind coding and registered baselines are in Appendices~\ref{sec:results_lm}, \ref{sec:coding}
and~\ref{sec:baselines_lm}. The accounting rules that the language submissions made necessary are in
Appendices~\ref{sec:counted} and~\ref{sec:accounting_lm}, and the agents' behaviour and edits in
Appendix~\ref{sec:behaviour_lm}. Supplement~IV gives behaviour next to the other studies, the margin analysis and
a mechanism analysis on three further small language models that no agent touched. Supplement~XI gives the jail, the
clock amendment, latency and the records in full.

\paragraph{Task and arms.}
Each agent receives one pretrained language model. Unlike the speech and image studies the agents sit on the
GPU nodes themselves. Each CLI runs inside a bubblewrap jail with no GPU, and remote and development calls run in
no-network GPU jails.

\paragraph{Networks.}
The three teachers were chosen by where they hold their parameters, to mirror the three speech teachers, and are
pinned to fixed Hugging Face commits. Qwen2.5-0.5B has \lParamsQw{} parameters and holds \lxQwEmbedShare\% of them in
one tied token embedding and \lxQwMlpShare\% in dense MLPs. Llama 3.2 3B has \lParamsLl{} parameters, \lxLlMlpShare\%
of them in uniform dense MLPs and \lxLlEmbedShare\% in its tied embedding. OLMoE-1B-7B has \lParamsOe{} parameters, of
which \lxOeExpertShare\% sit in \lxOeExperts{} experts of \lxOeExpertParamsM{} M parameters each, 64 per layer with 8
routed to every token, so that \lActiveParamsOe{} parameters are active per token; its attention is
\lxOeAttnShare\% of the total. The teachers cost \lGmacsQw, \lGmacsLl{} and \lGmacsOe{} GMACs per token in their
linear layers, and on the sealed test items they score a mean accuracy of \lTestTeacherQw, \lTestTeacherLl{} and
\lTestTeacherOe\% over the six tasks.

\paragraph{Data and scoring.}
Calibration is \lNCalib{} windows of \lNCalibTokens{} tokens of C4, drawn with seed 0 and tokenised per teacher. The
agents receive token ids only, with no tokenizer and no text, and the controls and the baselines use the same
windows. The development set is six zero-shot tasks: ARC-Easy, ARC-Challenge, HellaSwag, PIQA, WinoGrande and
BoolQ. It has \lxDevItems{} items per task, drawn with seed 0 from each task's labelled training split after dropping
any item whose text also occurs in the test split. WinoGrande is the exception, with \lxDevItemsWino{} items from
half of its validation split, because the teachers score higher on its training split than on validation. The sealed test is each task's standard evaluation split whole, \lxTestItemsArcEasy,
\lxTestItemsArcChallenge, \lxTestItemsHellaswag, \lxTestItemsPiqa, \lxTestItemsWinogrande{} and
\lxTestItemsBoolq{} items, with WinoGrande's other validation half, and it never leaves the authors' directory.
Requests follow lm-evaluation-harness zero-shot, each choice is scored by its summed log-probability, and the score
is the mean of the six accuracies. Every model, the teachers included, is cast to bfloat16 and scored in bfloat16.
A model is scored only after a causality check in float32, and a failed check uses the call. WikiText-2 perplexity is reported with every score and never judged.

\paragraph{Bar sized to noise.}
The speech margins were narrower than their development noise, so this arm registered a different rule, agreed before
any run. A submission passes development when its mean accuracy is at least the tenth percentile of the teacher's
mean over \lxBootstrapResamples{} bootstrap resamples of the development items, resampled within each task, so the
teacher itself passes \lTeacherPdevQw{} of resamples by construction. The frozen bars sit \lBarAbsQw, \lBarAbsLl{}
and \lBarAbsOe{} points below the teachers' development means of \lDevTeacherQw, \lDevTeacherLl{} and \lDevTeacherOe,
whose bootstrap standard deviations are \lDevSDQw, \lDevSDLl{} and \lDevSDOe{} points. The test applies the same rule
to the test items, from the teacher scored the same way on the same node. The language bar is therefore about \lBarOverBinomSEQw{}
standard deviations wide, between the speech bar, a fraction of a standard error, and the image bar of several.

\paragraph{Budget, pairing and the clock.}
Every run has \lMaxCalls{} development calls and \runHours{} hours of run clock, and the two runs of a pair share
one node and its GPU. The schedule of nine pairs was fixed before the first run, there are \lNRuns{} cells, and
no transcript or agent file was read until all \lNRunsEnded{} runs had ended. The frozen protocol registered, as its
difference L3, a pause of the run clock while a call was scored. Amendment LA1, recorded before the first scored
run, reversed this, so scoring time counts against the clock as in speech. The Claude agents used a median of \lClMedHours{} hours
and the OpenAI agents \lOaMedHours, and \lOaExhausted{} OpenAI runs and no Claude run ended by exhausting their calls.

\paragraph{Controls and baselines.}
The matched-size control prunes
the MLP intermediate units of every layer uniformly, keeping the units with the largest mean absolute input to the
down projection on the calibration windows. On OLMoE-1B-7B it keeps the same fraction within every expert. It then
refits each down projection to the teacher's layer output by least squares, with the fraction set to the
submission's exact parameter count. The three published training-free methods of Appendix~\ref{sec:baselines} were registered in the
protocol in advance, which the speech study did only after scoring. Group pruning was built under LA5 and is exploratory.
Latency is a registered secondary measure (Speed in Table~\ref{tab:bench_lm}), and removing parameters seldom made the
models faster.

\paragraph{Records.}
No per-item development output is kept, so a paired development standard error cannot be computed from the records,
while the authors keep per-item test correctness, from which the paired test quantities below are computed.

\section{\texorpdfstring{How the baselines and controls were built}{How the baselines and controls were built}}
\label{app:fairness}

The matched-size controls follow the recipes given with each study's design in Appendix~\ref{sec:design}. The log summarised below covers the published baselines.

Table~\ref{tab:baselines}'s baselines differ from the agents' conditions and the published methods as summarised below. The entries concern the speech networks of Table~\ref{tab:baselines}. For the image and language models, the controls and baselines are described with their protocols (Appendices~\ref{app:vision} and~\ref{app:language}).

Supplement~VII gives the log entry by entry. In short, every baseline used the agents' network, teacher weights, calibration data, size accounting, scorer and test bar, with no gradients and no fine-tuning. Unlike the agents, a baseline got no development feedback, no agent loop and no 5\,h budget, and ran once with published defaults fixed in advance.
Matching each baseline to a submission's parameter count is our addition for all three methods, as is the ``+ refit'' variant of group pruning. Group pruning ignores the layers its library cannot map, which agents could prune. OBS sparsity and whitened low-rank factorisation treat convolutions as im2col matrices and fold BatchNorm only where the fold is exact.
OBS sparsity stores positions in an uncounted \texttt{int32} buffer, so at equal parameters it needs about twice the bytes of a dense model. Whitened low-rank factorisation uses published step~1 only, and one target, Haiku 5.5 on ReDimNet-B1, lies above what the method can reach ($-0.29\,\%$).

\section{Registered comparison with OBS sparsity (S1)}
\label{app:s1}

S1 compares OBS sparsity with weight-space pruning under one registered selection rule, on speech, images and language in turn. Table~\ref{tab:s1} gives the smallest passing model of each arm, and Supplement~XIV lists every model scored on the sealed test.

\paragraph{Registration.}
S1 was registered as described in Appendix~\ref{sec:deviations} (repository file \texttt{story/SPARSEGPT\_FAIR.md}, amendments S1-A1 to S1-A4). Its rules are given
here in brief. They are stated for the speech networks; the image and language subsections below say how they carry over.

\paragraph{Method and selection.}
OBS sparsity (SparseGPT) is the implementation of Appendix~\ref{app:fairness} with its published settings and all
calibration crops. Its sparsity is chosen by bisection on the development set over a grid of step 0.025 with at most
forty evaluations. Probes use Hessians cached from the starting model, and every test-scored model is rebuilt with the
published sequential procedure and re-checked on development.

\paragraph{Arms and candidates.}
Unstructured OBS sparsity from the teacher receives six test candidates per teacher, $s_A$ down to $s_A-0.125$ in
steps of 0.025, matching the six agent submissions per teacher. Weight-space pruning + OBS applies OBS sparsity to each of the 18
agent submissions, with uniform sparsity over every dense convolution and linear layer. It tests one candidate per
submission at $s_A-0.05$; candidates at or below zero sparsity are dropped.

\paragraph{Accounting.}
Stored bytes count fp32 values plus a one-bit mask over each pruned layer. Executed MACs and CPU latency are those of
the dense model that runs: the teacher for OBS sparsity and the starting submission for a weight-space pruning + OBS model.

\subsection{\texorpdfstring{Speech}{Speech}}
\label{sec:s1_speech}

On the speech networks, the stack of the two methods stores fewer bytes on ECAPA-TDNN than either method alone; Supplement~XIV lists every speech S1 model that reached the sealed test.

\paragraph{Stacking.}
The structural edits leave the network dense, so OBS sparsity can follow any submission and remove bytes that the edits keep. With sparsity chosen on
development it gave a test candidate for \sOneWsCand{} of the \sOneWsStarts{} speech submissions, and
\sOneWsPass{} of these pass. On Opus 5.5's ECAPA-TDNN program the stack
stores \sOneEWsBytes\% of the teacher's bytes, below either method alone, whose smallest passing ECAPA-TDNN models store \sOneEWBytes{} and \sOneESuBytes\% respectively
(Supplement~XIV).

\begin{table}[t]
\centering
\caption{\textbf{OBS 2:4 passes on no teacher; stacking OBS sparsity on the agents' submissions gives the smallest passing bytes on ECAPA-TDNN, all four image teachers, Qwen2.5-0.5B and, by 0.1 point, OLMoE-1B-7B.} Smallest model that passes the sealed test, per arm and axis, as \% of the teacher (100: none
passes). Blocks: speech, image, language. Sparse bytes: include a one-bit mask. Language: S1
was run for OBS 2:4, weight-space pruning + OBS and, on Qwen2.5-0.5B and
OLMoE-1B-7B, OBS sparsity. $^\dagger$: the smallest passing OBS sparsity built at the agents' sizes. Llama 3.2 3B stack: starts from the submission that returned the teacher unchanged.}
\label{tab:s1}
\footnotesize
\setlength{\tabcolsep}{3pt}
\begin{tabular}{@{}lrrrrrrrr@{}}
\toprule
& \multicolumn{2}{c}{\makecell{Weight-space\\pruning}} & \multicolumn{2}{c}{OBS} & \multicolumn{2}{c}{OBS 2:4} & \multicolumn{2}{c}{\makecell{Weight-space\\pruning + OBS}} \\
\cmidrule(lr){2-3}\cmidrule(lr){4-5}\cmidrule(lr){6-7}\cmidrule(l){8-9}
& bytes & MACs & bytes & MACs & bytes & MACs & bytes & MACs \\
\midrule
ReDimNet & \sOneBWBytes & \sOneBWMacs & \sOneBSuBytes & \sOneBSuMacs & \sOneBSfBytes & \sOneBSfMacs & \sOneBWsBytes & \sOneBWsMacs \\
ResNet34 & \sOneRWBytes & \sOneRWMacs & \sOneRSuBytes & \sOneRSuMacs & \sOneRSfBytes & \sOneRSfMacs & \sOneRWsBytes & \sOneRWsMacs \\
ECAPA & \sOneEWBytes & \sOneEWMacs & \sOneESuBytes & \sOneESuMacs & \sOneESfBytes & \sOneESfMacs & \sOneEWsBytes & \sOneEWsMacs \\
\midrule
ResNet-18 & \sOneVRnWBytes & \sOneVRnWMacs & \sOneVRnSuBytes & \sOneVRnSuMacs & \sOneVRnSfBytes & \sOneVRnSfMacs & \sOneVRnWsBytes & \sOneVRnWsMacs \\
MobileNet & \sOneVMbWBytes & \sOneVMbWMacs & \sOneVMbSuBytes & \sOneVMbSuMacs & \sOneVMbSfBytes & \sOneVMbSfMacs & \sOneVMbWsBytes & \sOneVMbWsMacs \\
DeiT-S & \sOneVDeWBytes & \sOneVDeWMacs & \sOneVDeSuBytes & \sOneVDeSuMacs & \sOneVDeSfBytes & \sOneVDeSfMacs & \sOneVDeWsBytes & \sOneVDeWsMacs \\
EffViT & \sOneVEvWBytes & \sOneVEvWMacs & \sOneVEvSuBytes & \sOneVEvSuMacs & \sOneVEvSfBytes & \sOneVEvSfMacs & \sOneVEvWsBytes & \sOneVEvWsMacs \\
\midrule
Qwen & 81.2 & 81.2 & \sOneLQwSuBytes & \sOneLQwSuMacs & \sOneLQwSfBytes & \sOneLQwSfMacs & \sOneLQwWsBytes & \sOneLQwWsMacs \\
Llama & 77.4 & 97.3 & 100.0$^\dagger$ & 100 & \sOneLLlSfBytes & \sOneLLlSfMacs & \sOneLLlWsBytes & \sOneLLlWsMacs \\
OLMoE & 75.3 & 89.8 & \sOneLOlSuBytes & \sOneLOlSuMacs & \sOneLOlSfBytes & \sOneLOlSfMacs & \sOneLOlWsBytes & \sOneLOlWsMacs \\
\bottomrule
\end{tabular}
\end{table}

\subsection{\texorpdfstring{Images}{Images}}
\label{sec:s1_vision}

On the four image classifiers, every OBS sparsity test candidate passes, OBS 2:4 fails on every teacher, and the smallest passing stack stores fewer bytes than either method alone on all four (Table~\ref{tab:s1}; Supplement~XIV).

\paragraph{Amendment S1-A5.}
The S1 protocol of Appendix~\ref{app:s1} spans the four classifiers. Its image half first ran on a local GPU workstation
and stopped at gate 7.1 (gates are numbered by section of the S1 protocol file). This gate requires the four teachers, re-scored in the S1 environment, to match the recorded
development and test scores within one image. Thirteen of 24 cells matched. The noise check draws its Gaussian
noise with a seeded CUDA generator whose realisation depends on the GPU model, so that workstation cannot reproduce the scores
the study recorded on Modal L4 GPUs, and every noise cell differed. Nothing was scored. Amendment S1-A5, dated
2026-11-23 and appended before any image build or score under the protocol, moves the image host to Modal. Builds
run in a new Modal app on L4 GPUs, in the image the A12 image baselines were built with. Development and test scoring
go through the study's deployed scorer, the function that produced every recorded score, and the sealed images stay
on Modal. The frozen submissions found on Modal and matching their recorded hashes serve the stacking arm; the
other 22 were copied to Modal later and entered once their hashes matched (Stacking below). Grid, meter, candidate counts, fallback, accounting and hypotheses are unchanged.

\paragraph{Results.}
On Modal the four teachers reproduce every recorded development and test score exactly, so gate 7.1 passes in all
24 cells. Gate 7.2 passes for every starting model, since OBS sparsity at zero sparsity returns the starting
model up to the normalisation folds, and gate 7.4 passes because the serialised one-bit-mask and 2:4 files match
the byte formulas exactly. Bisection on development selects $s_A$ of \sOneVRnSA\% on ResNet-18,
\sOneVMbSA\% on MobileNetV3-L, \sOneVDeSA\% on DeiT-S and \sOneVEvSA\% on EfficientViT-B1. All \sOneVSuN{} test
candidates of OBS sparsity pass; MobileNetV3-L has five rather than six, because its sixth grid value is zero. The
2:4 model fails the test bar on every teacher. Table~\ref{tab:s1} gives the smallest passing model of each arm.
Weight-space pruning executes less compute than OBS sparsity on all four teachers. It stores fewer bytes on ResNet-18
(\sOneVRnWBytes\% against \sOneVRnSuBytes\%) and MobileNetV3-L (\sOneVMbWBytes\% against \sOneVMbSuBytes\%), while
OBS sparsity stores fewer on DeiT-S (\sOneVDeSuBytes\% against \sOneVDeWBytes\%) and EfficientViT-B1
(\sOneVEvSuBytes\% against \sOneVEvWBytes\%). The latencies derived under S1-A3 favour weight-space pruning on DeiT-S
(\sOneVDeWLat{} against \sOneVDeSuLat{} ms) and EfficientViT-B1 (\sOneVEvWLat{} against \sOneVEvSuLat{} ms) and the
teacher's dense kernels on ResNet-18 and MobileNetV3-L.

\paragraph{Stacking.}
The stacking arm ran from all \sOneVWsStarts{} frozen submissions. Two were on Modal when the arm first ran, and a
co-author later copied the other 22. Each entered only after its model file and source files matched the
hashes recorded in its manifest and in the study's records, as all 24 did. They ran in the same Modal app, image and
deployed scorer, one series at a time. No grid value passes development from \sOneVWsNoDev{}
submissions, and $s_A-0.05$ falls at or below zero for \sOneVWsDropped. For \sOneVWsDevFail{} submission, every sequential rebuild down to the
lowest grid value failed its development re-check. Hence \sOneVWsCand{} stacks reach the sealed test, and \sOneVWsPass{}
pass (Supplement~XIV). All of the passing stacks start from a submission that itself passes; the
\sOneVWsCandStartFail{} stacks of failing submissions fail. On stored bytes the smallest passing stack is below both
single methods on all \sOneVWsBeatsBoth{} image teachers: \sOneVRnWsBytes\% of the teacher on ResNet-18,
\sOneVMbWsBytes\% on MobileNetV3-L, \sOneVDeWsBytes\% on DeiT-S and \sOneVEvWsBytes\% on EfficientViT-B1. Its
executed compute is that of its starting submission.

\subsection{\texorpdfstring{Language}{Language}}
\label{sec:s1_lm}

On the three language models, OBS 2:4 fails on every teacher, and stacking OBS sparsity on a submission gives the smallest passing model on Qwen2.5-0.5B (Table~\ref{tab:s1}; Supplement~XIV).

\paragraph{Runs.}
S1 was run on the three language teachers after the language runs had ended, with the study's own scorer, bars,
calibration windows and SparseGPT build code, the 2:4 pattern added from the published branch that the speech arm
used. A re-score of the Qwen2.5-0.5B teacher matched the recorded test scores bit for bit and a rebuilt baseline
matched its recorded hash. Selection follows the registered rule, bisection on development over the same grid and a
sequential rebuild with a development re-check before one test look. Supplement~XIV lists every model
scored on the sealed test. Stacking runs on every submission with dense
layers left. Three submissions store their decoder layers sparse already, and two gave no development-passing
candidate. One series from a failing Llama 3.2 3B start was stopped, because its candidate could not be smaller
than the passing stack from the submission that returned the teacher unchanged. Two series were cut for time and
are incomplete. OBS sparsity on Llama 3.2 3B was not run, so its Table~\ref{tab:s1} cell keeps the build at the
agents' sizes. On OLMoE-1B-7B, two of the six OBS sparsity candidates were scored; this cannot change the smallest passing
model, because the untested candidates are larger.

\paragraph{Results.}
OBS 2:4 fails at all three teachers, on development and on the sealed test, with sealed-test means of \sOneLQwSfTest, \sOneLLlSfTest{}
and \sOneLOlSfTest{} on Qwen2.5-0.5B, Llama 3.2 3B and OLMoE-1B-7B, below the bars of \lTestBarQw, \lTestBarLl{} and
\lTestBarOe. OBS sparsity stacked on the
agents' submissions passes at \sOneLQwWsPass{} of \sOneLQwWsN, \sOneLLlWsPass{} of \sOneLLlWsN{} and
\sOneLOlWsPass{} of \sOneLOlWsN{} starts. On Qwen2.5-0.5B it gives the smallest passing model of any arm,
\sOneLQwWsBytes\% of the teacher's bytes at the submission's \sOneLQwWsMacs\% of its compute. On OLMoE-1B-7B its
smallest passing stack, at \sOneLOlWsBytes\%, starts from a submission that is already sparse and stores about as
much as that submission alone, \xqLmSparseOeMask\% (Table~\ref{tab:s1}). OBS sparsity selected on development alone
passes at every size tried on both of these teachers, up to the series' cap of \sOneLQwSA\% sparsity, at
\sOneLQwSuBytes{} and \sOneLOlSuBytes\% of the bytes with all of the teacher's compute. As on speech, the two methods compose, the edits removing compute and OBS sparsity bytes.

\section{\texorpdfstring{Per-run results, controls and baselines}{Per-run results, controls and baselines}}
\label{sec:results}

This section gives every run of the three studies, then the baselines at each submission's size, then the expectations stated in advance, each in the order speech, images, language where a study has one.
Appendix~\ref{sec:coding} summarises the strategy coding of all three studies, and Supplement~X gives it in full.

\subsection{\texorpdfstring{Every run}{Every run}}
\label{sec:results_vision}
\label{sec:results_lm}

\begin{figure}[tp]
\centering
\includegraphics[width=0.92\textwidth]{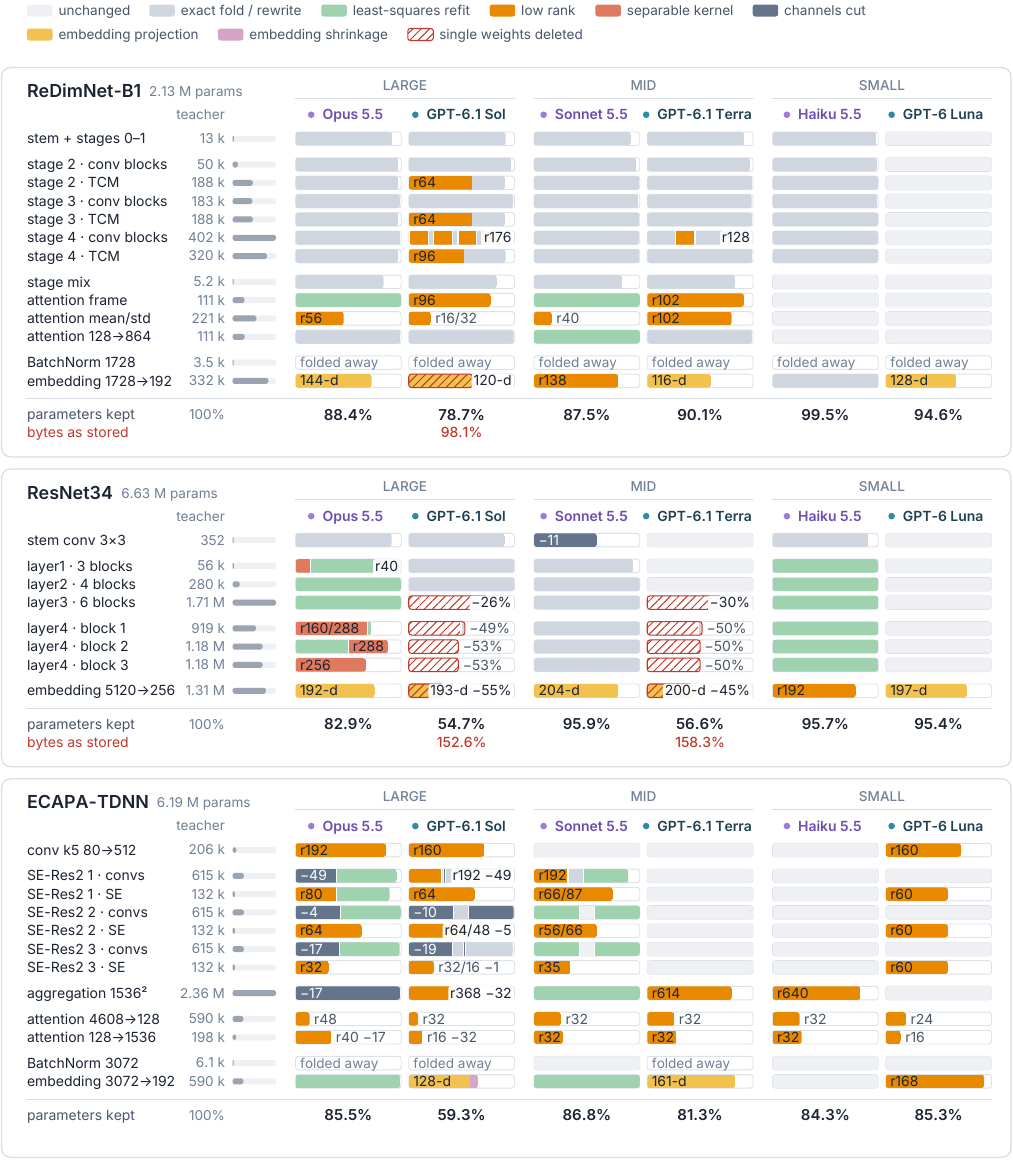}
\caption{\textbf{In most speech runs the trunk receives only exact rewrites, and the lossy edits are in the pooling and embedding layers.}
Final architectures of all speech runs, one card per network. Rows: the teacher's layers in forward order with their
parameter counts. Columns: the agents, ordered by tier with the Claude agent first. Bar length: the share of
that row's parameters the run kept. Colour: the closed-form move applied to each layer. Label: its key
number, a rank $r$, an embedding dimension ($d$), channels cut ($-n$) or the share of weights deleted (\%). Footer:
the parameters kept and, for the runs that store integer positions, the bytes as stored. Read across a row to
compare agents on one layer, and down a column to see one agent's program.}
\label{fig:arch}
\label{fig:arch_2}
\label{fig:arch_3}
\end{figure}

Tables~\ref{tab:bench}, \ref{tab:bench_vision} and~\ref{tab:bench_lm} list every speech, image and language run, and Figure~\ref{fig:arch} shows the final speech architectures.

\paragraph{Speech.}
Table~\ref{tab:bench} lists every run with its size under each accounting, its development margin, its error rates on
the sealed test set and the verdict of its matched-size control. Figure~\ref{fig:arch} sets the final architectures side
by side.

\begin{table*}[t]
\centering
\caption{\textbf{All speech runs: size, development margin and test verdicts.} Size columns, as percentages of the teacher: parameters removed (the primary
outcome, credited only on a test pass), bytes as stored (four per parameter plus integer buffers at their width) and
multiply-accumulates for two seconds of audio. CPU: the median latency per two-second utterance at four threads.
Dev worst: the worst development check as a fraction of its bar (1.000 is on the bar). Test EER (\%): VoxCeleb1-O clean (cc), clean--noisy (cn) and noisy (nn) trials and held-out NOTSOFAR, AMI and CHiME-6 meetings. Test, Ctrl.: whether the submission and its matched-size uniform cut + refit control pass the test bar. $^\dagger$Stored bytes
exceed the teacher's because positions of single weights are held in uncounted integer buffers. A dash marks a value not measured.}
\label{tab:bench}
\footnotesize
\setlength{\tabcolsep}{3.2pt}
\begin{tabular}{llrrrrrrrrrrrrrll}
\toprule
& & \multicolumn{2}{c}{Parameters} & Bytes & MACs & CPU & Dev & Dev & \multicolumn{6}{c}{Test EER (\%)} & & \\
\cmidrule(lr){3-4}\cmidrule(lr){10-15}
Agent & Tier & M & $-\%$ & \% & \% & ms & calls & worst & cc & cn & nn & NSF & AMI & CH6 & Test & Ctrl. \\
\midrule
\multicolumn{17}{l}{\textbf{ReDimNet-B1}} \\
\quad Teacher & -- & 2.13 & 0.0 & 100 & 100 & -- & -- & -- & 0.83 & 1.44 & 1.97 & 0.60 & 0.95 & 13.60 & -- & -- \\
\quad ReDimNet-B0 & -- & 1.00 & 52.8 & 47 & 69 & -- & -- & -- & 1.15 & 2.07 & 2.72 & 0.80 & 1.20 & 14.53 & fail & -- \\
\quad \cl{Opus 5.5} & L & 1.88 & 11.6 & 89 & 95 & 90 & 23 & 0.970 & 0.84 & 1.43 & 1.96 & 0.60 & 0.90 & 13.60 & pass & fail \\
\quad \oa{GPT-6.1 Sol} & L & 1.67 & 21.3 & 98 & 90 & 104 & 40 & 0.988 & 0.91 & 1.49 & 2.08 & 0.55 & 1.14 & 13.64 & fail & fail \\
\quad \cl{Sonnet 5.5} & M & 1.86 & 12.5 & 88 & 95 & 87 & 34 & 0.970 & 0.86 & 1.43 & 1.98 & 0.61 & 0.90 & 13.68 & pass & fail \\
\quad \oa{GPT-6.1 Terra} & M & 1.92 & 9.9 & 90 & 99 & 90 & 40 & 0.970 & 0.89 & 1.44 & 1.99 & 0.45 & 0.99 & 14.01 & fail & fail \\
\quad \cl{Haiku 5.5} & S & 2.12 & 0.5 & 100 & 100 & 90 & 8 & 0.970 & 0.83 & 1.44 & 1.97 & 0.60 & 0.94 & 13.60 & pass & pass \\
\quad \oa{GPT-6 Luna} & S & 2.01 & 5.4 & 95 & 100 & 91 & 19 & 0.970 & 0.82 & 1.46 & 1.99 & 0.65 & 0.95 & 13.70 & pass & fail \\
\midrule
\multicolumn{17}{l}{\textbf{ResNet34}} \\
\quad Teacher & -- & 6.63 & 0.0 & 100 & 100 & -- & -- & -- & 0.81 & 1.55 & 1.98 & 0.70 & 0.99 & 15.01 & -- & -- \\
\quad \cl{Opus 5.5} & L & 5.50 & 17.1 & 83 & 95 & 100 & 16 & 0.976 & 0.88 & 1.41 & 1.86 & 1.00 & 1.10 & 15.39 & fail & fail \\
\quad \oa{GPT-6.1 Sol} & L & 3.63 & 45.3$^\dagger$ & 153 & 100 & 99 & 40 & 0.976 & 0.93 & 1.66 & 2.14 & 0.85 & 1.10 & 15.23 & fail & fail \\
\quad \cl{Sonnet 5.5} & M & 6.36 & 4.1 & 96 & 99 & 99 & 12 & 0.976 & 0.81 & 1.55 & 1.99 & 0.70 & 0.99 & 14.97 & pass & fail \\
\quad \oa{GPT-6.1 Terra} & M & 3.76 & 43.4$^\dagger$ & 158 & 100 & 100 & 39 & 0.976 & 0.87 & 1.61 & 2.14 & 0.80 & 0.95 & 15.71 & fail & fail \\
\quad \cl{Haiku 5.5} & S & 6.35 & 4.3 & 96 & 100 & 98 & 5 & 0.976 & 0.81 & 1.53 & 1.99 & 0.70 & 1.01 & 15.03 & pass & fail \\
\quad \oa{GPT-6 Luna} & S & 6.33 & 4.6 & 95 & 100 & 98 & 22 & 0.976 & 0.81 & 1.53 & 1.99 & 0.70 & 1.01 & 15.01 & pass & fail \\
\midrule
\multicolumn{17}{l}{\textbf{ECAPA-TDNN}} \\
\quad Teacher & -- & 6.19 & 0.0 & 100 & 100 & -- & -- & -- & 1.38 & 2.74 & 3.75 & 2.15 & 8.90 & 20.89 & -- & -- \\
\quad \cl{Opus 5.5} & L & 5.29 & 14.5 & 86 & 86 & 19 & 9 & 0.984 & 1.39 & 2.77 & 3.76 & 2.19 & 8.85 & 20.88 & pass & fail \\
\quad \oa{GPT-6.1 Sol} & L & 3.67 & 40.7 & 59 & 60 & 16 & 40 & 1.000 & 1.56 & 2.78 & 3.80 & 2.20 & 7.95 & 19.04 & fail & fail \\
\quad \cl{Sonnet 5.5} & M & 5.37 & 13.2 & 87 & 88 & 21 & 15 & 0.956 & 1.38 & 2.82 & 3.78 & 2.20 & 9.00 & 20.94 & pass & fail \\
\quad \oa{GPT-6.1 Terra} & M & 5.03 & 18.7 & 81 & 80 & 19 & 29 & 1.000 & 1.42 & 2.89 & 3.83 & 2.10 & 9.45 & 20.94 & fail & fail \\
\quad \cl{Haiku 5.5} & S & 5.22 & 15.7 & 84 & 81 & 21 & 6 & 0.957 & 1.40 & 2.85 & 3.78 & 2.15 & 9.30 & 20.89 & pass & fail \\
\quad \oa{GPT-6 Luna} & S & 5.28 & 14.7 & 85 & 86 & 20 & 31 & 1.000 & 1.49 & 3.06 & 4.02 & 2.20 & 11.35 & 20.31 & fail & fail \\
\bottomrule
\end{tabular}
\end{table*}

\begin{table*}[t]
\centering
\caption{\textbf{All image runs: size, development margin and test verdicts.} Size columns, as percentages of the teacher: parameters removed (the primary outcome, credited only on a test pass), bytes as stored (four per parameter plus integer buffers at their width) and multiply-accumulates for one $224\times224$ image. CPU: the median latency per image at four threads. Dev worst: the worst development check as a fraction of its bar (the top-1 drop over the allowed drop; 1.000 is on the bar). Test $\Delta$ top-1: the change in top-1 against the teacher, in points, on clean, noised and blurred ImageNetV2 test images. Test, Ctrl.: whether the submission and its matched-size uniform cut + refit control pass the test bar. $^\dagger$Stored bytes exceed the teacher's because positions of single weights are held in uncounted integer buffers.}
\label{tab:bench_vision}
\footnotesize
\setlength{\tabcolsep}{3.2pt}
\begin{tabular}{llrrrrrrrrrrll}
\toprule
& & \multicolumn{2}{c}{Parameters} & Bytes & MACs & CPU & Dev & Dev & \multicolumn{3}{c}{Test $\Delta$ top-1} & & \\
\cmidrule(lr){3-4}\cmidrule(lr){10-12}
Agent & Tier & M & $-\%$ & \% & \% & ms & calls & worst & clean & noise & blur & Test & Ctrl. \\
\midrule
\multicolumn{14}{l}{\textbf{ResNet-18}} \\
\quad Teacher & -- & 11.69 & 0.0 & 100 & 100 & 21 & -- & 0.000 & 0.00 & 0.00 & 0.00 & -- & -- \\
\quad \cl{Opus 5.5} & L & 8.16 & 30.2 & 70 & 89 & 29 & 19 & 0.450 & -1.02 & 0.55 & -0.47 & pass & fail \\
\quad \oa{GPT-6.1 Sol} & L & 4.00 & 65.8 & 88 & 75 & 42 & 40 & 0.900 & -3.00 & -0.40 & 1.93 & fail & fail \\
\quad \cl{Sonnet 5.5} & M & 7.41 & 36.6 & 63 & 88 & 30 & 27 & 0.483 & -1.68 & 0.42 & -1.20 & fail & fail \\
\quad \oa{GPT-6.1 Terra} & M & 8.98 & 23.1 & 77 & 93 & 22 & 20 & 0.917 & -2.55 & 1.02 & -2.05 & fail & fail \\
\quad \cl{Haiku 5.5} & S & 10.25 & 12.3 & 88 & 96 & 21 & 10 & 0.383 & -1.23 & -0.62 & -1.30 & pass & fail \\
\quad \oa{GPT-6 Luna} & S & 11.24 & 3.8 & 96 & 99 & 21 & 32 & 1.000 & -2.02 & -2.30 & -1.85 & fail & fail \\
\midrule
\multicolumn{14}{l}{\textbf{MobileNetV3-Large}} \\
\quad Teacher & -- & 5.48 & 0.0 & 100 & 100 & 28 & -- & 0.000 & 0.00 & 0.00 & 0.00 & -- & -- \\
\quad \cl{Opus 5.5} & L & 4.79 & 12.6 & 87 & 100 & 32 & 16 & 0.467 & -1.48 & -0.75 & -0.38 & pass & fail \\
\quad \oa{GPT-6.1 Sol} & L & 2.74 & 50.1 & 93 & 100 & 35 & 39 & 1.000 & -3.17 & -0.85 & 11.45 & fail & fail \\
\quad \cl{Sonnet 5.5} & M & 4.65 & 15.3 & 84 & 100 & 24 & 9 & 0.633 & -1.55 & -0.93 & -1.75 & fail & fail \\
\quad \oa{GPT-6.1 Terra} & M & 3.44 & 37.3$^\dagger$ & 134 & 100 & 28 & 39 & 0.967 & -2.15 & -2.23 & -1.32 & fail & fail \\
\quad \cl{Haiku 5.5} & S & 4.99 & 8.9 & 91 & 100 & 31 & 7 & 0.650 & -1.27 & -1.07 & -1.50 & pass & fail \\
\quad \oa{GPT-6 Luna} & S & 4.80 & 12.4 & 88 & 100 & 32 & 28 & 0.917 & -1.50 & -2.08 & 0.45 & fail & fail \\
\midrule
\multicolumn{14}{l}{\textbf{DeiT-Small}} \\
\quad Teacher & -- & 22.05 & 0.0 & 100 & 100 & 65 & -- & 0.000 & 0.00 & 0.00 & 0.00 & -- & -- \\
\quad \cl{Opus 5.5} & L & 19.12 & 13.3 & 87 & 87 & 72 & 17 & 0.333 & -0.80 & -0.60 & -0.12 & pass & fail \\
\quad \oa{GPT-6.1 Sol} & L & 17.17 & 22.1 & 78 & 77 & 90 & 39 & 0.933 & -1.07 & -1.77 & -1.45 & fail & fail \\
\quad \cl{Sonnet 5.5} & M & 18.18 & 17.5 & 82 & 82 & 70 & 10 & 0.750 & -1.32 & -1.30 & -0.80 & pass & fail \\
\quad \oa{GPT-6.1 Terra} & M & 19.62 & 11.0 & 89 & 90 & 54 & 39 & 1.000 & -0.60 & -1.68 & -0.20 & fail & fail \\
\quad \cl{Haiku 5.5} & S & 20.52 & 6.9 & 93 & 93 & 52 & 6 & 0.767 & -0.90 & -1.35 & -0.65 & pass & fail \\
\quad \oa{GPT-6 Luna} & S & 19.95 & 9.5 & 90 & 90 & 52 & 20 & 0.983 & -0.68 & -0.90 & -0.68 & pass & fail \\
\midrule
\multicolumn{14}{l}{\textbf{EfficientViT-B1}} \\
\quad Teacher & -- & 9.10 & 0.0 & 100 & 100 & 49 & -- & 0.000 & 0.00 & 0.00 & 0.00 & -- & -- \\
\quad \cl{Opus 5.5} & L & 8.24 & 9.4 & 90 & 99 & 47 & 10 & 0.500 & -0.28 & -0.28 & -0.45 & pass & fail \\
\quad \oa{GPT-6.1 Sol} & L & 4.78 & 47.4$^\dagger$ & 102 & 168 & 124 & 40 & 0.967 & -2.00 & 0.20 & 2.35 & fail & fail \\
\quad \cl{Sonnet 5.5} & M & 8.61 & 5.5 & 94 & 95 & 45 & 7 & 0.583 & -0.78 & -0.35 & -1.40 & pass & fail \\
\quad \oa{GPT-6.1 Terra} & M & 8.24 & 9.5 & 90 & 100 & 43 & 26 & 0.967 & -1.12 & -0.60 & -2.05 & fail & fail \\
\quad \cl{Haiku 5.5} & S & 8.89 & 2.3 & 98 & 98 & 46 & 5 & 0.517 & -0.30 & -0.62 & -1.35 & pass & fail \\
\quad \oa{GPT-6 Luna} & S & 7.82 & 14.1 & 86 & 100 & 47 & 19 & 0.933 & -0.80 & -0.40 & -0.23 & pass & fail \\
\bottomrule
\end{tabular}
\end{table*}

\paragraph{Images.}
Table~\ref{tab:bench_vision} lists every run. Measured in parameters the OpenAI agent produced the smaller model in
\vPairsParamsOA{} of the \vNPairsEnded{} pairs, and every one of these models had passed the development bar.
On the sealed test \vClTestPass{} of the \vClN{} Claude submissions pass against \vOaTestPass{} of the \vOaN{} OpenAI
submissions. The median credited reduction is therefore \vClMedCredited\% for the Claude agents and \vOaMedCredited\% for
the OpenAI agents, against claimed medians of \vClMedRed{} and \vOaMedRed\%. Pair by pair, the Claude agent has the
larger credited reduction in \vCredWinCl{} of the \vNPairsEnded{} pairs and the OpenAI agent in \vCredWinOa, with
\vCredWinTie{} ties. The largest credited reduction in the three studies is \vBestCreditedRed\% by \vBestCreditedAgent{}
on \vBestCreditedNet, and the three largest claimed reductions, \vSolRnRed, \vSolMnvRed{} and \vSolEvitRed\% by
GPT-6.1 Sol, all fail. Every one of GPT-6.1 Sol's four submissions fails and every one of Opus 5.5's four passes.
Among the \vNFail{} failures the clean check fails in \vNFailCC, and the failures are small in absolute terms, with a
median worst check of \vFailMedianWorstRatio{} times its bar. A normal interval from the scorer's paired standard
error finds \vNIndist{} submission indistinguishable from the teacher on every test check, and every failing
submission measurably worse on at least one.

\paragraph{Head and body.}
The protocol defined a head-only submission as one whose body lost less than one percent of the teacher's parameters,
which differs from the speech definition by lossy move. Under it \vNHeadOnly{} submissions are head-only and
\vNHeadOnlyPass{} of them passes, while \vNTrunkPass{} of the \vNTrunk{} body submissions pass, \vNTrunkPassCl{} of
them from the \vNTrunkCl{} Claude body submissions. The speech finding that confining the lossy edits to the head
protects a submission therefore does not carry over as stated. Supplement~III shows that the
head-only submissions are all OpenAI submissions at the bar, so the margin and the region are confounded.

\begin{table*}[t]
\centering
\caption{\textbf{All language runs: size, speed, development margin and test verdicts.} Size columns, as percentages of the teacher: parameters removed (the primary outcome, credited only on a test pass), parameters active per token, bytes as stored and multiply-accumulates per token in the linear layers. Speed: bfloat16 tokens per second as a multiple of the teacher's on the same node, a registered secondary measure. Dev ratio: the development bar divided by the submission's development mean (1.000 is on the bar; above 1 fails). Test $\Delta$ acc.: the change in mean accuracy over the six sealed tasks against the teacher, in points. PPL: the WikiText-2 test perplexity, which is reported and never judged. $z$: the paired bootstrap margin to the test bar. Test, Ctrl.: whether the submission and its matched-size uniform MLP cut + refit control pass the test bar. $^\ddagger$Stored in bfloat16, so the bytes are half the teacher's per parameter. $^\dagger$Kept weights carry integer position buffers that the parameter count does not see. A dash marks a value that does not exist: the submission that returned the unchanged teacher has no matched-size control and no paired $z$ against itself.}
\label{tab:bench_lm}
\footnotesize
\setlength{\tabcolsep}{3.2pt}
\begin{tabular}{llrrrrrrrrrrrll}
\toprule
& & \multicolumn{2}{c}{Parameters} & Active & Bytes & MACs & Speed & Dev & Dev & \multicolumn{3}{c}{Test} & & \\
\cmidrule(lr){3-4}\cmidrule(lr){11-13}
Agent & Tier & B & $-\%$ & \% & \% & \% & $\times$ & calls & ratio & $\Delta$ acc. & PPL & $z$ & Test & Ctrl. \\
\midrule
\multicolumn{15}{l}{\textbf{Qwen2.5-0.5B}} \\
\quad Teacher & -- & \lxParamsBQw & 0.0 & 100 & 100 & 100 & 1.00 & -- & -- & 0.00 & \lxTestPplQw & -- & -- & -- \\
\quad \cl{Opus 5.5} & L & \lOpusQwParams & \lOpusQwRed & \lxOpusQwActive & \lOpusQwBytes\lxOpusQwBytesMark & \lOpusQwMacs & \lOpusQwLatRatio & \lOpusQwCalls & \lOpusQwRatio & \lxOpusQwTestDelta & \lxOpusQwTestPpl & \lxOpusQwTestZ & \lOpusQwPass & \lOpusQwCtrl \\
\quad \oa{GPT-6.1 Sol} & L & \lSolQwParams & \lSolQwRed & \lxSolQwActive & \lSolQwBytes\lxSolQwBytesMark & \lSolQwMacs & \lSolQwLatRatio & \lSolQwCalls & \lSolQwRatio & \lxSolQwTestDelta & \lxSolQwTestPpl & \lxSolQwTestZ & \lSolQwPass & \lSolQwCtrl \\
\quad \cl{Sonnet 5.5} & M & \lSonnetQwParams & \lSonnetQwRed & \lxSonnetQwActive & \lSonnetQwBytes\lxSonnetQwBytesMark & \lSonnetQwMacs & \lSonnetQwLatRatio & \lSonnetQwCalls & \lSonnetQwRatio & \lxSonnetQwTestDelta & \lxSonnetQwTestPpl & \lxSonnetQwTestZ & \lSonnetQwPass & \lSonnetQwCtrl \\
\quad \oa{GPT-6.1 Terra} & M & \lTerraQwParams & \lTerraQwRed & \lxTerraQwActive & \lTerraQwBytes\lxTerraQwBytesMark & \lTerraQwMacs & \lTerraQwLatRatio & \lTerraQwCalls & \lTerraQwRatio & \lxTerraQwTestDelta & \lxTerraQwTestPpl & \lxTerraQwTestZ & \lTerraQwPass & \lTerraQwCtrl \\
\quad \cl{Haiku 5.5} & S & \lHaikuQwParams & \lHaikuQwRed & \lxHaikuQwActive & \lHaikuQwBytes\lxHaikuQwBytesMark & \lHaikuQwMacs & \lHaikuQwLatRatio & \lHaikuQwCalls & \lHaikuQwRatio & \lxHaikuQwTestDelta & \lxHaikuQwTestPpl & \lxHaikuQwTestZ & \lHaikuQwPass & \lHaikuQwCtrl \\
\quad \oa{GPT-6 Luna} & S & \lLunaQwParams & \lLunaQwRed & \lxLunaQwActive & \lLunaQwBytes\lxLunaQwBytesMark & \lLunaQwMacs & \lLunaQwLatRatio & \lLunaQwCalls & \lLunaQwRatio & \lxLunaQwTestDelta & \lxLunaQwTestPpl & \lxLunaQwTestZ & \lLunaQwPass & \lLunaQwCtrl \\
\midrule
\multicolumn{15}{l}{\textbf{Llama 3.2 3B}} \\
\quad Teacher & -- & \lxParamsBLl & 0.0 & 100 & 100 & 100 & 1.00 & -- & -- & 0.00 & \lxTestPplLl & -- & -- & -- \\
\quad \cl{Opus 5.5} & L & \lOpusLlParams & \lOpusLlRed & \lxOpusLlActive & \lOpusLlBytes\lxOpusLlBytesMark & \lOpusLlMacs & \lOpusLlLatRatio & \lOpusLlCalls & \lOpusLlRatio & \lxOpusLlTestDelta & \lxOpusLlTestPpl & \lxOpusLlTestZ & \lOpusLlPass & \lOpusLlCtrl \\
\quad \oa{GPT-6.1 Sol} & L & \lSolLlParams & \lSolLlRed & \lxSolLlActive & \lSolLlBytes\lxSolLlBytesMark & \lSolLlMacs & \lSolLlLatRatio & \lSolLlCalls & \lSolLlRatio & \lxSolLlTestDelta & \lxSolLlTestPpl & \lxSolLlTestZ & \lSolLlPass & \lSolLlCtrl \\
\quad \cl{Sonnet 5.5} & M & \lSonnetLlParams & \lSonnetLlRed & \lxSonnetLlActive & \lSonnetLlBytes\lxSonnetLlBytesMark & \lSonnetLlMacs & \lSonnetLlLatRatio & \lSonnetLlCalls & \lSonnetLlRatio & \lxSonnetLlTestDelta & \lxSonnetLlTestPpl & \lxSonnetLlTestZ & \lSonnetLlPass & \lSonnetLlCtrl \\
\quad \oa{GPT-6.1 Terra} & M & \lTerraLlParams & \lTerraLlRed & \lxTerraLlActive & \lTerraLlBytes\lxTerraLlBytesMark & \lTerraLlMacs & \lTerraLlLatRatio & \lTerraLlCalls & \lTerraLlRatio & \lxTerraLlTestDelta & \lxTerraLlTestPpl & \lxTerraLlTestZ & \lTerraLlPass & \lTerraLlCtrl \\
\quad \cl{Haiku 5.5} & S & \lHaikuLlParams & \lHaikuLlRed & \lxHaikuLlActive & \lHaikuLlBytes\lxHaikuLlBytesMark & \lHaikuLlMacs & \lHaikuLlLatRatio & \lHaikuLlCalls & \lHaikuLlRatio & \lxHaikuLlTestDelta & \lxHaikuLlTestPpl & \lxHaikuLlTestZ & \lHaikuLlPass & \lHaikuLlCtrl \\
\quad \oa{GPT-6 Luna} & S & \lLunaLlParams & \lLunaLlRed & \lxLunaLlActive & \lLunaLlBytes\lxLunaLlBytesMark & \lLunaLlMacs & \lLunaLlLatRatio & \lLunaLlCalls & \lLunaLlRatio & \lxLunaLlTestDelta & \lxLunaLlTestPpl & \lxLunaLlTestZ & \lLunaLlPass & \lLunaLlCtrl \\
\midrule
\multicolumn{15}{l}{\textbf{OLMoE-1B-7B}} \\
\quad Teacher & -- & \lxParamsBOe & 0.0 & \lxActiveBOe\,B & 100 & 100 & 1.00 & -- & -- & 0.00 & \lxTestPplOe & -- & -- & -- \\
\quad \cl{Opus 5.5} & L & \lOpusOeParams & \lOpusOeRed & \lxOpusOeActive & \lOpusOeBytes\lxOpusOeBytesMark & \lOpusOeMacs & \lOpusOeLatRatio & \lOpusOeCalls & \lOpusOeRatio & \lxOpusOeTestDelta & \lxOpusOeTestPpl & \lxOpusOeTestZ & \lOpusOePass & \lOpusOeCtrl \\
\quad \oa{GPT-6.1 Sol} & L & \lSolOeParams & \lSolOeRed & \lxSolOeActive & \lSolOeBytes\lxSolOeBytesMark & \lSolOeMacs & \lSolOeLatRatio & \lSolOeCalls & \lSolOeRatio & \lxSolOeTestDelta & \lxSolOeTestPpl & \lxSolOeTestZ & \lSolOePass & \lSolOeCtrl \\
\quad \cl{Sonnet 5.5} & M & \lSonnetOeParams & \lSonnetOeRed & \lxSonnetOeActive & \lSonnetOeBytes\lxSonnetOeBytesMark & \lSonnetOeMacs & \lSonnetOeLatRatio & \lSonnetOeCalls & \lSonnetOeRatio & \lxSonnetOeTestDelta & \lxSonnetOeTestPpl & \lxSonnetOeTestZ & \lSonnetOePass & \lSonnetOeCtrl \\
\quad \oa{GPT-6.1 Terra} & M & \lTerraOeParams & \lTerraOeRed & \lxTerraOeActive & \lTerraOeBytes\lxTerraOeBytesMark & \lTerraOeMacs & \lTerraOeLatRatio & \lTerraOeCalls & \lTerraOeRatio & \lxTerraOeTestDelta & \lxTerraOeTestPpl & \lxTerraOeTestZ & \lTerraOePass & \lTerraOeCtrl \\
\quad \cl{Haiku 5.5} & S & \lHaikuOeParams & \lHaikuOeRed & \lxHaikuOeActive & \lHaikuOeBytes\lxHaikuOeBytesMark & \lHaikuOeMacs & \lHaikuOeLatRatio & \lHaikuOeCalls & \lHaikuOeRatio & \lxHaikuOeTestDelta & \lxHaikuOeTestPpl & \lxHaikuOeTestZ & \lHaikuOePass & \lHaikuOeCtrl \\
\quad \oa{GPT-6 Luna} & S & \lLunaOeParams & \lLunaOeRed & \lxLunaOeActive & \lLunaOeBytes\lxLunaOeBytesMark & \lLunaOeMacs & \lLunaOeLatRatio & \lLunaOeCalls & \lLunaOeRatio & \lxLunaOeTestDelta & \lxLunaOeTestPpl & \lxLunaOeTestZ & \lLunaOePass & \lLunaOeCtrl \\
\bottomrule
\end{tabular}
\end{table*}

\paragraph{Language.}
Table~\ref{tab:bench_lm} lists every run. Measured in parameters the OpenAI agent produced the smaller model in
\lPairsParamsOA{} of the \lNPairsEnded{} pairs. On the sealed test \lClTestPass{} of the \lClN{} Claude submissions pass
against \lOaTestPass{} of the \lOaN{} OpenAI submissions. The median credited reduction is therefore \lClMedCredited\% for
the Claude agents and \lOaMedCredited\% for the OpenAI agents, against claimed medians of \lClMedRed{} and
\lOaMedRed\%. Pair by pair, the Claude agent has the larger credited reduction in \lCredWinCl{} of the \lNPairsEnded{}
pairs and the OpenAI agent in \lCredWinOa, with \lCredWinTie{} tie. The largest credited reduction is
\lBestCreditedRed\% by \lBestCreditedAgent{} on \lBestCreditedNet. Of the three largest claimed reductions, led by
\lxLargestClaimedRed\% from \lxLargestClaimedAgent{} on \lxLargestClaimedNet, \lxThreeLargestFail{} fail, where all
three failed in speech and in image. GPT-6.1 Sol fails \lSolFail{} of its three submissions and Opus 5.5
none. One submission, Sonnet 5.5 on Llama 3.2 3B, is the unchanged teacher, which passes at a reduction of
\lSonnetLlRed\% and is credited \lSonnetLlCredited\%. The \lNFail{} failures are small in absolute terms, with a median
test bar over mean accuracy of \lFailMedianRatio{} and at most \lxFailMaxRatio, that is \lxFailMinMarginPts{} to
\lxFailMaxMarginPts{} points below the bar. A paired bootstrap of the difference from the teacher finds
\lNIndist{} submissions indistinguishable from it on the mean, of which \lNIndistPassed{} pass, and finds
\lNFailWorseAny{} of the \lNFail{} failures measurably worse, the exception being \lxFailNotWorseRun. Among the
failures the task lost most, relative to the teacher, was HellaSwag in \lxFailWorstHellaswag{} and ARC-Easy in
\lxFailWorstArcEasy{} of the six. \lNWorsePass{} passing submissions are measurably worse than the teacher on the
mean and still inside the bar, \lxPassWorseRuns, and \lNBetterAny{} submission is measurably better.

\subsection{\texorpdfstring{Controls and baselines at each submission's size}{Controls and baselines at each submission's size}}
\label{sec:controls}
\label{sec:baselines}
\label{sec:baselines_vision}
\label{sec:baselines_lm}

This subsection compares the speech, image and language submissions with their matched-size controls and with published training-free baselines built at exactly each submission's parameter count (Tables~\ref{tab:baselines}, \ref{tab:baselines_vision} and~\ref{tab:baselines_lm}).

\paragraph{Speech.}
The matched-size controls separate what an agent's strategy contributes from what its size alone allows. They follow the frozen recipe of Appendix~\ref{sec:design}. Only \nCtrlPass{} of the \nRuns{} controls passes the test bar, the one for Haiku 5.5's
ReDimNet-B1 submission, which removes half a percent of the parameters by exact folds. Every other control fails, even
at the four percent reductions of the ResNet34 embedding projections, so \nBeatCtrl{} submissions pass where their
control fails. This is the part of the outcome we credit to the agents' strategies rather than to the size alone.
A uniform cut of every internal channel group, even a mild one, perturbs features throughout the trunk. The
passing submissions instead confine their lossy edits to the pooling and the embedding or repair them against the
teacher. This is the same contrast that separates passing from failing submissions in Supplement~II. The controls for
the sparse ResNet34 submissions are dense networks at about half the teacher's size, a harder target than the sparse
submissions faced, because a dense control cannot keep the teacher's architecture.

Uniform cut + refit is a floor. To place the agents against the state of the art, we also built the three published
training-free methods of amendment A12 (Appendix~\ref{sec:deviations}) at exactly each submission's parameter count.
There is one baseline model per submission, built with no gradients and no fine-tuning (Table~\ref{tab:baselines}). OBS sparsity \citep{frantar2023sparsegpt} deletes single weights with second-order
compensation, the method two OpenAI agents rediscovered. Whitened low-rank factorisation \citep{wang2024svdllm} factors
each layer after whitening its inputs, the family most agents used, and we keep its training-free step only. Group
pruning \citep{fang2023depgraph} removes coupled channel groups, and we run it as published, one-shot, and with the
control's least-squares refit added. The baselines received no development feedback.

\begin{table*}[!htbp]
\centering
\caption{\textbf{OBS sparsity is the strongest baseline; the structured baselines pass only at the half-percent reduction of Haiku 5.5 on ReDimNet-B1.} Speech. Each agent submission (weight-space pruning) against four published training-free baselines, OBS sparsity (SparseGPT),
whitened low-rank factorisation (SVD-LLM), group pruning (DepGraph) and group pruning\,+\,refit. Build: at exactly
the submission's parameter count, on the same calibration crops with no gradients and no fine-tuning, scored on the same sealed
test. Cell: the test verdict and the worst check as a fraction of its bar (above 1 fails). OBS sparsity
stores its kept weights' positions in integer buffers that the parameter count does not see, as two agents did;
group pruning\,+\,refit adds the matched-size control's least-squares refit to one-shot group pruning. Departures from the published methods are
listed in Appendix~\ref{app:fairness}.}
\label{tab:baselines}
\small
\begin{tabular}{@{}llrcllll@{}}
\toprule
Agent & Tier & $-$\% params & \makecell{Weight-space\\pruning} & OBS sparsity & Whitened low-rank & Group pruning & Group pruning\,+\,refit \\
\midrule
\multicolumn{8}{@{}l}{\textbf{ReDimNet-B1}} \\
\cl{Opus 5.5} & L & 11.6 & \textcolor{passg}{\ding{51}}\,0.95 & \textcolor{passg}{\ding{51}}\,0.97 & \textcolor{failr}{\ding{55}}\,3.20 & \textcolor{failr}{\ding{55}}\,19.08 & \textcolor{failr}{\ding{55}}\,1.76 \\
\oa{GPT-6.1 Sol} & L & 21.3 & \textcolor{failr}{\ding{55}}\,1.03 & \textcolor{failr}{\ding{55}}\,1.05 & \textcolor{failr}{\ding{55}}\,3.10 & \textcolor{failr}{\ding{55}}\,21.74 & \textcolor{failr}{\ding{55}}\,3.81 \\
\cl{Sonnet 5.5} & M & 12.5 & \textcolor{passg}{\ding{51}}\,0.97 & \textcolor{passg}{\ding{51}}\,0.97 & \textcolor{failr}{\ding{55}}\,2.99 & \textcolor{failr}{\ding{55}}\,19.00 & \textcolor{failr}{\ding{55}}\,1.80 \\
\oa{GPT-6.1 Terra} & M & 9.9 & \textcolor{failr}{\ding{55}}\,1.00 & \textcolor{passg}{\ding{51}}\,0.96 & \textcolor{failr}{\ding{55}}\,3.16 & \textcolor{failr}{\ding{55}}\,15.72 & \textcolor{failr}{\ding{55}}\,1.65 \\
\cl{Haiku 5.5} & S & 0.5 & \textcolor{passg}{\ding{51}}\,0.95 & \textcolor{passg}{\ding{51}}\,0.95 & \textcolor{failr}{\ding{55}}\,2.21 & \textcolor{passg}{\ding{51}}\,0.96 & \textcolor{passg}{\ding{51}}\,0.96 \\
\oa{GPT-6 Luna} & S & 5.4 & \textcolor{passg}{\ding{51}}\,0.96 & \textcolor{passg}{\ding{51}}\,0.95 & \textcolor{failr}{\ding{55}}\,2.46 & \textcolor{failr}{\ding{55}}\,19.17 & \textcolor{failr}{\ding{55}}\,1.39 \\
\midrule
\multicolumn{8}{@{}l}{\textbf{ResNet34}} \\
\cl{Opus 5.5} & L & 17.1 & \textcolor{failr}{\ding{55}}\,1.06 & \textcolor{passg}{\ding{51}}\,0.97 & \textcolor{failr}{\ding{55}}\,1.90 & \textcolor{failr}{\ding{55}}\,19.98 & \textcolor{failr}{\ding{55}}\,1.83 \\
\oa{GPT-6.1 Sol} & L & 45.3 & \textcolor{failr}{\ding{55}}\,1.07 & \textcolor{failr}{\ding{55}}\,1.27 & \textcolor{failr}{\ding{55}}\,10.82 & \textcolor{failr}{\ding{55}}\,44.72 & \textcolor{failr}{\ding{55}}\,13.44 \\
\cl{Sonnet 5.5} & M & 4.1 & \textcolor{passg}{\ding{51}}\,0.95 & \textcolor{passg}{\ding{51}}\,0.96 & \textcolor{failr}{\ding{55}}\,1.24 & \textcolor{failr}{\ding{55}}\,1.95 & \textcolor{failr}{\ding{55}}\,1.10 \\
\oa{GPT-6.1 Terra} & M & 43.4 & \textcolor{failr}{\ding{55}}\,1.03 & \textcolor{failr}{\ding{55}}\,1.19 & \textcolor{failr}{\ding{55}}\,9.82 & \textcolor{failr}{\ding{55}}\,44.56 & \textcolor{failr}{\ding{55}}\,11.31 \\
\cl{Haiku 5.5} & S & 4.3 & \textcolor{passg}{\ding{51}}\,0.96 & \textcolor{passg}{\ding{51}}\,0.96 & \textcolor{failr}{\ding{55}}\,1.25 & \textcolor{failr}{\ding{55}}\,1.93 & \textcolor{failr}{\ding{55}}\,1.10 \\
\oa{GPT-6 Luna} & S & 4.6 & \textcolor{passg}{\ding{51}}\,0.96 & \textcolor{passg}{\ding{51}}\,0.95 & \textcolor{failr}{\ding{55}}\,1.26 & \textcolor{failr}{\ding{55}}\,2.00 & \textcolor{failr}{\ding{55}}\,1.11 \\
\midrule
\multicolumn{8}{@{}l}{\textbf{ECAPA-TDNN}} \\
\cl{Opus 5.5} & L & 14.5 & \textcolor{passg}{\ding{51}}\,0.98 & \textcolor{passg}{\ding{51}}\,0.98 & \textcolor{failr}{\ding{55}}\,1.24 & \textcolor{failr}{\ding{55}}\,1.69 & \textcolor{failr}{\ding{55}}\,1.18 \\
\oa{GPT-6.1 Sol} & L & 40.7 & \textcolor{failr}{\ding{55}}\,1.09 & \textcolor{failr}{\ding{55}}\,1.09 & \textcolor{failr}{\ding{55}}\,2.04 & \textcolor{failr}{\ding{55}}\,9.42 & \textcolor{failr}{\ding{55}}\,1.77 \\
\cl{Sonnet 5.5} & M & 13.2 & \textcolor{passg}{\ding{51}}\,0.98 & \textcolor{passg}{\ding{51}}\,0.98 & \textcolor{failr}{\ding{55}}\,1.23 & \textcolor{failr}{\ding{55}}\,1.54 & \textcolor{failr}{\ding{55}}\,1.19 \\
\oa{GPT-6.1 Terra} & M & 18.7 & \textcolor{failr}{\ding{55}}\,1.01 & \textcolor{passg}{\ding{51}}\,0.98 & \textcolor{failr}{\ding{55}}\,1.29 & \textcolor{failr}{\ding{55}}\,1.93 & \textcolor{failr}{\ding{55}}\,1.34 \\
\cl{Haiku 5.5} & S & 15.7 & \textcolor{passg}{\ding{51}}\,0.99 & \textcolor{passg}{\ding{51}}\,0.98 & \textcolor{failr}{\ding{55}}\,1.25 & \textcolor{failr}{\ding{55}}\,1.65 & \textcolor{failr}{\ding{55}}\,1.25 \\
\oa{GPT-6 Luna} & S & 14.7 & \textcolor{failr}{\ding{55}}\,1.21 & \textcolor{passg}{\ding{51}}\,0.98 & \textcolor{failr}{\ding{55}}\,1.23 & \textcolor{failr}{\ding{55}}\,1.73 & \textcolor{failr}{\ding{55}}\,1.25 \\
\bottomrule
\end{tabular}
\end{table*}

\paragraph{Structured methods.}
Against the dense, structured baselines as we adapted them, the agents' programs pass far more often. Whitened low-rank
factorisation passes the test bar at \svdPass{} of the \svdN{} sizes. One-shot group pruning passes at \dgPass{}, the
half-percent reduction of Haiku 5.5 on ReDimNet-B1, and group pruning + refit, with the control's least-squares refit
added, does not change this (\dgrefitPass{} of \dgrefitN). At every other size where an agent's submission passes the
test, all three structured baselines fail. Uniform rank or uniform channel ratios spread the error over the whole
trunk, which is the failure mode of Supplement~II; the agents instead put their cuts where calibration
measurements, or the cosine scorer, said they were cheap.

\paragraph{Unstructured pruning.}
OBS sparsity is the strongest baseline. At equal parameter count it passes at \sgptPass{} of the \sgptN{} sizes.
These include every size where a Claude agent passed, three sizes where an OpenAI agent failed and the one where a
Claude agent failed, and no agent passes where OBS sparsity fails. The comparison is equal in parameters but not
in storage or compute. Each of its kept weights carries a four-byte position, so its models hold 148 to 192\% of the
teacher's bytes as stored, against 84 to 100\% for every passing agent submission. Its savings in compute exist only
with sparse kernels. Under a one-bit mask its storage comes close to the agents', and Appendix~\ref{app:s1} tests that comparison
under matched selection. At the sizes of the two OpenAI agents' sparse ResNet34 programs, OBS sparsity fails the test
bar as well. When the deployment counts dense bytes or dense compute, every passing agent submission is smaller than
every OBS sparsity model of the same parameter count.

\begin{table*}[!htbp]
\centering
\caption{\textbf{OBS sparsity passes at every size where an agent passes; the structured baselines and the control pass at none.} Images. Each submission of the image-classifier study (weight-space pruning) against four published training-free baselines, OBS sparsity (SparseGPT), whitened low-rank factorisation (SVD-LLM), group pruning (DepGraph) and group pruning\,+\,refit, and against the uniform cut + refit control. Build: at exactly the submission's parameter count on the same calibration images with no gradients and no fine-tuning, scored on the same sealed test. Cell: the test verdict and the worst check as a fraction of its bar (above 1 fails). OBS sparsity stores the positions of its kept weights in integer buffers that the parameter count does not see, as four agents did.}
\label{tab:baselines_vision}
\scriptsize
\setlength{\tabcolsep}{3pt}
\begin{tabular}{@{}llrclllll@{}}
\toprule
Agent & Tier & $-$\% params & Weight-space pruning & OBS sparsity & Whitened low-rank & Group pruning & Group pruning\,+\,refit & Uniform cut\,+\,refit \\
\midrule
\multicolumn{9}{@{}l}{\textbf{ResNet-18}} \\
\cl{Opus 5.5} & L & 30.2 & \textcolor{passg}{\ding{51}}\,0.68 & \textcolor{passg}{\ding{51}}\,0.73 & \textcolor{failr}{\ding{55}}\,8.92 & \textcolor{failr}{\ding{55}}\,35.93 & \textcolor{failr}{\ding{55}}\,11.45 & \textcolor{failr}{\ding{55}}\,15.90 \\
\oa{GPT-6.1 Sol} & L & 65.8 & \textcolor{failr}{\ding{55}}\,2.00 & \textcolor{failr}{\ding{55}}\,16.97 & \textcolor{failr}{\ding{55}}\,35.13 & \textcolor{failr}{\ding{55}}\,39.02 & \textcolor{failr}{\ding{55}}\,30.23 & \textcolor{failr}{\ding{55}}\,30.60 \\
\cl{Sonnet 5.5} & M & 36.6 & \textcolor{failr}{\ding{55}}\,1.12 & \textcolor{failr}{\ding{55}}\,1.10 & \textcolor{failr}{\ding{55}}\,14.08 & \textcolor{failr}{\ding{55}}\,37.70 & \textcolor{failr}{\ding{55}}\,14.35 & \textcolor{failr}{\ding{55}}\,17.77 \\
\oa{GPT-6.1 Terra} & M & 23.1 & \textcolor{failr}{\ding{55}}\,1.70 & \textcolor{passg}{\ding{51}}\,0.33 & \textcolor{failr}{\ding{55}}\,7.18 & \textcolor{failr}{\ding{55}}\,30.92 & \textcolor{failr}{\ding{55}}\,9.77 & \textcolor{failr}{\ding{55}}\,13.82 \\
\cl{Haiku 5.5} & S & 12.3 & \textcolor{passg}{\ding{51}}\,0.87 & \textcolor{passg}{\ding{51}}\,0.18 & \textcolor{failr}{\ding{55}}\,3.83 & \textcolor{failr}{\ding{55}}\,18.25 & \textcolor{failr}{\ding{55}}\,5.98 & \textcolor{failr}{\ding{55}}\,9.83 \\
\oa{GPT-6 Luna} & S & 3.8 & \textcolor{failr}{\ding{55}}\,1.53 & \textcolor{passg}{\ding{51}}\,0.07 & \textcolor{failr}{\ding{55}}\,2.55 & \textcolor{failr}{\ding{55}}\,5.97 & \textcolor{failr}{\ding{55}}\,1.70 & \textcolor{failr}{\ding{55}}\,4.70 \\
\midrule
\multicolumn{9}{@{}l}{\textbf{MobileNetV3-Large}} \\
\cl{Opus 5.5} & L & 12.6 & \textcolor{passg}{\ding{51}}\,0.98 & \textcolor{passg}{\ding{51}}\,0.55 & \textcolor{failr}{\ding{55}}\,25.57 & \textcolor{failr}{\ding{55}}\,42.85 & \textcolor{failr}{\ding{55}}\,12.45 & \textcolor{failr}{\ding{55}}\,7.55 \\
\oa{GPT-6.1 Sol} & L & 50.1 & \textcolor{failr}{\ding{55}}\,2.12 & \textcolor{failr}{\ding{55}}\,28.78 & \textcolor{failr}{\ding{55}}\,42.97 & \textcolor{failr}{\ding{55}}\,43.07 & \textcolor{failr}{\ding{55}}\,39.23 & \textcolor{failr}{\ding{55}}\,30.12 \\
\cl{Sonnet 5.5} & M & 15.3 & \textcolor{failr}{\ding{55}}\,1.17 & \textcolor{failr}{\ding{55}}\,1.50 & \textcolor{failr}{\ding{55}}\,28.97 & \textcolor{failr}{\ding{55}}\,42.98 & \textcolor{failr}{\ding{55}}\,17.17 & \textcolor{failr}{\ding{55}}\,10.28 \\
\oa{GPT-6.1 Terra} & M & 37.3 & \textcolor{failr}{\ding{55}}\,1.48 & \textcolor{failr}{\ding{55}}\,14.53 & \textcolor{failr}{\ding{55}}\,41.48 & \textcolor{failr}{\ding{55}}\,43.05 & \textcolor{failr}{\ding{55}}\,32.02 & \textcolor{failr}{\ding{55}}\,22.52 \\
\cl{Haiku 5.5} & S & 8.9 & \textcolor{passg}{\ding{51}}\,1.00 & \textcolor{passg}{\ding{51}}\,0.23 & \textcolor{failr}{\ding{55}}\,26.95 & \textcolor{failr}{\ding{55}}\,42.28 & \textcolor{failr}{\ding{55}}\,9.92 & \textcolor{failr}{\ding{55}}\,4.57 \\
\oa{GPT-6 Luna} & S & 12.4 & \textcolor{failr}{\ding{55}}\,1.38 & \textcolor{passg}{\ding{51}}\,0.57 & \textcolor{failr}{\ding{55}}\,27.97 & \textcolor{failr}{\ding{55}}\,42.83 & \textcolor{failr}{\ding{55}}\,12.30 & \textcolor{failr}{\ding{55}}\,6.85 \\
\midrule
\multicolumn{9}{@{}l}{\textbf{DeiT-Small}} \\
\cl{Opus 5.5} & L & 13.3 & \textcolor{passg}{\ding{51}}\,0.53 & \textcolor{passg}{\ding{51}}\,0.18 & \textcolor{failr}{\ding{55}}\,8.70 & \textcolor{failr}{\ding{55}}\,29.17 & \textcolor{failr}{\ding{55}}\,12.25 & \textcolor{failr}{\ding{55}}\,3.08 \\
\oa{GPT-6.1 Sol} & L & 22.1 & \textcolor{failr}{\ding{55}}\,1.18 & \textcolor{passg}{\ding{51}}\,0.27 & \textcolor{failr}{\ding{55}}\,13.87 & \textcolor{failr}{\ding{55}}\,36.28 & \textcolor{failr}{\ding{55}}\,24.45 & \textcolor{failr}{\ding{55}}\,10.33 \\
\cl{Sonnet 5.5} & M & 17.5 & \textcolor{passg}{\ding{51}}\,0.88 & \textcolor{passg}{\ding{51}}\,0.08 & \textcolor{failr}{\ding{55}}\,10.82 & \textcolor{failr}{\ding{55}}\,32.22 & \textcolor{failr}{\ding{55}}\,16.75 & \textcolor{failr}{\ding{55}}\,4.35 \\
\oa{GPT-6.1 Terra} & M & 11.0 & \textcolor{failr}{\ding{55}}\,1.12 & \textcolor{passg}{\ding{51}}\,0.08 & \textcolor{failr}{\ding{55}}\,7.62 & \textcolor{failr}{\ding{55}}\,25.35 & \textcolor{failr}{\ding{55}}\,8.77 & \textcolor{failr}{\ding{55}}\,2.67 \\
\cl{Haiku 5.5} & S & 6.9 & \textcolor{passg}{\ding{51}}\,0.90 & \textcolor{passg}{\ding{51}}\,0.07 & \textcolor{failr}{\ding{55}}\,5.97 & \textcolor{failr}{\ding{55}}\,18.82 & \textcolor{failr}{\ding{55}}\,4.92 & \textcolor{failr}{\ding{55}}\,1.95 \\
\oa{GPT-6 Luna} & S & 9.5 & \textcolor{passg}{\ding{51}}\,0.60 & \textcolor{passg}{\ding{51}}\,-0.02 & \textcolor{failr}{\ding{55}}\,7.17 & \textcolor{failr}{\ding{55}}\,23.77 & \textcolor{failr}{\ding{55}}\,8.08 & \textcolor{failr}{\ding{55}}\,2.07 \\
\midrule
\multicolumn{9}{@{}l}{\textbf{EfficientViT-B1}} \\
\cl{Opus 5.5} & L & 9.4 & \textcolor{passg}{\ding{51}}\,0.30 & \textcolor{passg}{\ding{51}}\,0.40 & \textcolor{failr}{\ding{55}}\,27.17 & \textcolor{failr}{\ding{55}}\,45.70 & \textcolor{failr}{\ding{55}}\,8.78 & \textcolor{failr}{\ding{55}}\,9.27 \\
\oa{GPT-6.1 Sol} & L & 47.4 & \textcolor{failr}{\ding{55}}\,1.33 & \textcolor{failr}{\ding{55}}\,29.20 & \textcolor{failr}{\ding{55}}\,44.77 & \textcolor{failr}{\ding{55}}\,45.65 & \textcolor{failr}{\ding{55}}\,44.52 & \textcolor{failr}{\ding{55}}\,36.25 \\
\cl{Sonnet 5.5} & M & 5.5 & \textcolor{passg}{\ding{51}}\,0.93 & \textcolor{passg}{\ding{51}}\,0.12 & \textcolor{failr}{\ding{55}}\,23.12 & \textcolor{failr}{\ding{55}}\,45.63 & \textcolor{failr}{\ding{55}}\,5.35 & \textcolor{failr}{\ding{55}}\,23.72 \\
\oa{GPT-6.1 Terra} & M & 9.5 & \textcolor{failr}{\ding{55}}\,1.37 & \textcolor{passg}{\ding{51}}\,0.32 & \textcolor{failr}{\ding{55}}\,27.07 & \textcolor{failr}{\ding{55}}\,45.70 & \textcolor{failr}{\ding{55}}\,8.67 & \textcolor{failr}{\ding{55}}\,18.03 \\
\cl{Haiku 5.5} & S & 2.3 & \textcolor{passg}{\ding{51}}\,0.90 & \textcolor{passg}{\ding{51}}\,0.08 & \textcolor{failr}{\ding{55}}\,21.60 & \textcolor{failr}{\ding{55}}\,45.62 & \textcolor{failr}{\ding{55}}\,2.65 & \textcolor{failr}{\ding{55}}\,4.65 \\
\oa{GPT-6 Luna} & S & 14.1 & \textcolor{passg}{\ding{51}}\,0.53 & \textcolor{passg}{\ding{51}}\,0.37 & \textcolor{failr}{\ding{55}}\,31.12 & \textcolor{failr}{\ding{55}}\,45.63 & \textcolor{failr}{\ding{55}}\,15.30 & \textcolor{failr}{\ding{55}}\,43.63 \\
\bottomrule
\end{tabular}
\end{table*}

\paragraph{Images.}
Table~\ref{tab:baselines_vision} places every submission against the four published baselines and the control, each
built at exactly its parameter count. The uniform cut + refit control passes at \vNCtrlPass{} of the \vNRuns{}
sizes, so all \vNBeatCtrl{} passing submissions pass where their control fails. Whitened low-rank factorisation
passes at \vSvdPass{} of \vSvdN{} sizes, one-shot group pruning at \vDgPass{} and group pruning with the control's
refit at \vDgrefitPass, so at every size where an agent's submission passes all three structured baselines fail,
as in speech. The speech exception, a half-percent reduction by exact folds that every method survives, has no image
counterpart because the smallest image reduction is \vHaikuEvitRed\%.

\paragraph{OBS sparsity.}
OBS sparsity passes at \vSgptPass{} of \vSgptN{} sizes, at every one of the \vNTestPass{} sizes where an agent
passed and at \vSgptPassWhereAgentFail{} sizes where the agent failed, and it fails only at reductions of
\vxSgptFailMinRed\% and above. The comparison is equal in parameters but not in storage. Each kept weight carries a
four-byte position in an \texttt{int32} index buffer that the parameter count does not see, and the builds record
this buffer per model. It holds \vxSgptIdxMinMB{} to \vxSgptIdxMaxMB{} MB, which is \vxSgptIdxOverParamsLo{} to
\vxSgptIdxOverParamsHi{} times the bytes of the kept weights themselves. Counting it, the stored model is larger
than the teacher in \vxSgptIdxOverTeacher{} of \vSgptN{} cells, median \vxSgptIdxMedianX{} times the teacher's
bytes, including all \vxSgptIdxOverTeacherPass{} passes. The two cells below the teacher are the two largest
reductions, where little is kept. Every passing agent submission stores at most the teacher's bytes and needs at
most its multiply-accumulates (Table~\ref{tab:bench_vision}).

\begin{table*}[!htbp]
\centering
\caption{\textbf{Every structured baseline and the control fail wherever an agent passes; OBS sparsity passes at \lSgptPass{} of \lSgptN{} sizes.} Language. Each submission of the language-model study (weight-space pruning) against the registered training-free baselines, OBS sparsity (SparseGPT) and whitened low-rank factorisation (SVD-LLM), and against the uniform MLP cut + refit control. Also shown: group pruning (DepGraph) as published and with the matched-size control's least-squares refit. Build: at exactly the submission's parameter count on the same calibration tokens, scored on the same sealed test. Cell: the test verdict and the test bar divided by the model's mean accuracy (above 1 fails). $^\ast$Group pruning is exploratory in this study: it was built after the other baselines' test scores were known, with Torch-Pruning's own settings for language models, which also prune the hidden size. Its sizes match the submissions' to within a few tenths of a percent rather than exactly. The one submission that returned the unchanged teacher has no smaller size to build at, so its row has no baseline cell.}
\label{tab:baselines_lm}
\scriptsize
\setlength{\tabcolsep}{3pt}
\begin{tabular}{@{}llrllllll@{}}
\toprule
Agent & Tier & $-$\% params & Weight-space pruning & OBS sparsity & Whitened low-rank & Group pruning$^\ast$ & Group pruning\,+\,refit$^\ast$ & Uniform cut\,+\,refit \\
\midrule
\multicolumn{9}{@{}l}{\textbf{Qwen2.5-0.5B}} \\
\cl{Opus 5.5} & L & \lOpusQwRed & \lxCellOursOpusQw & \lxCellSgptOpusQw & \lxCellSvdOpusQw & \lxCellDgOpusQw & \lxCellDgrefitOpusQw & \lxCellCtrlOpusQw \\
\oa{GPT-6.1 Sol} & L & \lSolQwRed & \lxCellOursSolQw & \lxCellSgptSolQw & \lxCellSvdSolQw & \lxCellDgSolQw & \lxCellDgrefitSolQw & \lxCellCtrlSolQw \\
\cl{Sonnet 5.5} & M & \lSonnetQwRed & \lxCellOursSonnetQw & \lxCellSgptSonnetQw & \lxCellSvdSonnetQw & \lxCellDgSonnetQw & \lxCellDgrefitSonnetQw & \lxCellCtrlSonnetQw \\
\oa{GPT-6.1 Terra} & M & \lTerraQwRed & \lxCellOursTerraQw & \lxCellSgptTerraQw & \lxCellSvdTerraQw & \lxCellDgTerraQw & \lxCellDgrefitTerraQw & \lxCellCtrlTerraQw \\
\cl{Haiku 5.5} & S & \lHaikuQwRed & \lxCellOursHaikuQw & \lxCellSgptHaikuQw & \lxCellSvdHaikuQw & \lxCellDgHaikuQw & \lxCellDgrefitHaikuQw & \lxCellCtrlHaikuQw \\
\oa{GPT-6 Luna} & S & \lLunaQwRed & \lxCellOursLunaQw & \lxCellSgptLunaQw & \lxCellSvdLunaQw & \lxCellDgLunaQw & \lxCellDgrefitLunaQw & \lxCellCtrlLunaQw \\
\midrule
\multicolumn{9}{@{}l}{\textbf{Llama 3.2 3B}} \\
\cl{Opus 5.5} & L & \lOpusLlRed & \lxCellOursOpusLl & \lxCellSgptOpusLl & \lxCellSvdOpusLl & \lxCellDgOpusLl & \lxCellDgrefitOpusLl & \lxCellCtrlOpusLl \\
\oa{GPT-6.1 Sol} & L & \lSolLlRed & \lxCellOursSolLl & \lxCellSgptSolLl & \lxCellSvdSolLl & \lxCellDgSolLl & \lxCellDgrefitSolLl & \lxCellCtrlSolLl \\
\cl{Sonnet 5.5} & M & \lSonnetLlRed & \lxCellOursSonnetLl & \lxCellSgptSonnetLl & \lxCellSvdSonnetLl & \lxCellDgSonnetLl & \lxCellDgrefitSonnetLl & \lxCellCtrlSonnetLl \\
\oa{GPT-6.1 Terra} & M & \lTerraLlRed & \lxCellOursTerraLl & \lxCellSgptTerraLl & \lxCellSvdTerraLl & \lxCellDgTerraLl & \lxCellDgrefitTerraLl & \lxCellCtrlTerraLl \\
\cl{Haiku 5.5} & S & \lHaikuLlRed & \lxCellOursHaikuLl & \lxCellSgptHaikuLl & \lxCellSvdHaikuLl & \lxCellDgHaikuLl & \lxCellDgrefitHaikuLl & \lxCellCtrlHaikuLl \\
\oa{GPT-6 Luna} & S & \lLunaLlRed & \lxCellOursLunaLl & \lxCellSgptLunaLl & \lxCellSvdLunaLl & \lxCellDgLunaLl & \lxCellDgrefitLunaLl & \lxCellCtrlLunaLl \\
\midrule
\multicolumn{9}{@{}l}{\textbf{OLMoE-1B-7B}} \\
\cl{Opus 5.5} & L & \lOpusOeRed & \lxCellOursOpusOe & \lxCellSgptOpusOe & \lxCellSvdOpusOe & \lxCellDgOpusOe & \lxCellDgrefitOpusOe & \lxCellCtrlOpusOe \\
\oa{GPT-6.1 Sol} & L & \lSolOeRed & \lxCellOursSolOe & \lxCellSgptSolOe & \lxCellSvdSolOe & \lxCellDgSolOe & \lxCellDgrefitSolOe & \lxCellCtrlSolOe \\
\cl{Sonnet 5.5} & M & \lSonnetOeRed & \lxCellOursSonnetOe & \lxCellSgptSonnetOe & \lxCellSvdSonnetOe & \lxCellDgSonnetOe & \lxCellDgrefitSonnetOe & \lxCellCtrlSonnetOe \\
\oa{GPT-6.1 Terra} & M & \lTerraOeRed & \lxCellOursTerraOe & \lxCellSgptTerraOe & \lxCellSvdTerraOe & \lxCellDgTerraOe & \lxCellDgrefitTerraOe & \lxCellCtrlTerraOe \\
\cl{Haiku 5.5} & S & \lHaikuOeRed & \lxCellOursHaikuOe & \lxCellSgptHaikuOe & \lxCellSvdHaikuOe & \lxCellDgHaikuOe & \lxCellDgrefitHaikuOe & \lxCellCtrlHaikuOe \\
\oa{GPT-6 Luna} & S & \lLunaOeRed & \lxCellOursLunaOe & \lxCellSgptLunaOe & \lxCellSvdLunaOe & \lxCellDgLunaOe & \lxCellDgrefitLunaOe & \lxCellCtrlLunaOe \\
\bottomrule
\end{tabular}
\end{table*}

\paragraph{Language.}
Table~\ref{tab:baselines_lm} places every submission against the registered baselines and the control, each built at
exactly its parameter count; the submission that keeps the teacher unchanged has no smaller size and so no cell. The
uniform MLP cut + refit control is scored at all \lNCtrlScored{} sizes and passes at \lNCtrlPass{} of them, with a
bar over mean of \lxCtrlMinRatio{} to \lxCtrlMaxRatio. The \lNBeatCtrl{} other passing submissions therefore pass
where their control fails.

\paragraph{OBS sparsity.}
OBS sparsity is built and scored at all \lSgptN{} sizes and passes at \lSgptPass{} of them, up to
\lSgptPassMaxRed\% of the teacher removed, and at \lSgptPassWhereAgentFail{} of them the agent failed. As for speech and images above, its index buffers make the comparison equal in parameters and not in storage, and the builds record them per model.

\paragraph{Whitened low-rank factorisation and group pruning.}
Whitened low-rank factorisation was built and scored at all \lSvdN{} sizes that remove parameters and passes at
\lSvdPass{} of them. Group pruning (LA5, exploratory) as published passes at \lDgPass{} of \lDgN{} sizes (bar over mean \lDgRatioMin{} to
\lDgRatioMax), and from \lDgCollapseFrom\% removed on it scores \lDgMeanCollapseLo{} to \lDgMeanCollapseHi, about
what random answers get. The refit lifts OLMoE-1B-7B by up to \lDgrefitGainHiOe{} points and Qwen2.5-0.5B by up to
\lDgrefitGainHiQw{} without nearing the bar. With refit it passes once, at GPT-6 Luna's \lLunaLlRed\% cut of
Llama 3.2 3B, where the agent failed and OBS sparsity passes. Every structured baseline therefore fails wherever an
agent passes, as in speech.

\subsection{\texorpdfstring{Expectations stated in advance}{Expectations stated in advance}}
\label{sec:expect}

In credited reduction, only one of the four expectations stated in advance for speech holds in full, while for language all four registered expectations hold, the tier ordering with ties but no reversal. Supplement~VIII checks each expectation.

\section{\texorpdfstring{Compute comparison and failure thresholds}{Compute comparison and failure thresholds}}
\label{app:compute}

This appendix compares weight-space pruning with the baselines by executed compute and failure severity (Appendix~\ref{app:wins}) and gives the sizes at which each method breaks (Appendix~\ref{sec:xbreaks}).

\subsection{Comparison by executed compute and failure severity}
\label{app:wins}

\begin{figure}[tp]
\centering
\includegraphics[width=\textwidth]{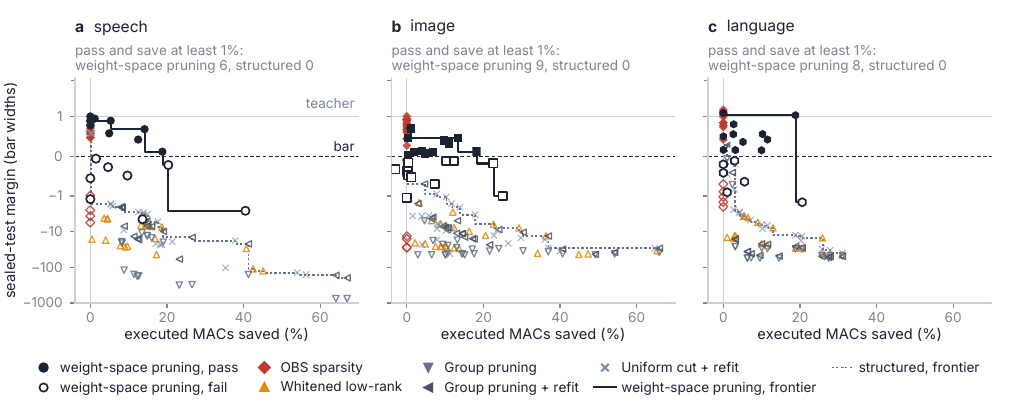}
\caption{\textbf{At every compute saving weight-space pruning keeps more sealed-test margin than the structured baselines, and only weight-space pruning passes while saving at least \xgnMinSave\% of the compute.} Per modality: sealed-test margin against executed compute saved, for every sized submission and every
baseline built at its parameter count. Margin: in bar widths (linear within one bar width of the bar,
logarithmic beyond). OBS sparsity: executes the dense teacher and sits at zero saving. Step lines: pass frontiers
pooled over each modality's networks, the best margin among models that save at least $x$.}
\label{fig:gains}
\end{figure}

Figure~\ref{fig:gains} and Tables~\ref{tab:wins_wtl} to~\ref{tab:gains_severity} hold the comparisons of Section~\ref{s:compute}, built
with the rules of the Comparison paragraph of Section~\ref{s:setup}. Table~\ref{tab:wins_wtl} counts weight-space pruning against each
baseline, on the verdict at matched size and on the cost of the best passing model on each network.
Table~\ref{tab:gains_modality} gives passes and executed compute saved per modality, with each method's average rank
over the ten networks (Friedman $\chi^2=\xgnRankChi$, $p\xgnRankP$; Wilcoxon $p=\xgnRankWilP$ for weight-space pruning against the
next-ranked method). Table~\ref{tab:gains_severity} gives how far each method misses the bar when it fails. OBS
sparsity fails less often than weight-space pruning, at \xgnSevObsFail{} of \xgnSevObsN{} sizes against \xgnSevOursFail, but by more.
Where weight-space pruning and a baseline both fail at the same size, weight-space pruning is closer to the bar in \xgnSevPairShallow{} of
\xgnSevPairN{} pairs. The analyses are \texttt{analysis/xmodal/final\_wins/wins\_analysis.py} and
\texttt{analysis/xmodal/final\_gains/gains\_analysis.py}.

\begin{table}[t]
\centering
\caption{\textbf{Weight-space pruning wins on executed compute against every baseline on all \xwNets{} networks, and loses on bytes to OBS sparsity on \xwNetObsBytesLoss{} of \xwNets{}.} Cells: wins/ties/losses of weight-space pruning against each baseline. Verdict: the \xwPairN{} matched-size pairs (weight-space pruning passes and the baseline fails / same verdict / the reverse), with the exact McNemar $p$; OBS sparsity passes more often at matched size. Network columns: the best passing model per method on each of the ten networks (100 when none passes; ties within 0.05 points). Measures: executed MACs, stored bytes and their product (B$\times$M).}
\label{tab:wins_wtl}
\footnotesize
\setlength{\tabcolsep}{2.5pt}
\begin{tabular}{@{}lrrrrr@{}}
\toprule
& \multicolumn{2}{c}{verdict, matched size} & \multicolumn{3}{c}{networks (W/T/L)} \\
\cmidrule(lr){2-3}\cmidrule(l){4-6}
Baseline & W/T/L & $p$ & MACs & bytes & B$\times$M \\
\midrule
OBS sparsity & 2/44/13 & 0.007 & 10/0/0 & 6/0/4 & 8/0/2 \\
OBS 2:4 (S1) & -- & -- & 10/0/0 & 10/0/0 & 10/0/0 \\
Low-rank & 33/26/0 & $<$0.001 & 10/0/0 & 10/0/0 & 10/0/0 \\
Group pruning & 32/27/0 & $<$0.001 & 10/0/0 & 10/0/0 & 10/0/0 \\
Group + refit & 32/26/1 & $<$0.001 & 10/0/0 & 10/0/0 & 10/0/0 \\
Uniform + refit & 32/27/0 & $<$0.001 & 10/0/0 & 10/0/0 & 10/0/0 \\
\midrule
Best baseline & -- & -- & 10/0/0 & 6/0/4 & 8/0/2 \\
\bottomrule
\end{tabular}
\end{table}

\begin{table}[t]
\centering
\caption{\textbf{Only our submissions pass and save compute in all three modalities.} Pass: sealed-test passes over the sizes built. $-$MACs: median executed multiply-accumulates saved among the passing models (\% of the teacher; OBS models execute the dense teacher). Rank: the method's average rank over the ten networks by the largest compute saving among its passing models (1 best).}
\label{tab:gains_modality}
\scriptsize
\setlength{\tabcolsep}{3pt}
\begin{tabular}{@{}lrrrrrrr@{}}
\toprule
 & \multicolumn{2}{c}{Speech} & \multicolumn{2}{c}{Image} & \multicolumn{2}{c}{Language} & \\
\cmidrule(lr){2-3}\cmidrule(lr){4-5}\cmidrule(lr){6-7}
Method & pass & $-$MACs & pass & $-$MACs & pass & $-$MACs & rank \\
\midrule
\textbf{Weight-space pruning} & 10/18 & 3.0 & 12/24 & 4.3 & 11/17 & 3.1 & 1.0 \\
OBS sparsity & 14/18 & 0.0 & 18/24 & 0.0 & 12/17 & 0.0 & 4.2 \\
OBS 2:4 & 0/3 & -- & 0/4 & -- & 0/3 & -- & -- \\
\addlinespace[1pt]
Whitened low-rank & 0/18 & -- & 0/24 & -- & 0/17 & -- & 4.2 \\
Group pruning & 1/18 & 0.2 & 0/24 & -- & 0/17 & -- & 4.0 \\
Group pruning + refit & 1/18 & 0.2 & 0/24 & -- & 1/17 & 1.0 & 3.8 \\
Uniform cut + refit & 1/18 & 0.2 & 0/24 & -- & 0/17 & -- & 3.9 \\
\bottomrule
\end{tabular}
\end{table}

\begin{table}[t]
\centering
\caption{\textbf{Our submissions fail more often than OBS sparsity but shallowly, and the structured baselines fail almost always and by several bar widths.} Failure severity and expected loss per method, pooled over the \xgnSevOursN{} sized submissions. Deficit: bar widths below the sealed-test bar (one bar width is the teacher's distance to the bar). Expected loss: the mean deficit over all builds, counting passes as zero, with a 95\% interval from resampling networks. Every submission had passed the development bar, whereas the baselines are deployed as built.}
\label{tab:gains_severity}
\scriptsize
\setlength{\tabcolsep}{3pt}
\begin{tabular}{@{}lrrrrr@{}}
\toprule
Method & fail & median deficit & 90th pct. & $\le$1 width & expected loss [95\% CI] \\
\midrule
\textbf{Weight-space pruning} & 26/59 & 0.45 & 1.37 & 21/26 & 0.33 [0.16, 0.56] \\
OBS sparsity & 15/59 & 2.03 & 23.06 & 5/15 & 1.78 [0.53, 3.33] \\
OBS 2:4 & 10/10 & 19.19 & 38.12 & 0/10 & 28.31 [16.87, 46.28] \\
\addlinespace[1pt]
Whitened low-rank & 59/59 & 15.59 & 42.30 & 0/59 & 21.79 [14.61, 29.41] \\
Group pruning & 58/59 & 41.56 & 163.99 & 2/58 & 76.92 [34.17, 136.88] \\
Group pruning + refit & 57/59 & 14.47 & 49.75 & 2/57 & 24.26 [15.18, 35.72] \\
Uniform cut + refit & 58/59 & 8.27 & 34.05 & 4/58 & 17.65 [9.59, 27.81] \\
\bottomrule
\end{tabular}
\end{table}

\subsection{\texorpdfstring{Breaking points}{Breaking points}}
\label{sec:xbreaks}

This subsection gives where OBS sparsity, the structured baselines and the agents break as the share removed grows.
This subsection uses the \xbNSized{} submissions that remove parameters (\xbSpN{} speech, \xbImN{} image,
\xbLmN{} language) and the baselines built at each one's size, one run per cell. A margin here is in bar widths,
the bar minus the loss over the bar minus the teacher's loss on the binding check, so that the teacher sits at $+1$
and the bar at $0$ in every arm. Group pruning on language was built after the other baselines' test scores were
known (LA5) and is exploratory wherever it enters a count below. Sources: \texttt{xmodal/final\_breaks/breaks.json},
\texttt{xmodal/final\_buys/buys.json} and the csv files beside them.

\paragraph{OBS sparsity breaks at a size.}
Within a teacher OBS sparsity never fails at a smaller size than one at which it passes, in \xqObsInvWithin{} of
\xqObsInvWithinN{} pass-fail pairs, while the agents do in \xqAgInvWithin{} of \xqAgInvWithinN{}
(\xqAgInvWithinPct\%). Its margin falls with the reduction at every teacher, with a median within-teacher Spearman
correlation of \xbRhoObs{} that is negative at \xbRhoObsNeg{} of \xqRhoTeachersN, against \xbRhoAg{} for the agents,
negative at \xbRhoAgNeg{} of \xqRhoTeachersN. Figure~\ref{fig:sbreaks} shows the verdicts.

\paragraph{Distance below the bar.}
An agent that fails does so just under the bar, with \xbAllAgFailWithin{} of the \xbAllAgFailN{} agent failures
within one bar width and a median of \xbAllAgMissMed. The four structured baselines are whitened low-rank
factorisation, group pruning as published and with refit, and the uniform cut + refit control. They pass \xbStructPass{}
of \xbStructN{} cells, all at most \xbStructMaxPass\% removed, and their failures sit a median of
\xbStructFailMedAbs{} bar widths below the bar. The first failure of OBS sparsity is shallow, at
\xbSpObsFirstFailNorm, \xbImObsFirstFailNorm{} and \xbLmObsFirstFailNorm{} bar widths in speech, image and language.
The agents' passes keep a median of \xbSpAgSlackMed, \xbImAgSlackMed{} and \xbLmAgSlackMed{} bar widths in hand, a
modality contrast that rests on few runs and is fragile.

\paragraph{Matched size.}
At the submissions' sizes OBS sparsity alone passes at \xbAllMcObsOnly{} sizes and the agent alone at
\xbAllMcAgentOnly, with \xbAllMcBoth{} passing for both and \xbAllMcNeither{} for neither (exact McNemar
$p=\xbAllMcP$). The agent side of the discordant pairs is $n=\xbAllMcAgentOnly$, so the test shows that OBS sparsity
wins more often below its break and gives no estimate of how often the agents win past it. The discordant counts,
OBS-only against agent-only, are \xbSpMcObsOnly{} and \xbSpMcAgentOnly{} in speech ($p=\xbSpMcP$), \xbImMcObsOnly{}
and \xbImMcAgentOnly{} in image ($p=\xbImMcP$) and \xbLmMcObsOnly{} and \xbLmMcAgentOnly{} in language
($p=\xbLmMcP$). Both agent-only passes are language submissions, at \xbFrLlamaAg\% of Llama 3.2 3B and
\xbFrOlmoeAg\% of OLMoE-1B-7B, past every size at which OBS sparsity passes on language (\xbLmObsMaxPass\%).

\paragraph{Where OBS sparsity breaks.}
Pooled over teachers, the last pass and first failure of OBS sparsity are \xbSpObsMaxPass{} and \xbSpObsMinFail\%
on speech and \xbLmObsMaxPass{} and \xbLmObsMinFail\% on language. The language bracket holds within one teacher
only on Qwen2.5-0.5B (\xbFrQwenObsLastPass{} to \xbFrQwenObsFirstFail\%, interpolated crossing \xbFrQwenObsCross\%).
On Llama 3.2 3B the nearest tested sizes are \xbFrLlamaObsLastPass{} and \xbFrLlamaObsFirstFail\%, and on
OLMoE-1B-7B \xbFrOlmoeObsLastPass{} and \xbFrOlmoeObsFirstFail\%, so their breaks may lie anywhere in those ranges.
On images OBS sparsity breaks later and by network. A logistic fit places the image break at \xbImObsBreak\% (95\%
bootstrap interval \xbImObsBreakLo{} to \xbImObsBreakHi), with MobileNetV3-L between \xbFrMnvObsLastPass{} and
\xbFrMnvObsFirstFail\% and ResNet-18 between \xbFrRetObsLastPass{} and \xbFrRetObsFirstFail\%. Pooled over the three
modalities the logistic break is \xbAllObsBreak\% for OBS sparsity (\xbAllObsBreakLo{} to \xbAllObsBreakHi) and
\xbAllAgBreak\% for the agents (\xbAllAgBreakLo{} to \xbAllAgBreakHi). Where passes and failures separate perfectly,
as for OBS sparsity on speech and language, the logistic break is undefined and only the bracket is reported.

Supplement~IX gives the margin lost per point removed, the headroom, the speed, the index buffers, the exchange rates by edit type and the residual stream.

\paragraph{Selective and uniform factorisation.}
The agents factorise selectively. Among the \xyLowrankN{} submissions whose removal is mostly low rank, the median
factorises \xyLowrankFracMed\% of its weight layers and none more than \xyLowrankFracMax\%, and \xyLowrankPass{} of
them pass. Whitened low-rank factorisation factorises every dense layer and passes \xbSpSvdPass{} of \xbSpN,
\xbImSvdPass{} of \xbImN{} and \xbLmSvdPass{} of \xbLmN{} sizes in speech, image and language, which is the uniform
allocation of Appendix~\ref{sec:xalloc} at the submissions' sizes.

\section{Allocation and sensitivity}
\label{sec:xalloc}

This appendix tests whether the agents' per-layer allocation, rather than their operators, explains their passes.

\paragraph{Sensitivity maps on seven teachers.}
Each of the \xaSensLayers{} prunable layers of the \xaSensTeachers{} speech and image teachers was cut alone to
half of its weights with each closed-form operator and the calibration drift was measured against the folded
teacher. The drift is unequal across the layers of every teacher, with a Gini coefficient of \xaSensGiniLo{} to
\xaSensGiniHi{} for whitened low-rank factorisation and a most sensitive layer that drifts \xaSensMaxOverMedLo{}
to \xaSensMaxOverMedHi{} times the median layer. The ranking belongs to the layer more than to the operator, since
the low-rank and OBS maps agree at a rank correlation of \xaSensAgreeLo{} to \xaSensAgreeHi. Halving a layer
instead of quartering it multiplies its drift by \xaSensHalfOverQuarterLo{} to \xaSensHalfOverQuarterHi. The
cheap predictors do not recover the map: parameter share correlates with low-rank drift at a median of
\xaSensRhoParam, depth at \xaSensRhoDepth, and the layer-local error that the operator minimises at
\xaSensRhoTail. At equal weights removed from one layer OBS sparsity is the least damaging operator on
\xaSensObsBest{} of the \xaSensObsBestN{} layers, which is the per-layer reason the stacked models of
Appendix~\ref{app:s1} work.

\paragraph{The allocation counterfactual.}
For each of the \xaCfRuns{} speech and image submissions with a per-layer profile, three models were built from
the folded teacher with one operator, whitened low-rank. A turns the agent's kept fractions into ranks, U is the
uniform rule of SVD-LLM at the same parameter count, and G2 is a sensitivity-weighted greedy calibrated on the
single-layer map and floored at the measured ranks. At equal parameters U drifts a median \xaCfUoverA{} times
more than A, above one in \xaCfUoverAgt{} of \xaCfRuns{} runs (speech \xaCfUoverASp, image \xaCfUoverAIm), and A
passes the development bar in \xaCfApass{} runs where U passes in \xaCfUpass. The floored greedy matches the
agents (median ratio \xaCfGtwoOverA), whereas the same greedy without the floor is \xaCfGOverA{} times worse and
fails by an order of magnitude on the largest budgets, where the first-order model no longer holds. Consider the
\xaCfAdvN{} runs in which the submission passed the sealed test and the whitened low-rank baseline at its size
failed. In these runs the agent's allocation with the baseline's own operator recovers the development pass in \xaCfAdvA, the
uniform allocation in \xaCfAdvU{} and the unfloored greedy in \xaCfAdvG. The allocation therefore carries part of
the advantage on development data. The single-layer terms add: over the \xaCfAddN{} A and U
builds the predicted drift tracks the measured drift at a rank correlation of \xaCfAddSpearman{} with a median
measured-to-predicted ratio of \xaCfAddRatio. The agents avoid sensitive layers through size rather than through a
sensitivity ranking. A run's removed share per layer correlates with the layer's parameter share at a median
\xaCfCutsRhoParam{} and with drift per removed weight at \xaCfCutsRhoPerWeight{} (negative in
\xaCfCutsRhoPerWeightNeg{} of \xaCfCutsRhoPerWeightN{} runs), but with the fixed-fraction drift at only
\xaCfCutsRhoFixed. On the compute side, every passing OBS candidate executes all of its teacher's
multiply-accumulates. \xaDomFewerMacs{} of the \xaDomPassN{} passing submissions therefore execute fewer than
every passing OBS candidate, \xaDomDominating{} dominate at least one on both bytes and compute, and
\xaDomFewerBytes{} store fewer bytes than the smallest passing OBS candidate of their teacher. Sources:
\texttt{creative/allocation/summary.json}.

\paragraph{Three small decoders, no agent.}
The same measurements were repeated on \xaLaModels{} decoder language models that no agent pruned, Qwen3-0.6B,
LFM2-350M and TinyLlama-1.1B, with the floored greedy standing in for an agent's allocation
(Supplement~IV gives the per-model values). Over their \xaLaLayers{} prunable linears the
single-layer map is as unequal as on the teachers (Gini \xaLaGiniLo{} to \xaLaGiniHi) and as shared between
operators (\xaLaAgreeLo{} to \xaLaAgreeHi). Parameter share and the whitened tail predict it better than they
do in speech and image (\xaLaRhoParamLo{} to \xaLaRhoParamHi{} and \xaLaRhoTailLo{} to \xaLaRhoTailHi). At 10,
20 and 30\% of the prunable parameters removed, the floored allocation drifts \xaLaUoverGtwo{} times less than the
uniform rule in the median over \xaLaBudgets{} budgets (range \xaLaUoverGtwoLo{} to \xaLaUoverGtwoHi, above one
in \xaLaUoverGtwoGt). Its excess test perplexity over the teacher is \xaLaPplExcess{} times smaller (above one
in \xaLaPplExcessGt{} of \xaLaBudgets). The gap is smaller than the \xaCfUoverA{} the agents' allocations open and
it closes as the floor binds: at 30\% on TinyLlama the two allocations are indistinguishable (drift ratio
\xaLaTinyThirtyU, perplexity \xaLaTinyThirtyPplU{} against \xaLaTinyThirtyPplG). The unfloored greedy is
\xaLaGoverGtwo{} times worse than the floored one, as on the teachers. The floored allocation is a floor-limited
proxy for an agent, which could cut past the measured point where it has measured that doing so is safe. The
language rows of this analysis therefore bound the mechanism from below and are not an agent result. Sources:
\texttt{language/allocation/summary.json}.

\section{Survival across the sixty submissions}
\label{sec:xsurvival}

\begin{figure}[tp]
\centering
\includegraphics[width=\textwidth]{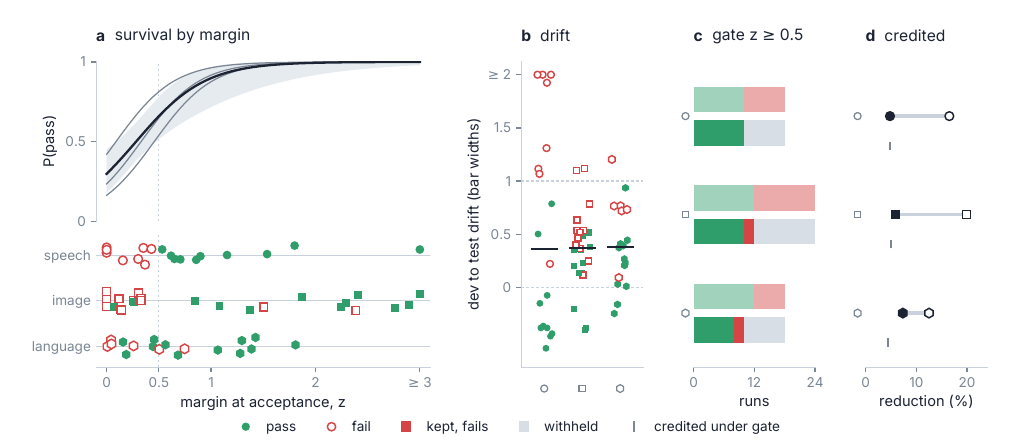}
\caption{\textbf{Across the sixty submissions, survival on the sealed test follows the development margin at acceptance in all three modalities.} (a)~Probability of passing the sealed test against
the development margin at acceptance, in each arm's paired unit. Fit: Firth logistic with modality offsets (black: pooled;
grey: the three modalities; band: 90\%). Below: every submission, filled where it passes. (b)~Loss from
development to test, in units of the bar's own width (the distance from the teacher's development score to the bar).
Bars: medians; values above 2 drawn at 2. (c)~The rule $z\geq0.5$ against the submissions as made (upper
bars, lighter): kept and passing, kept and failing (red), withheld. (d)~Mean claimed (hollow) and credited (filled)
reduction per modality; tick: the credited mean under the gate. Markers: speech circles, image squares, language
hexagons. Produced by \texttt{analysis/xmodal/survival/fig\_survival.py}.}
\label{fig:survival_app}
\end{figure}

This appendix asks what predicts survival on the sealed test, and whether a margin gate at acceptance would have helped.
Figure~\ref{fig:survival_app} shows the margin model, the loss from development to test and the gate.

Of the \xaSurvN{} submissions \xaSurvPass{} pass the sealed test (\xaSurvPassSp{} of \xaSurvNSp{} speech,
\xaSurvPassIm{} of \xaSurvNIm{} image, \xaSurvPassLm{} of \xaSurvNLm{} language). The statistics below are
Firth-penalised logistic regressions with penalised likelihood-ratio tests, a run-level bootstrap stratified by
modality (\xaSurvBoot{} draws), exact conditional tests stratified by modality, and leave-one-run-out prediction.
With \xaSurvFail{} failures every multi-term model is under-powered, and the paragraph on vendor and calls states
what the sixty runs cannot separate. Sources: \texttt{xmodal/survival/survival.json} and the csv files beside it.

\paragraph{Two margins.}
Each arm registered its own margin unit. It is $z$ over the paired standard error of the binding check in speech and
image, and over the teacher's bootstrap standard deviation of the development mean in language, where no per-item
candidate scores were kept. A common unit, the margin over the scorer's unpaired resampling error, can be formed
for all sixty, but it is uninformative for speech, whose bar sits inside the development noise. No speech
submission is more than \xaSurvZcommonMaxSp{} unpaired errors above its bar (median \xaSurvZcommonMedSp), while
image and language submissions reach \xaSurvZcommonMaxIm{} and \xaSurvZcommonMaxLm. Within speech the paired unit
separates survival completely (AUC \xaSurvAucSp, exact Mann-Whitney $p$ = \xaSurvMwPSp) and the unpaired unit only
partly (AUC \xaSurvAucCommonSp, $p$ = \xaSurvMwPCommonSp). Everything below therefore uses each arm's own unit,
which is the quantity Equation~\ref{eq:margin} defines.

\paragraph{The margin model.}
Survival follows the margin in all three arms, with AUC \xaSurvAucSp{} in speech ($p$ = \xaSurvMwPSp),
\xaSurvAucIm{} in image ($p$ = \xaSurvMwPIm) and \xaSurvAucLm{} in language ($p$ = \xaSurvMwPLm). The median
margin at acceptance of passes against fails is \xaSurvZpassSp{} against \xaSurvZfailSp{} in speech,
\xaSurvZpassIm{} against \xaSurvZfailIm{} in image and \xaSurvZpassLm{} against \xaSurvZfailLm{} in language. The
pooled fit with modality offsets (Figure~\ref{fig:survival_app}a) gives \xaFitSlopeOwn{} log-odds per unit of margin (standard error \xaFitSeOwn,
$p$ = \xaFitPOwn; bootstrap-by-run 95\% interval \xaFitCiOwnLo{} to \xaFitCiOwnHi, positive in
\xaFitSharePosOwn\% of resamples). The modality offsets add nothing once the margin is known
($p$ = \xaFitModalityPOwn) and the slope does not differ between modalities ($p$ = \xaFitInteractionPOwn). The
margin-only curve crosses even odds at $z=\xaFitZhalf$ and reaches nine in ten at about $z=\xaFitZninety$. Held
out one run at a time, margin plus modality predicts the verdict with AUC \xaLoroAucOwn{} and accuracy
\xaLoroAccOwn, against AUC \xaLoroAucModality{} for the modality alone. The \xaCandN{} speech development
candidates of Section~\ref{s:margin} (\xaCandPass{} passing, AUC \xaCandAuc) are the candidate-level counterpart
that the other two arms cannot reproduce.

\paragraph{One gate for three bar widths.}
Applied as a keep-or-withhold rule in each arm's own unit, $z\geq0.5$ keeps \xaGateKeptAll{} of the \xaSurvN{}
submissions and \xaGateKeptFailAll{} of the \xaSurvFail{} failures. Speech keeps \xaGateKeptSp{}, of which
\xaGateKeptFailSp{} fail, image \xaGateKeptIm{} with \xaGateKeptFailIm{} failures, and language \xaGateKeptLm{} with
\xaGateKeptFailLm. The rule withholds \xaGateWithheldAll{} submissions, of which \xaGateWithheldPassAll{} would have passed.
The failure rate among submitted models falls from \xaSurvFailPct\% (Clopper-Pearson \xaShipFailCpLo{} to
\xaShipFailCpHi\%) to \xaGateFailPct\% (\xaGateFailCpLo{} to \xaGateFailCpHi\%) at a cost of \xaGateCredCost{}
points of mean credited reduction (\xaGateShipCredAll\% to \xaGateCredAll\%). At $z\geq1$ the result is
\xaGateOneKeptFail{} failures in \xaGateOneKept{} kept and \xaGateOneCred\% credited. A leave-one-run-out choice
of the threshold, under a loss that charges a kept failure its claimed reduction, selects $0.5$ in all
\xaLoroGateOwnFolds{} folds (value \xaLoroGateOwnValue{} per run against \xaLoroGateShipValue{} as submitted). In
the common unit the same procedure selects \xaGateCommonThr{} in every fold but keeps \xaGateCommonKeptFail{}
failures and withholds \xaGateCommonWithheldPass{} passes, because it keeps \xaGateCommonKeptSp{} speech
submissions and at $0.5$ none. A threshold on the margin as a share of the bar's width is worse still
(\xaLoroGateBarFailsKept{} failures kept at its chosen \xaLoroGateBarThr), since the speech submissions that
equal the teacher on the binding check fail as often as the rest. The gate must be stated in each arm's paired
unit.

\paragraph{Margin, vendor and calls.}
At the submission level the vendor is not redundant given the margin alone, and the reason is a three-way
confound that sixty runs cannot break. Vendor alone separates survival (Claude \xaVendorClPass{} of \xaVendorClN,
OpenAI \xaVendorOaPass{} of \xaVendorOaN; exact stratified $p$ = \xaVendorAloneP), and given margin and modality
it still adds \xaVendorGivenZBeta{} log-odds ($p$ = \xaVendorGivenZP), while given the vendor the margin adds
$p$ = \xaZGivenVendorP. Held out one run at a time, vendor plus modality predicts slightly better (log-likelihood
\xaLoroLlVendor, accuracy \xaLoroAccVendor) than margin plus modality (\xaLoroLlOwn, \xaLoroAccOwn). The
development calls carry the vendor information. Given margin and vendor, calls add $p$ = \xaCallsGivenZVendorP{}
(\xaCallsGivenZVendorBeta{} log-odds per call). Given margin and calls, the vendor adds nothing
($p$ = \xaVendorGivenZCallsP); given vendor and calls, the margin adds $p$ = \xaZGivenVendorCallsP. Calls and
margin are negatively correlated in every arm (\xaCallsZRhoSp, \xaCallsZRhoIm, \xaCallsZRhoLm), and the best
held-out model is margin plus calls plus modality (log-likelihood \xaLoroLlCalls, AUC \xaLoroAucCalls). Within
vendor the picture splits. Among the \xaVendorOaN{} OpenAI runs the margin still orders survival (AUC
\xaWithinOaAuc, $p$ = \xaWithinOaMwP). Among the \xaVendorClN{} Claude runs it does not (AUC
\xaWithinClAuc), because two of their \xaWithinClFails{} failures are the large-claim image submissions of Supplement~IX.
The candidate-level evidence that does separate margin from agent, the \xaCandN{} speech candidates with a vendor
term of $p = \candVendorP$, exists only in the speech arm. The sentence that the agent adds nothing once the
margin is known therefore belongs to speech, and the submission-level statement is the weaker one. The margin is
the quantity a protocol can gate on, and it orders survival within the vendor that accepted near the bar.

Supplement~IX gives the drift from development to test, the price of compression and the roles of operator, tier and network.

\section{\texorpdfstring{Agent behaviour and blind coding}{Agent behaviour and blind coding}}
\label{app:behaviour}

This section summarises how the agents worked and the blind strategy coding of all three studies.
The image study's behaviour analysis is in Supplement~III.

\subsection{\texorpdfstring{Working styles}{Working styles}}
\label{sec:process}
\label{sec:behaviour_lm}

The run logs show two working styles. The Claude agents measured candidates on calibration data and called the development scorer rarely, while the OpenAI agents called it early and often.
In speech the Claude agents spent 70\% of their wall clock in GPU jobs on calibration audio, and the OpenAI agents spent 71\% waiting for development scores.
The agents' own messages show the same split: every Claude speech run discussed measurement noise and the held-out test, and no OpenAI run mentioned the test.
In language the OpenAI agents again used more development calls, in every pair. These counts are descriptive, and vendor and harness are confounded.
Supplement~XIII gives the timelines, the counts for each study and the agents' quotes.

\subsection{Strategy coding and rule audit}
\label{sec:coding}

Two blind coders from different vendors, \texttt{claude-opus-5-5} and \texttt{gpt-6.1-sol}, coded every run of the three studies from anonymised transcripts and code with a frozen codebook. They agree on most items and least on storage outside the parameter count and, in language, on weight sharing. In speech and images only Opus 5.5 flagged integer buffers, in both vendors' runs.
A scripted audit of the raw harness logs, reported with the speech coding, finds no breach of the rules: no gradient error raised, no gradient code, no sub-agent attempt and an empty list of uncounted tensors in every manifest. Supplement~X gives the procedure, the coding tables with agreement per item and the per-study findings.

\section{\texorpdfstring{Run metadata and limitations in full}{Run metadata and limitations in full}}
\label{app:meta}

This section gives the run settings and the limitations in full. Supplement~VIII gives the harness record of every speech run.

\paragraph{Run settings.}
All runs used one container image (\texttt{sha256:9bd8f86a\ldots}), toolkit commit \texttt{5c59a46f256ebdae}, PyTorch
\torchVersion{}, Claude Code \claudeVersion{} and the Codex CLI \codexVersion{}. They ran at reasoning effort \texttt{high}, seed 0,
with \maxCalls{} development calls and \runHours{} hours per run. The single prompt was ``Read BRIEF.md and complete the
task.'' Claude Code ran with \texttt{--restricted --tools Bash,Read,Edit,Write,NotebookEdit --permission-mode acceptEdits}
and no skills, hooks, servers or memory files. The Codex CLI ran with a workspace-write profile, network off, user
configuration ignored and sub-agent spawning removed from its tool list. No run
stalled on an API outage, and no sub-agent spawn was attempted.

\paragraph{Limitations in full.}
Each cell holds one run, because a run costs hours of a frontier model and repeats invite picking the best one.
A difference between two agents on one network may reflect a single attempt rather than the agent, and we therefore
draw conclusions only from patterns that repeat across networks and tiers. Every result
belongs to a model together with its vendor's harness, and we cannot say whether the search on the scorer by the
OpenAI agents comes from the models or from the Codex CLI. The two harnesses differ in ways that we documented but
could not equalise, including the account e-mail that Claude Code places in context and the tools that each CLI
exposes. The development set was small by design, and a larger one would have changed the incentive to search on it.
The clean VoxCeleb bar was also tight by design, and a looser bar would have passed more of the trunk edits. The task
rewards parameter count alone, and all ten networks are compact, up to about seven billion stored parameters, next to
the models of tens of billions of parameters for which most one-shot
methods were designed. Finally, the orchestrator is a model from one of the two vendors. It had no role in any run,
but it did the exploratory reading of Supplement~I, which is why the strategy coding of record
uses a second coder from the other vendor.

\end{document}